%% file: main.tex
\documentclass{article}
\usepackage{hyperref}

\newif\ifpreprint
\preprinttrue
\ifpreprint
  \usepackage[preprint]{icml2027}
  \usepackage{dustfront}
\else
  \usepackage{icml2027}           %
\fi

\input{preamble}

\input{macros}
\finaltrue

\newcommand{\papertitle}{Dust: Small Open Models That Write 3D Assets as Code}
\newcommand{\paperauthors}[1]{%
  #1{Thibault Neveu}#1{Andrea Loy}#1{Lucy Paureau}#1{Maëlys Jusseaux}%
  #1{Glenn Avezoux}#1{Fadwa Qorchi}#1{July Rabot}}
\newcommand{\paperaffiliation}{Sandflow}
\newcommand{\papercorrespondence}{Thibault Neveu}
\newcommand{\paperemail}{thibault.neveu@sandflow.ai}

\icmltitlerunning{\papertitle}
\ifpreprint
  \dustpdfmeta{\papertitle}{\paperauthors{\dustpdfauthor}}
\else
  \newcommand{\icmlsandflowauthor}[1]{\icmlauthor{#1}{sandflow}}
\fi

\begin{document}

\ifpreprint
  \dustlinks{\href{https://huggingface.co/collections/Sandflow/dust}{\raisebox{-0.18em}{\includegraphics[height=1.05em]{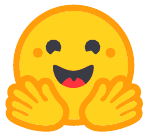}}\,\textcolor{dustviolet}{Models}}%
    \quad
    \href{https://huggingface.co/collections/Sandflow/sand3d-datasets}{\raisebox{-0.18em}{\includegraphics[height=1.05em]{figures/logos/huggingface}}\,\textcolor{dustviolet}{Data}}%
    \qquad
    \href{http://sandflow.ai/dust}{\raisebox{-0.12em}{\includegraphics[height=0.9em]{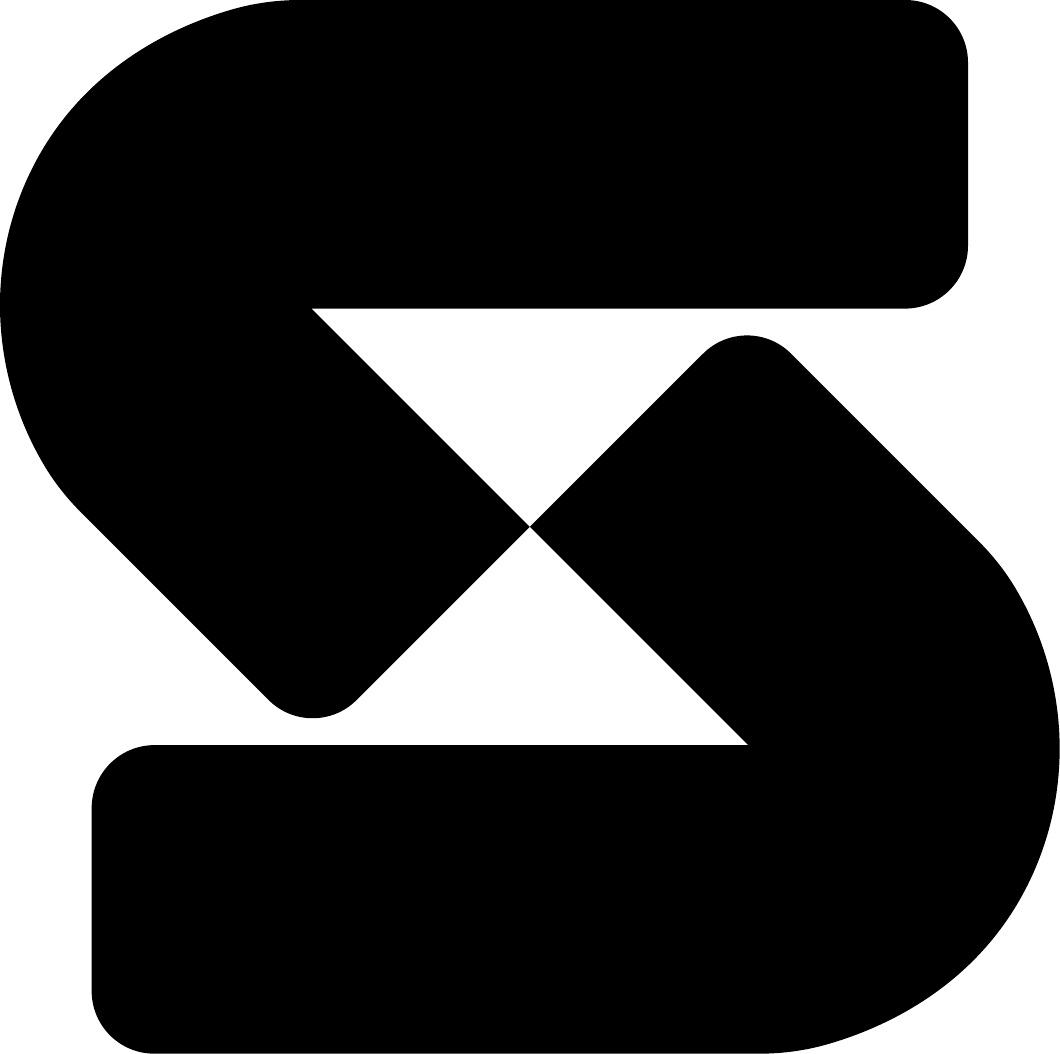}}\,\textcolor{dustviolet}{sandflow.ai/dust}}}
  \twocolumn[
    \dustfront{wordmark}{\paperauthors{\dustauthor}}{\paperaffiliation}%
      {Correspondence to: \papercorrespondence{} \textless\paperemail\textgreater}{sections/00-abstract}
    \icmlkeywords{3D generation, code generation, reinforcement learning}
    \input{figures/teaser}
  ]
  \dustnotice
\else
  \twocolumn[
    \icmltitle{\papertitle}
    \begin{icmlauthorlist}
      \paperauthors{\icmlsandflowauthor}
    \end{icmlauthorlist}
    \icmlaffiliation{sandflow}{\paperaffiliation}
    \icmlcorrespondingauthor{\papercorrespondence}{\paperemail}
    \icmlkeywords{3D generation, code generation, reinforcement learning}
    \vskip 0.3in
  ]
  \printAffiliationsAndNotice{}
  \input{sections/00-abstract}
\fi
\input{sections/01-introduction}
\input{sections/02-related-work}
\input{sections/03-sand3d}
\input{sections/04-training}
\input{sections/05-results}

\input{sections/06-substrate}
\input{sections/07-conclusion}
\input{sections/08-impact}

\bibliographystyle{icml2027}
\bibliography{refs}

\newpage
\appendix
\crefalias{section}{appendix}
\crefalias{subsection}{subappendix}
\crefalias{subsubsection}{subsubappendix}
\onecolumn
\input{sections/A-appendix}

\end{document}

%% file: preamble.tex
\usepackage[T1]{fontenc}
\usepackage{amsmath,amssymb}
\usepackage{graphicx}
\usepackage{booktabs}
\usepackage{subcaption}
\usepackage{xcolor}
\usepackage{colortbl} %
\usepackage{xspace}
\usepackage{microtype}
\usepackage{needspace}
\usepackage{placeins} %
\usepackage{listings} %
\usepackage{tikz}     %
\usetikzlibrary{arrows.meta,positioning}
\makeatletter
\@ifpackageloaded{natbib}{}{\usepackage[numbers,sort&compress]{natbib}}
\@ifpackageloaded{hyperref}{}{\usepackage[colorlinks,allcolors=blue!60!black]{hyperref}}
\makeatother
\usepackage[capitalise,noabbrev]{cleveref} %

\graphicspath{{figures/}{figures/}}

\colorlet{figcodemute}{black!40} %
\lstdefinestyle{figcode}{
  language=Python,
  basicstyle=\def\ttdefault{zi4}\ttfamily\fontsize{4.1}{4.75}\selectfont,
  keywordstyle=\color{blue!55!black},
  commentstyle=\color{black!50},
  stringstyle=\color{green!35!black},
  showstringspaces=false,
  upquote=true,
  columns=fixed,
  basewidth=0.5em, %
  breaklines=true,
  postbreak=\mbox{\textcolor{figcodemute}{$\hookrightarrow$}\space},
  breakindent=6pt,
  numbers=left,
  numberstyle=\fontsize{3.2}{4.75}\fontfamily{zi4}\selectfont\color{figcodemute},
  numbersep=2.5pt,
  xleftmargin=7.5pt,
  aboveskip=0pt,
  belowskip=0pt,
  tabsize=4,
}

%% file: macros.tex
\newif\iffinal

\makeatletter
\DeclareRobustCommand{\res}[1]{%
  \@ifundefined{res@#1}%
    {\PackageError{numbers}{Unknown result key `#1'}%
      {The key is not in paper/numbers.tex. Check its spelling there,
       or add the number to a frozen source and run python3 scripts/numbers.py.}}%
    {\@nameuse{res@#1}}}
\makeatother
\input{numbers}

\newcommand{\sand}{Sand3D\xspace}
\newcommand{\sandval}{Sand3D-Bench\xspace}
\newcommand{\bpy}{\texttt{bpy}\xspace}
\newcommand{\cadquery}{CadQuery\xspace}
\newcommand{\articraft}{Articraft\xspace}
\newcommand{\articraftsdk}{Articraft SDK\xspace}
\newcommand{\featurescript}{FeatureScript\xspace}
\newcommand{\glsl}{GLSL\xspace}
\newcommand{\threejs}{three.js\xspace}
\newcommand{\objaverse}{Objaverse\xspace}

\newcommand{\twoB}{2B\xspace}
\newcommand{\fourB}{4B\xspace}
\newcommand{\nineB}{9B\xspace}
\newcommand{\qwenbase}{Qwen3.5\xspace}
\newcommand{\rlckpt}{RL~3000\xspace}
\newcommand{\dust}{Dust\xspace}
\newcommand{\dustTwo}{Dust-2B\xspace}
\newcommand{\dustFour}{Dust-4B\xspace}
\newcommand{\dustNine}{Dust-9B\xspace}

\newcommand{\codebench}{3DCodeBench\xspace}
\newcommand{\pthreedbench}{P3D-Bench\xspace}
\newcommand{\cadbench}{CADBench\xspace}
\newcommand{\dino}{DINOv3\xspace}
\newcommand{\dinotwo}{DINOv2\xspace}
\newcommand{\siglip}{SigLIP-2\xspace}
\newcommand{\unithreed}{Uni3D\xspace}

\newcommand{\zerotocad}{Zero-To-CAD\xspace}
\newcommand{\codeverse}{3DCodeVerse\xspace}
\newcommand{\ccby}{CC~BY~4.0\xspace}
\newcommand{\ccbync}{CC~BY-NC~4.0\xspace}

\newcommand{\gptFiveFive}{GPT-5.5\xspace}
\newcommand{\gptFiveFour}{GPT-5.4\xspace}
\newcommand{\gptSol}{GPT-6.2 Sol\xspace}
\newcommand{\opusFiveFive}{Claude Opus 5.5\xspace}
\newcommand{\opusFourSeven}{Claude Opus 4.7\xspace}
\newcommand{\geminiThreeOne}{Gemini 3.1 Pro\xspace}
\newcommand{\kimiKThreeOne}{Kimi K3.1 Pro\xspace}
\newcommand{\kimiKTwoSix}{Kimi K2.6\xspace}
\newcommand{\mistralLargeFour}{Mistral Large 4\xspace}
\newcommand{\deepseekFourOne}{DeepSeek-V4.1-Flash\xspace}
\newcommand{\glmFiveThree}{GLM-5.3-Flash\xspace}
\newcommand{\qwenFour}{Qwen4-35B-A3B\xspace}
\newcommand{\qwenThreeEight}{Qwen3.8-27B\xspace}
\newcommand{\codingdino}{CodingDINO\xspace}
\newcommand{\cadrille}{cadrille\xspace}
\newcommand{\fluxklein}{FLUX~3 Image Klein\xspace}
\newcommand{\cadcoder}{CAD-Coder\xspace}
\newcommand{\nanobanana}{Nano Banana~2 Flash\xspace} %

\newcommand{\figcodehead}[3]{%
  \par\noindent{\footnotesize\textbf{#1}\hfill\scriptsize #2\,\textperiodcentered\,#3}\par
  \vspace{-1pt}\noindent\rule{\linewidth}{0.4pt}\par\vspace{2pt}}

\newcommand{\finding}[1]{\par\noindent\textbf{#1}\enspace}

\newcommand{\keeptogether}{\Needspace{12\baselineskip}}

%% file: figures/teaser.tex
\newcommand{\teasercaption}{Selected assets built by the \dust models in a single attempt.
    Center: an input image generated by \nanobanana, part of the program \dustNine wrote for it, and the built asset.
    Unmarked assets come from free prompts, not a benchmark, and \cref{sec:appendix-gallery-raw} shows every output of \dustNine on these prompts.}
\ifpreprint
  {\centering
    \includegraphics[width=\textwidth]{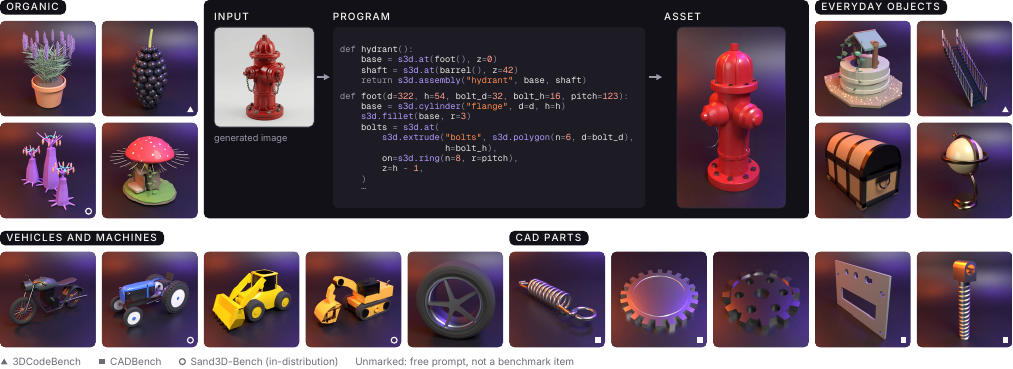}\par
    \captionof{figure}{\teasercaption}
    \label{fig:teaser}\par}
  \vskip 0.2in
\else
  \begin{figure*}[t]
    \centering
    \includegraphics[width=\textwidth]{teaser-compact}
    \caption{\teasercaption}
    \label{fig:teaser}
  \end{figure*}
\fi

%% file: sections/00-abstract.tex
\begin{abstract}
Frontier language models write programs that build 3D assets.
Small open models rarely do, and we argue that what they lack is structured training data.
We propose a three-part recipe, starting with \sand: a compact Python language for 3D modeling, in which we write, with one structure, a corpus of more than \res{corpus.total.floor} industrial, hard-surface and organic assets that we release.
A model is fine-tuned on this corpus, then trained by reinforcement learning with a reward that checks validity, connectivity and absolute scale on top of appearance and geometry.
The resulting models, \dust, have \twoB to \nineB parameters and write each program in a single attempt.
On three 3D generation benchmarks, the \nineB model is ahead of every open model we evaluate in rigid F1, up to a mixture of experts of \res{model.kimik31.params-total} parameters, and on \codebench our models are statistically indistinguishable in shape from two of the frontier models we evaluate. %
On \codebench, fine-tuning takes the base models from almost no valid program to valid programs on two thirds of the tasks, and reinforcement learning then makes nearly all programs build and improves their shapes.
Controlled studies at equal assets show that the language matters: Blender Python programs are a median \res{tok.ratio.bpy.r1} times as long as their \sand programs, and on articulated assets, training in \sand nearly doubles the build rate of the SDK they were written in.
\end{abstract}

%% file: sections/01-introduction.tex
\section{Introduction}
\label{sec:intro}

\ifpreprint\else\input{figures/teaser}\fi

A program that builds a 3D asset exposes the asset's parts and dimensions as code that a person can read and edit~\citep{jones2020shapeassembly,dai2025meshcoder,raji2026proc3d}.
Frontier large language models (LLMs) now write such programs from images or text~\citep{gao20263dcodebench}, but this ability remains with large closed models.
On the benchmarks we evaluate, frontier models are far ahead of open ones, and small open models, out of the box, build almost no asset that resembles its target (\cref{tab:main,tab:stages}).
\Cref{fig:teaser} shows what small models build once trained with the recipe of this paper.

We argue that what small models lack is structured training data.
A large model can improve from rewards computed on the assets it builds, because it already writes programs that run.
When a model of a few billion parameters writes no valid program, a reward computed on the assets has nothing to reinforce: the model first needs supervised data that teaches it a code structure it can write reliably.
Nothing in this phase is specific to small models, but small models cannot do without it.

Three obstacles stand in the way of such data.
The first is the code itself.
General-purpose APIs such as Blender Python (\bpy) make programs long and open-ended: for the same CAD part, a \bpy program is a median \res{tok.ratio.bpy.r1} times as long as its \sand program (\cref{sec:sand3d-tokens}), and the \qwenbase bases write \bpy until their token limit without building anything (\cref{sec:appendix-sand3d-bench-tokens}).
Small models writing such long programs often repeat themselves until the token limit, and a program cut off there builds nothing (\cref{sec:substrate}).
\citet{gao20263dcodeverse} fine-tune the same \qwenbase-\nineB base, which then executes most of its \codebench programs, report the same loops under greedy decoding in their fine-tuned models, and remove them with a preference-optimization step on termination.
The second obstacle is the data.
Corpora of 3D programs exist, but each covers one domain, such as procedural \cadquery parts, or mixes languages and conventions (\cref{tab:corpora}).
Concurrent work translates many of them, ours included, into one geometry language~\citep{zheng2026code}, but without the materials and joints of the assets, and without one structure for how a program is written.
The third is the reward.
Rewards for 3D programs score how close the built shape is to its target, which is enough for a single part but not for an asset made of several.
A shape metric can score an assembly well while its parts float apart or have the wrong size.
\codebench reports floating parts even in programs that render~\citep{gao20263dcodebench}.
We expect a small model to depend on this signal more than a large one, since it has fewer priors to fall back on and learns what the reward pays for.
What makes an asset correct has to be written into the reward (\cref{sec:related}).

We give a recipe that addresses the three obstacles (\cref{fig:pipeline}).
\sand is an embedded Python language for 3D modeling whose level of abstraction keeps programs short while covering industrial, hard-surface and organic assets.
In it, a part is placed relative to a named face or frame of another, as with the mates introduced by Procedura~\citep{lin2026procedura}, so that the program states which part rests on which (\cref{sec:sand3d}).
\sand runs on Blender, but the vocabulary the model writes is ours: where \bpy follows Blender and its human scripters, and \cadquery its CAD kernel and the engineers who use it, \sand can evolve for the models that write it.
It already has: while agents wrote the corpus, we revised it from their errors, renaming arguments they misread, adding warnings where their mistakes were silent and adopting a verb they used unprompted (\cref{sec:appendix-sand3d-revisions}).
Its corpus can be rewritten by agents for each version, and the language only has to stay readable enough for a person to inspect and correct the asset.
This is a trade-off: in an ablation, the same model trained on a flat, compiled form of the language, one operation per line with no names, raised IoU on \zerotocad from \res{bc.source.iou} to \res{bc.bytecode.iou} and wrote \res{bc.tokens.ratio} times fewer tokens, but what it writes is no longer something a person can comfortably read or edit (\cref{sec:appendix-bytecode}).
We therefore keep the language as compact as readability allows, not as compact as possible.
We release a dataset of more than \res{corpus.total.floor} 3D assets, each represented as a \sand program (\cref{sec:corpus}).
The programs follow one structure, from the whole to the details: a program that assembles parts opens with a plan that names and places them, and builds each part further down (\cref{fig:program-map}).
We fine-tune \qwenbase models of \twoB, \fourB and \nineB on a multitask mix built around this corpus, then train them with reinforcement learning (RL) under a reward that checks, beside appearance and geometry, that the program runs without warnings, that the parts are attached and that the asset has the requested size (\cref{sec:training}).
We call the resulting models \dustTwo, \dustFour and \dustNine.

Supervised fine-tuning takes the base models from almost no valid program to about two thirds of the \codebench assets, and RL then brings nearly all of them to build and improves the shape of those that already did (\cref{sec:results-stages}).
On three benchmarks, \dust outperforms or is on par with every open model we evaluate, up to a mixture of experts of \res{model.kimik31.params-total} parameters, and on \codebench we measure no difference in rigid F1 from \gptFiveFive and \opusFiveFive, which stay ahead in appearance, while \gptSol remains ahead on all three (\cref{sec:results-main,sec:results-short}). %
Given a bounding box, \dust builds most assets within a tenth of the requested size on all three axes (\cref{sec:results-size}).
Controlled studies at \twoB isolate the code.
At equal assets, training in \sand gives slightly better shapes than \bpy or \cadquery on the parts both build, in distribution, and on articulated assets it builds nearly twice as often as the \articraftsdk the assets were written in, mostly because fewer programs reach the token limit (\cref{sec:substrate}).

Within \sand, how a program is written changes how often a small fine-tuned model builds the asset in one attempt: placing the plan first builds more programs than placing it last, lifting the numbers to constants at the top of the file makes far fewer programs build, and a few named constants from which the other dimensions derive build about as often as the released programs (\cref{sec:substrate-writing}).

Our contributions are the following.
\begin{itemize}
  \item \textbf{\sand and its corpus}: a compact embedded language for 3D modeling, and more than \res{corpus.total.floor} industrial, hard-surface and organic assets written in it with one structure, released publicly (\cref{sec:sand3d}).
  \item \textbf{A training recipe and the \dust models}: supervised fine-tuning on the corpus, then RL with a reward that adds runtime validity, connectivity and absolute scale to appearance and geometry, which lets small open models build 3D assets from images, views or text.
    The resulting \dust models at \twoB, \fourB and \nineB outperform or are on par with every open model we evaluate, and RL improves over fine-tuning at the three sizes (\cref{sec:training,sec:results}). %
  \item \textbf{A controlled study of the training code}: the same assets written in three languages, and the same \sand programs written six ways, under three seeds, to measure what the language of the programs and their writing contribute (\cref{sec:substrate}).
\end{itemize}

%% file: sections/02-related-work.tex
\section{Related work}
\label{sec:related}

\paragraph{Languages for 3D programs.}
Shape programs represent objects with geometric primitives~\citep{sharma2017csgnet,tian2019learning}, named parts with free parameters~\citep{jones2020shapeassembly}, or learned or designed libraries~\citep{jones2023shapecoder,jones2025shapelib}, and recent languages target LLMs~\citep{raji2026proc3d}.
A domain-specific language (DSL) makes programs short, but it also bounds what they can express: CAD languages describe manufactured parts, and the authors of an agent-centric DSL (aDSL) report that its agent is bounded by the language and its geometric primitives~\citep{wang2026adsl}.
At the other end, models write Blender Python (\bpy), an open-ended general-purpose API, after training~\citep{du2024blenderllm} or as training-free agents~\citep{lu2025ll3m,wang20263dcos}.
MeshCoder sits in between, with custom Blender functions that build objects part by part~\citep{dai2025meshcoder}.
It also shows how much the data limit such a language.
Its paired data are produced by its own part-to-code model, which keeps only the objects whose every part that model already reconstructs, and the paper targets human-made objects and leaves organic forms open.
How parts are placed matters as much as how they are drawn.
Procedura has a frozen frontier model assemble OpenSCAD parts through typed mates, so that a placement is computed from the frames of the parts rather than written as coordinates.
It argues that agents placing parts by transforms estimated from renders lose how the parts connect~\citep{lin2026procedura}.
\sand sits between these ends: an embedded language with a fixed vocabulary over \bpy, readable and editable by a person, abstract enough for short programs, general enough for CAD parts, organic objects and articulated assets, and with placement relative to named faces and frames (\cref{sec:sand3d}).
At equal assets, training in it gives slightly better shapes than \bpy or \cadquery on the parts both build, in distribution, from fewer training tokens, and on articulated assets it builds nearly twice as often as the \articraftsdk (\cref{sec:sand3d-tokens,sec:substrate}).

\paragraph{CAD as code.}
CAD models are generated as sketch-and-extrude sequences~\citep{wu2021deepcad,xu2024cadmllm} or as \cadquery Python: CAD-Recode from point clouds~\citep{rukhovich2024cadrecode}, \cadrille from point clouds, images or text~\citep{kolodiazhnyi2025cadrille}, and \cadcoder from images~\citep{doris2025cadcoder} or, in another model of the same name, from text~\citep{guan2025cadcoder}.
Zero-To-CAD uses an agent to synthesize a \cadquery corpus~\citep{ataei2026zerotocad}, and VisCAD writes FreeCAD Python for industrial parts~\citep{li2026viscad}.
These works show that code is a good target for single manufactured parts, and that a model trained on enough of it rebuilds them from points, images or text.
Their corpora come from one domain, often generated procedurally, and hold no organic forms.
Our corpus follows Zero-To-CAD in having agents write the programs, and extends that approach to three domains in one language: we rebuild its parts in \sand, next to organic and hard-surface assets.
\cadbench then tests whether a language that covers more domains loses ground on CAD parts (\cref{sec:results-main}).

\paragraph{Reinforcement learning for code-to-3D.}
After SFT, \cadrille and the text-conditioned \cadcoder use RL with geometric rewards~\citep{kolodiazhnyi2025cadrille,guan2025cadcoder}, for \cadrille intersection over union with an invalid-output penalty~\citep{kolodiazhnyi2025cadrille}.
CADFusion learns from a vision model's preferences over rendered CAD outputs~\citep{wang2025text}, and reinforcement learning from rendering feedback (RLRF) rewards renders of vector graphics~\citep{rodriguez2025rendering}.
CodingDINO trains an agent by multi-turn RL on execution validity and on the consistency of its renders with the target, in frozen DINO features and relative depth~\citep{yu2026codingdino}, and PartPO rewards the code of each part of a program that builds many parts~\citep{zhang2026partpo}.
Most of these rewards score how close the output looks to the target or how much it overlaps it.
For an asset made of several parts, such scores are no longer enough: an assembly can overlap its target well and still have floating parts, the wrong size or a cut that did nothing.
Our reward keeps appearance and geometry, and adds what makes the asset usable: whether the program runs without warnings, whether its parts are attached and whether it has the requested size (\cref{sec:training-reward}).

\begin{table}[t]
  \caption{Languages of public corpora of 3D programs, and what the corpora written in each cover: CAD parts, everyday objects, articulated assets, organic assets, whole scenes and materials, as each paper and release page give them ($\checkmark$ covered, $\circ$ only a small subset or part of the domain).
    \codeverse, written in six languages, contributes to several rows.
    $^{*}$URDF describes joints over meshes, not the geometry.
    \Cref{tab:corpora-full} gives the corpora in detail, with their sizes, licenses and sources.}
  \label{tab:corpora}
  \centering
  \scriptsize
  \setlength{\tabcolsep}{2.5pt}
  \input{tables/corpora-compact}
\end{table}

\paragraph{Corpora and benchmarks.}
Training corpora hold programs in \cadquery~\citep{rukhovich2024cadrecode,ataei2026zerotocad,elistratov2026cadevolve}, OpenSCAD~\citep{fresacher2026codecad}, FeatureScript~\citep{pyatov2026cadfs}, \bpy~\citep{du2024blenderllm,dai2025meshcoder}, the \articraftsdk~\citep{zhou2026articraft}, URDF~\citep{lyu2026rfwa} or scene layouts~\citep{avetisyan2024scenescript,mao2025spatiallm}, or in several languages at once~\citep{gao20263dcodeverse}.
The corpora of each language cover some of the domains of \cref{tab:corpora}, and \codeverse covers more of them only by mixing languages.
The \sand corpus covers industrial, hard-surface, articulated and organic assets, with their materials, in one language with one structure, but holds no whole scenes.
Our external benchmarks are \codebench, object reconstruction over categories drawn from Infinigen~\citep{gao20263dcodebench,raistrick2023infinite}, and \cadbench, which we evaluate from rendered views~\citep{doris2026cadbench} (\cref{sec:results-protocol}).

\paragraph{Concurrent work.}
Code-Any-Shape translates programs from public corpora, the \sand corpus among them, into GeoFunc, one geometry language over Blender, and trains a \fourB model by SFT and RL on execution and Chamfer distance to write a program from one untextured render~\citep{zheng2026code}.
Its language describes geometry only: the materials and joints of the translated assets have no counterpart in it.
Its ablation of the output language agrees with ours: the same recipe trained on \bpy builds less often and writes longer programs (\cref{sec:substrate-language}).
Our models are trained on varied inputs, from one to four views and renders under several lightings to drawing sheets, photo-like images and text, read the official inputs of each benchmark, write materials and joints, and are trained with a reward that also scores appearance, size and connectivity.

%% file: tables/corpora-compact.tex
\begin{tabular}{@{}l@{\hspace{4pt}}p{0.33\columnwidth}@{\hspace{3pt}}cccccc@{}}
\toprule
Language & Largest public corpora & CAD & Obj. & Art. & Org. & Scene & Mat. \\
\midrule
GeoFunc & \raggedright CAS-600K (617K) & \checkmark & \checkmark &  & \checkmark &  &  \\
\bpy & \raggedright MeshCoder (100K), BlendNet, \codebench, \codeverse & $\circ$ & \checkmark &  & \checkmark & $\circ$ & \checkmark \\
\cadquery & \raggedright CAD-Recode (1M), \zerotocad, CADEvolve, \codeverse & \checkmark & $\circ$ & $\circ$ &  &  &  \\
OpenSCAD & \raggedright CodeCAD (76K) & \checkmark & $\circ$ &  &  &  &  \\
FeatureScript & \raggedright CADFS (450K) & \checkmark &  &  &  &  &  \\
\articraftsdk & \raggedright \articraft (10K) &  & \checkmark & \checkmark &  &  & $\circ$ \\
URDF$^{*}$ & \raggedright RFW-A (402K) &  & \checkmark & \checkmark &  &  & \checkmark \\
\threejs & \raggedright \codeverse (305) &  & $\circ$ &  &  & $\circ$ & $\circ$ \\
Scene layout & \raggedright SceneScript (100K), SpatialLM (12K) &  &  &  &  & \checkmark &  \\
\midrule
\sand & \raggedright \sand (\res{corpus.total.k}) & \checkmark & \checkmark & \checkmark & \checkmark &  & \checkmark \\
\bottomrule
\end{tabular}

%% file: sections/03-sand3d.tex
\section{\sand and its corpus}
\label{sec:sand3d}

\sand sits between the two kinds of languages of \cref{sec:related}.
A general API such as \bpy can express anything, but a program spends its tokens creating and applying each cutter and modifier.
A domain-specific language keeps programs short, but whole domains fall outside what it can express.
\sand aims for programs that are short to write, general enough for CAD parts, organic objects and articulated assets, and that let a model reason about parts relative to each other.
We describe its design (\cref{sec:sand3d-design}), the length of its programs (\cref{sec:sand3d-tokens}) and the corpus written in it (\cref{sec:corpus}).

\input{figures/program-map}

\subsection{Design}
\label{sec:sand3d-design}

\sand is an embedded domain-specific language (eDSL)~\citep{hudak1996building}: a vocabulary of Python functions over \bpy, the Python API of Blender.
We call these functions \emph{verbs}: a program imports the eDSL and builds the asset with them.
The verbs cover profiles, solids, edits, placement, natural forms and assembly (\cref{tab:verbs} in \cref{sec:appendix-sand3d-api}, and \cref{fig:verbs} for how often the corpus calls each).
Three rules shape the language, and one convention shapes its programs.

\textbf{Closed vocabulary.}
By design, a program uses Python control flow (loops, conditions, functions) and named \sand operations such as \texttt{revolve}, \texttt{shell} and \texttt{hole}, and does not call \bpy or \texttt{bmesh} directly.

\textbf{Feedback a model can act on.}
An invalid call either raises an error that names the failing operation, or, when a reasonable result exists, builds it and warns.
A corner radius too large for its sides is clamped, and a cut that misses the part leaves it unchanged.
Both choices serve a model that learns from what its program does.
An error that names the operation tells an agent what to fix.
A warning lets the asset build, so that RL can grade the fault with a penalty set per warning instead of scoring the whole program as a failure, which would leave the model little to improve on (\cref{sec:training-reward}).
\Cref{tab:warnings} lists the warnings and their penalties.

\textbf{Grounded units and origin.}
Lengths are in millimeters unless the program sets another unit, so a program states the absolute size of its asset.
Primitives are built on the plane $z = 0$, and most faces are named by the verb that made them (\texttt{top}, \texttt{side}), so a placement reads as a relation to a named face or frame.
As with the mates of Procedura~\citep{lin2026procedura}, the program states which part rests on which, and the library computes where.

\textbf{From the whole to the details.}
The convention belongs to the corpus rather than to the library: the programs we release that assemble parts are written top-down.
It opens with the plan, a function named after the asset that calls one function per part, places each part on a frame of its parent and declares each joint on that frame.
The part functions come after the plan, and each builds its geometry with its dimensions written in place.
A model that writes such a program decides the parts and their layout before it writes any of them (\cref{fig:program-map}).
The common convention of human-written code goes the other way, with constants declared first and the assembly last.
\Cref{sec:substrate-writing} tests these choices on the same assets, with a \twoB model after fine-tuning only: the writing changes how often the model builds an asset in one attempt.
Placing the plan first builds more programs than placing it last.
Lifting the dimensions to constants at the top of the file, as human-written code does, makes far fewer programs build, and a few named constants from which the other dimensions derive build about as often as our convention.

\subsection{Program length}
\label{sec:sand3d-tokens}

We counted tokens per program with the \qwenbase-\twoB tokenizer, without special tokens, on the \res{tok.n} single CAD parts of the substrate study (\cref{sec:substrate}), from \zerotocad~\citep{ataei2026zerotocad} and ABC, each written in \sand, \cadquery and \bpy.
The pool keeps parts that both \sand and \bpy already rebuild (\cref{sec:appendix-sand3d-pool}), so the counts say nothing about parts that one of the two fails to rebuild.
\sand programs are the shortest of the three: for the same part, the median \bpy program is \res{tok.ratio.bpy.r1} times as long, and the median \cadquery program \res{tok.ratio.cadquery.r1} times (\cref{fig:program-length}a).
The difference is what the library does for the program: the \sand program states the profile and the features, while the \bpy program also creates and applies each cutter and modifier (\cref{fig:languages} in the appendix shows one part in the three languages).
For the same part, a small model thus has fewer tokens to write, and fewer in which to start repeating itself (\cref{sec:substrate}).

\input{figures/program-length}

On the benchmarks, the length of a program also depends on its writer.
To hold the structure fixed, we prompted \opusFiveFive, \gptSol and \kimiKThreeOne for the program structure of \dust: one root function, then one function and one material per part.
Under this prompt, the \bpy programs of \gptSol and \kimiKThreeOne remain longer than those of \dustNine on both benchmarks, by a median ratio of \res{plen.cb3d.sol.all} and \res{plen.cb3d.kimik31.all} on \codebench (\cref{fig:program-length}b).
The programs of \opusFiveFive show no measurable difference in length from those of \dustNine on hard-surface assets, and are shorter on organic ones, where they hold \res{plen.cb3d.opus55.literals.organic} times as many numeric literals on \codebench.
Translated into \sand by the same method, the shorter \opusFiveFive programs become shorter still (\cref{fig:program-length}c).
This suggests that the organic gap comes from a sparser method, not from the language (\cref{sec:appendix-sand3d-bench-tokens}).

\subsection{The corpus}
\label{sec:corpus}

\textbf{Sources.}
The \sand corpus supplies the asset--program pairs of the supervised fine-tuning (SFT) mix (\cref{sec:training-sft}).
Every program was written by a frontier LLM agent that runs its program, sees what it builds and revises it within a fixed budget of calls (\cref{sec:appendix-sand3d-construction}).
Any recent frontier model that writes code well can do this transcription, and the choice between them is one of cost and quality.
For everyday objects from \objaverse, the agent rebuilds a source mesh and is shown how far its asset is from it.
For CAD parts from \zerotocad and for articulated assets from \articraft~\citep{zhou2026articraft}, it rewrites the source program, in \bpy or in the \articraftsdk, into \sand and is scored against the source mesh and joints.
The Nature set is created from scratch and depends on no source dataset: its prompts are drawn from a taxonomy of natural subjects, plants, fungi, rocks, terrain, water and ice, plus objects crafted from natural materials, outdoor props and reclaimed objects (\cref{tab:nature}).
It has no living creatures and no cloth.
\Cref{tab:corpora} compares it with prior corpora.

\textbf{Public datasets.}
We release \res{corpus.total} programs as \res{corpus.datasets} public datasets, which rebuild assets of \objaverse, \zerotocad, CADFS, \articraft, AutoMate and SimReady, and include the Nature set.
All are written in the same language with the same structure, whatever their domain.
Each record holds a program, a render and the exported file, under \ccby, and a record rebuilt from a source asset keeps that asset's license.
A record enters only after its program is run again and passes a quality threshold (\cref{sec:appendix-sand3d-construction}).
Concurrent work already translates part of the corpus into its own language~\citep{zheng2026code}.

\textbf{In-distribution test set.}
\sandval is a test set made by the pipeline of the corpus and kept out of training (\cref{sec:results}): its objects and subjects are not in the training set, but they come from the same sources and are built by the same pipeline, so its distribution stays close to the training one.
Its \res{val.n} assets are half hard-surface \objaverse objects and half Nature assets.
Two public benchmarks built independently of our corpus, \codebench and \cadbench, complement it (\cref{sec:results}).

%% file: figures/program-map.tex
\begin{figure*}[t]
  \centering
  \begin{tikzpicture}[x=1cm,y=1cm]
  \node[anchor=north west,inner sep=0,text width=7.90cm,font=\fontsize{7}{8.4}\selectfont] at (0.00,0.32) {\textbf{(a)} A program of the released corpus (\articraft source)};
  \node[anchor=center,inner sep=0] at (1.450,-1.829) {\includegraphics[width=2.90cm,height=3.56cm,keepaspectratio]{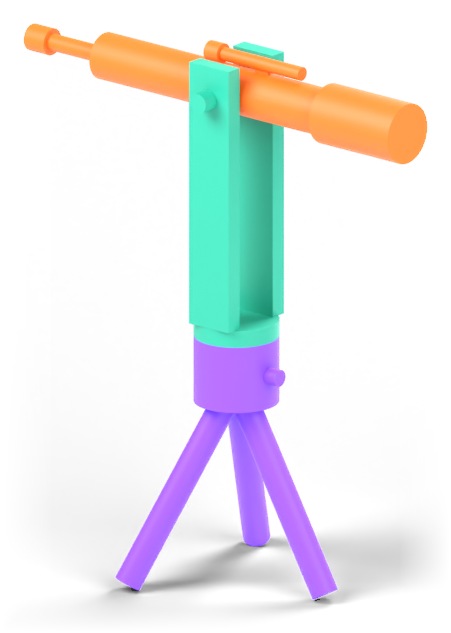}};
  \node[anchor=west,inner sep=0,font=\fontfamily{zi4}\fontsize{5.2}{6.75}\selectfont] at (3.250,-0.169) {\strut def\ tabletop\_telescope():};
  \node[anchor=east,inner sep=0,font=\fontsize{6}{7}\selectfont\itshape,text=black!60] at (7.900,-0.169) {the plan};
  \node[anchor=west,inner sep=0,font=\fontfamily{zi4}\fontsize{5.2}{6.75}\selectfont] at (3.250,-0.406) {\strut \ \ \ \ base\ =\ {\color[HTML]{793CFF}\bfseries tripod\_base}()};
  \node[anchor=west,inner sep=0,font=\fontfamily{zi4}\fontsize{5.2}{6.75}\selectfont] at (3.250,-0.643) {\strut \ \ \ \ head\ =\ {\color[HTML]{16A085}\bfseries tripod\_head}()};
  \fill[fill={rgb,255:red,239;green,237;blue,232}] (3.190,-0.762) rectangle (7.900,-0.999);
  \node[anchor=west,inner sep=0,font=\fontfamily{zi4}\fontsize{5.2}{6.75}\selectfont] at (3.250,-0.880) {\strut \ \ \ \ f\ =\ s3d.local(base,\ 0,\ 0,\ 145)};
  \fill[fill={rgb,255:red,239;green,237;blue,232}] (3.190,-0.999) rectangle (7.900,-1.236);
  \node[anchor=west,inner sep=0,font=\fontfamily{zi4}\fontsize{5.2}{6.75}\selectfont] at (3.250,-1.118) {\strut \ \ \ \ head\ =\ s3d.at(head,\ on=f)};
  \node[anchor=west,inner sep=0,font=\fontfamily{zi4}\fontsize{5.2}{6.75}\selectfont] at (3.250,-1.355) {\strut \ \ \ \ s3d.joint("azimuth\_joint",\ head,\ f,\ ...)};
  \node[anchor=west,inner sep=0,font=\fontfamily{zi4}\fontsize{5.2}{6.75}\selectfont] at (3.250,-1.592) {\strut \ \ \ \ tube\ =\ {\color[HTML]{FF6408}\bfseries telescope\_tube}()};
  \fill[fill={rgb,255:red,239;green,237;blue,232}] (3.190,-1.711) rectangle (7.900,-1.948);
  \node[anchor=west,inner sep=0,font=\fontfamily{zi4}\fontsize{5.2}{6.75}\selectfont] at (3.250,-1.829) {\strut \ \ \ \ f\ =\ s3d.local(head,\ 0,\ 0,\ 150)};
  \fill[fill={rgb,255:red,239;green,237;blue,232}] (3.190,-1.948) rectangle (7.900,-2.185);
  \node[anchor=west,inner sep=0,font=\fontfamily{zi4}\fontsize{5.2}{6.75}\selectfont] at (3.250,-2.067) {\strut \ \ \ \ tube\ =\ s3d.at(tube,\ on=f)};
  \node[anchor=west,inner sep=0,font=\fontfamily{zi4}\fontsize{5.2}{6.75}\selectfont] at (3.250,-2.304) {\strut \ \ \ \ s3d.joint("altitude\_joint",\ tube,\ f,\ ...)};
  \node[anchor=west,inner sep=0,font=\fontfamily{zi4}\fontsize{5.2}{6.75}\selectfont] at (3.250,-2.541) {\strut \ \ \ \ return\ s3d.assembly("tabletop\_telescope",\ ...)};
  \node[anchor=west,inner sep=0,font=\fontfamily{zi4}\fontsize{5.2}{6.75}\selectfont] at (3.250,-2.778) {\strut def\ {\color[HTML]{8F8B97}cyl}(...):\ {\color{black!45}...}};
  \node[anchor=east,inner sep=0,font=\fontsize{6}{7}\selectfont\itshape,text=black!60] at (7.900,-2.778) {a helper};
  \fill[fill={rgb,255:red,121;green,60;blue,255}] (2.980,-3.090) rectangle ++(0.15,0.15);
  \node[anchor=west,inner sep=0,font=\fontfamily{zi4}\fontsize{5.2}{6.75}\selectfont] at (3.250,-3.015) {\strut def\ {\color[HTML]{793CFF}\bfseries tripod\_base}():\ {\color{black!45}...}};
  \fill[fill={rgb,255:red,22;green,160;blue,133}] (2.980,-3.328) rectangle ++(0.15,0.15);
  \node[anchor=west,inner sep=0,font=\fontfamily{zi4}\fontsize{5.2}{6.75}\selectfont] at (3.250,-3.253) {\strut def\ {\color[HTML]{16A085}\bfseries tripod\_head}():\ {\color{black!45}...}};
  \fill[fill={rgb,255:red,255;green,100;blue,8}] (2.980,-3.565) rectangle ++(0.15,0.15);
  \node[anchor=west,inner sep=0,font=\fontfamily{zi4}\fontsize{5.2}{6.75}\selectfont] at (3.250,-3.490) {\strut def\ {\color[HTML]{FF6408}\bfseries telescope\_tube}():\ {\color{black!45}...}};
  \node[anchor=north east,inner sep=0,font=\fontsize{6}{7}\selectfont\itshape,text=black!60] at (7.900,-3.689) {\textcolor[HTML]{EFEDE8}{\rule[-0.4pt]{9pt}{5pt}}~parts placed on a frame of their parent};
  \node[anchor=north west,inner sep=0,text width=8.80cm,font=\fontsize{7}{8.4}\selectfont] at (8.35,0.32) {\textbf{(b)} A program written by \dustNine for a \codebench input};
  \node[anchor=center,inner sep=0] at (9.850,-1.948) {\includegraphics[width=3.00cm,height=3.80cm,keepaspectratio]{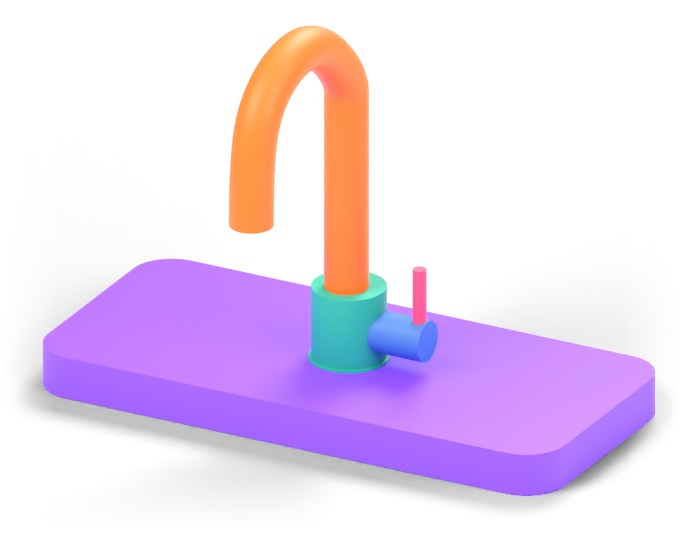}};
  \node[anchor=west,inner sep=0,font=\fontfamily{zi4}\fontsize{5.2}{6.75}\selectfont] at (11.700,-0.169) {\strut def\ faucet():};
  \node[anchor=east,inner sep=0,font=\fontsize{6}{7}\selectfont\itshape,text=black!60] at (17.150,-0.169) {the plan};
  \fill[fill={rgb,255:red,239;green,237;blue,232}] (11.640,-0.287) rectangle (17.150,-0.524);
  \node[anchor=west,inner sep=0,font=\fontfamily{zi4}\fontsize{5.2}{6.75}\selectfont] at (11.700,-0.406) {\strut \ \ \ \ base\ =\ s3d.at({\color[HTML]{793CFF}\bfseries base\_slab}(),\ x=14.17,\ y=-13.63,\ z=-22.8)};
  \fill[fill={rgb,255:red,239;green,237;blue,232}] (11.640,-0.524) rectangle (17.150,-0.762);
  \node[anchor=west,inner sep=0,font=\fontfamily{zi4}\fontsize{5.2}{6.75}\selectfont] at (11.700,-0.643) {\strut \ \ \ \ upright\ =\ s3d.at({\color[HTML]{16A085}\bfseries upright\_sleeve}(),\ x=14.17,\ ...)};
  \node[anchor=west,inner sep=0,font=\fontfamily{zi4}\fontsize{5.2}{6.75}\selectfont] at (11.700,-0.880) {\strut \ \ \ \ return\ s3d.assembly("faucet",\ base,\ upright)};
  \fill[fill={rgb,255:red,121;green,60;blue,255}] (11.430,-1.193) rectangle ++(0.15,0.15);
  \node[anchor=west,inner sep=0,font=\fontfamily{zi4}\fontsize{5.2}{6.75}\selectfont] at (11.700,-1.118) {\strut def\ {\color[HTML]{793CFF}\bfseries base\_slab}(...):\ {\color{black!45}...}};
  \fill[fill={rgb,255:red,22;green,160;blue,133}] (11.430,-1.430) rectangle ++(0.15,0.15);
  \node[anchor=west,inner sep=0,font=\fontfamily{zi4}\fontsize{5.2}{6.75}\selectfont] at (11.700,-1.355) {\strut def\ {\color[HTML]{16A085}\bfseries upright\_sleeve}(...):};
  \node[anchor=west,inner sep=0,font=\fontfamily{zi4}\fontsize{5.2}{6.75}\selectfont] at (11.700,-1.592) {\strut {\color{black!45}\ \ \ \ ...}};
  \fill[fill={rgb,255:red,239;green,237;blue,232}] (11.640,-1.711) rectangle (17.150,-1.948);
  \node[anchor=west,inner sep=0,font=\fontfamily{zi4}\fontsize{5.2}{6.75}\selectfont] at (11.700,-1.829) {\strut \ \ \ \ spout\ =\ s3d.at({\color[HTML]{FF6408}\bfseries arched\_spout}(),\ x=-0.7,\ y=-53.4,\ z=28.5)};
  \fill[fill={rgb,255:red,239;green,237;blue,232}] (11.640,-1.948) rectangle (17.150,-2.185);
  \node[anchor=west,inner sep=0,font=\fontfamily{zi4}\fontsize{5.2}{6.75}\selectfont] at (11.700,-2.067) {\strut \ \ \ \ barrel\ =\ s3d.at({\color[HTML]{3B6FB6}\bfseries control\_barrel}(),\ x=24.8,\ y=0,\ z=9)};
  \node[anchor=west,inner sep=0,font=\fontfamily{zi4}\fontsize{5.2}{6.75}\selectfont] at (11.700,-2.304) {\strut {\color{black!45}\ \ \ \ ...}};
  \fill[fill={rgb,255:red,255;green,100;blue,8}] (11.430,-2.616) rectangle ++(0.15,0.15);
  \node[anchor=west,inner sep=0,font=\fontfamily{zi4}\fontsize{5.2}{6.75}\selectfont] at (11.700,-2.541) {\strut def\ {\color[HTML]{FF6408}\bfseries arched\_spout}(...):\ {\color{black!45}...}};
  \fill[fill={rgb,255:red,59;green,111;blue,182}] (11.430,-2.853) rectangle ++(0.15,0.15);
  \node[anchor=west,inner sep=0,font=\fontfamily{zi4}\fontsize{5.2}{6.75}\selectfont] at (11.700,-2.778) {\strut def\ {\color[HTML]{3B6FB6}\bfseries control\_barrel}(...):};
  \node[anchor=west,inner sep=0,font=\fontfamily{zi4}\fontsize{5.2}{6.75}\selectfont] at (11.700,-3.015) {\strut {\color{black!45}\ \ \ \ ...}};
  \fill[fill={rgb,255:red,239;green,237;blue,232}] (11.640,-3.134) rectangle (17.150,-3.371);
  \node[anchor=west,inner sep=0,font=\fontfamily{zi4}\fontsize{5.2}{6.75}\selectfont] at (11.700,-3.253) {\strut \ \ \ \ lever\ =\ s3d.at({\color[HTML]{FF456A}\bfseries control\_lever}(),\ x=16.5,\ y=-0.5,\ z=17)};
  \node[anchor=west,inner sep=0,font=\fontfamily{zi4}\fontsize{5.2}{6.75}\selectfont] at (11.700,-3.490) {\strut {\color{black!45}\ \ \ \ ...}};
  \fill[fill={rgb,255:red,255;green,69;blue,106}] (11.430,-3.802) rectangle ++(0.15,0.15);
  \node[anchor=west,inner sep=0,font=\fontfamily{zi4}\fontsize{5.2}{6.75}\selectfont] at (11.700,-3.727) {\strut def\ {\color[HTML]{FF456A}\bfseries control\_lever}(...):\ {\color{black!45}...}};
  \node[anchor=north east,inner sep=0,font=\fontsize{6}{7}\selectfont\itshape,text=black!60] at (17.150,-3.926) {\textcolor[HTML]{EFEDE8}{\rule[-0.4pt]{9pt}{5pt}}~parts placed by coordinates};
  \end{tikzpicture}
  \caption{How the plan of a \sand program maps onto the asset it builds.
  Each asset is rendered with every part in the color of the function that builds it, and the program is cut down to the plan and the calls to part functions.
  (a)~A corpus program opens with the plan, which calls one function per part, places each part on a frame of its parent and declares the joints.
  (b)~A program of \dustNine also opens with a plan, but places its parts by coordinates, some of them from inside a part function.
  Both were chosen by hand, and \cref{fig:program-structure} gives longer extracts with their renders.}
  \label{fig:program-map}
\end{figure*}

%% file: figures/program-length.tex
\begin{figure}[t]
\centering
\includegraphics[width=\columnwidth]{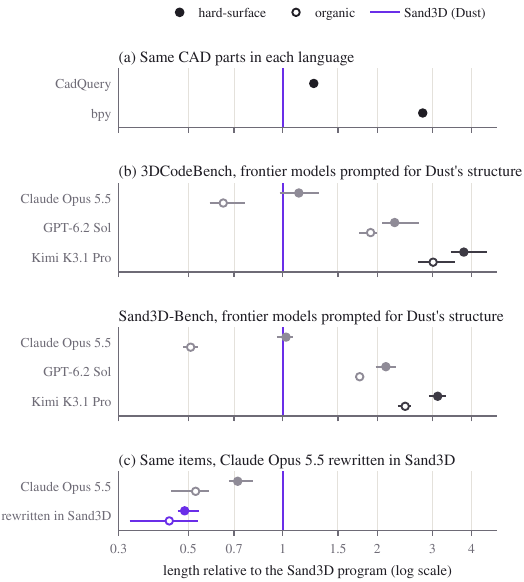}
\caption{Program length relative to a \sand program, median with \res{plen.level}\% interval in (b) and (c): above one, \sand is shorter.
(a)~The same CAD parts in three languages, against their \sand programs.
(b)~Frontier models prompted for the program structure of \dust, against \dustNine.
(c)~On the \codebench items where \opusFiveFive wrote shorter programs than \dustNine, the same programs rewritten in \sand are shorter still.}
\label{fig:program-length}
\end{figure}

%% file: sections/04-training.tex
\section{Training with an asset reward}
\label{sec:training}

\input{figures/training}

We trained the \qwenbase base models at \twoB, \fourB and \nineB in two stages: supervised fine-tuning (SFT) on a mix of tasks built around the programs of \cref{sec:sand3d}, then reinforcement learning (RL) with a reward computed on the built asset (\cref{fig:pipeline}).
We used the same data allocations, training objective and reward at all three sizes.
Each run used one node of \res{compute.gpus} GPUs: SFT took \res{compute.sft.2b.h} to \res{compute.sft.9b.h} hours on \res{compute.sft.2b.gpu} from \twoB to \nineB, and RL up to \dust \res{compute.rl.2b.h} to \res{compute.rl.9b.h} hours, on \res{compute.rl.2b.gpu} at \twoB and \fourB and on \res{compute.rl.9b.gpu} at \nineB (\cref{tab:compute}).

\subsection{Supervised fine-tuning}
\label{sec:training-sft}

The SFT mix holds \res{sft.examples} served examples, counting a repeated target each time, grouped into task families (\cref{fig:pipeline}, middle).
Editing is the largest family: the model receives a draft program and views of the target, and writes the edit.
Its drafts come from removing one to three parts of a corpus program, from variants of CAD programs, and from agent sessions, kept only when the edit improves the shape.
Neither RL nor our evaluation uses editing: the \dust models are trained by RL and evaluated on generation only.
The other families generate a program from visual inputs or from a text description, or transpile a \bpy or \articraftsdk program into \sand (\cref{fig:pipeline} lists their inputs).
Their visual inputs are one to four of four fixed views, a single render or an orbit of renders, a drawing sheet, a photo-like image, views of a simulated scan of the asset with its measured dimensions (Scan), or views of a subset of its parts, whose target is the program of that subset (Sub-assembly).
The inputs are varied by design, so that a model does not depend on one camera, lighting or rendering convention.
Every input but the text of a Nature asset is made by us from the asset (\cref{sec:appendix-training-inputs}): views rendered by our rasterizer or by Blender Cycles, orthographic drawing sheets, photo-like images generated from a render by an image model, \fluxklein~\citep{blackforestlabs2026flux3klein}, and captions written by an LLM from two renders.
Only some drawing sheets carry dimensions.
Elsewhere, the prompt can state the target's size, as its bounding box or its largest dimension, so that the program can be built at absolute scale.
Most examples target \sand, and the four-fixed-views and text families also target \bpy, \cadquery, the OpenGL Shading Language (\glsl), the \articraftsdk, \featurescript and \threejs.
\Cref{fig:pipeline} gives target-language shares across the full SFT mix.
A small share of the mix comes from subsets of the corpus of \citet{gao20263dcodeverse}: Shadertoy \glsl shaders, DeepCAD parts in \cadquery, a bio-inspired subset, coding-agent programs and \threejs scenes.
We did not select its \codebench factory collection, the generators that \codebench draws its objects from (\cref{sec:related}).
We fine-tuned all language-model weights with a warmup-stable-decay schedule (\cref{sec:appendix-training}).
The final SFT checkpoint of each size initialized its RL run, and \cref{tab:stages} reports all three.

\subsection{Reinforcement learning}
\label{sec:training-rl}

We started RL from the SFT checkpoint, with the vision encoder frozen, and optimized the policy $\pi_\theta$ with a variant of group relative policy optimization (GRPO) \citep{shao2024deepseekmath} (\cref{sec:appendix-training}).
Like DAPO~\citep{yu2025dapo}, we replace groups that carry no signal, clip the probability ratio asymmetrically, average the loss over tokens and drop the Kullback--Leibler penalty.
Each prompt is sampled as a group of $G$ programs, and each step trains on a fixed number of groups.
DAPO discards a group whose binary rewards are all equal.
Our rewards are continuous, so the sampler replaces the prompt of a group whose rewards barely vary.
It also gives a second chance, which DAPO does not: a group with some spread but no program that stands out, because its best reward is neither high nor far above the group median, draws $G$ more programs, once.
The advantage $A_i$ of program $o_i$ is its reward minus the mean over its group of $G$ or $2G$ programs.
Unlike the original GRPO, we do not divide it by the group's standard deviation, for two reasons.
Our rewards are continuous, and the division would amplify small differences within groups that vary little, the difficulty bias described by \citet{liu2025understanding}.
It would also cancel the margin by which a failed program falls below the worst program of its group that runs (\cref{sec:appendix-training}).
We exclude draws whose scoring fails for infrastructure reasons from both the group mean and the loss.
The policy maximizes a token-level clipped objective with asymmetric clipping, a capped importance weight for the rollout sampler, and no Kullback--Leibler penalty (\cref{eq:grpo}).

The RL pool holds \res{rl.groups} prompts for \sand generation, each an asset with one input and a reference mesh for scoring, and no editing task.
Its three domains are of about equal size (\cref{fig:pipeline}, right), and an organic asset appears twice, with two different inputs.
Each domain has its own reward profile for visual prompts, and the text prompts of organic assets and objects share a text-judge profile.
CAD parts come with four fixed views, orbit views or a drawing sheet, never with text, because the available CAD captions are not precise enough to rebuild a part, which its views describe better.
Organic assets come with the same visual inputs or a text description, and hard-surface objects from \objaverse add views of a part subset, single renders and photo-like images.
Prompts give a size as in SFT, or omit it.
We call \dust the checkpoint at step \res{rl.dust.step} of each run, the latest evaluated on every benchmark, in runs that went on to \res{rl.stop.min} to \res{rl.stop.max} steps (\cref{sec:appendix-results}).
Other evaluated checkpoints appear in \cref{tab:val-full,tab:cadbench-full}.

\subsection{The asset reward}
\label{sec:training-reward}

The reward asks of each generated asset a series of questions, from the most basic to the finest: does the program build, does the asset have the look and the shape of the target, is it the right size, does it hold together, and does it avoid silent no-ops.
Each question is one term, and the terms combine as
\begin{equation}
  r = \Phi_y(s) - \omega, \qquad s = \min(b, \kappa\, b),
  \label{eq:reward}
\end{equation}
where the base score $b$ answers look and shape, the factor $\kappa$ size, the adjustment $\Phi_y$ connectivity and the penalty $\omega$ validity.
We take them in that order.

\textbf{Does the program build.}
For visual and text prompts alike, a program is scored only if it emits an end token within the completion budget, runs in a supervised Blender worker within the time limit, and produces a valid, non-empty mesh $y$ within the vertex and face limits.
Otherwise it receives the failure reward (\cref{sec:appendix-training}), and no other term applies.

\textbf{Look and shape: the base score $b$.}
For a visual prompt of domain $d$, $b$ weighs an appearance term $D$ against a geometry term $F$:
\begin{equation}
  \begin{aligned}
    b &= w_d \max\!\big(\nu(D; D_0), -1\big)\\
      &\quad + (1 - w_d) \max\!\big(\nu(F; F_0), 0\big),\\
    \nu(x; x_0) &= (x - x_0) / (1 - x_0).
  \end{aligned}
  \label{eq:reward-base}
\end{equation}
Both terms are scored relative to trivial shapes: $D_0$ and $F_0$ are the best scores reached by the box that fills the target's bounding box and by the three axis-aligned elliptic cylinders inscribed in it, each capped below one.
After $\nu$, a score of zero means no better than the best of these shapes, and one a perfect score.
$D$ scores how the asset looks: it is the \dinotwo similarity between views of $y$ and of the target, rendered in clay for CAD parts and in their materials for organic assets and objects.
$F$ scores its shape: it is an F1 score of surface samples, at the threshold of rigid F1 (\cref{sec:results-protocol}) for objects and organic assets.
For CAD parts, it is the mean of surface F1 and sharp-edge F1, both computed at a stricter threshold.
Unlike the rigid alignment of evaluation, the reward takes $F$ at a pose selected by a quarter-turn search and a fit of scale and shift.
The weight $w_d$ of appearance differs by domain: CAD parts weigh appearance and geometry equally, objects lean toward appearance, and organic assets lean toward it most.
For a text prompt, a judge supplies $b$ instead, and the rest of \cref{eq:reward} is shared.
We ask a frozen vision-language model (VLM), \qwenbase \nineB, separate from the policy, whether the rendered asset depicts the caption.
Its probability of ``yes'', normalized over ``yes'' and ``no'', supplies $b$, as in VQAScore~\citep{lin2024evaluating}.
We chose it over \siglip because, on a pilot set of our renders, its scores agreed far better with those of a larger VLM judge (\cref{sec:appendix-training}).

\textbf{Size: the factor $\kappa$.}
Because $F$ is computed in normalized coordinates, a factor $\kappa$ scores absolute size in all three domains: one when the prompt gives no size, it falls linearly to zero as the relative size error and, for bounding-box prompts, the normalized center displacement grow.
Through $s = \min(b, \kappa\, b)$, a wrong size lowers a positive score and leaves a negative one as it is.

\textbf{Holding together: the adjustment $\Phi_y$.}
During development, we found that a program can raise its F1 and its \dinotwo similarity by adding parts that float away from the asset.
A component that floats farther from the main body than the target's own parts do therefore cannot raise the score: $\Phi_y$ discounts what it adds (\cref{sec:appendix-training}).

\textbf{Silent no-ops: the penalty $\omega$.}
$\omega$ is the largest warning severity under the domain's profile, subject to a cap, over the \sand runtime warnings the program raises, such as an empty intersection (\cref{tab:warnings}).
The CAD profile does not penalize a cut that removes nothing.
\Cref{sec:appendix-training} describes the pose search, connectivity adjustment, warning profiles and failure rewards.

SFT teaches the model to write \sand, and RL is meant to make it build more: more programs that yield usable assets, with the right look, shape and size, connected, and without silent no-ops.
\Cref{sec:results-stages} measures what RL adds over SFT at the three sizes.
We did not ablate the reward terms one by one (\cref{sec:conclusion}).

%% file: figures/training.tex
\begin{figure*}[t]
  \centering
  \definecolor{trencre}{HTML}{121117}\definecolor{trgris}{HTML}{6E6B76}
  \definecolor{trviolet}{HTML}{793CFF}\definecolor{trorange}{HTML}{FF6408}\definecolor{trcorail}{HTML}{FF456A}
  \newcommand{\trT}{\fontsize{8}{9.5}\fontseries{sb}\selectfont\color{trencre}}
  \newcommand{\trL}{\fontsize{6.5}{7.5}\fontseries{medium}\selectfont\color{trencre}}
  \newcommand{\trS}{\fontsize{6}{7}\fontseries{m}\selectfont\color{trgris}}
  \tikzset{
    trline/.style={draw=trencre!70, line width=0.45pt, line cap=round, line join=round},
    trtile/.style={fill=white, draw=trencre!14, line width=0.3pt, rounded corners=1.2pt},
    trpill/.style={fill=white, draw=#1!35, line width=0.4pt, rounded corners=2.5pt},
    trflow/.style={-{Stealth[length=3pt, width=3pt]}, draw=trencre!45, line width=0.6pt},
    trbig/.style={-{Stealth[length=4.5pt, width=4.5pt]}, draw=trencre!40, line width=1.1pt},
    pics/trmesh/.style={code={\draw[trline] (0,0.12)--(0.105,0.06)--(0.105,-0.06)--(0,-0.12)--(-0.105,-0.06)
      --(-0.105,0.06)--cycle (0,0)--(0,-0.12) (0,0)--(0.105,0.06) (0,0)--(-0.105,0.06);}},
    pics/trcode/.style={code={\draw[trline] (-0.045,0.085)--(-0.12,0)--(-0.045,-0.085) (0.045,0.085)--(0.12,0)
      --(0.045,-0.085) (0.025,0.1)--(-0.025,-0.1);}},
    pics/trjoint/.style={code={\draw[trline] (-0.12,-0.1)--(0,0.02)--(0.12,-0.1);
      \draw[trline, fill=white] (0,0.02) circle (0.035);
      \draw[trline, -{Stealth[length=1.6pt, width=1.8pt]}] (-0.08,0.08) arc (150:30:0.09);}},
    pics/trleaf/.style={code={\draw[trline] (-0.1,-0.1) .. controls (-0.11,0.06) and (0.03,0.11) .. (0.11,0.11)
      .. controls (0.11,-0.03) and (0.02,-0.11) .. cycle; \draw[trline] (-0.12,-0.12)--(0.04,0.04);}},
    pics/trbubble/.style={code={\draw[trline, rounded corners=0.8pt] (-0.12,-0.05) rectangle (0.12,0.11);
      \draw[trline] (-0.07,-0.05)--(-0.09,-0.12)--(-0.01,-0.05); \draw[trline] (-0.07,0.055)--(0.07,0.055)
      (-0.07,0.005)--(0.03,0.005);}},
    pics/trparts/.style={code={\draw[trline] (-0.12,-0.02) rectangle (-0.02,0.08) (0.02,-0.12) rectangle (0.12,-0.02);
      \draw[trline, dash pattern=on 0.6pt off 0.8pt] (-0.07,-0.02)--(-0.07,-0.07)--(0.02,-0.07);}},
    pics/treye/.style={code={\draw[trline] (-0.12,0) .. controls (-0.05,0.085) and (0.05,0.085) .. (0.12,0)
      .. controls (0.05,-0.085) and (-0.05,-0.085) .. cycle; \fill[trencre!70] (0,0) circle (0.035);}},
    pics/trscale/.style={code={\draw[trline, {Stealth[length=1.6pt, width=2pt]}-{Stealth[length=1.6pt, width=2pt]}]
      (-0.1,0)--(0.1,0); \draw[trline] (-0.125,-0.065)--(-0.125,0.065) (0.125,-0.065)--(0.125,0.065);}},
    pics/trlink/.style={code={\draw[trline] (-0.07,-0.045)--(0.07,0.045);
      \fill[trencre!70] (-0.08,-0.05) circle (0.04) (0.08,0.05) circle (0.04);}},
    pics/trwarn/.style={code={\draw[trline] (0,0.12)--(0.125,-0.095)--(-0.125,-0.095)--cycle;
      \draw[trline] (0,0.04)--(0,-0.025); \fill[trencre!70] (0,-0.06) circle (0.013);}},
    pics/trrun/.style={code={\draw[trline] (0,0) circle (0.13);
      \fill[trencre!70] (-0.04,0.065)--(0.07,0)--(-0.04,-0.065)--cycle;}},
    pics/trloop/.style={code={\draw[trline, -{Stealth[length=1.8pt, width=2.2pt]}] (0.11,0.03) arc (15:325:0.11);}},
  }
  {\fontfamily{Inter-TLF}\selectfont
  \begin{tikzpicture}[x=1cm, y=1cm]
    \fill[trviolet!7, rounded corners=5pt] (0,0) rectangle ++(4.55,-6.5);
    \draw[trviolet!30, line width=0.5pt, rounded corners=5pt] (0,0) rectangle ++(4.55,-6.5);
    \fill[trviolet] (0.36,-0.34) circle (0.15);
    \node[anchor=center, inner sep=0] at (0.36,-0.34) {\fontsize{6.5}{7}\fontseries{sb}\selectfont\color{white}1};
    \node[anchor=west, inner sep=0, yshift=-0.5pt] at (0.6,-0.34) {\trT \sand corpus};
    \node[anchor=west, inner sep=0] at (0.25,-0.72) {\trS Sources};
    \draw[trpill=trviolet] (0.25,-0.9) rectangle (4.3,-1.29);
    \pic at (0.47,-1.095) {trmesh};
    \node[anchor=base west, inner sep=0] at (0.72,-1.17) {\trL Everyday objects};
    \node[anchor=base east, inner sep=0] at (4.18,-1.17) {\trS \objaverse};
    \draw[trpill=trviolet] (0.25,-1.37) rectangle (4.3,-1.76);
    \pic at (0.47,-1.565) {trcode};
    \node[anchor=base west, inner sep=0] at (0.72,-1.64) {\trL CAD parts};
    \node[anchor=base east, inner sep=0] at (4.18,-1.64) {\trS \zerotocad};
    \draw[trpill=trviolet] (0.25,-1.84) rectangle (4.3,-2.23);
    \pic at (0.47,-2.035) {trjoint};
    \node[anchor=base west, inner sep=0] at (0.72,-2.11) {\trL Articulated assets};
    \node[anchor=base east, inner sep=0] at (4.18,-2.11) {\trS \articraft};
    \draw[trpill=trviolet] (0.25,-2.31) rectangle (4.3,-2.7);
    \pic at (0.47,-2.505) {trleaf};
    \node[anchor=base west, inner sep=0] at (0.72,-2.58) {\trL Nature};
    \node[anchor=base east, inner sep=0] at (4.18,-2.58) {\trS from scratch};
    \draw[trflow] (2.275,-2.74) -- ++(0,-0.24);
    \draw[trpill=trviolet, fill=trviolet!14] (0.25,-3.02) rectangle (4.3,-3.62);
    \pic at (0.5,-3.32) {trloop};
    \node[anchor=west, inner sep=0] at (0.75,-3.22) {\trL Coding agent};
    \node[anchor=west, inner sep=0] at (0.75,-3.45) {\trS writes, runs, looks, revises};
    \draw[trflow] (2.275,-3.66) -- ++(0,-0.24);
    \node[anchor=west, inner sep=0] at (0.25,-4.07) {\trL \res{corpus.total} programs\quad\trS \res{corpus.datasets} public datasets};
    \fill[white, rounded corners=1.2pt] (0.25,-5.223) rectangle ++(0.952,0.952);
    \begin{scope}\clip[rounded corners=1.2pt] (0.25,-5.223) rectangle ++(0.952,0.952);\node[inner sep=0] at (0.726,-4.746) {\includegraphics[height=0.952cm]{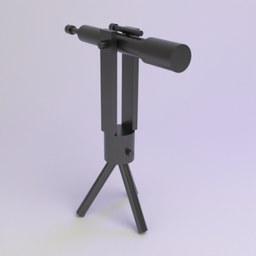}};\end{scope}
    \draw[trencre!14, line width=0.3pt, rounded corners=1.2pt] (0.25,-5.223) rectangle ++(0.952,0.952);
    \fill[white, rounded corners=1.2pt] (1.283,-5.223) rectangle ++(0.952,0.952);
    \begin{scope}\clip[rounded corners=1.2pt] (1.283,-5.223) rectangle ++(0.952,0.952);\node[inner sep=0] at (1.759,-4.746) {\includegraphics[height=0.952cm]{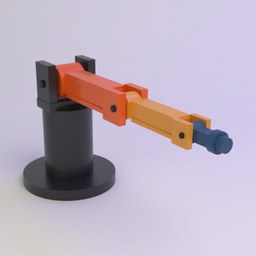}};\end{scope}
    \draw[trencre!14, line width=0.3pt, rounded corners=1.2pt] (1.283,-5.223) rectangle ++(0.952,0.952);
    \fill[white, rounded corners=1.2pt] (2.315,-5.223) rectangle ++(0.952,0.952);
    \begin{scope}\clip[rounded corners=1.2pt] (2.315,-5.223) rectangle ++(0.952,0.952);\node[inner sep=0] at (2.791,-4.746) {\includegraphics[height=0.952cm]{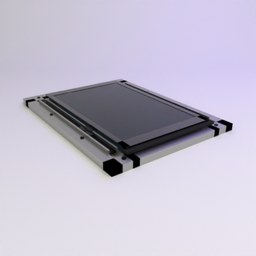}};\end{scope}
    \draw[trencre!14, line width=0.3pt, rounded corners=1.2pt] (2.315,-5.223) rectangle ++(0.952,0.952);
    \fill[white, rounded corners=1.2pt] (3.348,-5.223) rectangle ++(0.952,0.952);
    \begin{scope}\clip[rounded corners=1.2pt] (3.348,-5.223) rectangle ++(0.952,0.952);\node[inner sep=0] at (3.824,-4.746) {\includegraphics[height=0.952cm]{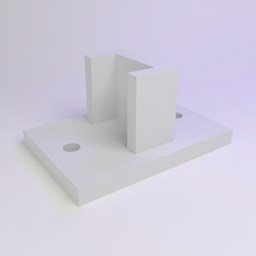}};\end{scope}
    \draw[trencre!14, line width=0.3pt, rounded corners=1.2pt] (3.348,-5.223) rectangle ++(0.952,0.952);
    \fill[white, rounded corners=1.2pt] (0.25,-6.255) rectangle ++(0.952,0.952);
    \begin{scope}\clip[rounded corners=1.2pt] (0.25,-6.255) rectangle ++(0.952,0.952);\node[inner sep=0] at (0.726,-5.779) {\includegraphics[height=0.952cm]{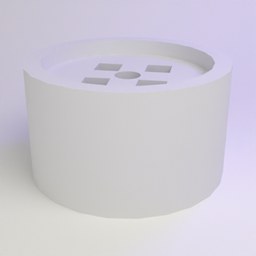}};\end{scope}
    \draw[trencre!14, line width=0.3pt, rounded corners=1.2pt] (0.25,-6.255) rectangle ++(0.952,0.952);
    \fill[white, rounded corners=1.2pt] (1.283,-6.255) rectangle ++(0.952,0.952);
    \begin{scope}\clip[rounded corners=1.2pt] (1.283,-6.255) rectangle ++(0.952,0.952);\node[inner sep=0] at (1.759,-5.779) {\includegraphics[height=0.952cm]{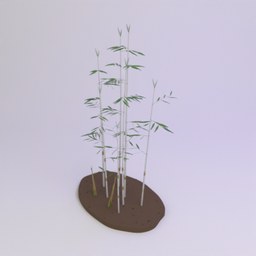}};\end{scope}
    \draw[trencre!14, line width=0.3pt, rounded corners=1.2pt] (1.283,-6.255) rectangle ++(0.952,0.952);
    \fill[white, rounded corners=1.2pt] (2.315,-6.255) rectangle ++(0.952,0.952);
    \begin{scope}\clip[rounded corners=1.2pt] (2.315,-6.255) rectangle ++(0.952,0.952);\node[inner sep=0] at (2.791,-5.779) {\includegraphics[height=0.952cm]{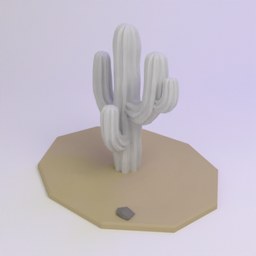}};\end{scope}
    \draw[trencre!14, line width=0.3pt, rounded corners=1.2pt] (2.315,-6.255) rectangle ++(0.952,0.952);
    \fill[white, rounded corners=1.2pt] (3.348,-6.255) rectangle ++(0.952,0.952);
    \begin{scope}\clip[rounded corners=1.2pt] (3.348,-6.255) rectangle ++(0.952,0.952);\node[inner sep=0] at (3.824,-5.779) {\includegraphics[height=0.952cm]{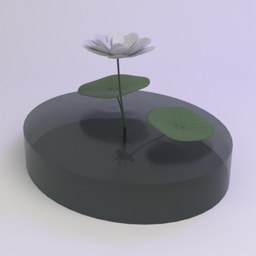}};\end{scope}
    \draw[trencre!14, line width=0.3pt, rounded corners=1.2pt] (3.348,-6.255) rectangle ++(0.952,0.952);
    \fill[trcorail!7, rounded corners=5pt] (4.97,0) rectangle ++(6,-6.5);
    \draw[trcorail!30, line width=0.5pt, rounded corners=5pt] (4.97,0) rectangle ++(6,-6.5);
    \fill[trcorail] (5.33,-0.34) circle (0.15);
    \node[anchor=center, inner sep=0] at (5.33,-0.34) {\fontsize{6.5}{7}\fontseries{sb}\selectfont\color{white}2};
    \node[anchor=west, inner sep=0, yshift=-0.5pt] at (5.57,-0.34) {\trT Supervised fine-tuning};
    \node[anchor=west, inner sep=0] at (5.22,-0.72) {\trS from \qwenbase \twoB, \fourB, \nineB\quad\res{sft.examples} examples};
    \draw[trpill=trcorail] (5.22,-0.9) rectangle ++(2.68,-0.7);
    \fill[white, rounded corners=1.2pt] (5.28,-1.54) rectangle ++(0.58,0.58);
    \begin{scope}\clip[rounded corners=1.2pt] (5.28,-1.54) rectangle ++(0.58,0.58);\node[inner sep=0] at (5.57,-1.25) {\includegraphics[height=0.58cm]{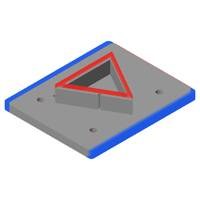}};\end{scope}
    \draw[trencre!14, line width=0.3pt, rounded corners=1.2pt] (5.28,-1.54) rectangle ++(0.58,0.58);
    \node[anchor=base west, inner sep=0] at (5.96,-1.19) {\trL Edit a draft};
    \fill[trencre!8, rounded corners=0.6pt] (5.96,-1.345) rectangle (7.06,-1.415);
    \fill[trcorail, rounded corners=0.6pt] (5.96,-1.345) rectangle (7.06,-1.415);
    \node[anchor=east, inner sep=0] at (7.78,-1.38) {\trS 31.7\%};
    \draw[trpill=trcorail] (5.22,-1.69) rectangle ++(2.68,-0.7);
    \fill[white, rounded corners=1.2pt] (5.28,-2.33) rectangle ++(0.58,0.58);
    \begin{scope}\clip[rounded corners=1.2pt] (5.28,-2.33) rectangle ++(0.58,0.58);\node[inner sep=0] at (5.57,-2.04) {\includegraphics[height=0.58cm]{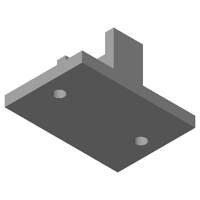}};\end{scope}
    \draw[trencre!14, line width=0.3pt, rounded corners=1.2pt] (5.28,-2.33) rectangle ++(0.58,0.58);
    \node[anchor=base west, inner sep=0] at (5.96,-1.98) {\trL Four views};
    \fill[trencre!8, rounded corners=0.6pt] (5.96,-2.135) rectangle (7.06,-2.205);
    \fill[trcorail, rounded corners=0.6pt] (5.96,-2.135) rectangle (6.974,-2.205);
    \node[anchor=east, inner sep=0] at (7.78,-2.17) {\trS 29.2\%};
    \draw[trpill=trcorail] (5.22,-2.48) rectangle ++(2.68,-0.7);
    \draw[trtile] (5.28,-3.12) rectangle ++(0.58,0.58);
    \pic at (5.57,-2.83) {trparts};
    \node[anchor=base west, inner sep=0] at (5.96,-2.77) {\trL Sub-assembly};
    \fill[trencre!8, rounded corners=0.6pt] (5.96,-2.925) rectangle (7.06,-2.995);
    \fill[trcorail, rounded corners=0.6pt] (5.96,-2.925) rectangle (6.45,-2.995);
    \node[anchor=east, inner sep=0] at (7.78,-2.96) {\trS 14.1\%};
    \draw[trpill=trcorail] (5.22,-3.27) rectangle ++(2.68,-0.7);
    \draw[trtile] (5.28,-3.91) rectangle ++(0.58,0.58);
    \pic at (5.57,-3.62) {trbubble};
    \node[anchor=base west, inner sep=0] at (5.96,-3.56) {\trL Text};
    \fill[trencre!8, rounded corners=0.6pt] (5.96,-3.715) rectangle (7.06,-3.785);
    \fill[trcorail, rounded corners=0.6pt] (5.96,-3.715) rectangle (6.389,-3.785);
    \node[anchor=east, inner sep=0] at (7.78,-3.75) {\trS 12.4\%};
    \draw[trpill=trcorail] (5.22,-4.06) rectangle ++(2.68,-0.7);
    \fill[white, rounded corners=1.2pt] (5.28,-4.7) rectangle ++(0.58,0.58);
    \begin{scope}\clip[rounded corners=1.2pt] (5.28,-4.7) rectangle ++(0.58,0.58);\node[inner sep=0] at (5.57,-4.41) {\includegraphics[height=0.58cm]{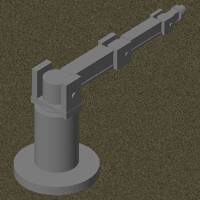}};\end{scope}
    \draw[trencre!14, line width=0.3pt, rounded corners=1.2pt] (5.28,-4.7) rectangle ++(0.58,0.58);
    \node[anchor=base west, inner sep=0] at (5.96,-4.35) {\trL Scan};
    \fill[trencre!8, rounded corners=0.6pt] (5.96,-4.505) rectangle (7.06,-4.575);
    \fill[trcorail, rounded corners=0.6pt] (5.96,-4.505) rectangle (6.117,-4.575);
    \node[anchor=east, inner sep=0] at (7.78,-4.54) {\trS 4.5\%};
    \draw[trpill=trcorail] (8.04,-0.9) rectangle ++(2.68,-0.7);
    \fill[white, rounded corners=1.2pt] (8.1,-1.54) rectangle ++(0.58,0.58);
    \begin{scope}\clip[rounded corners=1.2pt] (8.1,-1.54) rectangle ++(0.58,0.58);\node[inner sep=0] at (8.39,-1.25) {\includegraphics[height=0.58cm]{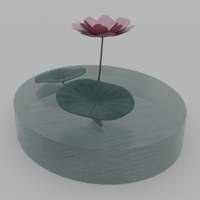}};\end{scope}
    \draw[trencre!14, line width=0.3pt, rounded corners=1.2pt] (8.1,-1.54) rectangle ++(0.58,0.58);
    \node[anchor=base west, inner sep=0] at (8.78,-1.19) {\trL Cycles orbit};
    \fill[trencre!8, rounded corners=0.6pt] (8.78,-1.345) rectangle (9.88,-1.415);
    \fill[trcorail, rounded corners=0.6pt] (8.78,-1.345) rectangle (8.882,-1.415);
    \node[anchor=east, inner sep=0] at (10.6,-1.38) {\trS 2.9\%};
    \draw[trpill=trcorail] (8.04,-1.69) rectangle ++(2.68,-0.7);
    \fill[white, rounded corners=1.2pt] (8.1,-2.33) rectangle ++(0.58,0.58);
    \begin{scope}\clip[rounded corners=1.2pt] (8.1,-2.33) rectangle ++(0.58,0.58);\node[inner sep=0] at (8.39,-2.04) {\includegraphics[height=0.58cm]{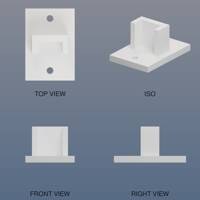}};\end{scope}
    \draw[trencre!14, line width=0.3pt, rounded corners=1.2pt] (8.1,-2.33) rectangle ++(0.58,0.58);
    \node[anchor=base west, inner sep=0] at (8.78,-1.98) {\trL Drawing sheet};
    \fill[trencre!8, rounded corners=0.6pt] (8.78,-2.135) rectangle (9.88,-2.205);
    \fill[trcorail, rounded corners=0.6pt] (8.78,-2.135) rectangle (8.851,-2.205);
    \node[anchor=east, inner sep=0] at (10.6,-2.17) {\trS 2.0\%};
    \draw[trpill=trcorail] (8.04,-2.48) rectangle ++(2.68,-0.7);
    \fill[white, rounded corners=1.2pt] (8.1,-3.12) rectangle ++(0.58,0.58);
    \begin{scope}\clip[rounded corners=1.2pt] (8.1,-3.12) rectangle ++(0.58,0.58);\node[inner sep=0] at (8.39,-2.83) {\includegraphics[height=0.58cm]{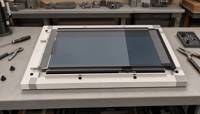}};\end{scope}
    \draw[trencre!14, line width=0.3pt, rounded corners=1.2pt] (8.1,-3.12) rectangle ++(0.58,0.58);
    \node[anchor=base west, inner sep=0] at (8.78,-2.77) {\trL Photo-like image};
    \fill[trencre!8, rounded corners=0.6pt] (8.78,-2.925) rectangle (9.88,-2.995);
    \fill[trcorail, rounded corners=0.6pt] (8.78,-2.925) rectangle (8.83,-2.995);
    \node[anchor=east, inner sep=0] at (10.6,-2.96) {\trS 1.4\%};
    \draw[trpill=trcorail] (8.04,-3.27) rectangle ++(2.68,-0.7);
    \draw[trtile] (8.1,-3.91) rectangle ++(0.58,0.58);
    \pic at (8.39,-3.62) {trcode};
    \node[anchor=base west, inner sep=0] at (8.78,-3.56) {\trL Transpile};
    \fill[trencre!8, rounded corners=0.6pt] (8.78,-3.715) rectangle (9.88,-3.785);
    \fill[trcorail, rounded corners=0.6pt] (8.78,-3.715) rectangle (8.827,-3.785);
    \node[anchor=east, inner sep=0] at (10.6,-3.75) {\trS 1.3\%};
    \draw[trpill=trcorail] (8.04,-4.06) rectangle ++(2.68,-0.7);
    \fill[white, rounded corners=1.2pt] (8.1,-4.7) rectangle ++(0.58,0.58);
    \begin{scope}\clip[rounded corners=1.2pt] (8.1,-4.7) rectangle ++(0.58,0.58);\node[inner sep=0] at (8.39,-4.41) {\includegraphics[height=0.58cm]{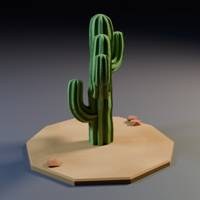}};\end{scope}
    \draw[trencre!14, line width=0.3pt, rounded corners=1.2pt] (8.1,-4.7) rectangle ++(0.58,0.58);
    \node[anchor=base west, inner sep=0] at (8.78,-4.35) {\trL Cycles render};
    \fill[trencre!8, rounded corners=0.6pt] (8.78,-4.505) rectangle (9.88,-4.575);
    \fill[trcorail, rounded corners=0.6pt] (8.78,-4.505) rectangle (8.796,-4.575);
    \node[anchor=east, inner sep=0] at (10.6,-4.54) {\trS 0.4\%};
    \node[anchor=west, inner sep=0] at (5.22,-5.01) {\trL Target language};
    \fill[trcorail!45, rounded corners=1.5pt] (5.22,-5.21) rectangle ++(5.5,-0.24);
    \fill[trcorail!16, rounded corners=1.5pt] (9.361,-5.21) rectangle ++(1.359,-0.24);
    \fill[trcorail!16] (9.361,-5.21) rectangle ++(0.05,-0.24);
    \node[anchor=west, inner sep=0] at (5.3,-5.33) {\trL \sand 75.3\%};
    \node[anchor=west, inner sep=0] at (9.441,-5.33) {\trL others 24.7\%};
    \node[anchor=base west, inner sep=0] at (5.22,-5.71) {\trS others: \bpy 10.8\%,\enspace \cadquery 7.2\%,\enspace \glsl 4.2\%};
    \node[anchor=base west, inner sep=0] at (5.22,-5.95) {\trS \articraftsdk 1.6\%,\enspace \featurescript 0.7\%,\enspace \threejs 0.1\%};
    \fill[trorange!7, rounded corners=5pt] (11.39,0) rectangle ++(5.755,-6.5);
    \draw[trorange!30, line width=0.5pt, rounded corners=5pt] (11.39,0) rectangle ++(5.755,-6.5);
    \fill[trorange] (11.75,-0.34) circle (0.15);
    \node[anchor=center, inner sep=0] at (11.75,-0.34) {\fontsize{6.5}{7}\fontseries{sb}\selectfont\color{white}3};
    \node[anchor=west, inner sep=0, yshift=-0.5pt] at (11.99,-0.34) {\trT Reinforcement learning};
    \node[anchor=west, inner sep=0] at (11.64,-0.72) {\trS \sand generation\quad\res{rl.groups} prompts};
    \fill[white, rounded corners=1.2pt] (11.76,-1.45) rectangle ++(0.5,0.5);
    \begin{scope}\clip[rounded corners=1.2pt] (11.76,-1.45) rectangle ++(0.5,0.5);\node[inner sep=0] at (12.01,-1.2) {\includegraphics[height=0.5cm]{training/views-in1.jpg}};\end{scope}
    \draw[trencre!14, line width=0.3pt, rounded corners=1.2pt] (11.76,-1.45) rectangle ++(0.5,0.5);
    \draw[trtile] (13.21,-1.33) rectangle ++(0.34,0.42);
    \draw[trtile] (13.15,-1.39) rectangle ++(0.34,0.42);
    \draw[trtile] (13.09,-1.45) rectangle ++(0.34,0.42);
    \draw[trencre!30, line width=0.5pt] (13.14,-1.13) -- ++(0.22,0);
    \draw[trencre!30, line width=0.5pt] (13.14,-1.21) -- ++(0.15,0);
    \draw[trencre!30, line width=0.5pt] (13.14,-1.29) -- ++(0.22,0);
    \draw[trencre!30, line width=0.5pt] (13.14,-1.37) -- ++(0.15,0);
    \draw[trtile] (14.36,-1.45) rectangle ++(0.5,0.5);
    \pic at (14.61,-1.2) {trrun};
    \draw[trtile] (15.66,-1.45) rectangle ++(0.5,0.5);
    \pic at (15.91,-1.2) {trmesh};
    \draw[trflow] (12.37,-1.2) -- (12.95,-1.2);
    \draw[trflow] (13.67,-1.2) -- (14.25,-1.2);
    \draw[trflow] (14.97,-1.2) -- (15.55,-1.2);
    \node[anchor=center, inner sep=0] at (12.01,-1.63) {\trS prompt};
    \node[anchor=center, inner sep=0] at (13.31,-1.63) {\trS $G$ programs};
    \node[anchor=center, inner sep=0] at (14.61,-1.63) {\trS build};
    \node[anchor=center, inner sep=0] at (15.91,-1.63) {\trS mesh $y$};
    \draw[trpill=trorange, fill=trorange!14] (11.64,-1.84) rectangle (16.895,-3.33);
    \node[anchor=west, inner sep=0] at (11.76,-2.03) {\trL Asset reward $r$};
    \node[anchor=east, inner sep=0] at (16.775,-2.03) {\trS no valid mesh: failure reward};
    \draw[trpill=trorange] (11.76,-2.2) rectangle ++(2.467,-0.31);
    \pic at (11.97,-2.355) {treye};
    \node[anchor=base west, inner sep=0] at (12.18,-2.43) {\trL Appearance};
    \node[anchor=base east, inner sep=0] at (14.127,-2.43) {\trS $D$};
    \draw[trpill=trorange] (11.76,-2.57) rectangle ++(2.467,-0.31);
    \pic at (11.97,-2.725) {trmesh};
    \node[anchor=base west, inner sep=0] at (12.18,-2.8) {\trL Geometry};
    \node[anchor=base east, inner sep=0] at (14.127,-2.8) {\trS $F$};
    \draw[trpill=trorange] (11.76,-2.94) rectangle ++(2.467,-0.31);
    \pic at (11.97,-3.095) {trscale};
    \node[anchor=base west, inner sep=0] at (12.18,-3.17) {\trL Scale};
    \node[anchor=base east, inner sep=0] at (14.127,-3.17) {\trS $\kappa$};
    \draw[trpill=trorange] (14.307,-2.2) rectangle ++(2.467,-0.31);
    \pic at (14.517,-2.355) {trlink};
    \node[anchor=base west, inner sep=0] at (14.727,-2.43) {\trL Connectivity};
    \node[anchor=base east, inner sep=0] at (16.675,-2.43) {\trS $\Phi_y$};
    \draw[trpill=trorange] (14.307,-2.57) rectangle ++(2.467,-0.31);
    \pic at (14.517,-2.725) {trwarn};
    \node[anchor=base west, inner sep=0] at (14.727,-2.8) {\trL Validity};
    \node[anchor=base east, inner sep=0] at (16.675,-2.8) {\trS $\omega$};
    \draw[trpill=trorange] (14.307,-2.94) rectangle ++(2.467,-0.31);
    \pic at (14.517,-3.095) {trbubble};
    \node[anchor=base west, inner sep=0] at (14.727,-3.17) {\trL Text judge};
    \node[anchor=base east, inner sep=0] at (16.675,-3.17) {\trS $b$};
    \node[anchor=west, inner sep=0, rotate=90] at (13.79,-4.31) {\trS views};
    \node[anchor=west, inner sep=0, rotate=90] at (14.04,-4.31) {\trS orbit};
    \node[anchor=west, inner sep=0, rotate=90] at (14.29,-4.31) {\trS sheet};
    \node[anchor=west, inner sep=0, rotate=90] at (14.54,-4.31) {\trS render};
    \node[anchor=west, inner sep=0, rotate=90] at (14.79,-4.31) {\trS photo};
    \node[anchor=west, inner sep=0, rotate=90] at (15.04,-4.31) {\trS parts};
    \node[anchor=west, inner sep=0, rotate=90] at (15.29,-4.31) {\trS text};
    \node[anchor=west, inner sep=0, rotate=90] at (15.7,-4.31) {\trS clay};
    \node[anchor=west, inner sep=0, rotate=90] at (15.95,-4.31) {\trS materials};
    \node[anchor=west, inner sep=0, rotate=90] at (16.36,-4.31) {\trS surface};
    \node[anchor=west, inner sep=0, rotate=90] at (16.61,-4.31) {\trS edges};
    \draw[trencre!30, line width=0.4pt] (13.71,-4.35) -- ++(0,-0.05) -- (15.37,-4.4) -- ++(0,0.05);
    \node[anchor=base, inner sep=0] at (14.54,-4.56) {\trS inputs};
    \draw[trencre!30, line width=0.4pt] (15.62,-4.35) -- ++(0,-0.05) -- (16.03,-4.4) -- ++(0,0.05);
    \node[anchor=base, inner sep=0] at (15.825,-4.56) {\trS $D$};
    \draw[trencre!30, line width=0.4pt] (16.28,-4.35) -- ++(0,-0.05) -- (16.69,-4.4) -- ++(0,0.05);
    \node[anchor=base, inner sep=0] at (16.485,-4.56) {\trS $F$};
    \node[anchor=base east, inner sep=0] at (13.56,-4.56) {\trS prompts};
    \node[anchor=west, inner sep=0] at (11.64,-4.79) {\trL CAD parts};
    \node[anchor=east, inner sep=0] at (13.56,-4.79) {\trS 19,114};
    \fill[trorange] (13.79,-4.79) circle (0.06);
    \fill[trorange] (14.04,-4.79) circle (0.06);
    \fill[trorange] (14.29,-4.79) circle (0.06);
    \fill[trencre!14] (14.54,-4.79) circle (0.03);
    \fill[trencre!14] (14.79,-4.79) circle (0.03);
    \fill[trencre!14] (15.04,-4.79) circle (0.03);
    \fill[trencre!14] (15.29,-4.79) circle (0.03);
    \fill[trorange] (15.7,-4.79) circle (0.06);
    \fill[trencre!14] (15.95,-4.79) circle (0.03);
    \fill[trorange] (16.36,-4.79) circle (0.06);
    \fill[trorange] (16.61,-4.79) circle (0.06);
    \node[anchor=west, inner sep=0] at (11.64,-5.04) {\trL Organic};
    \node[anchor=east, inner sep=0] at (13.56,-5.04) {\trS 19,110};
    \fill[trorange] (13.79,-5.04) circle (0.06);
    \fill[trorange] (14.04,-5.04) circle (0.06);
    \fill[trorange] (14.29,-5.04) circle (0.06);
    \fill[trencre!14] (14.54,-5.04) circle (0.03);
    \fill[trencre!14] (14.79,-5.04) circle (0.03);
    \fill[trencre!14] (15.04,-5.04) circle (0.03);
    \fill[trorange] (15.29,-5.04) circle (0.06);
    \fill[trencre!14] (15.7,-5.04) circle (0.03);
    \fill[trorange] (15.95,-5.04) circle (0.06);
    \fill[trorange] (16.36,-5.04) circle (0.06);
    \fill[trencre!14] (16.61,-5.04) circle (0.03);
    \node[anchor=west, inner sep=0] at (11.64,-5.29) {\trL Objects};
    \node[anchor=east, inner sep=0] at (13.56,-5.29) {\trS 19,114};
    \fill[trorange] (13.79,-5.29) circle (0.06);
    \fill[trorange] (14.04,-5.29) circle (0.06);
    \fill[trorange] (14.29,-5.29) circle (0.06);
    \fill[trorange] (14.54,-5.29) circle (0.06);
    \fill[trorange] (14.79,-5.29) circle (0.06);
    \fill[trorange] (15.04,-5.29) circle (0.06);
    \fill[trorange] (15.29,-5.29) circle (0.06);
    \fill[trencre!14] (15.7,-5.29) circle (0.03);
    \fill[trorange] (15.95,-5.29) circle (0.06);
    \fill[trorange] (16.36,-5.29) circle (0.06);
    \fill[trencre!14] (16.61,-5.29) circle (0.03);
    \draw[trpill=trorange, fill=white] (11.64,-5.46) rectangle (16.895,-6.3);
    \node[anchor=west, inner sep=0, yshift=-0.5pt] at (11.79,-5.88) {\trT \dust\quad\trS \twoB, \fourB, \nineB};
    \node[inner sep=0] at (14.605,-5.88) {\includegraphics[width=0.78cm, height=0.78cm, keepaspectratio]{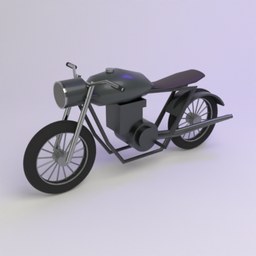}};
    \node[inner sep=0] at (15.505,-5.88) {\includegraphics[width=0.78cm, height=0.78cm, keepaspectratio]{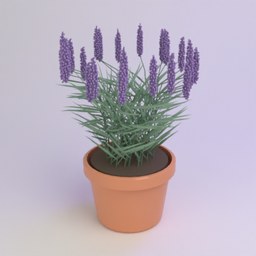}};
    \node[inner sep=0] at (16.405,-5.88) {\includegraphics[width=0.78cm, height=0.78cm, keepaspectratio]{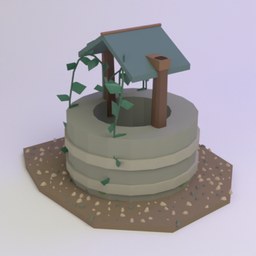}};
    \draw[trbig] (4.61,-3.25) -- (4.91,-3.25);
    \draw[trbig] (11.03,-3.25) -- (11.33,-3.25);
  \end{tikzpicture}}
  \caption{Training overview.
    Left: a coding agent writes the programs of the \sand corpus, from assets of three source datasets and from scratch for Nature (\cref{sec:corpus}).
    Middle: the SFT mix, each family named by its task and input, with its share of the \res{sft.examples} served examples, and the shares by target language.
    Right: RL on \sand generation, where dots mark the inputs of each domain and its reward profile, the renders of appearance $D$ and the samples of geometry $F$.
    A text judge replaces appearance and geometry for text prompts, and scale, connectivity and validity apply everywhere (\cref{eq:reward}).
    Thumbnails show served inputs, corpus records and \dust outputs.}
  \label{fig:pipeline}
\end{figure*}

%% file: sections/05-results.tex
\section{Results}
\label{sec:results}

\providecommand{\cadevolve}{CADEvolve\xspace}

We first follow the recipe stage by stage, then compare \dust with frontier and open models, test whether it builds at the requested size, and end with its gaps to the frontier models.

\begin{table*}[t]
\centering
\caption{Results with one output per task, failures counted as zero.
\codebench: four official views, \res{cb3d.n} categories.
\cadbench: gray view, \res{cadbench.n} parts, medians for IoU and rigid F1.
\sandval: clay renders, \res{val.n} assets.
Bold: the highest value of each column among frontier models and among open models, ours included.
Bold tests no difference: the paired intervals of our models against every row are in \cref{tab:frontier-pairs,tab:open-pairs}.
Params: total, or total / active for a mixture of experts, and a dash marks a result not reported in this table.}
\label{tab:main}
\small
\resizebox{\textwidth}{!}{%
\input{tables/main}}
\end{table*}

\subsection{Protocol}
\label{sec:results-protocol}

Every run is single-shot: one generation per task, without the error-feedback retries the \codebench harness allows.
\codebench and \cadbench are run on their official inputs, which follow none of the rendering conventions of our training data.
\dust decodes greedily with reasoning disabled, and the API models we ran use their lowest reasoning setting.
Some rows are outputs archived by the benchmark authors, at their settings (\cref{sec:appendix-results}).
We do not include the concurrent Code-Any-Shape~\citep{zheng2026code} on \codebench, for two reasons.
It reads one gray render of an untextured object in its own camera convention, not the four official views, and the scores it reports on \codebench come from such renders, which it makes from the reference mesh.
Its training data also hold other instances of nearly all the Infinigen categories that \codebench draws from, whereas we did not select the \codebench factory collection (\cref{sec:training-sft}).
On the gray view of \cadbench, which is not its training input either, we evaluated it under our protocol and report it in the appendix (\cref{sec:appendix-cas}).

\codebench~\citep{gao20263dcodebench} asks for a program that rebuilds an object from its four official views, and we score one task in each of its \res{cb3d.n} scorable categories, organic and hard-surface.
\cadbench~\citep{doris2026cadbench} asks for one from a gray view or a grid of four views.
We score \res{cadbench.n} parts drawn at random from five of its families, replayed with a corrected evaluator.
The objects and subjects of \sandval are not in our corpus, but they come from the same sources and are built by the same pipeline, so its distribution stays close to the training one (\cref{sec:corpus}).
\Cref{fig:chains} shows inputs of these benchmarks, the program \dust wrote for each and the built asset.
The headline metric is rigid F1, the F-score of \citet{tatarchenko2019what} between surface samples of the built and target meshes at a fixed distance threshold, with failures counted as zero.
Images or a text prompt leave the scale of an object, and often its orientation in the program's frame, open, so a program can build the right shape at another size or turned, and a metric without alignment would score it as wrong.
Each mesh is therefore first centered and scaled so that its longest side is one, and the built mesh is aligned to the target by iterative closest point from several starting rotations: four quarter turns about the vertical axis on \codebench, the rotations of the cube on \cadbench and \sandval.
The input views fix the vertical of a \codebench object, while a CAD part has no canonical up.
Size is scored apart, when the prompt gives it (\cref{sec:results-size}).
Rigid F1 is close to the geometry term of our reward, so we also report metrics outside it.
On \codebench, they are the benchmark's own encoder similarities~\citep{gao20263dcodebench}.
\siglip, its reference metric, compares renders of the built asset with the reference views, and \unithreed compares the built and reference shapes.
On \cadbench, they are the share of programs that produce a valid solid within the benchmark's time limit, which covers running the program and scoring its solid (VSR) and the intersection over union (IoU).
On \sandval, it is \dino between renders of the built asset and the input views.
Neither \siglip nor \dino is a term of our reward, whose appearance term uses \dinotwo, an earlier model of the same family (\cref{sec:training-reward}).
On each benchmark, the shape and appearance metrics order the systems almost as rigid F1 does, with swaps between neighboring rows (\cref{tab:main}).
We report the official Chamfer distance of \codebench in the appendix (\cref{tab:cb3d-encoders}), because it averages each system over its own outputs that load, so two systems are scored on different assets.
Each comparison is paired: both systems are scored on the same tasks, the same categories on \codebench, and their difference gets a \res{proto.level}\% percentile bootstrap interval over these tasks (\cref{tab:frontier-pairs,tab:open-pairs,tab:stages-paired}).
The intervals do not cover variation across reruns and are not corrected for multiple comparisons.

\subsection{Each stage of the recipe}
\label{sec:results-stages}

\begin{table}[t]
\centering
\caption{Base, SFT and SFT+RL (\dust) at each size, one output per task, failures at zero.
Base: the \qwenbase checkpoints prompted in \bpy, or in \cadquery on \cadbench.
F1: rigid F1. IoU: median. Bold: the best stage of each size in each column.
Paired differences: \cref{tab:stages-paired}.}
\label{tab:stages}
\footnotesize
\setlength{\tabcolsep}{3.2pt}
\input{tables/stages}
\end{table}

\finding{Fine-tuning gives small models a code they can write. Reinforcement learning makes that code build, and build better.}
Out of the box, the \qwenbase bases write \bpy programs that build almost no \codebench or \sandval asset, and none at all on \codebench at \twoB and \fourB (\cref{tab:stages}).
On \cadbench, where they write \cadquery, they do build valid solids for some parts, but more than half of the parts get no overlap with their target.
After SFT alone, in \sand, about two thirds of the programs run on \codebench, and more on \cadbench.
After RL, nearly every program builds, at every size and on the three benchmarks: these are the \dust models of \cref{tab:main}.
It also improves what was already there: on the tasks that both the SFT and the RL checkpoint build, rigid F1 rises at every size on \codebench and \sandval, and IoU on \cadbench (\cref{tab:stages-paired}).
The base and fine-tuned models differ in language as well as in training: a base model does not know \sand, so it writes the \bpy that the open models also write.
Longer SFT gives diminishing returns.
On held-out objects, the fifth pass over the mix changes the F1 after alignment by at most \res{sftp.p5.maxabs} at any size, with intervals that contain zero (\cref{tab:sft-passes}).
The first \res{rl.early.step} steps of RL, a small fraction of the run, already raise it by \res{rl.early.gain.min} to \res{rl.early.gain.max} on another held-out set (\cref{sec:appendix-training-curves}).

\subsection{Against frontier and open models}
\label{sec:results-main}

\finding{Against frontier models, the gap in shape closes on \codebench, not in appearance, and the strongest stay ahead.} %
On \codebench, the paired gap in rigid F1 with \gptFiveFive and \opusFiveFive is indistinguishable from zero at every size, and \unithreed agrees with \gptFiveFive, but \dust is behind \gptFiveFive in \dino, an appearance encoder, while \dust executes more of its programs than \gptFiveFive (\cref{tab:frontier-pairs,tab:cb3d-encoders}). %
On \sandval, close to its training distribution, \dustFour and \dustNine are above \opusFiveFive.
On \cadbench, \opusFiveFive keeps the better shapes, and \gptSol is ahead of \dust on all three benchmarks (\cref{sec:results-short}).
These comparisons count failures as zero, so they measure shape and reliability together.
They are single-shot, without the agentic retries the \codebench harness allows, with reasoning disabled for \dust and the lowest setting for \opusFiveFive, while the archived \gptFiveFive outputs are recorded at medium reasoning (\cref{sec:appendix-results}).

\input{figures/size}

\finding{Against open models, \dust is ahead on the three benchmarks, up to the largest we evaluate.}
From dense models of a few tens of billions of parameters to mixtures of experts of up to \res{model.kimik31.params-total} parameters, every open model we evaluate is below \dust in rigid F1, with one exception: on \codebench, \dustTwo and \dustFour are on par with \kimiKThreeOne, the largest of them (\cref{fig:size,tab:open-pairs}). %
The lead holds in rigid F1, not on every metric: in official Chamfer on the \codebench assets both build, \dust is on par with the general open models (\cref{tab:open-pairs}). %
Among CAD specialists, we include \cadcoder~\citep{doris2025cadcoder}, which takes a single rendered image as \cadbench gives it.
We leave out \cadrille~\citep{kolodiazhnyi2025cadrille} and \cadevolve~\citep{elistratov2026cadevolve}: they were trained on point clouds or on multi-view renders in their own format, and \cadbench reports that they do best from inputs derived from meshes and degrade when the images are not rendered in that format, which its official inputs are not~\citep{doris2026cadbench}.

\subsection{Absolute size}
\label{sec:results-size}

The reward checks absolute size when the prompt gives it (\cref{sec:training-reward}).
To test whether \dust follows a requested size, we gave each of \res{size.objects} objects per benchmark its true size through each channel of the training prompts, and measured the exported mesh (\cref{sec:appendix-size}).
With the bounding box in the prompt header, most assets land within a tenth of the requested size on all three axes, against almost none when no size is given.
With the same size stated in the text, \dustFour and \dustNine comply less often, while at \twoB the two channels are statistically tied (\cref{sec:appendix-size}).
A dimensioned sheet or the largest dimension alone yields fewer compliant assets (\cref{tab:size-header}).
When the box is scaled uniformly by one half or by two, the median asset scales with it (\cref{sec:appendix-size}).
When its axes are scaled differently, the median asset still follows each axis, but only about a fifth of the assets meet the three new dimensions at once.

\subsection{Gaps to the frontier}
\label{sec:results-short}

\Cref{tab:frontier-pairs} gives the leads of \gptSol on the three benchmarks and of \opusFiveFive on the \cadbench parts both build.
On the organic categories of \codebench, \dust is behind \gptFiveFive, and on the hard-surface ones, it is on par or ahead (\cref{tab:frontier-pairs}). %
On \codebench, \dust is also behind \gptFiveFive in \dino, and on the outputs that run, the benchmark paper's convention, in \siglip, \dino and official Chamfer (\cref{tab:cb3d-encoders}).
Its lead in execution hides weaker appearance on the assets it builds.
The image encoders are an imperfect yardstick, though: the reference mesh, rendered by the same chain, scores below several systems in \siglip and below \gptSol in \dino, while it stays far above every system in \unithreed.

%% file: tables/main.tex
\begin{tabular}{llrrrrrrrrr}
\toprule
& & \multicolumn{4}{c}{\codebench} & \multicolumn{3}{c}{\cadbench} & \multicolumn{2}{c}{\sandval} \\
\cmidrule(lr){3-6}\cmidrule(lr){7-9}\cmidrule(lr){10-11}
System & Params & Exec. & Rigid F1 & \siglip & \unithreed & VSR & IoU & Rigid F1 & Rigid F1 & \dino \\
\midrule
\multicolumn{11}{l}{\emph{Frontier models}} \\
\gptSol &  & \res{cb3d.official.exec.sol} & \textbf{\res{cb3d.official.f1.sol}} & \textbf{\res{cb3d.official.siglip.sol}} & \textbf{\res{cb3d.official.uni3d.sol}} & \res{cadbench.grey.vsr.sol} & \textbf{\res{cadbench.grey.iou.sol}} & \textbf{\res{cadbench.grey.f1.sol}} & \textbf{\res{val.clay.f1.sol}} & \textbf{\res{val.clay.dino.sol}} \\
\opusFiveFive &  & \textbf{\res{cb3d.official.exec.opus55}} & \res{cb3d.official.f1.opus55} & \res{cb3d.official.siglip.opus55} & \res{cb3d.official.uni3d.opus55} & \textbf{\res{cadbench.grey.vsr.opus55}} & \res{cadbench.grey.iou.opus55} & \res{cadbench.grey.f1.opus55} & \res{val.clay.f1.opus55} & \res{val.clay.dino.opus55} \\
\gptFiveFive &  & \res{cb3d.official.exec.gpt55} & \res{cb3d.official.f1.gpt55} & \res{cb3d.official.siglip.gpt55} & \res{cb3d.official.uni3d.gpt55} & -- & -- & -- & -- & -- \\
\opusFourSeven &  & \res{cb3d.official.exec.opus47} & \res{cb3d.official.f1.opus47} & \res{cb3d.official.siglip.opus47} & \res{cb3d.official.uni3d.opus47} & \res{cadbench.grey.vsr.opus47} & \res{cadbench.grey.iou.opus47} & \res{cadbench.grey.f1.opus47} & -- & -- \\
\geminiThreeOne &  & \res{cb3d.official.exec.gemini31} & \res{cb3d.official.f1.gemini31} & \res{cb3d.official.siglip.gemini31} & \res{cb3d.official.uni3d.gemini31} & -- & -- & -- & -- & -- \\
Gemini 3.1 &  & -- & -- & -- & -- & \res{cadbench.grey.vsr.gemini31} & \res{cadbench.grey.iou.gemini31} & \res{cadbench.grey.f1.gemini31} & -- & -- \\
\midrule
\multicolumn{11}{l}{\emph{Open models}} \\
\kimiKThreeOne & \res{model.kimik31.params-total} / \res{model.kimik31.params-active} & \res{cb3d.official.exec.kimik31} & \res{cb3d.official.f1.kimik31} & \res{cb3d.official.siglip.kimik31} & \res{cb3d.official.uni3d.kimik31} & \res{cadbench.grey.vsr.kimik31} & \res{cadbench.grey.iou.kimik31} & \res{cadbench.grey.f1.kimik31} & \res{val.clay.f1.kimik31} & \res{val.clay.dino.kimik31} \\
\mistralLargeFour & \res{model.mistral4.params-total} / \res{model.mistral4.params-active} & \res{cb3d.official.exec.mistral4} & \res{cb3d.official.f1.mistral4} & \res{cb3d.official.siglip.mistral4} & \res{cb3d.official.uni3d.mistral4} & \res{cadbench.grey.vsr.mistral4} & \res{cadbench.grey.iou.mistral4} & \res{cadbench.grey.f1.mistral4} & \res{val.clay.f1.mistral4} & \res{val.clay.dino.mistral4} \\
\deepseekFourOne & \res{model.deepseek41.params-total} / \res{model.deepseek41.params-active} & \res{cb3d.official.exec.deepseek41} & \res{cb3d.official.f1.deepseek41} & \res{cb3d.official.siglip.deepseek41} & \res{cb3d.official.uni3d.deepseek41} & \res{cadbench.grey.vsr.deepseek41} & \res{cadbench.grey.iou.deepseek41} & \res{cadbench.grey.f1.deepseek41} & \res{val.clay.f1.deepseek41} & \res{val.clay.dino.deepseek41} \\
\glmFiveThree & \res{model.glm53.params-total} / \res{model.glm53.params-active} & \res{cb3d.official.exec.glm53} & \res{cb3d.official.f1.glm53} & \res{cb3d.official.siglip.glm53} & \res{cb3d.official.uni3d.glm53} & \res{cadbench.grey.vsr.glm53} & \res{cadbench.grey.iou.glm53} & \res{cadbench.grey.f1.glm53} & \res{val.clay.f1.glm53} & \res{val.clay.dino.glm53} \\
\qwenFour & \res{model.qwen4.params-total} / \res{model.qwen4.params-active} & \res{cb3d.official.exec.qwen4} & \res{cb3d.official.f1.qwen4} & \res{cb3d.official.siglip.qwen4} & \res{cb3d.official.uni3d.qwen4} & \res{cadbench.grey.vsr.qwen4} & \res{cadbench.grey.iou.qwen4} & \res{cadbench.grey.f1.qwen4} & \res{val.clay.f1.qwen4} & \res{val.clay.dino.qwen4} \\
\qwenThreeEight, base & \res{model.qwen38.params-total} & \res{cb3d.official.exec.qwen38} & \res{cb3d.official.f1.qwen38} & \res{cb3d.official.siglip.qwen38} & \res{cb3d.official.uni3d.qwen38} & \res{cadbench.grey.vsr.qwen38} & \res{cadbench.grey.iou.qwen38} & \res{cadbench.grey.f1.qwen38} & \res{val.clay.f1.qwen38} & \res{val.clay.dino.qwen38} \\
\codingdino & \res{model.codingdino.params-total} & \res{cb3d.official.exec.codingdino} & \res{cb3d.official.f1.codingdino} & \res{cb3d.official.siglip.codingdino} & \res{cb3d.official.uni3d.codingdino} & -- & -- & -- & \res{val.clay.f1.codingdino} & \res{val.clay.dino.codingdino} \\
\cadcoder & \res{model.cadcoder.params-total} & -- & -- & -- & -- & \res{cadbench.grey.vsr.cadcoder} & \res{cadbench.grey.iou.cadcoder} & \res{cadbench.grey.f1.cadcoder} & -- & -- \\
\midrule
\multicolumn{11}{l}{\emph{Ours: \dust (\qwenbase bases, SFT, then RL)}} \\
\twoB SFT & \twoB & -- & -- & -- & -- & \res{cadbench.grey.vsr.sft-2b} & \res{cadbench.grey.iou.sft-2b} & \res{cadbench.grey.f1.sft-2b} & -- & -- \\
\dustTwo & \twoB & \res{cb3d.official.exec.rl3000-2b} & \res{cb3d.official.f1.rl3000-2b} & \res{cb3d.official.siglip.rl3000-2b} & \res{cb3d.official.uni3d.rl3000-2b} & \textbf{\res{cadbench.grey.vsr.rl3000-2b}} & \res{cadbench.grey.iou.rl3000-2b} & \res{cadbench.grey.f1.rl3000-2b} & \res{val.clay.f1.rl3000-2b} & \res{val.clay.dino.rl3000-2b} \\
\dustFour & \fourB & \textbf{\res{cb3d.official.exec.rl3000-4b}} & \res{cb3d.official.f1.rl3000-4b} & \res{cb3d.official.siglip.rl3000-4b} & \res{cb3d.official.uni3d.rl3000-4b} & \res{cadbench.grey.vsr.rl3000-4b} & \textbf{\res{cadbench.grey.iou.rl3000-4b}} & \res{cadbench.grey.f1.rl3000-4b} & \res{val.clay.f1.rl3000-4b} & \res{val.clay.dino.rl3000-4b} \\
\dustNine & \nineB & \textbf{\res{cb3d.official.exec.rl3000-9b}} & \textbf{\res{cb3d.official.f1.rl3000-9b}} & \textbf{\res{cb3d.official.siglip.rl3000-9b}} & \textbf{\res{cb3d.official.uni3d.rl3000-9b}} & \res{cadbench.grey.vsr.rl3000-9b} & \res{cadbench.grey.iou.rl3000-9b} & \textbf{\res{cadbench.grey.f1.rl3000-9b}} & \textbf{\res{val.clay.f1.rl3000-9b}} & \textbf{\res{val.clay.dino.rl3000-9b}} \\
\bottomrule
\end{tabular}

%% file: tables/stages.tex
\begin{tabular}{@{}ll*{6}{r}@{}}
\toprule
 & & \multicolumn{2}{c}{\codebench} & \multicolumn{2}{c}{\cadbench} & \multicolumn{2}{c}{\sandval} \\
\cmidrule(lr){3-4}\cmidrule(lr){5-6}\cmidrule(l){7-8}
Size & Stage & Exec. & F1 & VSR & IoU & Exec. & F1 \\
\midrule
2B & Base & 0.000 & 0.000 & 0.254 & 0.000 & 0.000 & 0.000 \\
 & SFT & 0.638 & 0.256 & 0.860 & 0.302 & 0.702 & 0.404 \\
 & \textbf{SFT+RL} & \textbf{0.986} & \textbf{0.452} & \textbf{0.955} & \textbf{0.509} & \textbf{0.982} & \textbf{0.627} \\
\addlinespace
4B & Base & 0.000 & 0.000 & 0.141 & 0.000 & 0.005 & 0.001 \\
 & SFT & 0.690 & 0.273 & 0.853 & 0.332 & 0.718 & 0.435 \\
 & \textbf{SFT+RL} & \textbf{0.995} & \textbf{0.467} & \textbf{0.949} & \textbf{0.540} & \textbf{0.982} & \textbf{0.663} \\
\addlinespace
9B & Base & 0.024 & 0.003 & 0.419 & 0.000 & 0.040 & 0.011 \\
 & SFT & 0.700 & 0.287 & 0.857 & 0.328 & 0.715 & 0.418 \\
 & \textbf{SFT+RL} & \textbf{0.995} & \textbf{0.475} & \textbf{0.945} & \textbf{0.507} & \textbf{0.982} & \textbf{0.666} \\
\bottomrule
\end{tabular}

%% file: figures/size.tex
\begin{figure}[t]
\centering
\includegraphics[width=\columnwidth]{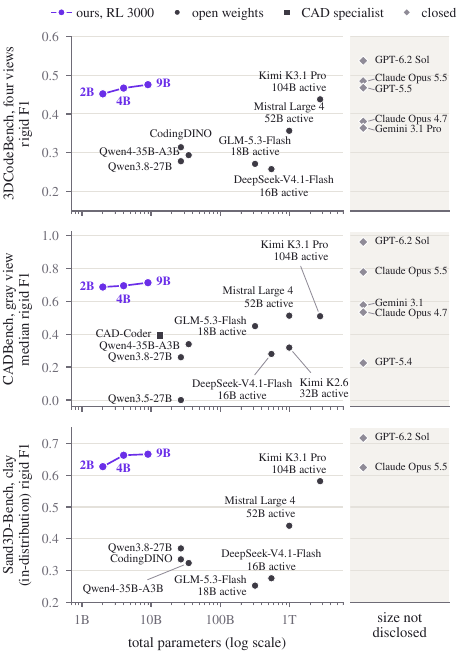}
\caption{Rigid F1 against model size on the three benchmarks (\cref{tab:main}), failures at zero.
Total parameters on a log scale, with the active parameters under the name of a mixture of experts.
Closed models without a disclosed size are in the shaded band, and \dust sits at the size of its \qwenbase base.}
\label{fig:size}
\end{figure}

%% file: sections/06-substrate.tex
\section{Does the code matter? Two controlled studies}
\label{sec:substrate}

\Cref{sec:results} compares systems that differ in their data, their size and their language at once.
Two studies at \twoB hold everything else fixed.
The first changes the language of the programs (\cref{sec:substrate-language}), the second only how \sand programs are written (\cref{sec:substrate-writing}).

\subsection{The language}
\label{sec:substrate-language}

We held the base checkpoint, the assets, the rendered views and the training recipe fixed and varied the target language together with its reference programs, prompt instructions and interpreter.

\begin{table}[t]
\centering
\caption{One \sand corpus written six ways, one \qwenbase-\twoB SFT per writing and training seed, sampled at temperature \res{wr.temp.t07} on \res{wr.test} test objects.
Mean over \res{wr.seeds} training seeds, each seed in \cref{tab:writing-seeds}.
IoU over each writing's own built objects, which does not rank the writings.
Bold: the most built and the fewest stopped.
$\dagger$: a slightly smaller training set (\cref{sec:appendix-writing}).}
\label{tab:writing}
\footnotesize
\setlength{\tabcolsep}{3pt}
\input{tables/writing}
\end{table}

\paragraph{Setup.}
The single parts come from Zero-To-CAD~\citep{ataei2026zerotocad} and ABC, each with a reference program in \sand, \bpy and \cadquery written by a different pipeline for each language.
We kept a part only when its \sand and \bpy programs rebuild the reference mesh almost exactly, which leaves \res{tok.n} parts (\cref{sec:appendix-sand3d-pool}).
Under each of three training seeds, we fine-tuned one \qwenbase-\twoB model per language on the same \res{sub.seed0.data.10k.n} parts, with the same recipe and views, and tested it on the \res{sub.audit.fuites.ztc.test} parts of the Zero-To-CAD test split.
For whole assets, we trained two \twoB models per seed on the same \res{sub.audit.fuites.articraft.train} \articraft assets~\citep{zhou2026articraft}, one in \sand and one in the \articraftsdk they were written in, and tested them on \res{sub.abl4b.graines.artval.0.runs.sand3d.n} assets of categories absent from training.
Decoding is greedy, with one attempt per item.
A program builds when it runs and leaves a non-empty mesh, and its shape is scored by the solid IoU with the target, as in Zero-To-CAD (\cref{sec:appendix-substrate}).
In the three languages, a cut that misses the part warns and leaves the mesh unchanged.
Each gap is \sand minus the other language under one seed, paired by test item, with a \res{proto.level}\% bootstrap interval over the items.

\begin{table}[t]
\centering
\small
\setlength{\tabcolsep}{3pt}
\caption{The substrate study, \qwenbase-\twoB SFT, mean of three training seeds.
A gap is \sand minus the language of its column, paired by test item, and its \res{proto.level}\% interval excludes zero under every seed unless marked $\dagger$.
\Cref{tab:substrate-full} gives each seed and interval.}
\label{tab:substrate}
\input{tables/substrate}
\end{table}

\finding{At equal assets, on the parts both models build, \sand's shapes are slightly better than \bpy's and \cadquery's.}
We ask two questions: does the model write a program that builds, and is what it builds right?
\sand's build rate is statistically tied with \bpy's under one seed and below it under the other two, by at most \res{sub.ztc.bpy-below.max.pp} (\cref{tab:sub-build-gaps}), and above \cadquery's: under seed~$0$, \sand builds \res{sub.ztc.graines.0.runs.sand3d-10k.succes.pct} of the parts against \res{sub.ztc.graines.0.runs.cadquery-10k.succes.pct} (\cref{tab:substrate,tab:substrate-full}).
Most \cadquery failures are a fillet or a chamfer that the geometry cannot carry, a failure that is rare in \sand, which reduces a radius that does not fit (\cref{sec:sand3d,tab:sub-errors}).
Against \bpy, the base model starts ahead: it already writes \bpy before any fine-tuning (\cref{sec:results-stages}) and has never seen \sand.
On the parts both models of a pair build, \sand's shapes are better.
Its IoU is a few hundredths higher, on a level near one half: under seed~$0$, \res{sub.ztc.graines.0.runs.sand3d-10k.iou.r3} on the parts \sand builds, against \res{sub.ztc.graines.0.runs.bpy-10k.iou.r3} for \bpy and \res{sub.ztc.graines.0.runs.cadquery-10k.iou.r3} for \cadquery, and the paired gap excludes zero against both languages under every seed.
\sand's lead in build rate over \cadquery thus does not come at the cost of shape.
The shape lead survives a rigid alignment of the built surface on the target and keeps its sign across pairings of seeds, but it does not carry over to the out-of-distribution test cases of RealCADBench~\citep{li2026realcadbench} and of \citet{yang2026p3dbench}, where the gaps change sign between seeds (\cref{sec:appendix-substrate}).
Concurrent work also finds its own geometry language ahead of \bpy in distribution~\citep{zheng2026code}.

\finding{On held-out \articraft categories, \sand nearly doubles the build rate of the \articraftsdk, mostly because fewer of its programs reach the token limit.}
Under seed~$0$, the \sand model builds \res{sub.abl4b.graines.artval.0.runs.sand3d.succes.pct} of the assets against \res{sub.abl4b.graines.artval.0.runs.sdk.succes.pct} for the SDK model, and every seed agrees (\cref{tab:substrate,tab:substrate-full}).
A program cut off at the token limit never builds an asset, and \res{sub.abl4b.graines.artval.0.arrets.sdk.max_new.n} generations of the SDK model stop there under seed~$0$, against \res{sub.abl4b.graines.artval.0.arrets.sand3d.max_new.n} for \sand.
Most generations that end on their own build in both languages, and on the assets both build, the shape gap keeps \sand's sign (\cref{sec:appendix-substrate}).
This is consistent with an effect of program length, which the study does not measure on the \articraft training programs.
Both arms learn the same assets, the leak audit finds no train--test pair sharing an asset, a program or a mesh, and articulations are not scored, only the shape at rest.
On the articulated assets of NVIDIA SimReady, \sand also builds more often, while the shapes of the assets both build are on par under at least one seed (\cref{tab:sub-simready-gaps}). %

\finding{The lead is not only execution, nor capacity.}
After a model-free repair that removes a failing call by the same rule in the three languages, \sand still gives the higher IoU under every seed, failures counted as zero (\cref{tab:substrate}).
A single model trained on the three languages at once also gives \sand the higher IoU on the parts it builds in all three (\cref{tab:substrate-full}).

\paragraph{Limits.}
On this pool, the median \sand program has \res{tok.median.sand3d} tokens, against \res{tok.median.bpy} for \bpy and \res{tok.median.cadquery} for \cadquery (\cref{tab:tokens}).
Each model makes the same number of passes over the same parts, so the \sand model trains on fewer tokens, and the study cannot tell whether shorter programs alone explain the gain.
The programs of each language also come from a different pipeline, so part of the gain may come from how they were written rather than from the language, and the second study shows that the writing matters.
The study covers a single model size.

\subsection{How the programs are written}
\label{sec:substrate-writing}

The second study keeps the language and the assets and changes only how each program is written.
The released corpus, and so the fine-tuning mix of \dust, writes every program that assembles parts plan first: a plan that names and places the parts, then writes the parts themselves (\cref{sec:sand3d}).
For this study, the programs of a set of objects from \objaverse, \articraft and SimReady were rewritten in five other ways, and one \qwenbase-\twoB model was fine-tuned per writing under each of \res{wr.seeds} training seeds, then tested on \res{wr.test} held-out objects of the same sources (\cref{sec:appendix-writing}).
Two rewrites move the plan after the parts, the second also reversing the order of the parts.
Two lift numbers to constants at the top of the file, either the parameters of the plan or every literal.
The last is an LLM rewrite with a few named constants that say what the object is, from which the other dimensions derive, kept only when it builds the same mesh as the released program.
We sample each model once per object at the temperature of RL, \res{wr.temp.t07}.

\finding{Lifting numbers to constants at the top of the file breaks generation.}
With the parameters of the plan on top, \res{wr.mean.constants-top.t07.built} of the programs build on average over the seeds, against \res{wr.mean.original.t07.built} for the released writing, and with every literal on top, almost none (\cref{tab:writing}).
Most generations of the every-literal writing stop at the token limit, and in a separate greedy run, the loop starts inside the block of constants, before any function (\cref{sec:appendix-writing}).

\finding{Placing the plan first builds more programs than placing it last.}
The released writing builds \res{wr.mean.original.t07.built} of the objects, against \res{wr.mean.inverted.t07.built} for the same programs with the plan last.
On the same objects, the paired gap averaged over the \res{wr.seeds} training seeds is \res{wr.pair.first-last.mean} \res{wr.pair.first-last.mean.ci}, with the same sign under each seed and an interval that contains zero under one of them (\cref{sec:appendix-writing}).
Reversing the parts of the plan-last writing builds more than the plan-last writing, but the reversed writing, like the named-constant one, trained on a slightly smaller set whose removed objects have longer programs (\cref{sec:appendix-writing}), so we do not attribute that difference to the order of the parts.

\finding{A few named constants build about as often as the released writing.}
The named-constant rewrite builds \res{wr.mean.constants-semantic.t07.built} of the objects, close to the released writing, and both rarely stop at the token limit (\cref{tab:writing}).

\finding{The writing changes how many programs build, and we see no clear change in the shapes they build.}
For the four writings without a block of constants on top, the IoU of the built objects stays close to the \res{wr.mean.original.t07.iou} of the released writing, low at this scale for a \twoB model fine-tuned without RL (\cref{tab:writing}).
These IoU are over each writing's own built objects, so they do not compare the same objects.
The study covers one model size and SFT only, and the named-constant rewrite changes more than one factor.

%% file: tables/writing.tex
\begin{tabular}{@{}lrrr@{}}
\toprule
Writing & Built (\%) & Token limit (\%) & IoU, built \\
\midrule
Released, plan first & 55.4 & 1.5 & 0.155 \\
Plan last & 48.5 & 2.9 & 0.160 \\
Plan last, reversed$^{\dagger}$ & 52.0 & 3.5 & 0.159 \\
Plan parameters on top & 33.7 & 13.1 & 0.173 \\
Every literal on top & 1.8 & 72.7 & 0.121 \\
Named constants$^{\dagger}$ & \textbf{57.0} & \textbf{1.0} & 0.154 \\
\bottomrule
\end{tabular}

%% file: tables/substrate.tex
\begin{tabular}{@{}l*{3}{c}@{}}
\toprule
& \multicolumn{1}{c}{\sand} & \multicolumn{1}{c}{\bpy} & \multicolumn{1}{c}{\cadquery} \\
\midrule
\multicolumn{4}{@{}l}{\emph{CAD parts, each model on its own}} \\
Build rate (\%) & 94.0 & 95.0 & 70.2 \\
IoU, parts it builds & 0.501 & 0.466 & 0.472 \\
\midrule
\multicolumn{4}{@{}l}{\emph{CAD parts, \sand{} minus this language}} \\
IoU, parts both build &  & +0.034 & +0.039 \\
IoU, one cut, failures at 0 &  & +0.043 & +0.051 \\
\midrule
\multicolumn{4}{@{}l}{\emph{Articulated assets, unseen categories}} \\[-0.2ex]
& \multicolumn{1}{c}{\sand} & \multicolumn{1}{c}{\articraftsdk} &  \\
\cmidrule(lr){2-2}\cmidrule(lr){3-3}
Build rate (\%) & 84.5 & 46.0 &  \\
Token-limit stops & 40 & 202 &  \\
\bottomrule
\end{tabular}

%% file: sections/07-conclusion.tex
\section{Limitations, future work and conclusion}
\label{sec:conclusion}

\paragraph{Limitations.}
\dust writes one program per task, without reasoning and without an agentic loop that reads the errors and renders of its program and corrects it.
In some assets, a part is still attached at the wrong place, despite the connectivity term of the reward.
That term only measures how far a component floats from the main body, not whether a part is placed relative to the one it belongs to.
Some \articraft records of the corpus carry the same defect (\cref{sec:appendix-sand3d-construction}).
The corpus holds single assets and no living creatures.
Each part already carries a physically based material from a preset of the language (\cref{tab:verbs}), which the reward sees only through renders.
Our evaluation has its own limits: \sandval is in-distribution, our \cadbench decontamination compares source identifiers only, we did not ablate the reward term by term, and the controlled studies cover a single model size (\cref{sec:results-protocol,sec:substrate}).

\paragraph{Future work.}
Because we own the language, we revised it from the errors of the agents that wrote the corpus (\cref{sec:appendix-sand3d-revisions}), and a next version can be revised in the same way from how the trained models use this one, from the calls that fail, the warnings that fire and where the tokens go, while it stays readable enough for a person to inspect and correct what the model built.
Adding reasoning and an agentic loop that corrects the program are natural next steps, together with training by RL the editing that the models learn in fine-tuning.
A finer reward, and an evaluation of the program step by step rather than of the final asset alone, could detect where a part is not built on its parent, and so could agentic steps or training data decomposed into steps that are each checked as a correct assembly.
Next releases of \sand and of its corpus can extend them naturally to animals, creatures and humanoids, and with them what the models can generate, as well as to scenes and more diverse objects.
Rewarding and evaluating the materials of the parts themselves is another natural next step.

\paragraph{Conclusion.}
Small open models can learn to build 3D assets from images, views or text, if they are given the right code to write and the right data to learn it from.
With a compact language, a corpus written in it with one structure, supervised fine-tuning and a reward that checks whether an asset is usable, models of two to nine billion parameters go from building almost nothing to leading the open models we evaluate and to the rigid F1 of \gptFiveFive and \opusFiveFive on \codebench. %
The controlled study suggests that the language itself, and the programs written in it, carry part of this gain.
We release the corpus under \ccby so that others can test the recipe on other models and at other scales, and will release the \dust weights under \ccbync.

%% file: sections/08-impact.tex
\section*{Impact statement}
\label{sec:impact}

This work aims to let small models write programs that build 3D assets, which could lower the cost of producing editable assets for design, games, simulation and robotics.
A program can expose its asset's dimensions and parts, so a user can inspect and correct what the model built.
It does not guarantee that the asset is right.
A generated CAD part should be checked before it is manufactured or used where its dimensions matter.
The training corpus draws on public 3D datasets.
Generated assets may resemble those sources or reproduce protected designs.

%% file: sections/A-appendix.tex
\makeatletter\setcounter{table}{\z@}\renewcommand{\thetable}{A\arabic{table}}\renewcommand{\theHtable}{A\arabic{table}}
\setcounter{figure}{\z@}\renewcommand{\thefigure}{A\arabic{figure}}\renewcommand{\theHfigure}{A\arabic{figure}}\makeatother
\phantomsection\label{sec:appendix}
\input{sections/A0-gallery}

\FloatBarrier
\input{sections/A3-sand3d}

\FloatBarrier
\input{sections/A4-training}
\FloatBarrier
\input{sections/A5-results}
\FloatBarrier
\input{sections/A6-substrate}

\FloatBarrier
\input{sections/A7-bytecode}
\FloatBarrier
\input{figures/gallery-raw}

%% file: sections/A0-gallery.tex
\section{Gallery}
\label{sec:appendix-gallery}

This appendix shows assets built by the \dust models in a single attempt: on benchmark inputs (\cref{fig:gallery}) and on free prompts written for a separate gallery (\cref{fig:gallery-prompts}).
For the raw, unfiltered outputs, \cref{sec:appendix-gallery-raw} shows every output of \dustNine on the free prompts.

\input{figures/gallery}
\input{figures/gallery-prompts}

%% file: figures/gallery.tex
\begin{figure}[!h]
  \centering
  \includegraphics[width=\textwidth,height=0.76\textheight,keepaspectratio]{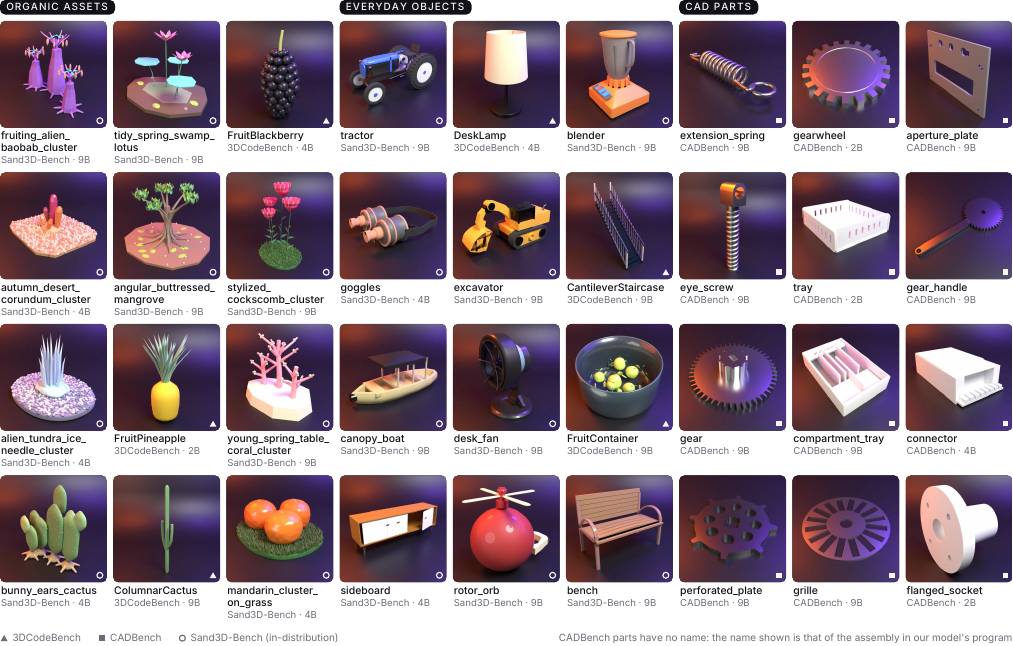}
  \caption{Assets built by the \dust models, grouped by theme: a hand-picked selection of good single-shot outputs, not a random sample.
    Under each asset, its name, the benchmark of its input and the size of the model.
    \cadbench parts have no name in the benchmark and carry the name our model gave the assembly.
    Each asset is rendered with the materials its program declares.}
  \label{fig:gallery}
\end{figure}

%% file: figures/gallery-prompts.tex
\begin{figure*}[p]
  \centering
  \includegraphics[width=\textwidth]{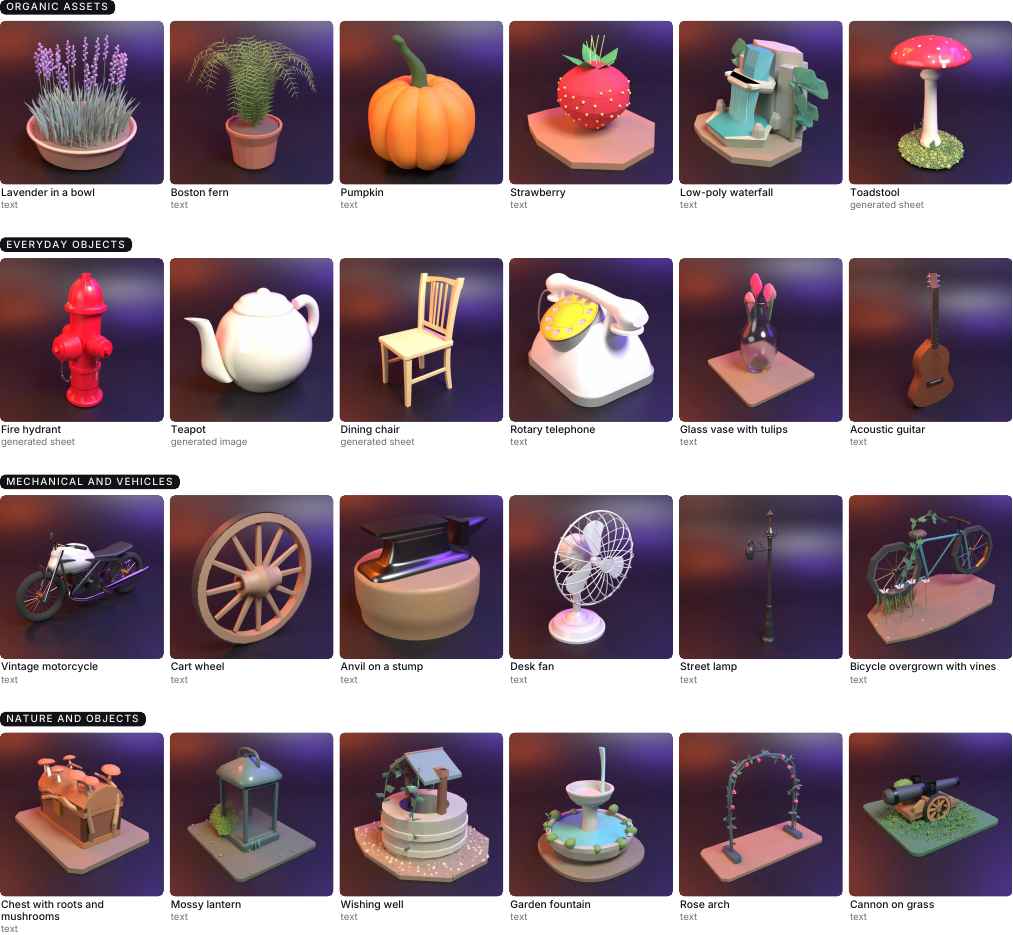}
  \caption{Assets that \dustNine built in a single attempt from the prompts of a separate gallery, grouped by theme: a hand-picked selection, not benchmark items and not a random sample.
    Under each asset, the subject of its prompt and the kind of input, a text, or an image or a reference sheet generated by \nanobanana.
    The inputs are not shown.}
  \label{fig:gallery-prompts}
\end{figure*}

%% file: sections/A3-sand3d.tex
\section{The language and the corpus}
\label{sec:appendix-sand3d}

This appendix completes \cref{sec:sand3d}: the API of the language, which verbs the corpus uses and how the agents' programs shaped the language, the pool behind the token counts, the length of the programs written in our benchmark runs, how the corpus was built, and its overlap with the benchmarks.

\subsection{The language}
\label{sec:appendix-sand3d-api}

This subsection presents \sand from the inside: its verbs and what a verb does, how a program reports errors and places its parts, and how the released corpus uses the verbs.
\Cref{tab:verbs} lists the verb families of \sand with examples of each, and \cref{fig:program-structure,fig:languages} show them in use.
The built asset exports to a mesh or to an OpenUSD scene that keeps the joints of an articulated asset.

\begin{table}[!htbp]
  \caption{Verb families of \sand, with examples from its documented API.}
  \label{tab:verbs}
  \centering
  \small
  \begin{tabular}{@{}ll@{}}
    \toprule
    Family & Examples \\
    \midrule
    Profiles & \texttt{rect}, \texttt{circle}, \texttt{poly}, \texttt{spline} \\
    Solids & \texttt{box}, \texttt{extrude}, \texttt{revolve}, \texttt{sweep}, \texttt{loft} \\
    Edits & \texttt{cut}, \texttt{join}, \texttt{hole}, \texttt{fillet}, \texttt{shell} \\
    Placement & \texttt{at}, \texttt{local}, \texttt{bbox}, \texttt{grid}, \texttt{ring} \\
    Natural forms & \texttt{field}, \texttt{displace}, \texttt{bend}, \texttt{twist} \\
    Assembly & \texttt{group}, \texttt{assembly}, \texttt{material}, \texttt{joint} \\
    \bottomrule
  \end{tabular}
\end{table}

\textbf{What a verb does.}
A verb is one call for one modeling operation.
A verb that makes a solid takes a name and the dimensions of the operation and returns the solid, and a verb that edits a solid returns it.
The verb hides the \bpy steps behind the operation, such as creating a cutter and applying it as a modifier, so a program states what is built rather than how Blender builds it.
Faces and edges are reached by the names their verb gave them (\texttt{top}, \texttt{side}, \texttt{rim}), not by coordinates computed by hand.

\textbf{Errors and warnings.}
Beyond the rules of \cref{sec:sand3d-design}, asking a group for a face raises an error that names the call.
A clamped corner radius is reduced to the largest that fits its sides.
A strict mode raises for specified warnings, such as a clamped radius.

\textbf{Placement.}
Primitives such as \texttt{box} are also centered in $x$ and $y$, and a verb such as \texttt{extrude} can build directly on a face with \texttt{on}.
\texttt{at} then gives explicit coordinates in the selected face or frame.
In an articulated program, each joint is declared on the same frame that places the moving part (\cref{fig:program-structure}a).

\textbf{Which verbs the corpus uses.}
The \res{verbs.programs} programs of the released corpus make \res{verbs.calls} verb calls, \res{verbs.per-program} per program on average, to \res{verbs.distinct} distinct verbs.
A few verbs carry most of the work: the \res{verbs.top90} most called make nine tenths of the calls (\cref{fig:verbs}a).
Placement comes first: \texttt{at}, which places an object, is called in \res{verbs.at.programs} of the programs.
Appearance and structure follow: \texttt{material} gives a part its material in \res{verbs.material.programs} of the programs, and \texttt{group} builds the part tree in \res{verbs.group.programs}.
The solids and their profiles come next, \texttt{extrude}, \texttt{box}, \texttt{rect} and \texttt{poly}, with \texttt{station}, a section of a loft.
Each kind of asset leans on its own verbs (\cref{fig:verbs}b).
CAD parts are built from boxes, extrusions, holes and joins, with almost no materials, and articulated assets from extruded profiles.
In every other kind of asset, a large share of the calls gives parts their materials.
Most programs also use Python around the verbs: \res{verbs.feature.def} define functions and \res{verbs.feature.loop} contain a loop.
The CAD parts are the exception: their programs build one part in a flat sequence of calls, and only \res{verbs.cad.def} of them define a function.

\input{figures/verbs}

\textbf{How the verbs are written.}
The calls repeat a small set of patterns.
We call an idiom a verb with the shape of its arguments, such as \texttt{at(C, x=N, y=N, z=N)}: a call placed at three numbers.
The corpus holds \res{verbs.idioms.distinct} distinct idioms, but the \res{verbs.idioms.half} most frequent cover half of the calls and the \res{verbs.idioms.eighty} most frequent four fifths (\cref{fig:verb-structure}a).
The verbs also nest: \res{verbs.nested.share} of the calls are written as an argument of another call.
The most frequent nestings follow the grammar of the language: stations inside a loft, a solid inside the \texttt{at} that places it, a profile inside the extrusion that raises it (\cref{fig:verb-structure}b).
The verbs of a program are also predictable from one to the next.
Its uncertainty drops from \res{verbs.bits.no-context} bits without context to \res{verbs.bits.two-previous} bits once the two previous verbs are known, out of \res{verbs.bits.uniform} if every verb were equally likely (\cref{fig:verb-structure}c).
This suggests that, once the previous verbs are known, the choice of the next one carries little information.
The longest calls are the verbs that take a list of points: the median \texttt{loft} call takes \res{verbs.loft.tokens-median} tokens and the median \texttt{poly} call \res{verbs.poly.tokens-median} (\cref{fig:verb-structure}d), against \res{verbs.copy.tokens-median} for \texttt{copy}.
Over the whole corpus, the calls to \texttt{at} and \texttt{material} hold \res{verbs.at.tokens-own} and \res{verbs.material.tokens-own} of the tokens, nested calls left out.

\input{figures/verb-structure}

\subsection{Revisions from the agents' programs}
\label{sec:appendix-sand3d-revisions}

This subsection tells how the programs written by LLM agents changed \sand before its first stable version, and sorts these changes by kind.
The first batch of agents rewrote \bpy CAD programs into \sand, and every breaking change of the first stable version comes from what these programs got wrong.
The changes are of four kinds (\cref{tab:revisions}).
\begin{itemize}
  \item \textbf{Remove a mistake the agents kept making.} The language now works the way the agents expected it to.
  \item \textbf{Make a silent mistake visible.} A mistake that built a wrong asset without saying so now raises an error or a warning that tells the agent what to fix.
  \item \textbf{Add what the agents wrote by hand.} The library now offers what the agents tried to write themselves.
  \item \textbf{Turn an error into a warning.} This kind goes the other way, for two errors.
    In a single-shot evaluation, an error turns a part with one misplaced hole into no part at all, while a warning still builds the part and lets the reward grade the fault (\cref{sec:sand3d-design}).
\end{itemize}
These revisions followed observed errors, not a controlled measurement: we did not rerun the agents on each version of the library.

\begin{table}[!ht]
  \caption{How the programs of LLM agents shaped \sand before its first stable version: what the agents did, and what the library does since.}
  \label{tab:revisions}
  \centering
  \small
  \begin{tabular}{@{}p{0.2\textwidth}p{0.37\textwidth}p{0.37\textwidth}@{}}
    \toprule
    Kind of change & What the agents did & What the library does since \\
    \midrule
    Remove a mistake the agents kept making & Placed boxes and cylinders with the half-height offset that \bpy needs & Every solid starts on the ground plane \\
     & Read the \texttt{closed} argument of a loft as ``closed with caps'' & The argument is renamed \texttt{loop} \\
    \addlinespace
    Make a silent mistake visible & Passed an invalid argument, which was accepted & Every verb checks its arguments and names the one at fault \\
     & Gave points in three dimensions to a planar profile, which flattened them & The profile raises an error \\
     & Joined parts and lost their materials without notice & The join warns \\
    \addlinespace
    Add what the agents wrote by hand & Repeated a solid one copy at a time for cuts and joins, and many of these programs crashed & Cuts and joins take patterns of frames \\
     & Wrote their own interpolation for a spline & Splines take tangents \\
     & Used the \texttt{station} verb of the corpus harness without being asked & \texttt{station} is part of the library \\
    \addlinespace
    Turn an error into a warning & Missed the part with a cut, the commonest silent mistake of the bench, which first raised an error & The cut warns and leaves the part unchanged \\
     & Gave a corner radius too large for its sides, which stopped programs written by our fine-tuned models & The radius is clamped to the largest that fits, with a warning \\
    \bottomrule
  \end{tabular}
\end{table}

\subsection{The pool of the token counts}
\label{sec:appendix-sand3d-pool}

This subsection describes the set of CAD parts behind the token counts of \cref{sec:sand3d-tokens}: where the parts come from and how they were filtered.
Comparing program lengths across languages needs the same parts written in each language, by programs that all build the part correctly: otherwise a shorter program could simply be a wrong one.
The token counts of \cref{sec:sand3d-tokens} therefore use a pool of \res{tok.n} CAD parts, each with a program in \sand, \bpy and \cadquery.
The single-part models of the substrate study (\cref{sec:substrate}) train on the training split of the same pool.
The parts come from two sources.
Most of them, \res{tok.groups.zero-to-cad.n}, come from \zerotocad, where the \cadquery program defines the part: its mesh is the reference.
The other \res{tok.groups.abc.n} come from ABC, whose \cadquery programs come from a prior corpus~\citep{gao20263dcodeverse}.
Three filters build the pool, and \cref{tab:sub-pool} counts what each removes.
\begin{itemize}
  \item \textbf{No test part.} The first filter removes detected copies of \zerotocad test parts.
    It searches them by identifier, by program text and by shape, and limits the shape search to the nearest candidate pairs.
  \item \textbf{Faithful programs.} The second filter keeps a part only if both its \sand and its \bpy programs reach a fixed surface F-score against the reference mesh, as recorded when the programs were written.
    The \zerotocad \cadquery programs need no such check, since they are the reference, and the ABC \cadquery programs did not go through it.
  \item \textbf{Same position.} The third filter, the frame check, builds the programs again and scores each mesh against the reference with the surface F-score, without fitting a rotation.
    A program must therefore build the part where the reference sits and facing the same way, not only with the right shape.
    On ABC, it checks the three languages.
    On \zerotocad, it checks \sand on every part and \bpy on a sample, the \cadquery program being the reference.
\end{itemize}
Because of the second filter, the token counts compare programs that are faithful to their part, and say nothing about the length of a program that misses it.
\Cref{tab:tokens} gives the median counts behind \cref{fig:program-length}a.

\begin{table}[t]
  \caption{Program length of the \res{tok.n} CAD parts of \cref{sec:sand3d-tokens}, each written in the three languages, in \qwenbase-\twoB tokens: median per language, and median per-part ratio to the \sand program.}
  \label{tab:tokens}
  \centering
  \small
  \begin{tabular}{@{}lrr@{}}
    \toprule
    Language & Median tokens & Ratio to \sand \\
    \midrule
    \sand & \res{tok.median.sand3d} & \\
    \cadquery & \res{tok.median.cadquery} & \res{tok.ratio.cadquery}$\times$ \\
    \bpy & \res{tok.median.bpy} & \res{tok.ratio.bpy}$\times$ \\
    \bottomrule
  \end{tabular}
\end{table}

\input{figures/program-structure}

\input{figures/languages}

\subsection{Program lengths in our benchmark runs}
\label{sec:appendix-sand3d-bench-tokens}

\begin{table*}[t]
  \caption{Median tokens per program in our benchmark runs (\qwenbase-\twoB tokenizer).
\dust writes \sand, with a material on each part, and the other rows \bpy, or \cadquery on \cadbench.
A dash: no run.
Paired ratios: \cref{tab:bench-tokens-pairs}.}
  \label{tab:bench-tokens}
  \centering
  \footnotesize
  \input{tables/bench-tokens}
\end{table*}

\Cref{sec:sand3d-tokens} measures the language itself, on the same parts written in three languages.
This subsection measures what each system actually writes on the benchmarks: the length of its programs, whatever its language, prompt and style (\cref{tab:bench-tokens}).
On \codebench and \sandval, the programs of every frontier model except \opusFiveFive are longer than those of \dust, up to \res{tokb.cb3d.gpt55.vs-dust2b.r1} times for \gptFiveFive in median paired ratio (\cref{tab:bench-tokens-pairs}), and so are the median programs of the open models (\cref{tab:bench-tokens}).
On \cadbench, where the other systems write \cadquery, the median paired ratio puts the programs of \dust above those of every frontier model (\cref{tab:bench-tokens-pairs}).
The \qwenbase base models write \bpy until they reach their token limit.
These lengths mix the language with the writer, its prompt and the comments it adds, and a shorter program is not a more faithful one.

We count the archived programs of each run with the tokenizer of \cref{sec:sand3d-tokens}, as the harness extracted them from the response, comments and docstrings included.
\Cref{tab:bench-tokens-pairs} compares each frontier model with each \dust model on the items both programs execute.
For each item, it takes the ratio of the frontier program's tokens to the \dust program's, then the median of these ratios over the items, with a \res{proto.level}\% percentile bootstrap interval.
Above one, the frontier program is longer.
The largest ratio, \gptFiveFive against \dustTwo on \codebench, stays within its interval when comments and docstrings are removed.

Two further passes hold the writer's choices fixed (\cref{fig:program-length}).
We count their programs by one rule: docstrings removed, the code reformatted by Python's \texttt{ast.unparse}, which drops the comments, and the tokenizer of \cref{sec:sand3d-tokens}, whose vocabulary is also that of \dustNine.
In the first pass, \opusFiveFive, \gptSol and \kimiKThreeOne received the \sandval color prompt with an added section that asks for the program structure of \dust: one root function, then one function and one material per part, on both benchmarks.
Against \dustNine, on the items both execute, the programs of \gptSol and \kimiKThreeOne remain longer on both benchmarks and both strata.
The programs of \opusFiveFive are shorter overall, with a median ratio of \res{plen.cb3d.opus55.all} \res{plen.cb3d.opus55.all.ci} on \codebench (\res{plen.cb3d.opus55.all.n} items) and \res{plen.val.opus55.all} \res{plen.val.opus55.all.ci} on \sandval.
The gap lies on organic assets, \res{plen.cb3d.opus55.organic} and \res{plen.val.opus55.organic}, while hard-surface assets show no measurable difference, \res{plen.cb3d.opus55.hard} and \res{plen.val.opus55.hard}, with intervals that contain one.
On organic assets, the \opusFiveFive programs also hold fewer numeric literals than those of \dustNine, \res{plen.cb3d.opus55.literals.organic} times as many on \codebench and \res{plen.val.opus55.literals.organic} on \sandval: they spell out less geometry.

The second pass holds the method fixed.
Agents translated the \bpy programs of \opusFiveFive into \sand, keeping the same parts built the same way, on the \res{plen.method.all.selected} \codebench items where its structured program was shorter than that of \dustNine, a selection that favors \bpy.
A translation counts when it runs in the \sand runtime that scored \dust and calls no \bpy: \res{plen.method.hard.pure} of \res{plen.method.hard.selected} hard-surface items and \res{plen.method.organic.pure} of \res{plen.method.organic.selected} organic ones.
Of the other organic items, \res{plen.method.organic.blocked} need a mesh built from indexed vertices, which \sand does not provide, and \res{plen.method.organic.calls-bpy} were translated only by calling \bpy.
The counted translations rebuild the \opusFiveFive mesh with a median F-score of \res{plen.method.all.fidelity}.
On them, the \bpy program is \res{plen.method.hard} times as long as its translation on hard-surface items and \res{plen.method.organic} times on organic ones, with intervals above one.
Written by the same method, \sand stays shorter than \bpy, which suggests that the shorter organic programs of \opusFiveFive come from its method rather than from \bpy.
This pass covers one benchmark and one frontier model, and only the organic items that \sand expresses without a vertex-level mesh builder.

\begin{table*}[ht]
\centering
\caption{Frontier over \dust program length, median of per-item token ratios on the items both programs execute, with \res{proto.level}\% percentile bootstrap intervals.
Above one, the frontier program is longer.
Frontier rows write \bpy on \codebench and \sandval and \cadquery on \cadbench, and \dust writes \sand.}
\label{tab:bench-tokens-pairs}
\small
\input{tables/bench-tokens-pairs}
\end{table*}

\subsection{Corpus construction}
\label{sec:appendix-sand3d-construction}

This subsection details how the corpus of \cref{sec:corpus} was made: how the agents wrote each program, what a released record holds and which checks it passed, and how the Nature set was generated from text alone.

\textbf{Agents.}
Every corpus program was written by an LLM agent with tools to run its program, view what it builds and submit it, within a fixed budget of tool calls.
For \objaverse and static SimReady assets, the agent rebuilds a source mesh and, after each run, sees how far its asset is from that mesh, overall and part by part, and which pieces are detached.
For \zerotocad and CADFS parts, it rewrites a \bpy program of the part into \sand, and for \articraft assets, it rewrites the asset's \articraftsdk program, with each joint checked against the source description.
AutoMate assemblies are built part by part, then assembled.
For the Nature set, a prompt drawn from the taxonomy of \cref{tab:nature} goes to an agent that writes its own visual brief and builds the asset, with a vision-language judge in the loop.
The session ends when the agent submits or runs out of calls, so a record is not an exact rebuild of its source: the release keeps the records above a quality floor set per source.

\textbf{Placement of parts in \articraft records.}
A first part-by-part check compares each part of a transcribed \articraft program, alone and in place, with the part of the same name in the source asset.
It flags records in which a part sits away from its place while the F-score of the whole asset stays close to one, a defect that a whole-asset score barely registers.
This check is preliminary and we report no figure from it.
The placement of parts in the \articraft records is a point to improve in a later version of the corpus.

\textbf{Public datasets.}
Each record of the public datasets holds a program, a render of what it builds and the exported OpenUSD file.
The agent's intermediate steps are not released.
A record enters only after its program is re-executed under the \sand library, exports, passes the quality floor of its source and passes a static lint.
A Nature program must also rebuild the mesh recorded when it was generated.
Programs, renders and exported files are released under \ccby.
Each record rebuilt from a source asset also carries the license of that asset and an attribution to it, and only attribution, Apache and public-domain source licenses were admitted.
Nature records start from text prompts, so their source-license and attribution fields are empty.

\textbf{The Nature set.}
Its prompts come from a frozen taxonomy of \res{nature.domains} domains and \res{nature.families} families (\cref{tab:nature}).
Each prompt combines a subject of a family with a composition, a style and a setting, and is rewritten by an LLM into a user request.
The taxonomy excludes living creatures, people and anatomy (\cref{sec:conclusion}).
Most domains are organic, and the others cover objects crafted from natural materials, outdoor props and reclaimed manufactured objects, so the set is mostly but not only organic.
The validation split holds out whole subjects.

\begin{table}[t]
  \caption{The Nature set: domains of its taxonomy, their kind, number of families and released assets (train and validation splits of the public dataset).}
  \label{tab:nature}
  \centering
  \scriptsize
  \setlength{\tabcolsep}{3pt}
  \input{tables/nature}
\end{table}

\subsection{Prior corpora}
\label{sec:appendix-sand3d-corpora}

\Cref{tab:corpora-full} details the comparison of \cref{tab:corpora}: the languages, domains and construction of each corpus as its paper describes them, and its size and license as the paper and the release page give them.

\begin{table*}[!htbp]
  \caption{Prior corpora of 3D programs and the \sand corpus, in detail.
    Languages, domains and construction follow each paper, and sizes, in the unit given, and licenses follow each paper and release page.
    ``Differs'': the paper and the release give different sizes.}
  \label{tab:corpora-full}
  \centering
  \footnotesize
  \input{tables/corpora}
\end{table*}

\subsection{Overlap with the benchmarks}
\label{sec:appendix-sand3d-decontamination}

A model can score higher on a benchmark when its test items were part of its training data, so we checked how our training data overlaps the two public benchmarks.

\textbf{\codebench.}
Its categories come from the Infinigen generators, and our training pool contains none of them.
It also contains none of the \codebench factory collection of \codeverse~\citep{gao20263dcodeverse}.

\textbf{\cadbench.}
We matched its \res{cadbench.contamination.scored} scored test parts, drawn from five families, DeepCAD, ABC extrude, ABC all operations, MCB and \objaverse, with the training data of our checkpoints, the SFT mix and the RL pool.
The match is by source identifier: the decimal prefix for ABC, the decimal identifier for DeepCAD and the lowercase identifier for \objaverse.
It finds \res{cadbench.contamination.overlap} of these parts in our training data.
The protocol of this audit does not say how MCB identifiers are normalized, so the match is less certain on the MCB parts.

\textbf{What this check misses.}
A match by identifier only finds the same source part.
It misses a geometric duplicate stored under another identifier, an alias, and a part the base model saw during its pretraining.
The \objaverse parts of \cadbench may share geometry with our \objaverse-derived training assets under other identifiers.

%% file: figures/verbs.tex
\begin{figure*}[t]
\centering
\includegraphics[width=\textwidth]{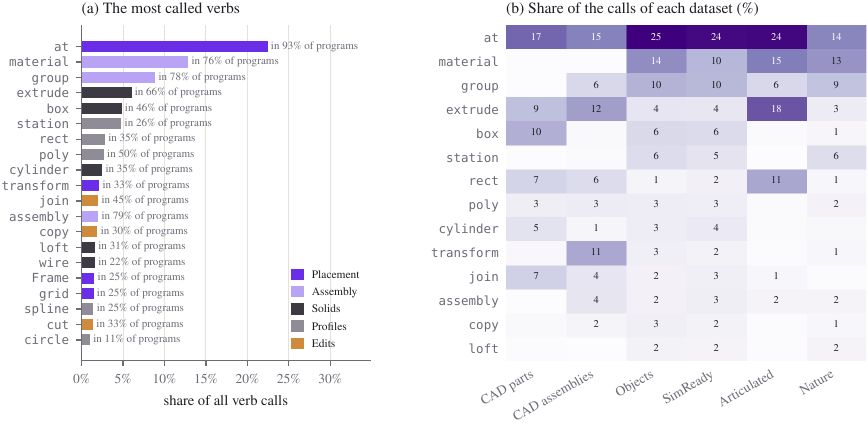}
\caption{How the released corpus uses the verbs of \sand.
(a) The most called verbs, as a share of all verb calls, colored by family as in \cref{tab:verbs}, with the share of programs that call each at least once.
(b) The same verbs in each dataset of the corpus, as a share of that dataset's verb calls (blank: under one percent).}
\label{fig:verbs}
\end{figure*}

%% file: figures/verb-structure.tex
\begin{figure*}[t]
\centering
\includegraphics[width=\textwidth]{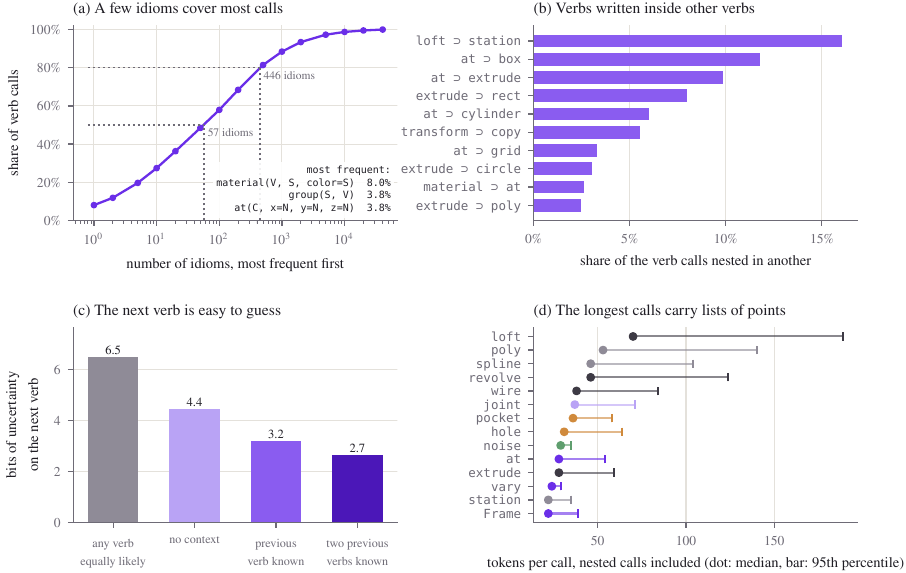}
\caption{The structure of the verb calls in the released corpus.
(a) Cumulative share of the verb calls covered by the most frequent idioms, an idiom being a verb with the shape of its arguments (N a number, S a string, V a name, L a list).
(b) The most frequent verb calls written as an argument of another verb call, as a share of all such nested calls.
(c) Conditional entropy of the next verb in source order, without context and given the previous one or two verbs.
(d) Length of a call in tokens of the \qwenbase tokenizer, for the longest of the thirty most called verbs.}
\label{fig:verb-structure}
\end{figure*}

%% file: figures/program-structure.tex
\begin{figure*}[t]
  \centering
  \definecolor{psplan}{HTML}{0072B2}%
  \definecolor{pspart}{HTML}{C65A00}%
  \definecolor{pshelper}{HTML}{7F7F7F}%
  \definecolor{psjoint}{HTML}{B4387F}%
  \definecolor{psmaterial}{HTML}{00805F}%
  \definecolor{psplace}{HTML}{3B6FA0}%
  {\small\textbf{(a)} A \sand program of the released dataset, for an articulated \articraft asset\par}
  \vspace{3pt}
  \noindent\begin{minipage}[t]{0.19\textwidth}\vspace{0pt}\centering
    \includegraphics[width=\linewidth]{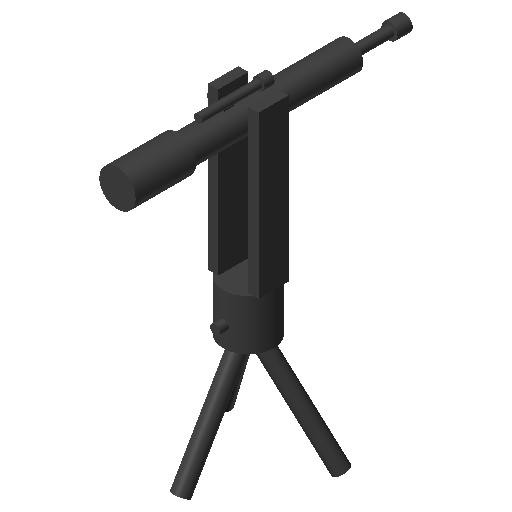}\par\vspace{4pt}
    \raggedright{\fontsize{5}{6.2}\selectfont\textcolor{psplace}{\textbf{at}, \textbf{local}}: placement on a frame of the parent\par\textcolor{psjoint}{\textbf{joint}}: declared on the frame that places the moving part\par\textcolor{psmaterial}{\textbf{material}}: material of a part\par\textcolor{psplan}{\textbf{assembly}, \textbf{group}}: the asset and its parts\par}
  \end{minipage}\hspace{0.015\textwidth}%
  \begin{minipage}[t]{0.39\textwidth}\vspace{0pt}
\begin{lstlisting}[style=figcode,firstnumber=1,basicstyle=\def\ttdefault{zi4}\ttfamily\fontsize{4.5}{5.2}\selectfont,emph={[1]joint},emphstyle={[1]\color{psjoint}\bfseries},emph={[2]material},emphstyle={[2]\color{psmaterial}\bfseries},emph={[3]local,at},emphstyle={[3]\color{psplace}\bfseries},emph={[4]assembly,group},emphstyle={[4]\color{psplan}\bfseries}]
import sand3d as s3d
\end{lstlisting}
\vspace{2pt}
{\fontsize{4.6}{5.4}\selectfont\color{psplan}\textbf{Plan: the assembly function, named after the asset}\par}
\begin{lstlisting}[style=figcode,firstnumber=4,basicstyle=\def\ttdefault{zi4}\ttfamily\fontsize{4.5}{5.2}\selectfont,emph={[1]joint},emphstyle={[1]\color{psjoint}\bfseries},emph={[2]material},emphstyle={[2]\color{psmaterial}\bfseries},emph={[3]local,at},emphstyle={[3]\color{psplace}\bfseries},emph={[4]assembly,group},emphstyle={[4]\color{psplan}\bfseries},frame=l,framerule=0.9pt,rulecolor=\color{psplan},framesep=1.5pt,xleftmargin=9pt]
def tabletop_telescope():
    base = tripod_base()
    head = tripod_head()
    f = s3d.local(base, 0, 0, 145)
    head = s3d.at(head, on=f)
    s3d.joint("azimuth_joint", head, f, kind="continuous", axis="+Z")
    tube = telescope_tube()
    f = s3d.local(head, 0, 0, 150)
    tube = s3d.at(tube, on=f)
    s3d.joint("altitude_joint", tube, f, kind="revolute", axis="-Y", range=(-20.0535, 60.1606))
    return s3d.assembly("tabletop_telescope", base, head, tube)
\end{lstlisting}
\vspace{2pt}
{\fontsize{4.6}{5.4}\selectfont\color{pshelper}\textbf{Helper}\par}
\begin{lstlisting}[style=figcode,firstnumber=17,basicstyle=\def\ttdefault{zi4}\ttfamily\fontsize{4.5}{5.2}\selectfont,emph={[1]joint},emphstyle={[1]\color{psjoint}\bfseries},emph={[2]material},emphstyle={[2]\color{psmaterial}\bfseries},emph={[3]local,at},emphstyle={[3]\color{psplace}\bfseries},emph={[4]assembly,group},emphstyle={[4]\color{psplan}\bfseries},frame=l,framerule=0.9pt,rulecolor=\color{pshelper},framesep=1.5pt,xleftmargin=9pt]
def cyl(name, d, h, x=0, y=0, z=0, rx=0, ry=0):
    ob = s3d.extrude(name, s3d.circle(d), h, both=True)
    return s3d.at(ob, x=x, y=y, z=z, rx=rx, ry=ry)
\end{lstlisting}
\vspace{2pt}
{\fontsize{4.6}{5.4}\selectfont\color{pspart}\textbf{Part}\par}
\begin{lstlisting}[style=figcode,firstnumber=22,basicstyle=\def\ttdefault{zi4}\ttfamily\fontsize{4.5}{5.2}\selectfont,emph={[1]joint},emphstyle={[1]\color{psjoint}\bfseries},emph={[2]material},emphstyle={[2]\color{psmaterial}\bfseries},emph={[3]local,at},emphstyle={[3]\color{psplace}\bfseries},emph={[4]assembly,group},emphstyle={[4]\color{psplan}\bfseries},frame=l,framerule=0.9pt,rulecolor=\color{pspart},framesep=1.5pt,xleftmargin=9pt]
def tripod_base():
    hub = cyl("tripod_base", 50, 40, z=125)
    knob = cyl("azimuth_knob", 10, 10, x=28, z=125, ry=90)
    legs = []
    for i, a in enumerate((0, 120, 240)):
        leg = cyl("leg%d" % i, 16, 150, x=30, z=65, ry=-30)
        legs.append(s3d.transform(leg, rz=a))
    s3d.join(hub, knob, *legs)
    s3d.material(hub, "steel", color="#666666")
    return s3d.group("tripod_base", hub)
\end{lstlisting}
  \end{minipage}\hspace{0.015\textwidth}%
  \begin{minipage}[t]{0.39\textwidth}\vspace{0pt}
{\fontsize{4.6}{5.4}\selectfont\color{pspart}\textbf{Part}\par}
\begin{lstlisting}[style=figcode,firstnumber=34,basicstyle=\def\ttdefault{zi4}\ttfamily\fontsize{4.5}{5.2}\selectfont,emph={[1]joint},emphstyle={[1]\color{psjoint}\bfseries},emph={[2]material},emphstyle={[2]\color{psmaterial}\bfseries},emph={[3]local,at},emphstyle={[3]\color{psplace}\bfseries},emph={[4]assembly,group},emphstyle={[4]\color{psplan}\bfseries},frame=l,framerule=0.9pt,rulecolor=\color{pspart},framesep=1.5pt,xleftmargin=9pt]
def tripod_head():
    base = cyl("head_base", 50, 10, z=5)
    left = s3d.at(s3d.extrude("left_arm", s3d.rect(30, 10), 160, both=True), y=20, z=90)
    right = s3d.at(s3d.extrude("right_arm", s3d.rect(30, 10), 160, both=True), y=-20, z=90)
    knob = cyl("altitude_knob", 12, 10, y=-30, z=150, rx=90)
    s3d.join(base, left, right, knob)
    s3d.material(base, "steel", color="#666666")
    return s3d.group("tripod_head", base)
\end{lstlisting}
\vspace{2pt}
{\fontsize{4.6}{5.4}\selectfont\color{pspart}\textbf{Part}\par}
\begin{lstlisting}[style=figcode,firstnumber=44,basicstyle=\def\ttdefault{zi4}\ttfamily\fontsize{4.5}{5.2}\selectfont,emph={[1]joint},emphstyle={[1]\color{psjoint}\bfseries},emph={[2]material},emphstyle={[2]\color{psmaterial}\bfseries},emph={[3]local,at},emphstyle={[3]\color{psplace}\bfseries},emph={[4]assembly,group},emphstyle={[4]\color{psplan}\bfseries},frame=l,framerule=0.9pt,rulecolor=\color{pspart},framesep=1.5pt,xleftmargin=9pt]
def telescope_tube():
    main = cyl("main_tube", 28, 200, ry=90)
    trunnion = cyl("trunnions", 10, 30, rx=90)
    dew = cyl("dew_shield", 36, 60, x=100, ry=90)
    eye_tube = cyl("eyepiece_tube", 10, 40, x=-120, ry=90)
    eye = cyl("eyepiece", 16, 15, x=-147.5, ry=90)
    finder = cyl("finder_tube", 8, 60, x=20, z=20, ry=90)
    finder_eye = cyl("finder_eyepiece", 12, 10, x=-15, z=20, ry=90)
    stalk = s3d.at(s3d.extrude("finder_stalk", s3d.rect(10, 2), 10, both=True), x=20, z=15)
    s3d.join(main, trunnion, dew, eye_tube, eye, finder, finder_eye, stalk)
    s3d.material(main, "steel", color="#666666")
    return s3d.group("telescope_tube", main)
\end{lstlisting}
  \end{minipage}\par
  \vspace{8pt}
  {\small\textbf{(b)} A \sand program written by \dustNine for a \codebench input, from the four official views\par}
  \vspace{3pt}
  \noindent\begin{minipage}[t]{0.15\textwidth}\vspace{0pt}\centering
    \includegraphics[width=0.48\linewidth]{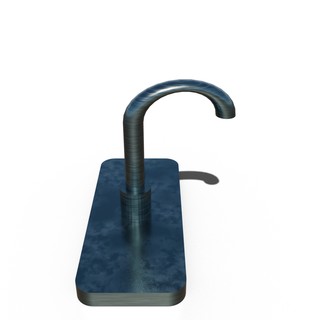}\hfill\includegraphics[width=0.48\linewidth]{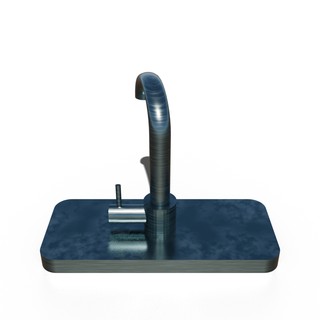}\par\vspace{2pt}\includegraphics[width=0.48\linewidth]{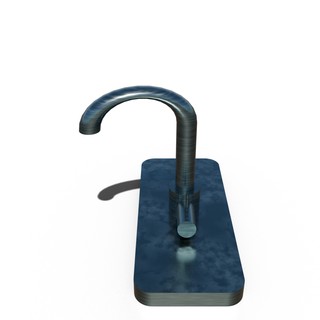}\hfill\includegraphics[width=0.48\linewidth]{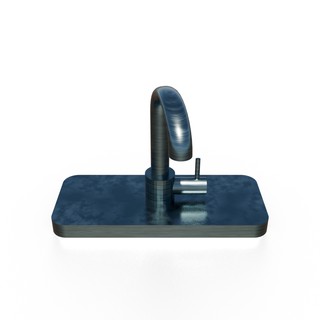}\par\vspace{2pt}
    {\scriptsize Input: four views\par}
  \end{minipage}\hfill\raisebox{-30pt}{$\rightarrow$}\hfill
  \begin{minipage}[t]{0.3\textwidth}\vspace{0pt}
\begin{lstlisting}[style=figcode,firstnumber=1,basicstyle=\def\ttdefault{zi4}\ttfamily\fontsize{4.5}{5.2}\selectfont,emph={[1]joint},emphstyle={[1]\color{psjoint}\bfseries},emph={[2]material},emphstyle={[2]\color{psmaterial}\bfseries},emph={[3]local,at},emphstyle={[3]\color{psplace}\bfseries},emph={[4]assembly,group},emphstyle={[4]\color{psplan}\bfseries}]
import sand3d as s3d
\end{lstlisting}
\vspace{2pt}
{\fontsize{4.6}{5.4}\selectfont\color{psplan}\textbf{Plan}\par}
\begin{lstlisting}[style=figcode,firstnumber=4,basicstyle=\def\ttdefault{zi4}\ttfamily\fontsize{4.5}{5.2}\selectfont,emph={[1]joint},emphstyle={[1]\color{psjoint}\bfseries},emph={[2]material},emphstyle={[2]\color{psmaterial}\bfseries},emph={[3]local,at},emphstyle={[3]\color{psplace}\bfseries},emph={[4]assembly,group},emphstyle={[4]\color{psplan}\bfseries},frame=l,framerule=0.9pt,rulecolor=\color{psplan},framesep=1.5pt,xleftmargin=9pt]
def faucet():
    base = s3d.at(base_slab(), x=14.17, y=-13.63, z=-22.8)
    upright = s3d.at(upright_sleeve(), x=14.17, y=-13.63, z=-2)
    return s3d.assembly("faucet", base, upright)
\end{lstlisting}
\vspace{2pt}
{\fontsize{4.6}{5.4}\selectfont\color{pspart}\textbf{Part}\par}
\begin{lstlisting}[style=figcode,firstnumber=10,basicstyle=\def\ttdefault{zi4}\ttfamily\fontsize{4.5}{5.2}\selectfont,emph={[1]joint},emphstyle={[1]\color{psjoint}\bfseries},emph={[2]material},emphstyle={[2]\color{psmaterial}\bfseries},emph={[3]local,at},emphstyle={[3]\color{psplace}\bfseries},emph={[4]assembly,group},emphstyle={[4]\color{psplan}\bfseries},frame=l,framerule=0.9pt,rulecolor=\color{pspart},framesep=1.5pt,xleftmargin=9pt]
def base_slab(w=300, d=138.2, h=22.8, r=22):
    solid = s3d.extrude("slab", s3d.rect(w=w, d=d, r=r), h=h)
    s3d.material(solid, "brushed_steel", color="#999b9c")
    return s3d.group("base_slab", solid)
\end{lstlisting}
  \end{minipage}\hspace{0.01\textwidth}%
  \begin{minipage}[t]{0.3\textwidth}\vspace{0pt}
{\fontsize{4.6}{5.4}\selectfont\color{pspart}\textbf{Part}\par}
\begin{lstlisting}[style=figcode,firstnumber=16,basicstyle=\def\ttdefault{zi4}\ttfamily\fontsize{4.5}{5.2}\selectfont,emph={[1]joint},emphstyle={[1]\color{psjoint}\bfseries},emph={[2]material},emphstyle={[2]\color{psmaterial}\bfseries},emph={[3]local,at},emphstyle={[3]\color{psplace}\bfseries},emph={[4]assembly,group},emphstyle={[4]\color{psplan}\bfseries},frame=l,framerule=0.9pt,rulecolor=\color{pspart},framesep=1.5pt,xleftmargin=9pt]
def upright_sleeve(d=39, h=42, rim_d=42, rim_h=3):
    solid = s3d.cylinder("upright", d=d, h=h)
    rim = s3d.cylinder("foot_rim", d=rim_d, h=rim_h)
    solid = s3d.join(solid, rim)
    s3d.material(solid, "chrome", color="#b5b8ba")
    spout = s3d.at(arched_spout(), x=-0.7, y=-53.4, z=28.5)
    barrel = s3d.at(control_barrel(), x=24.8, y=0, z=9)
    return s3d.group("upright_sleeve", solid, spout, barrel)
\end{lstlisting}
{\raggedright\fontsize{4.6}{5.4}\selectfont\color{pshelper}\textit{Lines 24--55 (32 lines: the part functions \texttt{arched\_spout}, \texttt{control\_barrel}, \texttt{control\_lever}) are not shown.}\par}
  \end{minipage}\hfill\raisebox{-30pt}{$\rightarrow$}\hfill
  \begin{minipage}[t]{0.17\textwidth}\vspace{0pt}\centering
    \includegraphics[width=\linewidth]{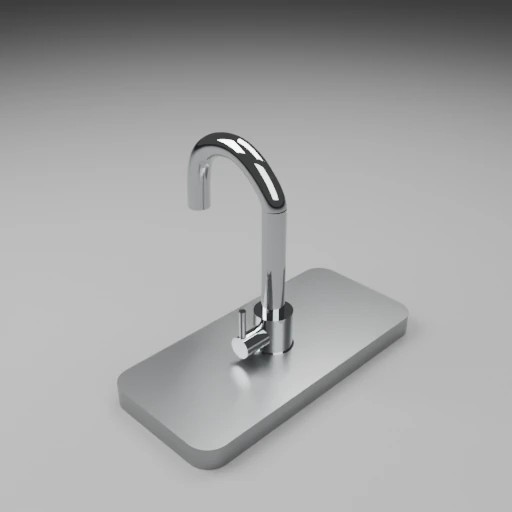}\par
    {\scriptsize The built asset\par}
  \end{minipage}
  \caption{The two programs of \cref{fig:program-map}, with their renders. (a)~A released corpus program for an articulated \articraft asset: the plan places each part on a frame of its parent and declares two joints. (b)~A program of \dustNine from the four official views of a \codebench input: its parts are placed by coordinates and it has no joint. Both were chosen by hand, (b) among outputs with a high rigid F1.}
  \label{fig:program-structure}
\end{figure*}

%% file: figures/languages.tex
\begin{figure*}[t]
  \centering
  \noindent\begin{minipage}[t]{0.2345\textwidth}
\figcodehead{\sand}{19 lines}{358 tokens}
  \end{minipage}\hspace{0.02\textwidth}%
  \begin{minipage}[t]{0.2345\textwidth}
\figcodehead{\cadquery}{51 lines}{445 tokens}
  \end{minipage}\hspace{0.02\textwidth}%
  \begin{minipage}[t]{0.489\textwidth}
\figcodehead{\bpy}{108 lines}{996 tokens}
  \end{minipage}\par
  \noindent\begin{minipage}[t]{0.2345\textwidth}\vspace{0pt}
\begin{lstlisting}[style=figcode]
import sand3d as s3d
OUTER_DIAMETER = 80
INNER_DIAMETER = 70
COVER_HEIGHT = 15
KNOB_HEIGHT = 10
KNOB_TOP_DIAMETER = 30
CLEARANCE_HOLE_DIAMETER = 10
FLANGE_THICKNESS = 5
FLANGE_WIDTH = 8
MOUNT_HOLE_DIAMETER = 4
CHAMFER_SIZE = 1

profile = [(0, 0), (OUTER_DIAMETER/2, 0), (OUTER_DIAMETER/2, COVER_HEIGHT-KNOB_HEIGHT-2), (INNER_DIAMETER/2, COVER_HEIGHT-KNOB_HEIGHT-2), (INNER_DIAMETER/2, COVER_HEIGHT-KNOB_HEIGHT), (KNOB_TOP_DIAMETER/2, COVER_HEIGHT-KNOB_HEIGHT), (KNOB_TOP_DIAMETER/2, COVER_HEIGHT+KNOB_HEIGHT), (0, COVER_HEIGHT+KNOB_HEIGHT)]
cover = s3d.revolve("Cover", profile)
flange = s3d.at(s3d.box("Flange", FLANGE_THICKNESS, FLANGE_WIDTH, COVER_HEIGHT), x=38.75)
s3d.join(cover, flange)
s3d.hole(cover, CLEARANCE_HOLE_DIAMETER)
s3d.hole(cover, MOUNT_HOLE_DIAMETER, on=s3d.ring(4, OUTER_DIAMETER/2-5))
s3d.chamfer(cover, CHAMFER_SIZE, edges="top", angle=30)
\end{lstlisting}
    \par\vspace{8pt}\centering
    \includegraphics[width=0.8\linewidth]{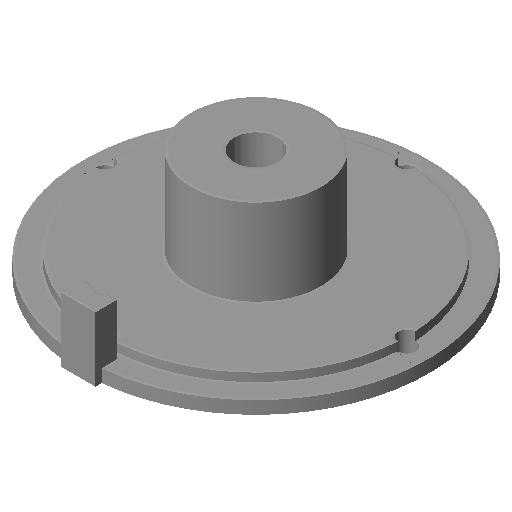}\par
    {\scriptsize The part, as built by its \sand program.\par}
  \end{minipage}\hspace{0.02\textwidth}%
  \begin{minipage}[t]{0.2345\textwidth}\vspace{0pt}
\begin{lstlisting}[style=figcode]
import cadquery as cq

outer_diameter = 80
inner_diameter = 70
cover_height = 15
knob_height = 10
knob_top_diameter = 30
clearance_hole_diameter = 10
flange_thickness = 5
flange_width = 8
mount_hole_diameter = 4
chamfer_size = 1

outer_radius = outer_diameter / 2.0
inner_radius = inner_diameter / 2.0
knob_top_radius = knob_top_diameter / 2.0
knob_base_height = cover_height - knob_height

base = (
    cq.Workplane("XZ")
    .lineTo(outer_radius, 0)
    .lineTo(outer_radius, knob_base_height - 2)
    .lineTo(inner_radius, knob_base_height - 2)
    .lineTo(inner_radius, knob_base_height)
    .lineTo(knob_top_radius, knob_base_height)
    .lineTo(knob_top_radius, cover_height)
    .lineTo(0, cover_height)
    .close()
    .revolve()
)

flange = (
    cq.Workplane("XY")
    .box(flange_thickness, flange_width, cover_height)
    .translate((outer_radius, 0, cover_height / 2))
)

knob = (
    cq.Workplane("XY")
    .circle(knob_top_radius)
    .extrude(knob_height)
    .translate((0, 0, cover_height))
)

result = base.union(flange).union(knob)

result = result.faces(">Z").workplane().hole(clearance_hole_diameter)

result = result.faces(">Z").workplane().polarArray(radius=outer_radius - 5, startAngle=0, angle=360, count=4).hole(mount_hole_diameter)

result = result.faces(">Z").edges().chamfer(chamfer_size)
\end{lstlisting}
  \end{minipage}\hspace{0.02\textwidth}%
  \begin{minipage}[t]{0.2345\textwidth}\vspace{0pt}
\begin{lstlisting}[style=figcode,firstnumber=1]
import bpy
import math

outer_diameter = 80
inner_diameter = 70
cover_height = 15
knob_height = 10
knob_top_diameter = 30
clearance_hole_diameter = 10
flange_thickness = 5
flange_width = 8
mount_hole_diameter = 4
chamfer_size = 1

outer_radius = outer_diameter / 2.0
inner_radius = inner_diameter / 2.0
knob_top_radius = knob_top_diameter / 2.0
knob_base_height = cover_height - knob_height

# A little extra cutter length ensures that the holes pass through the solid.
cutter_depth = cover_height + knob_height + flange_width + outer_diameter
cutter_center_z = (cover_height + knob_height) / 2.0

def make_cylinder(name, radius, depth, z):
    bpy.ops.mesh.primitive_cylinder_add(
        vertices=128, radius=radius, depth=depth, location=(0, 0, z)
    )
    obj = bpy.context.object
    obj.name = name
    return obj

def apply_boolean(target, tool, operation):
    bpy.context.view_layer.objects.active = target
    modifier = target.modifiers.new(name="Boolean", type="BOOLEAN")
    modifier.operation = operation
    modifier.solver = "EXACT"
    modifier.object = tool
    bpy.ops.object.modifier_apply(modifier=modifier.name)
    bpy.data.objects.remove(tool, do_unlink=True)

# The revolved profile forms a lower outer disk, a narrower raised disk,
# and the central boss.
base = make_cylinder("Cover", outer_radius, knob_base_height - 2, (knob_base_height - 2) / 2)
raised_disk = make_cylinder(
    "Raised disk", inner_radius, 2, (knob_base_height - 2) + 1
)
apply_boolean(base, raised_disk, "UNION")

boss = make_cylinder(
    "Boss", knob_top_radius, cover_height - (knob_base_height - 2),
    (cover_height + (knob_base_height - 2)) / 2
)
apply_boolean(base, boss, "UNION")
\end{lstlisting}
  \end{minipage}\hspace{0.02\textwidth}%
  \begin{minipage}[t]{0.2345\textwidth}\vspace{0pt}
\begin{lstlisting}[style=figcode,firstnumber=58]
# The side flange is centered at the outer radius, as in the source box.
bpy.ops.mesh.primitive_cube_add(
    size=1,
    location=(outer_radius, 0, cover_height / 2),
)
flange = bpy.context.object
flange.name = "Flange"
flange.dimensions = (flange_thickness, flange_width, cover_height)
bpy.ops.object.transform_apply(location=False, rotation=False, scale=True)
apply_boolean(base, flange, "UNION")

# The knob continues upward from the cover's top face.
knob = make_cylinder(
    "Knob", knob_top_radius, knob_height, cover_height + knob_height / 2
)
apply_boolean(base, knob, "UNION")

# Through hole at the center.
center_cutter = make_cylinder(
    "Clearance hole cutter",
    clearance_hole_diameter / 2,
    cutter_depth,
    cutter_center_z,
)
apply_boolean(base, center_cutter, "DIFFERENCE")

# Four equally spaced mounting holes.
mount_radius = outer_radius - 5
for index in range(4):
    angle = math.radians(index * 360 / 4)
    x = mount_radius * math.cos(angle)
    y = mount_radius * math.sin(angle)
    bpy.ops.mesh.primitive_cylinder_add(
        vertices=64,
        radius=mount_hole_diameter / 2,
        depth=cutter_depth,
        location=(x, y, cutter_center_z),
    )
    apply_boolean(base, bpy.context.object, "DIFFERENCE")

# Chamfer the top rim and the central hole rim, matching the top-face edge
# chamfer operation.
bevel = base.modifiers.new(name="Top edge chamfer", type="BEVEL")
bevel.width = chamfer_size
bevel.segments = 1
bevel.limit_method = "ANGLE"
bevel.angle_limit = math.radians(30)
bpy.context.view_layer.objects.active = base
bpy.ops.object.modifier_apply(modifier=bevel.name)

bpy.ops.export_scene.gltf(filepath="mesh.glb", export_format="GLB", export_apply=True)
\end{lstlisting}
  \end{minipage}
  \caption{The same CAD part written in \sand, \cadquery and \bpy, each program in full, comments included, with numbered lines and an arrow where a line wraps. The part was chosen by a fixed rule: a \sand program within 5\% of the median length, whose \bpy and \cadquery length ratios are closest to the median ratios of the pool (\cref{sec:sand3d-tokens}).}
  \label{fig:languages}
\end{figure*}

%% file: tables/bench-tokens.tex
\begin{tabular}{@{}llrrr@{}}
\toprule
System & Language & \codebench & \cadbench & \sandval \\
\midrule
\dustTwo & \sand & 750 & 450 & 1{,}116 \\
\dustFour & \sand & 850 & 416 & 1{,}274 \\
\dustNine & \sand & 1{,}040 & 482 & 1{,}437 \\
\addlinespace
\gptSol & \bpy\,/\,\cadquery & 1{,}341 & 434 & 1{,}700 \\
\gptFiveFive & \bpy & 4{,}422 & -- & -- \\
\opusFiveFive & \bpy\,/\,\cadquery & 580 & 252 & 662 \\
\addlinespace
\kimiKThreeOne & \bpy\,/\,\cadquery & 3{,}616 & 386 & 3{,}916 \\
\qwenThreeEight & \bpy\,/\,\cadquery & 2{,}022 & 442 & 2{,}410 \\
\addlinespace
\qwenbase-\nineB base & \bpy & 32{,}768 & -- & -- \\
\bottomrule
\end{tabular}

%% file: tables/bench-tokens-pairs.tex
\begin{tabular}{@{}llccc@{}}
\toprule
Benchmark & Frontier row & \dustTwo & \dustFour & \dustNine \\
\midrule
\codebench & \gptSol & 1.78 {\scriptsize[1.61, 1.89]} & 1.56 {\scriptsize[1.42, 1.65]} & 1.30 {\scriptsize[1.22, 1.41]} \\
 & \gptFiveFive & 5.56 {\scriptsize[5.20, 5.97]} & 4.94 {\scriptsize[4.62, 5.23]} & 4.25 {\scriptsize[3.98, 4.58]} \\
 & \opusFiveFive & 0.76 {\scriptsize[0.72, 0.83]} & 0.65 {\scriptsize[0.59, 0.71]} & 0.57 {\scriptsize[0.54, 0.63]} \\
 & \opusFourSeven & 1.71 {\scriptsize[1.60, 1.86]} & 1.50 {\scriptsize[1.36, 1.64]} & 1.25 {\scriptsize[1.19, 1.43]} \\
 & \geminiThreeOne & 1.70 {\scriptsize[1.52, 1.82]} & 1.46 {\scriptsize[1.33, 1.58]} & 1.31 {\scriptsize[1.17, 1.48]} \\
\addlinespace
\cadbench & \gptSol & 0.90 {\scriptsize[0.86, 0.92]} & 0.93 {\scriptsize[0.90, 0.95]} & 0.81 {\scriptsize[0.79, 0.83]} \\
 & \opusFiveFive & 0.51 {\scriptsize[0.49, 0.52]} & 0.54 {\scriptsize[0.52, 0.55]} & 0.47 {\scriptsize[0.45, 0.48]} \\
 & \opusFourSeven & 0.63 {\scriptsize[0.61, 0.66]} & 0.66 {\scriptsize[0.63, 0.69]} & 0.58 {\scriptsize[0.56, 0.61]} \\
 & \geminiThreeOne & 0.85 {\scriptsize[0.82, 0.89]} & 0.88 {\scriptsize[0.86, 0.92]} & 0.78 {\scriptsize[0.74, 0.81]} \\
 & \gptFiveFour & 0.85 {\scriptsize[0.81, 0.88]} & 0.92 {\scriptsize[0.88, 0.95]} & 0.79 {\scriptsize[0.76, 0.83]} \\
\addlinespace
\sandval & \gptSol & 1.55 {\scriptsize[1.49, 1.61]} & 1.37 {\scriptsize[1.32, 1.41]} & 1.19 {\scriptsize[1.15, 1.24]} \\
 & \opusFiveFive & 0.59 {\scriptsize[0.58, 0.62]} & 0.52 {\scriptsize[0.49, 0.56]} & 0.45 {\scriptsize[0.44, 0.48]} \\
\bottomrule
\end{tabular}

%% file: tables/nature.tex
\begin{tabular}{@{}llrr@{}}
\toprule
Domain & Kind & Families & Assets \\
\midrule
herbaceous flowers & organic & 13 & 730 \\
rocks minerals crystals & organic & 14 & 644 \\
trees & organic & 11 & 560 \\
produce seeds & organic & 11 & 557 \\
other plants & organic & 11 & 468 \\
landforms terrain & organic & 11 & 464 \\
shrubs hedges & organic & 8 & 429 \\
botanical parts & organic & 7 & 400 \\
water features & organic & 7 & 337 \\
ice snow & organic & 6 & 288 \\
algae seaweed corals & organic & 6 & 283 \\
fungi & organic & 6 & 277 \\
inert animal products & organic & 6 & 273 \\
succulents cacti & organic & 6 & 246 \\
grasses reeds cereals & organic & 5 & 207 \\
ferns mosses lichens & organic & 4 & 185 \\
deadwood litter & organic & 4 & 155 \\
aquatic wetland plants & organic & 4 & 129 \\
manufactured & reclaimed manufactured objects & 25 & 1,649 \\
crafted natural & crafted from natural materials & 25 & 1,129 \\
outdoor props & outdoor props & 10 & 647 \\
\midrule
Total & & 200 & 10,057 \\
\bottomrule
\end{tabular}

%% file: tables/corpora.tex
\begin{tabular}{@{}p{0.16\textwidth}p{0.15\textwidth}p{0.15\textwidth}p{0.16\textwidth}p{0.12\textwidth}p{0.12\textwidth}@{}}
\toprule
Corpus & Language & Domains & How the programs were made & Size (unit) & License \\
\midrule
\raggedright \codeverse~\citep{gao20263dcodeverse} & \raggedright \bpy, \cadquery, GLSL, three.js, OpenSCAD, URDF & \raggedright objects, articulated assets, scenes, graphics & \raggedright collected, converted by script, or agent-written & \raggedright 269{,}597 unique programs & CC BY-NC-SA 4.0, plus per-source terms \\
\arrayrulecolor{black!25}\midrule\arrayrulecolor{black}
\raggedright CAD-Recode~\citep{rukhovich2024cadrecode} & \raggedright \cadquery & \raggedright sketch-extrude CAD parts & \raggedright generated procedurally & \raggedright 1M programs & CC BY-NC 4.0 (release) \\
\arrayrulecolor{black!25}\midrule\arrayrulecolor{black}
\raggedright MeshCoder~\citep{dai2025meshcoder} & \raggedright \bpy with a custom API & \raggedright Infinigen indoor objects & \raggedright predicted per part by a model & \raggedright about 1M object--program pairs built, 100K released & conflicting: CC BY-SA 4.0 and CC BY-NC-SA 4.0 \\
\arrayrulecolor{black!25}\midrule\arrayrulecolor{black}
\raggedright BlendNet~\citep{du2024blenderllm} & \raggedright \bpy & \raggedright manufactured goods & \raggedright written by an LLM from instructions & \raggedright Differs & Apache 2.0 \\
\arrayrulecolor{black!25}\midrule\arrayrulecolor{black}
\raggedright \codebench scripts~\citep{gao20263dcodebench} & \raggedright \bpy & \raggedright Infinigen categories, organic and manufactured & \raggedright Infinigen factories made standalone & \raggedright 212 evaluation programs & BSD-3-Clause (scripts) \\
\arrayrulecolor{black!25}\midrule\arrayrulecolor{black}
\raggedright \articraft~\citep{zhou2026articraft} & \raggedright \articraftsdk & \raggedright articulated everyday objects & \raggedright written by LLM agents & \raggedright Differs & CC BY 4.0 \\
\arrayrulecolor{black!25}\midrule\arrayrulecolor{black}
\raggedright CAS-600K~\citep{zheng2026code} & \raggedright GeoFunc & \raggedright mechanical parts, architecture and furniture, household items, equipment and vehicles, organic forms & \raggedright translated from public corpora, or agent-written & \raggedright 617K image--shape--program triplets, a pilot release of 100K & per object, mostly CC BY 4.0 \\
\arrayrulecolor{black!25}\midrule\arrayrulecolor{black}
\raggedright CodeCAD~\citep{fresacher2026codecad} & \raggedright OpenSCAD & \raggedright engineering parts, enclosures, small tools & \raggedright written by people & \raggedright 76{,}047 models in the current release, over 95{,}000 in the paper & per model \\
\arrayrulecolor{black!25}\midrule\arrayrulecolor{black}
\raggedright CADFS~\citep{pyatov2026cadfs} & \raggedright FeatureScript & \raggedright real-world CAD models & \raggedright reconstructed from design histories & \raggedright 450K models & CC BY 4.0 \\
\arrayrulecolor{black!25}\midrule\arrayrulecolor{black}
\raggedright RFW-A~\citep{lyu2026rfwa} & \raggedright URDF over meshes & \raggedright articulated objects & \raggedright category generators written by agents & \raggedright 402{,}410 assets & Apache 2.0 for the code and a 10K subset; full set terms not published \\
\arrayrulecolor{black!25}\midrule\arrayrulecolor{black}
\raggedright SceneScript \citep{avetisyan2024scenescript} & \raggedright SceneScript commands & \raggedright indoor scene layouts & \raggedright generated procedurally & \raggedright 100K scenes & non-commercial \\
\arrayrulecolor{black!25}\midrule\arrayrulecolor{black}
\raggedright SpatialLM~\citep{mao2025spatiallm} & \raggedright Python layout scripts & \raggedright indoor scene layouts & \raggedright synthetic, annotated & \raggedright 12{,}328 scenes & CC BY-NC 4.0 \\
\arrayrulecolor{black!25}\midrule\arrayrulecolor{black}
\raggedright \sand (ours) & \raggedright \sand & \raggedright CAD parts, objects, articulated and organic assets & \raggedright iterative agent reconstruction of source assets; generation from text prompts for Nature & \raggedright \res{corpus.total} programs & \ccby (released programs, renders and exports) \\
\bottomrule
\end{tabular}

%% file: sections/A4-training.tex
\section{Training details}
\label{sec:appendix-training}

This appendix gives the settings behind \cref{sec:training}: the hyperparameters and compute of each run, the RL objective, each term of the reward in turn, the training curves and how the inputs of the training data are made.

\paragraph{Hyperparameters.}
SFT updated all the weights of the language model, with the vision encoder frozen, and \cref{tab:sft-settings} lists its settings.
Its learning rate warms up, stays constant over the first pass over the mix, then decays over the other passes (a warmup-stable-decay schedule).
We chose this shape from a pilot on the \twoB model with an earlier version of the mix and of the recipe, over \res{sftsched.passes} passes and one run per schedule.
Holding the rate constant over the first pass gave a higher F1 on \res{sftsched.items} held-out items than decaying it from the end of the warmup, \res{sftsched.f1.const} against \res{sftsched.f1.cos}, a paired difference of \res{sftsched.gap} \res{sftsched.gap.ci}.
\Cref{tab:rl-settings} lists the settings of RL, grouped by what they control.
In RL, the model writes several programs for the same prompt, a group, and each program is scored against the others of its group (\cref{sec:training-rl}).
Two rules act on the groups.
\begin{itemize}
  \item \textbf{Flat group.} A group whose rewards are almost equal gives no program an advantage over the others, so it is replaced by a new prompt.
  \item \textbf{Extended group.} A group in which no program scores well draws more programs, once.
\end{itemize}
These settings come from the configuration each run recorded at launch, and they are the same at the three sizes, as is the reward.
Only the checkpoint saving interval and the number of retained checkpoints differ between sizes.
We do not report the other settings of the reward profiles: the appearance weights $w_d$, the CAD threshold of $F$, the error at which $\kappa$ reaches zero and the warning cap.

\begin{table}[!htbp]
\centering
\caption{SFT settings, the same at the three sizes.}
\label{tab:sft-settings}
\small
\begin{tabular}{@{}p{0.27\textwidth}p{0.67\textwidth}@{}}
\toprule
Setting & Value \\
\midrule
Weights trained & All the weights of the language model, the vision encoder frozen \\
Peak learning rate & $\res{sft.lr}$ \\
Schedule & Linear warmup over \res{sft.warmup} steps, constant to the end of the first pass, step \res{sft.decay.start}, then cosine decay to $\res{sft.lr.final}$ at step \res{sft.steps.planned} \\
Passes over the mix & \res{sft.passes}, of \res{sft.steps.pass} steps each \\
Batch & \res{sft.batch} examples per step \\
Maximum length & \res{sft.maxlen} tokens, and a longer example is left out rather than truncated \\
Optimizer & AdamW, weight decay \res{sft.wd}, gradient norm clipped at \res{sft.clip} \\
Precision & Computation in sixteen-bit brain floating point, weights and optimizer state in single precision \\
\bottomrule
\end{tabular}
\end{table}

\begin{table}[!htbp]
\centering
\caption{RL settings, the same at the three sizes, grouped by what they control.}
\label{tab:rl-settings}
\small
\begin{tabular}{@{}p{0.27\textwidth}p{0.3\textwidth}p{0.37\textwidth}@{}}
\toprule
Setting & Value & What it controls \\
\midrule
\multicolumn{3}{@{}l}{\emph{Optimization}} \\
Learning rate & $\res{rl.lr}$, constant after \res{rl.warmup} warmup steps & The size of each update of the weights \\
\addlinespace
\multicolumn{3}{@{}l}{\emph{Sampling of the programs}} \\
Temperature & \res{rl.temperature}, without top-$k$ or nucleus truncation & How varied the programs of a group are \\
Maximum length & \res{rl.maxlen} generated tokens & The longest program the model can write \\
Inference engine & Colocated with training & Which model state writes the programs \\
\addlinespace
\multicolumn{3}{@{}l}{\emph{Groups}} \\
Programs per group & $G = \res{rl.g}$ & How many programs are compared for one prompt \\
Groups per step & \res{rl.prompts}, of which \res{rl.reserve} are first held back & How many prompts one update learns from \\
Flat group & Rewards spanning less than \res{rl.flat} & Replaced by a new prompt \\
Extended group & Best reward below \res{rl.extend.best} and less than \res{rl.extend.lead} above the median & Draws \res{rl.g} more programs, once, and is trained on as a group of \res{rl.g2} \\
\addlinespace
\multicolumn{3}{@{}l}{\emph{Objective (\cref{eq:grpo})}} \\
Clipping & $\epsilon_{\ell} = \res{rl.eps}$, $\epsilon_{h} = \res{rl.eps.high}$ & How far one update can lower or raise the probability of a token \\
Importance weight cap & $c = \res{rl.is.clip}$ & How much the update corrects for the gap between the engine that sampled and the model being trained \\
\bottomrule
\end{tabular}
\end{table}

\Cref{tab:compute} gives the compute of each run, from the training logs: SFT for its whole run, and RL from its first step to the \dust checkpoint, step \res{compute.rl.step}.

\begin{table}[!htbp]
\centering
\caption{Training compute of the \dust models, one node of \res{compute.gpus} GPUs per run: wall-clock hours and GPU-hours.
RL: from the first step to the \dust checkpoint.
Total: \res{compute.total.gpuh} GPU-hours.}
\label{tab:compute}
\small
\begin{tabular}{@{}llrr@{}}
\toprule
Stage and size & GPU & Hours & GPU-hours \\
\midrule
SFT, \twoB & \res{compute.sft.2b.gpu} & \res{compute.sft.2b.h} & \res{compute.sft.2b.gpuh} \\
SFT, \fourB & \res{compute.sft.4b.gpu} & \res{compute.sft.4b.h} & \res{compute.sft.4b.gpuh} \\
SFT, \nineB & \res{compute.sft.9b.gpu} & \res{compute.sft.9b.h} & \res{compute.sft.9b.gpuh} \\
RL, \twoB & \res{compute.rl.2b.gpu} & \res{compute.rl.2b.h} & \res{compute.rl.2b.gpuh} \\
RL, \fourB & \res{compute.rl.4b.gpu} & \res{compute.rl.4b.h} & \res{compute.rl.4b.gpuh} \\
RL, \nineB & \res{compute.rl.9b.gpu} & \res{compute.rl.9b.h} & \res{compute.rl.9b.gpuh} \\
\bottomrule
\end{tabular}
\end{table}

\paragraph{RL objective.}
In words, each RL update makes the model more likely to write the tokens of the programs that scored above their group, and less likely to write those of the programs that scored below.
Two safeguards limit an update.
\begin{itemize}
  \item \textbf{Clipping.} The update stops pushing a token once its probability has moved far enough from where it was when the program was sampled.
    The clipping lets a probability rise a little further than it lets it fall.
  \item \textbf{Engine correction.} The update corrects for the small gap between the inference engine that wrote the programs and the model being trained, and this correction is capped.
\end{itemize}
Every generated token of the batch counts once, so a long program weighs in proportion to its length.
There is no Kullback--Leibler penalty: nothing pulls the model back toward its SFT starting point.
This is the objective of DAPO~\citep{yu2025dapo}, with a capped correction for the inference engine:
\begin{equation}
  \begin{aligned}
    \mathcal{J}(\theta) &= \frac{1}{\sum_i |o_i|} \sum_{i,t} w_{i,t} \min\!\big(q_{i,t} A_i,\\
      &\qquad \operatorname{clip}(q_{i,t}, 1 - \epsilon_{\ell}, 1 + \epsilon_{h})\, A_i\big),\\
    q_{i,t} &= \pi_\theta(o_{i,t} \mid x_i, o_{i,<t}) / \pi_{\mathrm{old}}(o_{i,t} \mid x_i, o_{i,<t}),\\
    w_{i,t} &= \min\!\big(\pi_{\mathrm{old}}(o_{i,t} \mid x_i, o_{i,<t}) / \mu(o_{i,t} \mid x_i, o_{i,<t}),\, c\big),
  \end{aligned}
  \label{eq:grpo}
\end{equation}
with the symbols of \cref{tab:grpo-symbols}.

\begin{table}[!htbp]
\centering
\caption{The symbols of \cref{eq:grpo}.}
\label{tab:grpo-symbols}
\small
\begin{tabular}{@{}lp{0.75\textwidth}@{}}
\toprule
Symbol & Meaning \\
\midrule
$o_i$, $|o_i|$ & A program of the batch and its number of generated tokens. The batch holds the programs of several prompts, except those whose scoring failed for infrastructure reasons. \\
$o_{i,t}$, $o_{i,<t}$ & The $t$-th token of $o_i$, and the tokens before it \\
$x_i$ & The prompt of $o_i$, with its visual inputs when present \\
$A_i$ & The advantage of $o_i$: its reward minus the mean reward of its group (\cref{sec:training-rl}) \\
$\pi_\theta$ & The model being trained \\
$\pi_{\mathrm{old}}$ & The same model when the programs were sampled \\
$\mu$ & The inference engine that sampled the programs \\
& The three are evaluated at the sampling temperature. \\
$q_{i,t}$ & How much more likely the trained model makes the token than when it was sampled \\
$\epsilon_{\ell} < \epsilon_{h}$ & The clipping bounds, below and above: how far $q_{i,t}$ can go before the update stops pushing it \\
$w_{i,t}$, $c$ & The correction for the gap between the inference engine and the model, and its cap \\
\bottomrule
\end{tabular}
\end{table}

\paragraph{Appearance and geometry terms.}
\Cref{sec:training-reward} defines $D$ and $F$ and their normalization against trivial shapes.
Two details complete it.
\begin{itemize}
  \item \textbf{How $D$ is averaged.} Both meshes are rendered from the same fixed views, and $D$ is the mean cosine similarity between the \dinotwo embeddings of $y$ and of the target, view by view.
    Objects and organic assets are rendered in their own materials only when the target has them.
  \item \textbf{How the pose is chosen.} A cheap estimate of the reward guides a search over the four quarter turns about the vertical axis.
    Each turn that survives this pruning is tried as is and after an iterative closest point (ICP) fit of scale and shift.
    $F$ is read at the best pose, and $D$ is rendered again at that pose.
\end{itemize}

\paragraph{Text judge.}
The judge of \cref{sec:training-reward} sees a grid of rendered views of $y$, and its normalized probability of ``yes'' is maximized over the quarter turns about the vertical axis.
It is a frozen copy of \qwenbase-\nineB at a fixed revision, loaded by the reward service, and is never updated.
For \dustNine, it is the base model the policy was fine-tuned from.
We chose it on a pilot bench of renders paired with captions, where a larger open VLM served as reference.
The probability of ``yes'' of \qwenbase-\nineB agreed more closely with that reference than \siglip did, and gave degenerate shapes almost no credit.

\paragraph{Scale.}
The size factor $\kappa$ of \cref{sec:training-reward} is computed from an extent error.
A prompt gives size as the largest dimension or as a bounding box, and a dimensioned drawing sheet gives it through its annotations.
The extent error compares robust extents of $y$ with the size given: the largest dimension, the axes annotated on the drawing, or, for a bounding box, the target's extents in the prompt's units.
For a bounding box only, the error also adds how far the center of $y$ is from the box's center: the largest axis-wise displacement, divided by the box's longest edge.
$\kappa$ falls linearly with the mean relative error on the given dimensions and reaches zero at a fixed error.

\paragraph{Connectivity.}
A part that floats away from the rest of the asset should not earn reward, unless the target has such a gap too.
$\Phi_y$ applies this rule to the score $s$.
\begin{itemize}
  \item \textbf{How far apart.} The gap of $y$ is the largest distance from a detached component, above a minimum area, to the main component, measured in bounding-box diagonals.
    The target's own largest gap sets a tolerance band.
    A factor $\phi$ is one while the gap of $y$ stays below the band, falls smoothly to zero across it, and is zero beyond it.
  \item \textbf{What changes in the score.} When $\phi = 1$, or when the score is not positive, $\Phi_y$ leaves $s$ unchanged.
    Otherwise, for a text prompt, it multiplies the score by $\phi$: $\Phi_y$ returns $\phi s$.
    For a visual prompt, it can tell what the floating components add.
    It scores $y$ again without the components beyond the band's lower edge, which gives $s'$.
    If the floating components raise the score ($s \ge s'$), only a share $\phi$ of what they add is kept, and $\Phi_y$ returns $\max(\phi s,\, s' + \phi(s - s'))$.
    If they lower it ($s < s'$), the score already pays for them, and $\Phi_y$ returns $s$.
\end{itemize}

\paragraph{Warning profiles.}
Some mistakes do not stop a program: the \sand runtime builds a reasonable result and raises a warning instead (\cref{sec:sand3d-design}).
For example, a missed cut, hole or pocket leaves the part unchanged, a corner radius too large for its side is clamped to the largest that fits, and an invalid wall offset makes a fill use zero clearance.
The term $\omega$ makes such a program pay for its warnings.
\begin{itemize}
  \item \textbf{Severity.} Each warning has a severity, and \cref{tab:warnings} lists the \res{rl.warnings.n} warnings with their default severities.
  \item \textbf{Penalty.} $\omega$ is the largest severity among the warnings the program raises, not their sum, and it is capped.
  \item \textbf{Profiles.} Each reward profile can change a severity (\cref{sec:training-reward}).
\end{itemize}

\begin{table}[t]
  \caption{Runtime warnings of \sand and their default severity in the RL configuration, the same at the three sizes. A profile can override a severity, and $\omega$ takes the largest severity among the warnings a program raises.}
  \label{tab:warnings}
  \centering
  \footnotesize
  \begin{tabular}{@{}lr@{}}
    \toprule
    Warning & Severity \\
    \midrule
    \texttt{MissedCut} & \res{rl.warning.missedcut} \\
    \texttt{EmptyIntersection} & \res{rl.warning.emptyintersection} \\
    \texttt{LayCancelled} & \res{rl.warning.laycancelled} \\
    \texttt{SnapNoSurface} & \res{rl.warning.snapnosurface} \\
    \texttt{SnapNoFaces} & \res{rl.warning.snapnofaces} \\
    \texttt{AtNoCopies} & \res{rl.warning.atnocopies} \\
    \texttt{LoftSelfCrossing} & \res{rl.warning.loftselfcrossing} \\
    \texttt{LayWarning} & \res{rl.warning.laywarning} \\
    \texttt{UndersampledTwist} & \res{rl.warning.undersampledtwist} \\
    \texttt{ClampedRadius} & \res{rl.warning.clampedradius} \\
    \texttt{InvalidFillClearance} & \res{rl.warning.invalidfillclearance} \\
    \texttt{MaterialLoss} & \res{rl.warning.materialloss} \\
    \bottomrule
  \end{tabular}
\end{table}

\paragraph{Failure rewards.}
A program that fails to build has no asset to score, yet it still needs a reward, and that reward must stay below every program of its group that works.
\begin{itemize}
  \item \textbf{Some programs of the group build.} A failed program receives the lowest reward among them, minus a margin of \res{rl.margin}.
    A failure therefore always ranks last in its group, just below the weakest working program.
  \item \textbf{No program of the group builds.} Every program receives the same fixed reward.
  \item \textbf{The failure comes from our infrastructure, not from the program.} The program is left out of the update.
\end{itemize}

\paragraph{Training curves.}
\label{sec:appendix-training-curves}
During RL, each run is evaluated every \res{rl.heldout.cadence} steps on \res{rl.heldout.n} held-out presentations, decoded greedily, by the share of programs that execute and by the F1 after alignment, failures at zero.
After \res{rl.early.step} steps, that F1 has risen by \res{rl.early.2b.gain} at \twoB, \res{rl.early.4b.gain} at \fourB and \res{rl.early.9b.gain} at \nineB over the SFT checkpoint.
\Cref{tab:sft-passes} gives the SFT checkpoint saved at the end of each pass over the mix, on \res{sftp.n} \objaverse objects kept out of training.
Its F1 uses a threshold of five percent of the box edge, coarser than that of the RL held-out set, so \cref{sec:results-stages} compares the changes of the two scores, not their levels.

\begin{table}[!htbp]
\centering
\caption{The SFT checkpoints at the end of each pass over the mix, on \res{sftp.n} held-out \objaverse objects, greedy decoding: F1 after rigid alignment at a threshold of five percent of the box edge, failures at zero.
Last column: the fifth pass minus the fourth, paired by object, with its \res{proto.level}\% bootstrap interval.}
\label{tab:sft-passes}
\small
\setlength{\tabcolsep}{3pt}
\begin{tabular}{@{}lrrrrrl@{}}
\toprule
Size & Pass $1$ & Pass $2$ & Pass $3$ & Pass $4$ & Pass $5$ & Pass $5 - 4$ \\
\midrule
\twoB & \res{sftp.2b.p1.f1icp} & \res{sftp.2b.p2.f1icp} & \res{sftp.2b.p3.f1icp} & \res{sftp.2b.p4.f1icp} & \res{sftp.2b.p5.f1icp} & \res{sftp.2b.p5.d} {\scriptsize\res{sftp.2b.p5.d.ci}} \\
\fourB & \res{sftp.4b.p1.f1icp} & \res{sftp.4b.p2.f1icp} & \res{sftp.4b.p3.f1icp} & \res{sftp.4b.p4.f1icp} & \res{sftp.4b.p5.f1icp} & \res{sftp.4b.p5.d} {\scriptsize\res{sftp.4b.p5.d.ci}} \\
\nineB & \res{sftp.9b.p1.f1icp} & \res{sftp.9b.p2.f1icp} & \res{sftp.9b.p3.f1icp} & \res{sftp.9b.p4.f1icp} & \res{sftp.9b.p5.f1icp} & \res{sftp.9b.p5.d} {\scriptsize\res{sftp.9b.p5.d.ci}} \\
\bottomrule
\end{tabular}
\end{table}

\paragraph{Inputs.}
\label{sec:appendix-training-inputs}
Every input of the SFT mix and of the RL pool is made by us from the asset, except the text of a Nature asset.
Fixed views come from our GPU rasterizer, one to four per example.
Single renders and orbit views are rendered by Blender Cycles under four families of lighting.
Drawing sheets are orthographic views on one scale, rendered by Cycles with contour lines and labels, and only some carry dimensions.
Photo-like images start from a Cycles render: \fluxklein~\citep{blackforestlabs2026flux3klein} draws three candidates and a VLM keeps the best.
Captions are written by an LLM from two renders of the asset, in at most a short sentence on its overall shape, parts and materials, and state the size in half of the prompts.
The text of a Nature asset is the prompt it was built from.
Sub-assembly examples render a subset of the asset's parts, drawn from its part tree, and target the program that builds that subset.
Scan examples render a simulated scan of the asset, a point cloud with its grain, give its measured dimensions, and target the program of the asset.

%% file: sections/A5-results.tex
\section{Evaluation protocol and full results}
\label{sec:appendix-results}

This appendix gives the protocol behind \cref{sec:results}: the checkpoints and baselines we score, the test sets and how programs run, and the estimators of the paired intervals.
It then gives the comparisons the body cites in detail, the full table of each benchmark, and the absolute-size test of \cref{sec:results-size}.

\paragraph{Our checkpoints.}
We score one checkpoint of each size, always under the same generation rules.
\begin{itemize}
  \item \textbf{Which checkpoints.} The \dust models of the body are the \rlckpt checkpoints, one per size.
    The other RL steps we evaluated appear in \cref{tab:val-full,tab:cadbench-full}.
  \item \textbf{How they generate.} Each model writes one program per task, greedily, with reasoning disabled, and gets no error feedback and no retry.
  \item \textbf{On \cadbench.} The models write \sand programs that start with the header the language uses for a single part, and the programs run in our \sand executor.
    The benchmark shows four views of a part as one grid image, and we split it along the gaps between the views into four separate images.
\end{itemize}

\input{figures/chains}

\paragraph{Baseline runs we conducted.}
We ran the baseline rows ourselves, and the run manifests record each request sent to a model.
\Cref{tab:baseline-runs} gives, for each model, where it ran and with which settings.
What the baselines write depends on the benchmark.
\begin{itemize}
  \item \textbf{\codebench and \sandval clay.} They write Blender Python from the \codebench prompt.
  \item \textbf{\sandval color.} The models served through an API receive color views, and the same prompt with its geometry-only line replaced by an instruction to add materials.
  \item \textbf{\cadbench.} They write \cadquery, the only output the benchmark's evaluator accepts.
  \item \textbf{\codingdino~\citep{yu2026codingdino}.} It generates geometry only, with the official prompt of \codebench.
\end{itemize}

\begin{table}[!htbp]
\centering
\caption{The baseline runs we conducted: where each model ran, its weights, its reasoning setting and its temperature.
A dash: not reported or not applicable.}
\label{tab:baseline-runs}
\small
\begin{tabular}{@{}lp{0.2\textwidth}p{0.2\textwidth}ll@{}}
\toprule
Model & Served by & Weights & Reasoning & Temperature \\
\midrule
\opusFiveFive & Provider & -- & Minimal & Provider default \\
\gptSol & Provider & -- & Minimal & Provider default \\
\glmFiveThree & Z.AI & Eight-bit floating point & Minimal & Zero \\
\mistralLargeFour & -- & -- & Minimal & Zero \\
\kimiKThreeOne & Moonshot AI & Four-bit microscaling & Disabled & Zero \\
\deepseekFourOne & DeepInfra & Eight-bit floating point & Disabled & Zero \\
\qwenFour & Alibaba, through OpenRouter & Not reported & Disabled & -- \\
\codingdino & Our GPUs & Sixteen-bit brain floating point & -- & -- \\
\qwenThreeEight base & Our GPUs, and Chutes through OpenRouter on \sandval & Eight-bit floating point on \sandval & -- & -- \\
\bottomrule
\end{tabular}
\end{table}

\qwenFour on \sandval is a run of ours whose per-item scores were not kept.
Its run archived its aggregate scores and its paired differences with \opusFiveFive and with our models, computed at the time, and \cref{tab:main,tab:open-pairs} report those.

\paragraph{Archived and published rows.}
Some rows of the tables are not runs of ours: we score outputs that the benchmark authors released.
\begin{itemize}
  \item \textbf{\codebench.} The \gptFiveFive, \opusFourSeven and \geminiThreeOne rows are the benchmark authors' archived outputs, scored as released, one per task.
    The released logs record every \gptFiveFive output at medium reasoning and a temperature of one, while the benchmark paper states \gptFiveFive at high reasoning for its headline table~\citep{gao20263dcodebench}.
  \item \textbf{\cadbench.} The \opusFourSeven, Gemini, \gptFiveFour, \kimiKTwoSix, larger \qwenbase and \cadcoder rows are outputs published by the benchmark authors, from the gray view and from the grid (\cref{tab:cadbench-full,tab:cadbench-grid}).
\end{itemize}

\paragraph{Test sets.}
Each benchmark is used as follows.
\begin{itemize}
  \item \textbf{\codebench.} \res{cb3d.n} categories: we leave out two coral categories that have no usable target mesh.
  \item \textbf{\sandval.} \res{val.n-organic} assets of our Nature set, mostly organic (\cref{tab:nature}), and \res{val.n-hard} hard-surface assets from \objaverse (\cref{sec:corpus}).
    The organic and hard-surface halves of the tables follow this split by source.
    On the color track, our scores re-render the programs of the clay track with their materials: one generation, scored twice, not a separate run.
  \item \textbf{\cadbench.} A seeded random draw of \res{cadbench.n} parts, with equal counts from DeepCAD, ABC extrude, ABC all operations, MCB and \objaverse.
    \Cref{sec:appendix-sand3d-decontamination} checks it against our training data by source identifier.
\end{itemize}
The Base, SFT and RL rows of \cref{tab:stages,tab:stages-paired} use all the items of the three benchmarks.
There, the base models write \bpy on \codebench and \sandval and \cadquery on \cadbench, from the prompts of the open rows, and the SFT and RL checkpoints write \sand.

\paragraph{Execution on \cadbench.}
VSR counts the parts whose program yields a valid result within the benchmark's time limit, and IoU uses the same limit.
That limit covers both the execution of the program and the scoring of its solid, so a valid solid that is slow to score counts as a failure.
The benchmark's own \cadquery evaluator has a defect that fails some valid programs.
It runs a program with separate global and local namespaces, so the functions of the program cannot see the modules the program imports.
We run the unchanged programs again in a single namespace, which we call corrected execution, and \cref{tab:cadbench-full} gives the original evaluator's values in parentheses where they differ.
\sand programs run in our \sand executor, which does not have this defect.

\paragraph{Rigid F1.}
Rigid F1 scores a failed mesh execution as zero, and can score a valid mesh exported after the time limit.
It works in three steps.
\begin{enumerate}
  \item \textbf{Normalize.} It scales the built mesh and the target, each by its own bounding box, so it does not score absolute size.
  \item \textbf{Align.} It aligns the built mesh with the target, by a search over four vertical yaw starts on \codebench and over the rotations of the cube on \cadbench and \sandval, refined by rigid iterative closest point (ICP).
  \item \textbf{Score.} It scores the F1 of surface samples at a distance threshold relative to the unit-box edge.
\end{enumerate}

\paragraph{Estimators.}
A difference is ours minus the reference, with a \res{proto.level}\% percentile bootstrap interval.
What is paired depends on the benchmark.
\begin{itemize}
  \item \textbf{\codebench.} The mean of differences paired by category, over \res{proto.draws} draws.
    Official Chamfer keeps only the categories where both systems have an official Chamfer score.
  \item \textbf{\sandval.} The mean of differences paired by item, over \res{proto.draws} draws.
  \item \textbf{\cadbench.} VSR uses the mean of per-part differences, over \res{proto.draws} draws.
    IoU and rigid F1 use the median of per-part differences, with the seeded bootstrap of the main tables and fewer draws.
    The IoU on shared successes keeps only the parts both systems build within the time limit (\cref{tab:cadbench-quality}).
\end{itemize}
A median of per-part differences is not the difference of the two medians of \cref{tab:main}, and the two need not agree in size.
The comparisons of RL with SFT resample tasks over \res{stage.draws} draws, with medians of per-part differences for \cadbench IoU (\cref{tab:stages-paired}).
Two limits apply to every interval.
\begin{itemize}
  \item It covers the variation of the scored outputs only, not across generations.
  \item It is not corrected for multiple comparisons.
\end{itemize}
Statistically tied means that the interval contains zero.

\paragraph{Frontier pairs.}
\Cref{tab:frontier-pairs} gives the paired differences between our models and three frontier models, \gptFiveFive, \opusFiveFive and \gptSol, behind the comparisons of \cref{sec:results-main,sec:results-short}.
Its columns are, per benchmark:
\begin{itemize}
  \item \textbf{\codebench.} Rigid F1, overall and on each half, and official Chamfer.
  \item \textbf{\cadbench, gray view.} Rigid F1 over all items, and IoU on shared successes.
  \item \textbf{\sandval.} On clay, rigid F1, overall and on each half, and \siglip.
    On color, rigid F1.
\end{itemize}
\gptFiveFive has no \cadbench or \sandval run.
The table has no execution column.
On \codebench, our models execute more categories than \gptFiveFive at the three sizes: by \twoB \res{cb3d.official.exec.rl3000-2b.vs-gpt55} \res{cb3d.official.exec.rl3000-2b.vs-gpt55.ci}, \fourB \res{cb3d.official.exec.rl3000-4b.vs-gpt55} \res{cb3d.official.exec.rl3000-4b.vs-gpt55.ci} and \nineB \res{cb3d.official.exec.rl3000-9b.vs-gpt55} \res{cb3d.official.exec.rl3000-9b.vs-gpt55.ci}.

\paragraph{\sandval control outside the reward.}
A model trained on a reward can learn to please that reward rather than to improve, so we also score appearance with encoders the reward never uses.
The appearance term of our reward uses \dinotwo, and neither \siglip nor the \dino of \cref{tab:main} is part of it.
On \sandval clay, the \siglip of our models, at the three sizes:
\begin{itemize}
  \item is statistically tied with \opusFiveFive and below \gptSol (\cref{tab:frontier-pairs,tab:val-full}),
  \item and is above \kimiKThreeOne, a pair no table shows: \twoB \res{val.clay.siglip.rl3000-2b.vs-kimik31} \res{val.clay.siglip.rl3000-2b.vs-kimik31.ci}, \fourB \res{val.clay.siglip.rl3000-4b.vs-kimik31} \res{val.clay.siglip.rl3000-4b.vs-kimik31.ci} and \nineB \res{val.clay.siglip.rl3000-9b.vs-kimik31} \res{val.clay.siglip.rl3000-9b.vs-kimik31.ci}.
\end{itemize}

\paragraph{Official Chamfer of \codebench.}
The Chamfer distance is the official shape metric of \codebench, so we report it to stay comparable with the benchmark paper.
It measures how far apart the points of two surfaces are, and lower is better.
The official version computes it in three steps.
\begin{enumerate}
  \item \textbf{Sample.} It samples points on the built mesh and on the reference mesh.
  \item \textbf{Normalize.} It centers each point cloud and scales it to the unit sphere.
  \item \textbf{Turn.} It tries four quarter turns about the $z$ axis and keeps the lowest distance.
\end{enumerate}
Three properties set it apart from rigid F1, our main shape metric (\cref{sec:results-protocol}), and we report the two side by side.
\begin{itemize}
  \item \textbf{Each system is scored on different assets.} The mean covers only the outputs of a system that load, so two systems are averaged over different sets of assets.
    Rigid F1 instead counts a failure as zero.
  \item \textbf{A failure costs a different amount for each system.} The penalized variant replaces a failure by a multiple of the worst distance of the same run.
  \item \textbf{The turns do not undo a wrong orientation.} The meshes are stored with $y$ up, as glTF requires, so the turns about $z$ are about a horizontal axis.
    An asset turned about the vertical axis therefore stays turned.
    Rigid F1 instead searches turns about the vertical axis.
\end{itemize}
\Cref{tab:metric-frames} sums up, for each metric of \cref{tab:main} and for the official Chamfer, what it normalizes before scoring and how it counts a failure.

\begin{table}[!htbp]
\centering
\caption{What each metric normalizes before scoring, and how it counts a failure.
Size compliance (\cref{sec:results-size}) is the only measure that scores absolute size.}
\label{tab:metric-frames}
\footnotesize
\setlength{\tabcolsep}{3pt}
\begin{tabular}{@{}llll@{}}
\toprule
Metric & Scale & Rotation & Failure \\
\midrule
Rigid F1 & longest side to one & vertical quarter turns or cube, then ICP & zero \\
\siglip (\codebench) & camera distance from the extent & none, fixed views & zero \\
\unithreed (\codebench) & unit sphere & none & zero \\
IoU (\cadbench) & bounding box & principal axes & zero \\
\dino (\sandval) & built mesh to the target's extent & none, fixed views & zero \\
Official Chamfer & unit sphere & quarter turns about a horizontal axis & left out \\
\bottomrule
\end{tabular}
\end{table}

\begin{table}[ht]
\centering
\caption{\codebench, text track, \res{cb3d.n} categories.
Execution, \siglip and \unithreed, with failures at zero.
Bold: the best value of each column among closed models and among open models, \dust included and our other checkpoints left out.}
\label{tab:text}
\input{thibault/results/tables/text}
\end{table}

\paragraph{Text track of \codebench.}
On the text track, each system writes a program from the benchmark's description of the object.
\siglip measures the agreement between the description and renders of the built object, \unithreed the agreement between the description and the shape, both with failures at zero (\cref{tab:text}).
Against \gptFiveFive, our models execute more programs and are below it in \siglip at the three sizes (\cref{tab:text-pairs}), which also gives their \unithreed differences.

\begin{table}[!htbp]
\centering
\caption{\codebench text track: our models minus \gptFiveFive, paired by category, with \res{proto.level}\% bootstrap intervals.
Execution in percentage points, failures at zero for \siglip and \unithreed.}
\label{tab:text-pairs}
\small
\setlength{\tabcolsep}{3pt}
\begin{tabular}{@{}llll@{}}
\toprule
Size & Execution & \siglip & \unithreed \\
\midrule
\twoB & \res{cb3d.text.exec.rl3000-2b.vs-gpt55} {\scriptsize\res{cb3d.text.exec.rl3000-2b.vs-gpt55.ci}} & \res{cb3d.text.siglip.rl3000-2b.vs-gpt55} {\scriptsize\res{cb3d.text.siglip.rl3000-2b.vs-gpt55.ci}} & \res{cb3d.text.uni3d.rl3000-2b.vs-gpt55} {\scriptsize\res{cb3d.text.uni3d.rl3000-2b.vs-gpt55.ci}} \\
\fourB & \res{cb3d.text.exec.rl3000-4b.vs-gpt55} {\scriptsize\res{cb3d.text.exec.rl3000-4b.vs-gpt55.ci}} & \res{cb3d.text.siglip.rl3000-4b.vs-gpt55} {\scriptsize\res{cb3d.text.siglip.rl3000-4b.vs-gpt55.ci}} & \res{cb3d.text.uni3d.rl3000-4b.vs-gpt55} {\scriptsize\res{cb3d.text.uni3d.rl3000-4b.vs-gpt55.ci}} \\
\nineB & \res{cb3d.text.exec.rl3000-9b.vs-gpt55} {\scriptsize\res{cb3d.text.exec.rl3000-9b.vs-gpt55.ci}} & \res{cb3d.text.siglip.rl3000-9b.vs-gpt55} {\scriptsize\res{cb3d.text.siglip.rl3000-9b.vs-gpt55.ci}} & \res{cb3d.text.uni3d.rl3000-9b.vs-gpt55} {\scriptsize\res{cb3d.text.uni3d.rl3000-9b.vs-gpt55.ci}} \\
\bottomrule
\end{tabular}
\end{table}

We have no paired test against \kimiKThreeOne on this track.
Its \siglip is \res{cb3d.text.siglip.kimik31} and its \unithreed \res{cb3d.text.uni3d.kimik31}, against \res{cb3d.text.siglip.rl3000-9b} and \res{cb3d.text.uni3d.rl3000-9b} for our \nineB.

\paragraph{Qualitative examples.}
\Cref{fig:qualitative} shows organic, hard-surface and CAD items at a low and at the median rigid F1 of \dustNine, among targets that are not near-primitives, chosen by a rule rather than by appearance.
On the low organic row, the four input views frame only fragments of the branch.
On the low \cadbench row, the target mesh used for scoring differs visibly from the gray view.
\Cref{fig:gallery} adds a hand-picked selection of good outputs, grouped by theme, which is not a random sample.

\input{figures/qualitative}

\paragraph{Reproducibility.}
The benchmark tables in \cref{sec:results} and this appendix are generated by scripts from the per-item results, whose locations and checksums are recorded.
The evaluation harness, the scorers and the per-item outputs are not public at the time of writing.

\begin{table*}[ht]
\centering
\caption{\codebench, four official views, \res{cb3d.n} categories: appearance and shape scores of every system, and of the reference mesh through the same chain.
All: mean over all categories, failures at zero.
Built: mean over the categories the system builds, the benchmark paper's convention.
Chamfer (lower is better) averages the scored successes.
Bold: the best value of each column among closed models and among open models, \dust included and our other checkpoints left out.}
\label{tab:cb3d-encoders}
\small
\input{tables/cb3d-encoders}
\end{table*}

\begin{table}[tbp]
\centering
\caption{Our models minus each frontier model, paired by task (\cref{sec:appendix-results}).
Each difference has its \res{proto.level}\% bootstrap interval on the line below it, and $\dagger$ when that interval contains zero.
\codebench Chamfer is on the assets both build, lower is better.
The \sandval color track re-renders the clay programs.
A model without a run on a benchmark is left out of its rows.}
\label{tab:frontier-pairs}
\small
\setlength{\tabcolsep}{4pt}
\input{tables/frontier-pairs}
\end{table}

\begin{table}[tbp]
\centering
\caption{Our models minus each open model, paired by task (\cref{sec:appendix-results}).
Each difference has its \res{proto.level}\% bootstrap interval on the line below it, and $\dagger$ when that interval contains zero.
\codebench Chamfer is on the assets both build, lower is better.
The \sandval color track re-renders the clay programs.
A dash: no paired interval.
A model without one on a benchmark is left out of its rows.}
\label{tab:open-pairs}
\small
\setlength{\tabcolsep}{4pt}
\input{tables/open-pairs}
\end{table}

\begin{table}[ht]
\centering
\caption{\sandval, clay renders, \res{val.n} assets, every evaluated checkpoint.
Execution, rigid F1, \dino and \siglip, overall and on the organic and hard-surface halves, with failures at zero.
\siglip is outside our reward.
Bold: the best value of each column among closed models and among open models, \dust included and our other checkpoints left out.}
\label{tab:val-full}
\input{thibault/results/tables/clay-v1}
\end{table}

\begin{table}[ht]
\centering
\caption{\cadbench, gray view, \res{cadbench.n} parts, every evaluated checkpoint, corrected execution.
VSR, median IoU and median rigid F1 over all parts, with the original evaluator's values in parentheses where they differ.
Bold: the best value of each column among closed models and among open models, \dust included and our other checkpoints left out.}
\label{tab:cadbench-full}
\input{thibault/results/tables/singleview}
\end{table}

\begin{table}[ht]
\centering
\caption{\cadbench, four-view grid, \res{cadbench.n} parts, corrected execution: VSR, median IoU and median rigid F1, with the original evaluator's values in parentheses where they differ.
Rows of \opusFourSeven, Gemini, \cadcoder, \gptFiveFour, \kimiKTwoSix and the larger \qwenbase are the benchmark authors' outputs, the others our runs.
Bold: the best value of each column among closed models and among open models, \dust included and our other checkpoints left out.}
\label{tab:cadbench-grid}
\input{thibault/results/tables/multiview}
\end{table}

\begin{table}[ht]
\centering
\centering
\caption{\cadbench, gray view, IoU on the parts both systems build within the time limit: median of per-part differences, our models minus each comparator.
Each difference has its \res{proto.level}\% interval on the line below it, and $\dagger$ when that interval contains zero.}
\label{tab:cadbench-quality}
\small
\input{thibault/results/tables/quality}
\end{table}

\paragraph{Code-Any-Shape on \cadbench.}
\label{sec:appendix-cas}
We ran the concurrent Code-Any-Shape~\citep{zheng2026code} on the gray view of \cadbench, on the same \res{cas.all.n} parts and official images as \dust (\cref{tab:cadbench-cas,tab:cadbench-cas-families}).
It reads the official image as it is, a gray part on a white background, while it was trained on gray renders on a black background in its own camera convention, so this is not its training input.
It writes GeoFunc programs, run in Blender by its own executor, with the prompts of its model card, one greedy generation per part and its token limit, and our harness scores its meshes.
VSR counts a valid solid within the time limit of running and scoring the program, and the two executors time a program differently, so the table also gives VSR on the execution time alone.
Its programs build about as often as those of \dust, and \dust is ahead in IoU at every size, most on \objaverse objects (\cref{tab:cadbench-cas-families}).

\begin{table}[ht]
\centering
\caption{Code-Any-Shape and \dust on \cadbench, gray view, the same \res{cas.all.n} parts and official images.
VSR within the time limit of running and scoring, VSR on the execution time alone, median IoU and median rigid F1, failures at zero.
Below, \dust minus Code-Any-Shape paired by part, each gap with its \res{proto.level}\% interval under it and $\dagger$ when that interval contains zero.}
\label{tab:cadbench-cas}
\small
\setlength{\tabcolsep}{4pt}
\input{tables/cadbench-cas}
\end{table}

\begin{table}[ht]
\centering
\caption{Median IoU on \cadbench, gray view, by family: Code-Any-Shape, \dustNine, and their paired gap with its \res{proto.level}\% interval ($\dagger$: the interval contains zero).}
\label{tab:cadbench-cas-families}
\small
\setlength{\tabcolsep}{4pt}
\input{tables/cadbench-cas-families}
\end{table}

\begin{table*}[ht]
\centering
\caption{RL minus SFT at each size, paired by task, with \res{proto.level}\% percentile bootstrap intervals over \res{stage.draws} draws.
Execution and VSR over all tasks, and columns marked $^{c}$ restricted to the tasks both checkpoints build (Chamfer: lower is better).
\codebench: four official views. \cadbench: gray view, median of per-part IoU differences. \sandval: clay.}
\label{tab:stages-paired}
\small
\input{tables/stages-paired}
\end{table*}

\FloatBarrier
\subsection{Absolute size}
\label{sec:appendix-size}

This subsection gives the protocol of the size test of \cref{sec:results-size}, which checks whether \dust builds an asset at the size the prompt asks for.
\begin{itemize}
  \item \textbf{Objects.} We drew \res{size.objects} objects from each of \codebench, \sandval and \cadbench, \res{size.total} in all, and asked each \dust model for each object under several size conditions, with one greedy generation per object and condition.
  \item \textbf{How the size is given.} Through the same channels as in the training prompts: a sentence of the text prompt, a dimensioned drawing sheet, the largest dimension in the prompt header, or the bounding box in millimeters in the header, alone or with the sheet.
  \item \textbf{Sizes that differ from the true one.} Three requested boxes are not the object's true box: the true box scaled by one half, by two, and by two along one axis, one along another and one half along the third.
    A model that ignores the prompt and builds the object at its usual size fails them.
  \item \textbf{When an object complies.} Its exported mesh is within ten percent of the requested size on all three axes.
    It is measured after a rigid alignment, except for the box stretched differently along each axis, where it is measured in its own axes.
    A failed execution counts as not compliant.
  \item \textbf{Units.} On \cadbench, one unit of the STL file is one millimeter, and the other benchmarks give their scene dimensions.
\end{itemize}
Giving the bounding box rather than a text sentence helps \dustFour and \dustNine comply, and we measure no difference for \dustTwo.
Paired by object, the gains are \res{size.2b.box-vs-text} \res{size.2b.box-vs-text.ci} for \dustTwo, \res{size.4b.box-vs-text} \res{size.4b.box-vs-text.ci} for \dustFour and \res{size.9b.box-vs-text} \res{size.9b.box-vs-text.ci} for \dustNine.
When the requested box is the true one scaled by one half or by two, the median asset of each model measures \res{size.box-half.median} and \res{size.box-double.median} times the true box on each axis.
Fewer assets meet the scaled box within ten percent than meet the true one (\cref{tab:size-header}).

\begin{table}[ht]
\centering
\caption{Share of objects (\%) within ten percent of the requested size on all three axes, \res{size.total} objects per cell, failures counted as non-compliant.
The last three rows request the true box scaled by one half, by two, and by two along one axis, one along another and one half along the third, the last measured in the mesh's own axes.}
\label{tab:size-header}
\small
\input{tables/size-header}
\end{table}

\clearpage

%% file: figures/chains.tex
\begin{figure*}[t]
  \centering
  \includegraphics{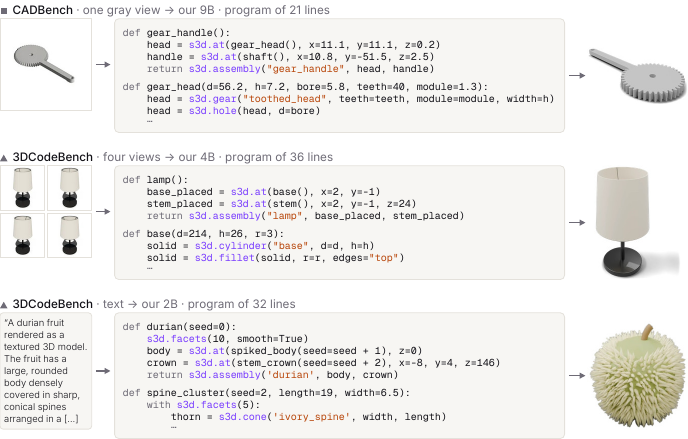}
  \caption{Three benchmark inputs, each with an excerpt of the \sand program a \dust model wrote for it in a single attempt, and the built asset: a \cadbench gray view, four \codebench views and a \codebench text.
    The header gives the benchmark, the input, the size of the model and the length of the program.
    A hand-picked selection, not a random sample.}
  \label{fig:chains}
\end{figure*}

%% file: thibault/results/tables/text.tex
\begin{center}
\small
\begin{tabular}{lrrr}
\toprule
System & Execution & SigLIP-2 & Uni3D \\
\midrule
GPT-5.5 & 87.6 \% & 0.153 & 0.232 \\
Claude Opus 4.7 & 89.0 \% & 0.143 & 0.225 \\
Gemini 3.1 Pro & 69.5 \% & 0.111 & 0.176 \\
Claude Opus 5.5 & \textbf{98.6} \% & 0.163 & 0.267 \\
GPT-6.2 Sol & 98.1 \% & \textbf{0.178} & \textbf{0.274} \\
Kimi K3.1 Pro & 86.2 \% & \textbf{0.150} & 0.234 \\
DeepSeek-V4.1-Flash & 62.9 \% & 0.096 & 0.157 \\
GLM-5.3-Flash & 51.0 \% & 0.079 & 0.129 \\
Mistral Large 4 & 86.2 \% & 0.136 & 0.222 \\
Qwen4-35B-A3B & 71.0 \% & 0.111 & 0.181 \\
Dust-2B & \textbf{100.0} \% & 0.141 & 0.246 \\
Dust-4B & 98.6 \% & 0.138 & 0.244 \\
Dust-9B & 98.1 \% & 0.141 & \textbf{0.247} \\
\bottomrule
\end{tabular}
\end{center}

%% file: figures/qualitative.tex
\begin{figure*}[!t]
\centering
\includegraphics[width=\textwidth]{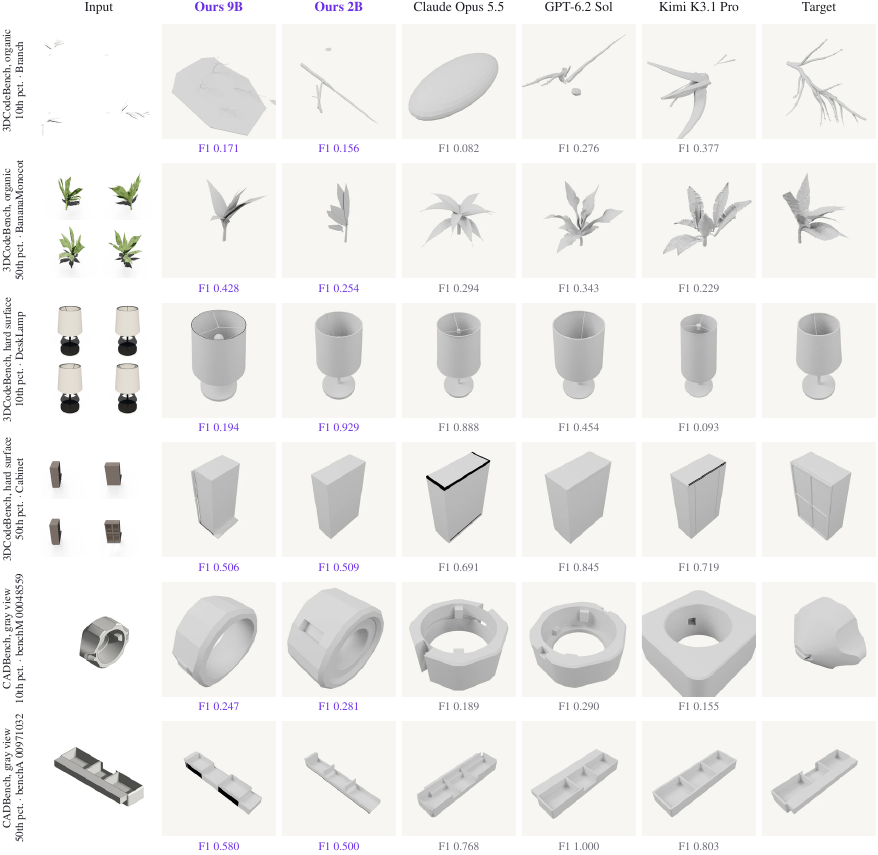}
\caption{Assets built from the same inputs, in clay, each mesh scaled to its own unit box.
Rows follow a rule fixed before rendering, not appearance.
Each group first sets aside near-primitive targets, from statistics of the target mesh alone: a \codebench target needs at least \res{qual.min.components} connected parts and a \cadbench part at least \res{qual.min.regions} surface patches between sharp edges, small pieces ignored.
The rows are then the items at the \res{qual.percentile.low}th and \res{qual.percentile.high}th percentiles of the rigid F1 of \dustNine.
Under each output, its rigid F1, failures at zero.}
\label{fig:qualitative}
\end{figure*}

%% file: tables/cb3d-encoders.tex
\begin{tabular}{@{}lr*{7}{r}@{}}
\toprule
 & & \multicolumn{2}{c}{\siglip} & \multicolumn{2}{c}{\dino} & \multicolumn{2}{c}{\unithreed 3D--3D} & Chamfer \\
\cmidrule(lr){3-4}\cmidrule(lr){5-6}\cmidrule(lr){7-8}\cmidrule(l){9-9}
System & Built & All & Built & All & Built & All & Built & Built \\
\midrule
\multicolumn{9}{l}{\emph{Frontier models}} \\
\gptSol & \res{cb3d.official.scored.sol} & \textbf{\res{cb3d.official.siglip.sol}} & \textbf{\res{cb3d.official.siglip-cond.sol}} & \textbf{\res{cb3d.official.dino.sol}} & \textbf{\res{cb3d.official.dino-cond.sol}} & \textbf{\res{cb3d.official.uni3d.sol}} & \textbf{\res{cb3d.official.uni3d-cond.sol}} & \textbf{\res{cb3d.official.chamfer.sol}} \\
\opusFiveFive & \res{cb3d.official.scored.opus55} & \res{cb3d.official.siglip.opus55} & \res{cb3d.official.siglip-cond.opus55} & \res{cb3d.official.dino.opus55} & \res{cb3d.official.dino-cond.opus55} & \res{cb3d.official.uni3d.opus55} & \res{cb3d.official.uni3d-cond.opus55} & \res{cb3d.official.chamfer.opus55} \\
\gptFiveFive & \res{cb3d.official.scored.gpt55} & \res{cb3d.official.siglip.gpt55} & \res{cb3d.official.siglip-cond.gpt55} & \res{cb3d.official.dino.gpt55} & \res{cb3d.official.dino-cond.gpt55} & \res{cb3d.official.uni3d.gpt55} & \res{cb3d.official.uni3d-cond.gpt55} & \textbf{\res{cb3d.official.chamfer.gpt55}} \\
\opusFourSeven & \res{cb3d.official.scored.opus47} & \res{cb3d.official.siglip.opus47} & \res{cb3d.official.siglip-cond.opus47} & \res{cb3d.official.dino.opus47} & \res{cb3d.official.dino-cond.opus47} & \res{cb3d.official.uni3d.opus47} & \res{cb3d.official.uni3d-cond.opus47} & \res{cb3d.official.chamfer.opus47} \\
\geminiThreeOne & \res{cb3d.official.scored.gemini31} & \res{cb3d.official.siglip.gemini31} & \res{cb3d.official.siglip-cond.gemini31} & \res{cb3d.official.dino.gemini31} & \res{cb3d.official.dino-cond.gemini31} & \res{cb3d.official.uni3d.gemini31} & \res{cb3d.official.uni3d-cond.gemini31} & \res{cb3d.official.chamfer.gemini31} \\
\midrule
\multicolumn{9}{l}{\emph{Open models}} \\
\kimiKThreeOne & \res{cb3d.official.scored.kimik31} & \res{cb3d.official.siglip.kimik31} & \textbf{\res{cb3d.official.siglip-cond.kimik31}} & \textbf{\res{cb3d.official.dino.kimik31}} & \textbf{\res{cb3d.official.dino-cond.kimik31}} & \res{cb3d.official.uni3d.kimik31} & \textbf{\res{cb3d.official.uni3d-cond.kimik31}} & \textbf{\res{cb3d.official.chamfer.kimik31}} \\
\mistralLargeFour & \res{cb3d.official.scored.mistral4} & \res{cb3d.official.siglip.mistral4} & \res{cb3d.official.siglip-cond.mistral4} & \res{cb3d.official.dino.mistral4} & \res{cb3d.official.dino-cond.mistral4} & \res{cb3d.official.uni3d.mistral4} & \res{cb3d.official.uni3d-cond.mistral4} & \res{cb3d.official.chamfer.mistral4} \\
\deepseekFourOne & \res{cb3d.official.scored.deepseek41} & \res{cb3d.official.siglip.deepseek41} & \res{cb3d.official.siglip-cond.deepseek41} & \res{cb3d.official.dino.deepseek41} & \res{cb3d.official.dino-cond.deepseek41} & \res{cb3d.official.uni3d.deepseek41} & \res{cb3d.official.uni3d-cond.deepseek41} & \res{cb3d.official.chamfer.deepseek41} \\
\glmFiveThree & \res{cb3d.official.scored.glm53} & \res{cb3d.official.siglip.glm53} & \res{cb3d.official.siglip-cond.glm53} & \res{cb3d.official.dino.glm53} & \res{cb3d.official.dino-cond.glm53} & \res{cb3d.official.uni3d.glm53} & \res{cb3d.official.uni3d-cond.glm53} & \res{cb3d.official.chamfer.glm53} \\
\qwenFour & \res{cb3d.official.scored.qwen4} & \res{cb3d.official.siglip.qwen4} & \res{cb3d.official.siglip-cond.qwen4} & \res{cb3d.official.dino.qwen4} & \res{cb3d.official.dino-cond.qwen4} & \res{cb3d.official.uni3d.qwen4} & \res{cb3d.official.uni3d-cond.qwen4} & \res{cb3d.official.chamfer.qwen4} \\
\qwenThreeEight, base & \res{cb3d.official.scored.qwen38} & \res{cb3d.official.siglip.qwen38} & \res{cb3d.official.siglip-cond.qwen38} & \res{cb3d.official.dino.qwen38} & \res{cb3d.official.dino-cond.qwen38} & \res{cb3d.official.uni3d.qwen38} & \res{cb3d.official.uni3d-cond.qwen38} & \res{cb3d.official.chamfer.qwen38} \\
\codingdino & \res{cb3d.official.scored.codingdino} & \res{cb3d.official.siglip.codingdino} & \res{cb3d.official.siglip-cond.codingdino} & \res{cb3d.official.dino.codingdino} & \res{cb3d.official.dino-cond.codingdino} & \res{cb3d.official.uni3d.codingdino} & \res{cb3d.official.uni3d-cond.codingdino} & \res{cb3d.official.chamfer.codingdino} \\
\midrule
\multicolumn{9}{l}{\emph{Ours (\qwenbase bases, SFT, then RL)}} \\
\fourB SFT & \res{cb3d.official.scored.sft-4b} & \res{cb3d.official.siglip.sft-4b} & \res{cb3d.official.siglip-cond.sft-4b} & \res{cb3d.official.dino.sft-4b} & \res{cb3d.official.dino-cond.sft-4b} & \res{cb3d.official.uni3d.sft-4b} & \res{cb3d.official.uni3d-cond.sft-4b} & \res{stage.4b.sft.cb3d.chamfer} \\
\nineB SFT & \res{cb3d.official.scored.sft-9b} & \res{cb3d.official.siglip.sft-9b} & \res{cb3d.official.siglip-cond.sft-9b} & \res{cb3d.official.dino.sft-9b} & \res{cb3d.official.dino-cond.sft-9b} & \res{cb3d.official.uni3d.sft-9b} & \res{cb3d.official.uni3d-cond.sft-9b} & \res{stage.9b.sft.cb3d.chamfer} \\
\dustTwo & \res{cb3d.official.scored.rl3000-2b} & \res{cb3d.official.siglip.rl3000-2b} & \res{cb3d.official.siglip-cond.rl3000-2b} & \res{cb3d.official.dino.rl3000-2b} & \res{cb3d.official.dino-cond.rl3000-2b} & \res{cb3d.official.uni3d.rl3000-2b} & \res{cb3d.official.uni3d-cond.rl3000-2b} & \res{cb3d.official.chamfer.rl3000-2b} \\
\dustFour & \res{cb3d.official.scored.rl3000-4b} & \res{cb3d.official.siglip.rl3000-4b} & \res{cb3d.official.siglip-cond.rl3000-4b} & \res{cb3d.official.dino.rl3000-4b} & \res{cb3d.official.dino-cond.rl3000-4b} & \res{cb3d.official.uni3d.rl3000-4b} & \res{cb3d.official.uni3d-cond.rl3000-4b} & \res{cb3d.official.chamfer.rl3000-4b} \\
\dustNine & \res{cb3d.official.scored.rl3000-9b} & \textbf{\res{cb3d.official.siglip.rl3000-9b}} & \res{cb3d.official.siglip-cond.rl3000-9b} & \res{cb3d.official.dino.rl3000-9b} & \res{cb3d.official.dino-cond.rl3000-9b} & \textbf{\res{cb3d.official.uni3d.rl3000-9b}} & \res{cb3d.official.uni3d-cond.rl3000-9b} & \res{cb3d.official.chamfer.rl3000-9b} \\
\midrule
Reference mesh & \res{cb3d.official.scored.reference} & \res{cb3d.official.siglip.reference} & \res{cb3d.official.siglip-cond.reference} & \res{cb3d.official.dino.reference} & \res{cb3d.official.dino-cond.reference} & \res{cb3d.official.uni3d.reference} & \res{cb3d.official.uni3d-cond.reference} & -- \\
\bottomrule
\end{tabular}

%% file: tables/frontier-pairs.tex
\begin{tabular}{@{}l*{6}{c}@{}}
\toprule
\multicolumn{7}{@{}l}{\emph{\codebench, four views}} \\[0.3ex]
 & \multicolumn{3}{c}{Rigid F1} & \multicolumn{3}{c}{Chamfer (lower is better)} \\
\cmidrule(lr){2-4}\cmidrule(lr){5-7}
Frontier model & \dustTwo & \dustFour & \dustNine & \dustTwo & \dustFour & \dustNine \\
\midrule
\gptFiveFive & \res{cb3d.official.f1.rl3000-2b.vs-gpt55}$^\dagger$ & \res{cb3d.official.f1.rl3000-4b.vs-gpt55}$^\dagger$ & \res{cb3d.official.f1.rl3000-9b.vs-gpt55}$^\dagger$ & \res{cb3d.official.chamfer.rl3000-2b.vs-gpt55} & \res{cb3d.official.chamfer.rl3000-4b.vs-gpt55} & \res{cb3d.official.chamfer.rl3000-9b.vs-gpt55} \\
 & {\scriptsize\res{cb3d.official.f1.rl3000-2b.vs-gpt55.ci}} & {\scriptsize\res{cb3d.official.f1.rl3000-4b.vs-gpt55.ci}} & {\scriptsize\res{cb3d.official.f1.rl3000-9b.vs-gpt55.ci}} & {\scriptsize\res{cb3d.official.chamfer.rl3000-2b.vs-gpt55.ci}} & {\scriptsize\res{cb3d.official.chamfer.rl3000-4b.vs-gpt55.ci}} & {\scriptsize\res{cb3d.official.chamfer.rl3000-9b.vs-gpt55.ci}} \\
\opusFiveFive & \res{cb3d.official.f1.rl3000-2b.vs-opus55}$^\dagger$ & \res{cb3d.official.f1.rl3000-4b.vs-opus55}$^\dagger$ & \res{cb3d.official.f1.rl3000-9b.vs-opus55}$^\dagger$ & \res{cb3d.official.chamfer.rl3000-2b.vs-opus55}$^\dagger$ & \res{cb3d.official.chamfer.rl3000-4b.vs-opus55}$^\dagger$ & \res{cb3d.official.chamfer.rl3000-9b.vs-opus55}$^\dagger$ \\
 & {\scriptsize\res{cb3d.official.f1.rl3000-2b.vs-opus55.ci}} & {\scriptsize\res{cb3d.official.f1.rl3000-4b.vs-opus55.ci}} & {\scriptsize\res{cb3d.official.f1.rl3000-9b.vs-opus55.ci}} & {\scriptsize\res{cb3d.official.chamfer.rl3000-2b.vs-opus55.ci}} & {\scriptsize\res{cb3d.official.chamfer.rl3000-4b.vs-opus55.ci}} & {\scriptsize\res{cb3d.official.chamfer.rl3000-9b.vs-opus55.ci}} \\
\gptSol & \res{cb3d.official.f1.rl3000-2b.vs-sol} & \res{cb3d.official.f1.rl3000-4b.vs-sol} & \res{cb3d.official.f1.rl3000-9b.vs-sol} & \res{cb3d.official.chamfer.rl3000-2b.vs-sol} & \res{cb3d.official.chamfer.rl3000-4b.vs-sol} & \res{cb3d.official.chamfer.rl3000-9b.vs-sol} \\
 & {\scriptsize\res{cb3d.official.f1.rl3000-2b.vs-sol.ci}} & {\scriptsize\res{cb3d.official.f1.rl3000-4b.vs-sol.ci}} & {\scriptsize\res{cb3d.official.f1.rl3000-9b.vs-sol.ci}} & {\scriptsize\res{cb3d.official.chamfer.rl3000-2b.vs-sol.ci}} & {\scriptsize\res{cb3d.official.chamfer.rl3000-4b.vs-sol.ci}} & {\scriptsize\res{cb3d.official.chamfer.rl3000-9b.vs-sol.ci}} \\
\midrule
\multicolumn{7}{@{}l}{\emph{\codebench, four views, rigid F1}} \\[0.3ex]
 & \multicolumn{3}{c}{Organic} & \multicolumn{3}{c}{Hard-surface} \\
\cmidrule(lr){2-4}\cmidrule(lr){5-7}
Frontier model & \dustTwo & \dustFour & \dustNine & \dustTwo & \dustFour & \dustNine \\
\midrule
\gptFiveFive & \res{cb3d.official.f1-organic.rl3000-2b.vs-gpt55} & \res{cb3d.official.f1-organic.rl3000-4b.vs-gpt55} & \res{cb3d.official.f1-organic.rl3000-9b.vs-gpt55} & \res{cb3d.official.f1-hard.rl3000-2b.vs-gpt55}$^\dagger$ & \res{cb3d.official.f1-hard.rl3000-4b.vs-gpt55} & \res{cb3d.official.f1-hard.rl3000-9b.vs-gpt55}$^\dagger$ \\
 & {\scriptsize\res{cb3d.official.f1-organic.rl3000-2b.vs-gpt55.ci}} & {\scriptsize\res{cb3d.official.f1-organic.rl3000-4b.vs-gpt55.ci}} & {\scriptsize\res{cb3d.official.f1-organic.rl3000-9b.vs-gpt55.ci}} & {\scriptsize\res{cb3d.official.f1-hard.rl3000-2b.vs-gpt55.ci}} & {\scriptsize\res{cb3d.official.f1-hard.rl3000-4b.vs-gpt55.ci}} & {\scriptsize\res{cb3d.official.f1-hard.rl3000-9b.vs-gpt55.ci}} \\
\opusFiveFive & \res{cb3d.official.f1-organic.rl3000-2b.vs-opus55} & \res{cb3d.official.f1-organic.rl3000-4b.vs-opus55}$^\dagger$ & \res{cb3d.official.f1-organic.rl3000-9b.vs-opus55}$^\dagger$ & \res{cb3d.official.f1-hard.rl3000-2b.vs-opus55}$^\dagger$ & \res{cb3d.official.f1-hard.rl3000-4b.vs-opus55}$^\dagger$ & \res{cb3d.official.f1-hard.rl3000-9b.vs-opus55}$^\dagger$ \\
 & {\scriptsize\res{cb3d.official.f1-organic.rl3000-2b.vs-opus55.ci}} & {\scriptsize\res{cb3d.official.f1-organic.rl3000-4b.vs-opus55.ci}} & {\scriptsize\res{cb3d.official.f1-organic.rl3000-9b.vs-opus55.ci}} & {\scriptsize\res{cb3d.official.f1-hard.rl3000-2b.vs-opus55.ci}} & {\scriptsize\res{cb3d.official.f1-hard.rl3000-4b.vs-opus55.ci}} & {\scriptsize\res{cb3d.official.f1-hard.rl3000-9b.vs-opus55.ci}} \\
\gptSol & \res{cb3d.official.f1-organic.rl3000-2b.vs-sol} & \res{cb3d.official.f1-organic.rl3000-4b.vs-sol} & \res{cb3d.official.f1-organic.rl3000-9b.vs-sol} & \res{cb3d.official.f1-hard.rl3000-2b.vs-sol} & \res{cb3d.official.f1-hard.rl3000-4b.vs-sol} & \res{cb3d.official.f1-hard.rl3000-9b.vs-sol} \\
 & {\scriptsize\res{cb3d.official.f1-organic.rl3000-2b.vs-sol.ci}} & {\scriptsize\res{cb3d.official.f1-organic.rl3000-4b.vs-sol.ci}} & {\scriptsize\res{cb3d.official.f1-organic.rl3000-9b.vs-sol.ci}} & {\scriptsize\res{cb3d.official.f1-hard.rl3000-2b.vs-sol.ci}} & {\scriptsize\res{cb3d.official.f1-hard.rl3000-4b.vs-sol.ci}} & {\scriptsize\res{cb3d.official.f1-hard.rl3000-9b.vs-sol.ci}} \\
\midrule
\multicolumn{7}{@{}l}{\emph{\cadbench, gray view}} \\[0.3ex]
 & \multicolumn{3}{c}{Rigid F1} & \multicolumn{3}{c}{IoU, parts both build} \\
\cmidrule(lr){2-4}\cmidrule(lr){5-7}
Frontier model & \dustTwo & \dustFour & \dustNine & \dustTwo & \dustFour & \dustNine \\
\midrule
\opusFiveFive & \res{cadbench.grey.f1.rl3000-2b.vs-opus55} & \res{cadbench.grey.f1.rl3000-4b.vs-opus55} & \res{cadbench.grey.f1.rl3000-9b.vs-opus55} & \res{cadbench.quality.iou.rl3000-2b.vs-opus55} & \res{cadbench.quality.iou.rl3000-4b.vs-opus55} & \res{cadbench.quality.iou.rl3000-9b.vs-opus55} \\
 & {\scriptsize\res{cadbench.grey.f1.rl3000-2b.vs-opus55.ci}} & {\scriptsize\res{cadbench.grey.f1.rl3000-4b.vs-opus55.ci}} & {\scriptsize\res{cadbench.grey.f1.rl3000-9b.vs-opus55.ci}} & {\scriptsize\res{cadbench.quality.iou.rl3000-2b.vs-opus55.ci}} & {\scriptsize\res{cadbench.quality.iou.rl3000-4b.vs-opus55.ci}} & {\scriptsize\res{cadbench.quality.iou.rl3000-9b.vs-opus55.ci}} \\
\gptSol & \res{cadbench.grey.f1.rl3000-2b.vs-sol} & \res{cadbench.grey.f1.rl3000-4b.vs-sol} & \res{cadbench.grey.f1.rl3000-9b.vs-sol} & \res{cadbench.quality.iou.rl3000-2b.vs-sol} & \res{cadbench.quality.iou.rl3000-4b.vs-sol} & \res{cadbench.quality.iou.rl3000-9b.vs-sol} \\
 & {\scriptsize\res{cadbench.grey.f1.rl3000-2b.vs-sol.ci}} & {\scriptsize\res{cadbench.grey.f1.rl3000-4b.vs-sol.ci}} & {\scriptsize\res{cadbench.grey.f1.rl3000-9b.vs-sol.ci}} & {\scriptsize\res{cadbench.quality.iou.rl3000-2b.vs-sol.ci}} & {\scriptsize\res{cadbench.quality.iou.rl3000-4b.vs-sol.ci}} & {\scriptsize\res{cadbench.quality.iou.rl3000-9b.vs-sol.ci}} \\
\midrule
\multicolumn{7}{@{}l}{\emph{\sandval, rigid F1}} \\[0.3ex]
 & \multicolumn{3}{c}{Clay} & \multicolumn{3}{c}{Color} \\
\cmidrule(lr){2-4}\cmidrule(lr){5-7}
Frontier model & \dustTwo & \dustFour & \dustNine & \dustTwo & \dustFour & \dustNine \\
\midrule
\opusFiveFive & \res{val.clay.f1.rl3000-2b.vs-opus55}$^\dagger$ & \res{val.clay.f1.rl3000-4b.vs-opus55} & \res{val.clay.f1.rl3000-9b.vs-opus55} & \res{val.color.f1.rl3000-2b.vs-opus55}$^\dagger$ & \res{val.color.f1.rl3000-4b.vs-opus55} & \res{val.color.f1.rl3000-9b.vs-opus55} \\
 & {\scriptsize\res{val.clay.f1.rl3000-2b.vs-opus55.ci}} & {\scriptsize\res{val.clay.f1.rl3000-4b.vs-opus55.ci}} & {\scriptsize\res{val.clay.f1.rl3000-9b.vs-opus55.ci}} & {\scriptsize\res{val.color.f1.rl3000-2b.vs-opus55.ci}} & {\scriptsize\res{val.color.f1.rl3000-4b.vs-opus55.ci}} & {\scriptsize\res{val.color.f1.rl3000-9b.vs-opus55.ci}} \\
\gptSol & \res{val.clay.f1.rl3000-2b.vs-sol} & \res{val.clay.f1.rl3000-4b.vs-sol} & \res{val.clay.f1.rl3000-9b.vs-sol} & \res{val.color.f1.rl3000-2b.vs-sol} & \res{val.color.f1.rl3000-4b.vs-sol} & \res{val.color.f1.rl3000-9b.vs-sol} \\
 & {\scriptsize\res{val.clay.f1.rl3000-2b.vs-sol.ci}} & {\scriptsize\res{val.clay.f1.rl3000-4b.vs-sol.ci}} & {\scriptsize\res{val.clay.f1.rl3000-9b.vs-sol.ci}} & {\scriptsize\res{val.color.f1.rl3000-2b.vs-sol.ci}} & {\scriptsize\res{val.color.f1.rl3000-4b.vs-sol.ci}} & {\scriptsize\res{val.color.f1.rl3000-9b.vs-sol.ci}} \\
\midrule
\multicolumn{7}{@{}l}{\emph{\sandval, clay, rigid F1}} \\[0.3ex]
 & \multicolumn{3}{c}{Organic} & \multicolumn{3}{c}{Hard-surface} \\
\cmidrule(lr){2-4}\cmidrule(lr){5-7}
Frontier model & \dustTwo & \dustFour & \dustNine & \dustTwo & \dustFour & \dustNine \\
\midrule
\opusFiveFive & \res{val.clay.f1-organic.rl3000-2b.vs-opus55}$^\dagger$ & \res{val.clay.f1-organic.rl3000-4b.vs-opus55} & \res{val.clay.f1-organic.rl3000-9b.vs-opus55} & \res{val.clay.f1-hard.rl3000-2b.vs-opus55}$^\dagger$ & \res{val.clay.f1-hard.rl3000-4b.vs-opus55} & \res{val.clay.f1-hard.rl3000-9b.vs-opus55} \\
 & {\scriptsize\res{val.clay.f1-organic.rl3000-2b.vs-opus55.ci}} & {\scriptsize\res{val.clay.f1-organic.rl3000-4b.vs-opus55.ci}} & {\scriptsize\res{val.clay.f1-organic.rl3000-9b.vs-opus55.ci}} & {\scriptsize\res{val.clay.f1-hard.rl3000-2b.vs-opus55.ci}} & {\scriptsize\res{val.clay.f1-hard.rl3000-4b.vs-opus55.ci}} & {\scriptsize\res{val.clay.f1-hard.rl3000-9b.vs-opus55.ci}} \\
\gptSol & \res{val.clay.f1-organic.rl3000-2b.vs-sol} & \res{val.clay.f1-organic.rl3000-4b.vs-sol}$^\dagger$ & \res{val.clay.f1-organic.rl3000-9b.vs-sol}$^\dagger$ & \res{val.clay.f1-hard.rl3000-2b.vs-sol} & \res{val.clay.f1-hard.rl3000-4b.vs-sol} & \res{val.clay.f1-hard.rl3000-9b.vs-sol} \\
 & {\scriptsize\res{val.clay.f1-organic.rl3000-2b.vs-sol.ci}} & {\scriptsize\res{val.clay.f1-organic.rl3000-4b.vs-sol.ci}} & {\scriptsize\res{val.clay.f1-organic.rl3000-9b.vs-sol.ci}} & {\scriptsize\res{val.clay.f1-hard.rl3000-2b.vs-sol.ci}} & {\scriptsize\res{val.clay.f1-hard.rl3000-4b.vs-sol.ci}} & {\scriptsize\res{val.clay.f1-hard.rl3000-9b.vs-sol.ci}} \\
\midrule
\multicolumn{7}{@{}l}{\emph{\sandval, clay}} \\[0.3ex]
 & \multicolumn{3}{c}{\siglip} &  &  &  \\
\cmidrule(lr){2-4}
Frontier model & \dustTwo & \dustFour & \dustNine &  &  &  \\
\midrule
\opusFiveFive & \res{val.clay.siglip.rl3000-2b.vs-opus55}$^\dagger$ & \res{val.clay.siglip.rl3000-4b.vs-opus55}$^\dagger$ & \res{val.clay.siglip.rl3000-9b.vs-opus55}$^\dagger$ &  &  &  \\
 & {\scriptsize\res{val.clay.siglip.rl3000-2b.vs-opus55.ci}} & {\scriptsize\res{val.clay.siglip.rl3000-4b.vs-opus55.ci}} & {\scriptsize\res{val.clay.siglip.rl3000-9b.vs-opus55.ci}} &  &  &  \\
\gptSol & \res{val.clay.siglip.rl3000-2b.vs-sol} & \res{val.clay.siglip.rl3000-4b.vs-sol} & \res{val.clay.siglip.rl3000-9b.vs-sol} &  &  &  \\
 & {\scriptsize\res{val.clay.siglip.rl3000-2b.vs-sol.ci}} & {\scriptsize\res{val.clay.siglip.rl3000-4b.vs-sol.ci}} & {\scriptsize\res{val.clay.siglip.rl3000-9b.vs-sol.ci}} &  &  &  \\
\bottomrule
\end{tabular}

%% file: tables/open-pairs.tex
\begin{tabular}{@{}l*{6}{c}@{}}
\toprule
\multicolumn{7}{@{}l}{\emph{\codebench, four views}} \\[0.3ex]
 & \multicolumn{3}{c}{Rigid F1} & \multicolumn{3}{c}{Chamfer (lower is better)} \\
\cmidrule(lr){2-4}\cmidrule(lr){5-7}
Open model & \dustTwo & \dustFour & \dustNine & \dustTwo & \dustFour & \dustNine \\
\midrule
\kimiKThreeOne & \res{cb3d.official.f1.rl3000-2b.vs-kimik31}$^\dagger$ & \res{cb3d.official.f1.rl3000-4b.vs-kimik31}$^\dagger$ & \res{cb3d.official.f1.rl3000-9b.vs-kimik31} & \res{cb3d.official.chamfer.rl3000-2b.vs-kimik31}$^\dagger$ & \res{cb3d.official.chamfer.rl3000-4b.vs-kimik31}$^\dagger$ & \res{cb3d.official.chamfer.rl3000-9b.vs-kimik31}$^\dagger$ \\
 & {\scriptsize\res{cb3d.official.f1.rl3000-2b.vs-kimik31.ci}} & {\scriptsize\res{cb3d.official.f1.rl3000-4b.vs-kimik31.ci}} & {\scriptsize\res{cb3d.official.f1.rl3000-9b.vs-kimik31.ci}} & {\scriptsize\res{cb3d.official.chamfer.rl3000-2b.vs-kimik31.ci}} & {\scriptsize\res{cb3d.official.chamfer.rl3000-4b.vs-kimik31.ci}} & {\scriptsize\res{cb3d.official.chamfer.rl3000-9b.vs-kimik31.ci}} \\
\mistralLargeFour & \res{cb3d.official.f1.rl3000-2b.vs-mistral4} & \res{cb3d.official.f1.rl3000-4b.vs-mistral4} & \res{cb3d.official.f1.rl3000-9b.vs-mistral4} & \res{cb3d.official.chamfer.rl3000-2b.vs-mistral4}$^\dagger$ & \res{cb3d.official.chamfer.rl3000-4b.vs-mistral4}$^\dagger$ & \res{cb3d.official.chamfer.rl3000-9b.vs-mistral4}$^\dagger$ \\
 & {\scriptsize\res{cb3d.official.f1.rl3000-2b.vs-mistral4.ci}} & {\scriptsize\res{cb3d.official.f1.rl3000-4b.vs-mistral4.ci}} & {\scriptsize\res{cb3d.official.f1.rl3000-9b.vs-mistral4.ci}} & {\scriptsize\res{cb3d.official.chamfer.rl3000-2b.vs-mistral4.ci}} & {\scriptsize\res{cb3d.official.chamfer.rl3000-4b.vs-mistral4.ci}} & {\scriptsize\res{cb3d.official.chamfer.rl3000-9b.vs-mistral4.ci}} \\
\deepseekFourOne & \res{cb3d.official.f1.rl3000-2b.vs-deepseek41} & \res{cb3d.official.f1.rl3000-4b.vs-deepseek41} & \res{cb3d.official.f1.rl3000-9b.vs-deepseek41} & \res{cb3d.official.chamfer.rl3000-2b.vs-deepseek41}$^\dagger$ & \res{cb3d.official.chamfer.rl3000-4b.vs-deepseek41}$^\dagger$ & \res{cb3d.official.chamfer.rl3000-9b.vs-deepseek41}$^\dagger$ \\
 & {\scriptsize\res{cb3d.official.f1.rl3000-2b.vs-deepseek41.ci}} & {\scriptsize\res{cb3d.official.f1.rl3000-4b.vs-deepseek41.ci}} & {\scriptsize\res{cb3d.official.f1.rl3000-9b.vs-deepseek41.ci}} & {\scriptsize\res{cb3d.official.chamfer.rl3000-2b.vs-deepseek41.ci}} & {\scriptsize\res{cb3d.official.chamfer.rl3000-4b.vs-deepseek41.ci}} & {\scriptsize\res{cb3d.official.chamfer.rl3000-9b.vs-deepseek41.ci}} \\
\glmFiveThree & \res{cb3d.official.f1.rl3000-2b.vs-glm53} & \res{cb3d.official.f1.rl3000-4b.vs-glm53} & \res{cb3d.official.f1.rl3000-9b.vs-glm53} & \res{cb3d.official.chamfer.rl3000-2b.vs-glm53}$^\dagger$ & \res{cb3d.official.chamfer.rl3000-4b.vs-glm53}$^\dagger$ & \res{cb3d.official.chamfer.rl3000-9b.vs-glm53}$^\dagger$ \\
 & {\scriptsize\res{cb3d.official.f1.rl3000-2b.vs-glm53.ci}} & {\scriptsize\res{cb3d.official.f1.rl3000-4b.vs-glm53.ci}} & {\scriptsize\res{cb3d.official.f1.rl3000-9b.vs-glm53.ci}} & {\scriptsize\res{cb3d.official.chamfer.rl3000-2b.vs-glm53.ci}} & {\scriptsize\res{cb3d.official.chamfer.rl3000-4b.vs-glm53.ci}} & {\scriptsize\res{cb3d.official.chamfer.rl3000-9b.vs-glm53.ci}} \\
\qwenFour & \res{cb3d.official.f1.rl3000-2b.vs-qwen4} & \res{cb3d.official.f1.rl3000-4b.vs-qwen4} & \res{cb3d.official.f1.rl3000-9b.vs-qwen4} & \res{cb3d.official.chamfer.rl3000-2b.vs-qwen4}$^\dagger$ & \res{cb3d.official.chamfer.rl3000-4b.vs-qwen4}$^\dagger$ & \res{cb3d.official.chamfer.rl3000-9b.vs-qwen4}$^\dagger$ \\
 & {\scriptsize\res{cb3d.official.f1.rl3000-2b.vs-qwen4.ci}} & {\scriptsize\res{cb3d.official.f1.rl3000-4b.vs-qwen4.ci}} & {\scriptsize\res{cb3d.official.f1.rl3000-9b.vs-qwen4.ci}} & {\scriptsize\res{cb3d.official.chamfer.rl3000-2b.vs-qwen4.ci}} & {\scriptsize\res{cb3d.official.chamfer.rl3000-4b.vs-qwen4.ci}} & {\scriptsize\res{cb3d.official.chamfer.rl3000-9b.vs-qwen4.ci}} \\
\qwenThreeEight, base & \res{cb3d.official.f1.rl3000-2b.vs-qwen38} & \res{cb3d.official.f1.rl3000-4b.vs-qwen38} & \res{cb3d.official.f1.rl3000-9b.vs-qwen38} & \res{cb3d.official.chamfer.rl3000-2b.vs-qwen38}$^\dagger$ & \res{cb3d.official.chamfer.rl3000-4b.vs-qwen38}$^\dagger$ & \res{cb3d.official.chamfer.rl3000-9b.vs-qwen38}$^\dagger$ \\
 & {\scriptsize\res{cb3d.official.f1.rl3000-2b.vs-qwen38.ci}} & {\scriptsize\res{cb3d.official.f1.rl3000-4b.vs-qwen38.ci}} & {\scriptsize\res{cb3d.official.f1.rl3000-9b.vs-qwen38.ci}} & {\scriptsize\res{cb3d.official.chamfer.rl3000-2b.vs-qwen38.ci}} & {\scriptsize\res{cb3d.official.chamfer.rl3000-4b.vs-qwen38.ci}} & {\scriptsize\res{cb3d.official.chamfer.rl3000-9b.vs-qwen38.ci}} \\
\codingdino & \res{cb3d.official.f1.rl3000-2b.vs-codingdino} & \res{cb3d.official.f1.rl3000-4b.vs-codingdino} & \res{cb3d.official.f1.rl3000-9b.vs-codingdino} & \res{cb3d.official.chamfer.rl3000-2b.vs-codingdino} & \res{cb3d.official.chamfer.rl3000-4b.vs-codingdino}$^\dagger$ & \res{cb3d.official.chamfer.rl3000-9b.vs-codingdino} \\
 & {\scriptsize\res{cb3d.official.f1.rl3000-2b.vs-codingdino.ci}} & {\scriptsize\res{cb3d.official.f1.rl3000-4b.vs-codingdino.ci}} & {\scriptsize\res{cb3d.official.f1.rl3000-9b.vs-codingdino.ci}} & {\scriptsize\res{cb3d.official.chamfer.rl3000-2b.vs-codingdino.ci}} & {\scriptsize\res{cb3d.official.chamfer.rl3000-4b.vs-codingdino.ci}} & {\scriptsize\res{cb3d.official.chamfer.rl3000-9b.vs-codingdino.ci}} \\
\midrule
\multicolumn{7}{@{}l}{\emph{\cadbench, rigid F1}} \\[0.3ex]
 & \multicolumn{3}{c}{Gray view} & \multicolumn{3}{c}{Four-view grid} \\
\cmidrule(lr){2-4}\cmidrule(lr){5-7}
Open model & \dustTwo & \dustFour & \dustNine & \dustTwo & \dustFour & \dustNine \\
\midrule
\kimiKThreeOne & \res{cadbench.grey.f1.rl3000-2b.vs-kimik31} & \res{cadbench.grey.f1.rl3000-4b.vs-kimik31} & \res{cadbench.grey.f1.rl3000-9b.vs-kimik31} & \res{cadbench.grid.f1.rl3000-2b.vs-kimik31} & \res{cadbench.grid.f1.rl3000-4b.vs-kimik31} & \res{cadbench.grid.f1.rl3000-9b.vs-kimik31} \\
 & {\scriptsize\res{cadbench.grey.f1.rl3000-2b.vs-kimik31.ci}} & {\scriptsize\res{cadbench.grey.f1.rl3000-4b.vs-kimik31.ci}} & {\scriptsize\res{cadbench.grey.f1.rl3000-9b.vs-kimik31.ci}} & {\scriptsize\res{cadbench.grid.f1.rl3000-2b.vs-kimik31.ci}} & {\scriptsize\res{cadbench.grid.f1.rl3000-4b.vs-kimik31.ci}} & {\scriptsize\res{cadbench.grid.f1.rl3000-9b.vs-kimik31.ci}} \\
\kimiKTwoSix & \res{cadbench.grey.f1.rl3000-2b.vs-kimik26} & \res{cadbench.grey.f1.rl3000-4b.vs-kimik26} & \res{cadbench.grey.f1.rl3000-9b.vs-kimik26} & \res{cadbench.grid.f1.rl3000-2b.vs-kimik26} & \res{cadbench.grid.f1.rl3000-4b.vs-kimik26} & \res{cadbench.grid.f1.rl3000-9b.vs-kimik26} \\
 & {\scriptsize\res{cadbench.grey.f1.rl3000-2b.vs-kimik26.ci}} & {\scriptsize\res{cadbench.grey.f1.rl3000-4b.vs-kimik26.ci}} & {\scriptsize\res{cadbench.grey.f1.rl3000-9b.vs-kimik26.ci}} & {\scriptsize\res{cadbench.grid.f1.rl3000-2b.vs-kimik26.ci}} & {\scriptsize\res{cadbench.grid.f1.rl3000-4b.vs-kimik26.ci}} & {\scriptsize\res{cadbench.grid.f1.rl3000-9b.vs-kimik26.ci}} \\
\mistralLargeFour & \res{cadbench.grey.f1.rl3000-2b.vs-mistral4} & \res{cadbench.grey.f1.rl3000-4b.vs-mistral4} & \res{cadbench.grey.f1.rl3000-9b.vs-mistral4} & \res{cadbench.grid.f1.rl3000-2b.vs-mistral4} & \res{cadbench.grid.f1.rl3000-4b.vs-mistral4} & \res{cadbench.grid.f1.rl3000-9b.vs-mistral4} \\
 & {\scriptsize\res{cadbench.grey.f1.rl3000-2b.vs-mistral4.ci}} & {\scriptsize\res{cadbench.grey.f1.rl3000-4b.vs-mistral4.ci}} & {\scriptsize\res{cadbench.grey.f1.rl3000-9b.vs-mistral4.ci}} & {\scriptsize\res{cadbench.grid.f1.rl3000-2b.vs-mistral4.ci}} & {\scriptsize\res{cadbench.grid.f1.rl3000-4b.vs-mistral4.ci}} & {\scriptsize\res{cadbench.grid.f1.rl3000-9b.vs-mistral4.ci}} \\
\deepseekFourOne & \res{cadbench.grey.f1.rl3000-2b.vs-deepseek41} & \res{cadbench.grey.f1.rl3000-4b.vs-deepseek41} & \res{cadbench.grey.f1.rl3000-9b.vs-deepseek41} & \res{cadbench.grid.f1.rl3000-2b.vs-deepseek41} & \res{cadbench.grid.f1.rl3000-4b.vs-deepseek41} & \res{cadbench.grid.f1.rl3000-9b.vs-deepseek41} \\
 & {\scriptsize\res{cadbench.grey.f1.rl3000-2b.vs-deepseek41.ci}} & {\scriptsize\res{cadbench.grey.f1.rl3000-4b.vs-deepseek41.ci}} & {\scriptsize\res{cadbench.grey.f1.rl3000-9b.vs-deepseek41.ci}} & {\scriptsize\res{cadbench.grid.f1.rl3000-2b.vs-deepseek41.ci}} & {\scriptsize\res{cadbench.grid.f1.rl3000-4b.vs-deepseek41.ci}} & {\scriptsize\res{cadbench.grid.f1.rl3000-9b.vs-deepseek41.ci}} \\
\glmFiveThree & \res{cadbench.grey.f1.rl3000-2b.vs-glm53} & \res{cadbench.grey.f1.rl3000-4b.vs-glm53} & \res{cadbench.grey.f1.rl3000-9b.vs-glm53} & \res{cadbench.grid.f1.rl3000-2b.vs-glm53} & \res{cadbench.grid.f1.rl3000-4b.vs-glm53} & \res{cadbench.grid.f1.rl3000-9b.vs-glm53} \\
 & {\scriptsize\res{cadbench.grey.f1.rl3000-2b.vs-glm53.ci}} & {\scriptsize\res{cadbench.grey.f1.rl3000-4b.vs-glm53.ci}} & {\scriptsize\res{cadbench.grey.f1.rl3000-9b.vs-glm53.ci}} & {\scriptsize\res{cadbench.grid.f1.rl3000-2b.vs-glm53.ci}} & {\scriptsize\res{cadbench.grid.f1.rl3000-4b.vs-glm53.ci}} & {\scriptsize\res{cadbench.grid.f1.rl3000-9b.vs-glm53.ci}} \\
\qwenFour & \res{cadbench.grey.f1.rl3000-2b.vs-qwen4} & \res{cadbench.grey.f1.rl3000-4b.vs-qwen4} & \res{cadbench.grey.f1.rl3000-9b.vs-qwen4} & \res{cadbench.grid.f1.rl3000-2b.vs-qwen4} & \res{cadbench.grid.f1.rl3000-4b.vs-qwen4} & \res{cadbench.grid.f1.rl3000-9b.vs-qwen4} \\
 & {\scriptsize\res{cadbench.grey.f1.rl3000-2b.vs-qwen4.ci}} & {\scriptsize\res{cadbench.grey.f1.rl3000-4b.vs-qwen4.ci}} & {\scriptsize\res{cadbench.grey.f1.rl3000-9b.vs-qwen4.ci}} & {\scriptsize\res{cadbench.grid.f1.rl3000-2b.vs-qwen4.ci}} & {\scriptsize\res{cadbench.grid.f1.rl3000-4b.vs-qwen4.ci}} & {\scriptsize\res{cadbench.grid.f1.rl3000-9b.vs-qwen4.ci}} \\
\qwenThreeEight, base & \res{cadbench.grey.f1.rl3000-2b.vs-qwen38} & \res{cadbench.grey.f1.rl3000-4b.vs-qwen38} & \res{cadbench.grey.f1.rl3000-9b.vs-qwen38} & \res{cadbench.grid.f1.rl3000-2b.vs-qwen38} & \res{cadbench.grid.f1.rl3000-4b.vs-qwen38} & \res{cadbench.grid.f1.rl3000-9b.vs-qwen38} \\
 & {\scriptsize\res{cadbench.grey.f1.rl3000-2b.vs-qwen38.ci}} & {\scriptsize\res{cadbench.grey.f1.rl3000-4b.vs-qwen38.ci}} & {\scriptsize\res{cadbench.grey.f1.rl3000-9b.vs-qwen38.ci}} & {\scriptsize\res{cadbench.grid.f1.rl3000-2b.vs-qwen38.ci}} & {\scriptsize\res{cadbench.grid.f1.rl3000-4b.vs-qwen38.ci}} & {\scriptsize\res{cadbench.grid.f1.rl3000-9b.vs-qwen38.ci}} \\
Qwen3.5-27B & \res{cadbench.grey.f1.rl3000-2b.vs-qwen35} & \res{cadbench.grey.f1.rl3000-4b.vs-qwen35} & \res{cadbench.grey.f1.rl3000-9b.vs-qwen35} & \res{cadbench.grid.f1.rl3000-2b.vs-qwen35} & \res{cadbench.grid.f1.rl3000-4b.vs-qwen35} & \res{cadbench.grid.f1.rl3000-9b.vs-qwen35} \\
 & {\scriptsize\res{cadbench.grey.f1.rl3000-2b.vs-qwen35.ci}} & {\scriptsize\res{cadbench.grey.f1.rl3000-4b.vs-qwen35.ci}} & {\scriptsize\res{cadbench.grey.f1.rl3000-9b.vs-qwen35.ci}} & {\scriptsize\res{cadbench.grid.f1.rl3000-2b.vs-qwen35.ci}} & {\scriptsize\res{cadbench.grid.f1.rl3000-4b.vs-qwen35.ci}} & {\scriptsize\res{cadbench.grid.f1.rl3000-9b.vs-qwen35.ci}} \\
\cadcoder & \res{cadbench.grey.f1.rl3000-2b.vs-cadcoder} & \res{cadbench.grey.f1.rl3000-4b.vs-cadcoder} & \res{cadbench.grey.f1.rl3000-9b.vs-cadcoder} & \res{cadbench.grid.f1.rl3000-2b.vs-cadcoder} & \res{cadbench.grid.f1.rl3000-4b.vs-cadcoder} & \res{cadbench.grid.f1.rl3000-9b.vs-cadcoder} \\
 & {\scriptsize\res{cadbench.grey.f1.rl3000-2b.vs-cadcoder.ci}} & {\scriptsize\res{cadbench.grey.f1.rl3000-4b.vs-cadcoder.ci}} & {\scriptsize\res{cadbench.grey.f1.rl3000-9b.vs-cadcoder.ci}} & {\scriptsize\res{cadbench.grid.f1.rl3000-2b.vs-cadcoder.ci}} & {\scriptsize\res{cadbench.grid.f1.rl3000-4b.vs-cadcoder.ci}} & {\scriptsize\res{cadbench.grid.f1.rl3000-9b.vs-cadcoder.ci}} \\
\midrule
\multicolumn{7}{@{}l}{\emph{\sandval, rigid F1}} \\[0.3ex]
 & \multicolumn{3}{c}{Clay} & \multicolumn{3}{c}{Color} \\
\cmidrule(lr){2-4}\cmidrule(lr){5-7}
Open model & \dustTwo & \dustFour & \dustNine & \dustTwo & \dustFour & \dustNine \\
\midrule
\kimiKThreeOne & \res{val.clay.f1.rl3000-2b.vs-kimik31} & \res{val.clay.f1.rl3000-4b.vs-kimik31} & \res{val.clay.f1.rl3000-9b.vs-kimik31} & \res{val.color.f1.rl3000-2b.vs-kimik31} & \res{val.color.f1.rl3000-4b.vs-kimik31} & \res{val.color.f1.rl3000-9b.vs-kimik31} \\
 & {\scriptsize\res{val.clay.f1.rl3000-2b.vs-kimik31.ci}} & {\scriptsize\res{val.clay.f1.rl3000-4b.vs-kimik31.ci}} & {\scriptsize\res{val.clay.f1.rl3000-9b.vs-kimik31.ci}} & {\scriptsize\res{val.color.f1.rl3000-2b.vs-kimik31.ci}} & {\scriptsize\res{val.color.f1.rl3000-4b.vs-kimik31.ci}} & {\scriptsize\res{val.color.f1.rl3000-9b.vs-kimik31.ci}} \\
\mistralLargeFour & \res{val.clay.f1.rl3000-2b.vs-mistral4} & \res{val.clay.f1.rl3000-4b.vs-mistral4} & \res{val.clay.f1.rl3000-9b.vs-mistral4} & \res{val.color.f1.rl3000-2b.vs-mistral4} & \res{val.color.f1.rl3000-4b.vs-mistral4} & \res{val.color.f1.rl3000-9b.vs-mistral4} \\
 & {\scriptsize\res{val.clay.f1.rl3000-2b.vs-mistral4.ci}} & {\scriptsize\res{val.clay.f1.rl3000-4b.vs-mistral4.ci}} & {\scriptsize\res{val.clay.f1.rl3000-9b.vs-mistral4.ci}} & {\scriptsize\res{val.color.f1.rl3000-2b.vs-mistral4.ci}} & {\scriptsize\res{val.color.f1.rl3000-4b.vs-mistral4.ci}} & {\scriptsize\res{val.color.f1.rl3000-9b.vs-mistral4.ci}} \\
\deepseekFourOne & \res{val.clay.f1.rl3000-2b.vs-deepseek41} & \res{val.clay.f1.rl3000-4b.vs-deepseek41} & \res{val.clay.f1.rl3000-9b.vs-deepseek41} & \res{val.color.f1.rl3000-2b.vs-deepseek41} & \res{val.color.f1.rl3000-4b.vs-deepseek41} & \res{val.color.f1.rl3000-9b.vs-deepseek41} \\
 & {\scriptsize\res{val.clay.f1.rl3000-2b.vs-deepseek41.ci}} & {\scriptsize\res{val.clay.f1.rl3000-4b.vs-deepseek41.ci}} & {\scriptsize\res{val.clay.f1.rl3000-9b.vs-deepseek41.ci}} & {\scriptsize\res{val.color.f1.rl3000-2b.vs-deepseek41.ci}} & {\scriptsize\res{val.color.f1.rl3000-4b.vs-deepseek41.ci}} & {\scriptsize\res{val.color.f1.rl3000-9b.vs-deepseek41.ci}} \\
\glmFiveThree & \res{val.clay.f1.rl3000-2b.vs-glm53} & \res{val.clay.f1.rl3000-4b.vs-glm53} & \res{val.clay.f1.rl3000-9b.vs-glm53} & \res{val.color.f1.rl3000-2b.vs-glm53} & \res{val.color.f1.rl3000-4b.vs-glm53} & \res{val.color.f1.rl3000-9b.vs-glm53} \\
 & {\scriptsize\res{val.clay.f1.rl3000-2b.vs-glm53.ci}} & {\scriptsize\res{val.clay.f1.rl3000-4b.vs-glm53.ci}} & {\scriptsize\res{val.clay.f1.rl3000-9b.vs-glm53.ci}} & {\scriptsize\res{val.color.f1.rl3000-2b.vs-glm53.ci}} & {\scriptsize\res{val.color.f1.rl3000-4b.vs-glm53.ci}} & {\scriptsize\res{val.color.f1.rl3000-9b.vs-glm53.ci}} \\
\qwenFour & \res{val.clay.f1.rl3000-2b.vs-qwen4} & \res{val.clay.f1.rl3000-4b.vs-qwen4} & \res{val.clay.f1.rl3000-9b.vs-qwen4} & \res{val.color.f1.rl3000-2b.vs-qwen4} & \res{val.color.f1.rl3000-4b.vs-qwen4} & \res{val.color.f1.rl3000-9b.vs-qwen4} \\
 & {\scriptsize\res{val.clay.f1.rl3000-2b.vs-qwen4.ci}} & {\scriptsize\res{val.clay.f1.rl3000-4b.vs-qwen4.ci}} & {\scriptsize\res{val.clay.f1.rl3000-9b.vs-qwen4.ci}} & {\scriptsize\res{val.color.f1.rl3000-2b.vs-qwen4.ci}} & {\scriptsize\res{val.color.f1.rl3000-4b.vs-qwen4.ci}} & {\scriptsize\res{val.color.f1.rl3000-9b.vs-qwen4.ci}} \\
\qwenThreeEight, base & \res{val.clay.f1.rl3000-2b.vs-qwen38} & \res{val.clay.f1.rl3000-4b.vs-qwen38} & \res{val.clay.f1.rl3000-9b.vs-qwen38} & \res{val.color.f1.rl3000-2b.vs-qwen38} & \res{val.color.f1.rl3000-4b.vs-qwen38} & \res{val.color.f1.rl3000-9b.vs-qwen38} \\
 & {\scriptsize\res{val.clay.f1.rl3000-2b.vs-qwen38.ci}} & {\scriptsize\res{val.clay.f1.rl3000-4b.vs-qwen38.ci}} & {\scriptsize\res{val.clay.f1.rl3000-9b.vs-qwen38.ci}} & {\scriptsize\res{val.color.f1.rl3000-2b.vs-qwen38.ci}} & {\scriptsize\res{val.color.f1.rl3000-4b.vs-qwen38.ci}} & {\scriptsize\res{val.color.f1.rl3000-9b.vs-qwen38.ci}} \\
\codingdino & \res{val.clay.f1.rl3000-2b.vs-codingdino} & \res{val.clay.f1.rl3000-4b.vs-codingdino} & \res{val.clay.f1.rl3000-9b.vs-codingdino} & -- & -- & -- \\
 & {\scriptsize\res{val.clay.f1.rl3000-2b.vs-codingdino.ci}} & {\scriptsize\res{val.clay.f1.rl3000-4b.vs-codingdino.ci}} & {\scriptsize\res{val.clay.f1.rl3000-9b.vs-codingdino.ci}} &  &  &  \\
\bottomrule
\end{tabular}

%% file: thibault/results/tables/clay-v1.tex
\begin{center}
\small
\resizebox{\linewidth}{!}{%
\begin{tabular}{lrrrrrrrrrrrr}
\toprule
System & \multicolumn{3}{c}{Execution} & \multicolumn{3}{c}{Rigid F1} & \multicolumn{3}{c}{DINOv3} & \multicolumn{3}{c}{SigLIP-2} \\
\cmidrule(lr){2-4}\cmidrule(lr){5-7}\cmidrule(lr){8-10}\cmidrule(lr){11-13}
 & T & O & H & T & O & H & T & O & H & T & O & H \\
\midrule
Claude Opus 5.5 & \textbf{98.7} \% & \textbf{99.3} \% & 98.0 \% & 0.625 & 0.644 & 0.605 & 0.772 & 0.750 & 0.793 & 0.904 & 0.900 & 0.908 \\
GPT-6.2 Sol & 98.3 \% & 98.0 \% & \textbf{98.7} \% & \textbf{0.717} & \textbf{0.690} & \textbf{0.744} & \textbf{0.844} & \textbf{0.827} & \textbf{0.862} & \textbf{0.927} & \textbf{0.917} & \textbf{0.937} \\
Kimi K3.1 Pro & 94.7 \% & 92.3 \% & 97.0 \% & 0.581 & 0.571 & 0.592 & 0.744 & 0.716 & 0.771 & 0.869 & 0.845 & 0.894 \\
GLM-5.3-Flash & 51.0 \% & 45.0 \% & 57.0 \% & 0.252 & 0.242 & 0.263 & 0.353 & 0.304 & 0.403 & 0.448 & 0.394 & 0.501 \\
Mistral Large 4 & 85.8 \% & 82.3 \% & 89.3 \% & 0.441 & 0.423 & 0.458 & 0.634 & 0.588 & 0.680 & 0.773 & 0.732 & 0.814 \\
DeepSeek-V4.1-Flash & 52.8 \% & 37.7 \% & 68.0 \% & 0.276 & 0.197 & 0.354 & 0.386 & 0.263 & 0.509 & 0.472 & 0.329 & 0.614 \\
Qwen4-35B-A3B & 63.2 \% & 46.7 \% & 79.7 \% & 0.324 & 0.259 & 0.388 & 0.440 & 0.317 & 0.563 & 0.559 & 0.410 & 0.707 \\
CodingDINO & 68.3 \% & 64.7 \% & 72.0 \% & 0.335 & 0.347 & 0.323 & 0.445 & 0.417 & 0.473 & 0.594 & 0.561 & 0.626 \\
Qwen3.8-27B, base & 72.0 \% & 62.7 \% & 81.3 \% & 0.370 & 0.337 & 0.403 & 0.485 & 0.415 & 0.555 & 0.633 & 0.548 & 0.717 \\
2B RL 2000 & 98.8 \% & 99.7 \% & 98.0 \% & 0.627 & 0.656 & 0.599 & 0.763 & 0.734 & 0.791 & 0.903 & 0.901 & 0.906 \\
Dust-2B & \textbf{98.2} \% & \textbf{99.0} \% & 97.3 \% & 0.627 & 0.653 & 0.601 & 0.766 & 0.736 & 0.795 & 0.899 & 0.895 & 0.903 \\
2B RL 3500 & 97.7 \% & 100.0 \% & 95.3 \% & 0.629 & 0.658 & 0.601 & 0.758 & 0.733 & 0.783 & 0.893 & 0.900 & 0.886 \\
2B RL 4000 & 98.2 \% & 98.3 \% & 98.0 \% & 0.626 & 0.638 & 0.613 & 0.762 & 0.723 & 0.801 & 0.897 & 0.886 & 0.908 \\
4B RL 2000 & 99.0 \% & 99.3 \% & 98.7 \% & 0.665 & 0.685 & 0.645 & 0.787 & 0.758 & 0.817 & 0.912 & 0.905 & 0.920 \\
4B RL 2500 & 97.7 \% & 98.3 \% & 97.0 \% & 0.660 & 0.678 & 0.643 & 0.782 & 0.759 & 0.804 & 0.901 & 0.898 & 0.905 \\
Dust-4B & \textbf{98.2} \% & 98.0 \% & \textbf{98.3} \% & 0.663 & 0.674 & \textbf{0.651} & 0.785 & 0.753 & \textbf{0.817} & 0.906 & 0.893 & \textbf{0.919} \\
9B RL 2000 & 98.5 \% & 99.0 \% & 98.0 \% & 0.671 & 0.696 & 0.645 & 0.784 & 0.764 & 0.804 & 0.909 & 0.905 & 0.912 \\
9B RL 2520 & 98.7 \% & 99.3 \% & 98.0 \% & 0.669 & 0.689 & 0.648 & 0.789 & 0.766 & 0.813 & 0.912 & 0.909 & 0.914 \\
Dust-9B & \textbf{98.2} \% & 98.3 \% & 98.0 \% & \textbf{0.666} & \textbf{0.685} & 0.648 & \textbf{0.788} & \textbf{0.761} & 0.815 & \textbf{0.908} & \textbf{0.901} & 0.915 \\
\bottomrule
\end{tabular}
}
\par\smallskip
T, O and H denote total, organic and hard-surface.
\end{center}

%% file: thibault/results/tables/singleview.tex
\begin{center}
\small
\begin{tabular}{lrrr}
\toprule
System & VSR & IoU & Rigid F1 \\
\midrule
Claude Opus 4.7 & 0.859 (0.791) & 0.452 (0.431) & 0.533 \\
Gemini 3.1 & 0.791 (0.716) & 0.464 (0.419) & 0.577 \\
CAD-Coder & 0.927 & 0.341 & 0.393 \\
GPT-5.4 & 0.553 (0.510) & 0.114 (0.018) & 0.225 \\
Kimi K2.6 & 0.643 (0.583) & 0.251 (0.167) & 0.318 \\
Qwen3.5-27B & 0.353 (0.320) & 0.000 & 0.000 \\
Claude Opus 5.5 & \textbf{0.954} (0.889) & 0.585 (0.574) & 0.777 \\
GPT-6.2 Sol & 0.935 (0.660) & \textbf{0.754} (0.666) & \textbf{0.959} \\
Kimi K3.1 Pro & 0.749 (0.677) & 0.382 (0.319) & 0.509 \\
DeepSeek-V4.1-Flash & 0.645 (0.623) & 0.224 (0.211) & 0.280 \\
GLM-5.3-Flash & 0.783 (0.709) & 0.373 (0.322) & 0.448 \\
Mistral Large 4 & 0.929 (0.805) & 0.434 (0.405) & 0.512 \\
Qwen4-35B-A3B & 0.749 (0.720) & 0.319 (0.308) & 0.339 \\
Qwen3.8-27B, on GPU & 0.669 (0.626) & 0.242 (0.193) & 0.260 \\
2B SFT & 0.860 & 0.302 & 0.484 \\
2B RL 2000 & 0.937 & 0.487 & 0.659 \\
2B RL 2500 & 0.951 & 0.510 & 0.691 \\
Dust-2B & \textbf{0.955} & 0.509 & 0.686 \\
2B RL 3500 & 0.953 & 0.514 & 0.689 \\
2B RL 4000 & 0.955 & 0.517 & 0.690 \\
4B RL 2000 & 0.941 & 0.525 & 0.690 \\
4B RL 2500 & 0.935 & 0.529 & 0.693 \\
Dust-4B & 0.949 & \textbf{0.540} & 0.694 \\
9B RL 2000 & 0.946 & 0.502 & 0.712 \\
9B RL 2520 & 0.944 & 0.497 & 0.718 \\
Dust-9B & 0.945 & 0.507 & \textbf{0.712} \\
\bottomrule
\end{tabular}
\par\smallskip
Corrected execution. Parentheses give the original evaluator value where it differs at the shown precision.
\end{center}

%% file: thibault/results/tables/multiview.tex
\begin{center}
\small
\begin{tabular}{lrrr}
\toprule
System & VSR & IoU & Rigid F1 \\
\midrule
Claude Opus 4.7 & \textbf{0.846} (0.781) & \textbf{0.457} (0.430) & \textbf{0.585} \\
Gemini 3.1 & 0.804 (0.747) & 0.452 (0.422) & 0.559 \\
CAD-Coder & 0.889 & 0.153 & 0.217 \\
GPT-5.4 & 0.569 (0.521) & 0.152 (0.047) & 0.232 \\
Kimi K2.6 & 0.583 (0.518) & 0.146 (0.035) & 0.219 \\
Qwen3.5-27B & 0.299 (0.263) & 0.000 & 0.000 \\
Kimi K3.1 Pro & 0.754 (0.651) & 0.357 (0.278) & 0.462 \\
DeepSeek-V4.1-Flash & 0.629 (0.608) & 0.208 (0.179) & 0.251 \\
GLM-5.3-Flash & 0.793 (0.722) & 0.352 (0.322) & 0.444 \\
Mistral Large 4 & 0.921 (0.796) & 0.419 (0.381) & 0.492 \\
Qwen4-35B-A3B & 0.767 (0.733) & 0.321 (0.304) & 0.341 \\
Qwen3.8-27B, on GPU & 0.663 (0.609) & 0.219 (0.173) & 0.228 \\
2B SFT & 0.829 & 0.257 & 0.507 \\
2B RL 2000 & 0.939 & 0.499 & 0.682 \\
2B RL 2500 & 0.943 & 0.495 & 0.692 \\
Dust-2B & 0.947 & 0.500 & 0.691 \\
2B RL 3500 & 0.937 & 0.518 & 0.719 \\
2B RL 4000 & 0.946 & 0.519 & 0.699 \\
4B RL 2000 & 0.945 & 0.556 & 0.712 \\
4B RL 2500 & 0.949 & 0.553 & 0.725 \\
Dust-4B & 0.948 & \textbf{0.564} & 0.732 \\
9B RL 2000 & 0.926 & 0.512 & 0.732 \\
9B RL 2520 & 0.943 & 0.540 & 0.752 \\
Dust-9B & \textbf{0.953} & 0.545 & \textbf{0.752} \\
\bottomrule
\end{tabular}
\par\smallskip
Corrected execution. Parentheses give the original evaluator value where it differs at the shown precision.
\end{center}

%% file: thibault/results/tables/quality.tex
\begin{tabular}{@{}lccc@{}}
\toprule
Comparator & Dust-2B & Dust-4B & Dust-9B \\
\midrule
Gemini 3.1 & \textminus{}0.020 & \textminus{}0.003$^\dagger$ & 0.000$^\dagger$ \\
 & {\scriptsize[\textminus{}0.030; \textminus{}0.006]} & {\scriptsize[\textminus{}0.015; +0.004]} & {\scriptsize[\textminus{}0.009; +0.006]} \\
Claude Opus 4.7 & +0.009 & +0.029 & +0.019 \\
 & {\scriptsize[+0.002; +0.020]} & {\scriptsize[+0.019; +0.038]} & {\scriptsize[+0.009; +0.031]} \\
GPT-5.4 & +0.028 & +0.044 & +0.038 \\
 & {\scriptsize[+0.014; +0.044]} & {\scriptsize[+0.032; +0.060]} & {\scriptsize[+0.023; +0.057]} \\
CAD-Coder & +0.087 & +0.110 & +0.097 \\
 & {\scriptsize[+0.072; +0.102]} & {\scriptsize[+0.096; +0.126]} & {\scriptsize[+0.079; +0.118]} \\
Qwen4-35B-A3B & +0.050 & +0.071 & +0.065 \\
 & {\scriptsize[+0.036; +0.067]} & {\scriptsize[+0.055; +0.088]} & {\scriptsize[+0.052; +0.079]} \\
Claude Opus 5.5 & \textminus{}0.041 & \textminus{}0.025 & \textminus{}0.028 \\
 & {\scriptsize[\textminus{}0.055; \textminus{}0.028]} & {\scriptsize[\textminus{}0.036; \textminus{}0.017]} & {\scriptsize[\textminus{}0.038; \textminus{}0.017]} \\
GPT-6.2 Sol & \textminus{}0.173 & \textminus{}0.158 & \textminus{}0.161 \\
 & {\scriptsize[\textminus{}0.186; \textminus{}0.161]} & {\scriptsize[\textminus{}0.172; \textminus{}0.144]} & {\scriptsize[\textminus{}0.176; \textminus{}0.145]} \\
\bottomrule
\end{tabular}

%% file: tables/cadbench-cas.tex
\begin{tabular}{@{}lcccc@{}}
\toprule
 & VSR & VSR, execution & IoU & Rigid F1 \\
\midrule
Code-Any-Shape & \res{cas.all.vsr.cas} & \res{cas.all.vsr-exec.cas} & \res{cas.all.iou.cas} & \res{cas.all.f1.cas} \\
\dustTwo & \res{cas.all.vsr.rl3000-2b} & \res{cas.all.vsr-exec.rl3000-2b} & \res{cas.all.iou.rl3000-2b} & \res{cas.all.f1.rl3000-2b} \\
\dustFour & \res{cas.all.vsr.rl3000-4b} & \res{cas.all.vsr-exec.rl3000-4b} & \res{cas.all.iou.rl3000-4b} & \res{cas.all.f1.rl3000-4b} \\
\dustNine & \res{cas.all.vsr.rl3000-9b} & \res{cas.all.vsr-exec.rl3000-9b} & \res{cas.all.iou.rl3000-9b} & \res{cas.all.f1.rl3000-9b} \\
\midrule
\multicolumn{5}{@{}l}{\textit{Dust minus Code-Any-Shape, paired by part}} \\
\dustTwo & \res{cas.all.vsr.rl3000-2b.vs-cas} & \res{cas.all.vsr-exec.rl3000-2b.vs-cas} & \res{cas.all.iou.rl3000-2b.vs-cas} & \res{cas.all.f1.rl3000-2b.vs-cas}$^\dagger$ \\
 & {\scriptsize\res{cas.all.vsr.rl3000-2b.vs-cas.ci}} & {\scriptsize\res{cas.all.vsr-exec.rl3000-2b.vs-cas.ci}} & {\scriptsize\res{cas.all.iou.rl3000-2b.vs-cas.ci}} & {\scriptsize\res{cas.all.f1.rl3000-2b.vs-cas.ci}} \\
\dustFour & \res{cas.all.vsr.rl3000-4b.vs-cas} & \res{cas.all.vsr-exec.rl3000-4b.vs-cas}$^\dagger$ & \res{cas.all.iou.rl3000-4b.vs-cas} & \res{cas.all.f1.rl3000-4b.vs-cas}$^\dagger$ \\
 & {\scriptsize\res{cas.all.vsr.rl3000-4b.vs-cas.ci}} & {\scriptsize\res{cas.all.vsr-exec.rl3000-4b.vs-cas.ci}} & {\scriptsize\res{cas.all.iou.rl3000-4b.vs-cas.ci}} & {\scriptsize\res{cas.all.f1.rl3000-4b.vs-cas.ci}} \\
\dustNine & \res{cas.all.vsr.rl3000-9b.vs-cas} & \res{cas.all.vsr-exec.rl3000-9b.vs-cas}$^\dagger$ & \res{cas.all.iou.rl3000-9b.vs-cas} & \res{cas.all.f1.rl3000-9b.vs-cas}$^\dagger$ \\
 & {\scriptsize\res{cas.all.vsr.rl3000-9b.vs-cas.ci}} & {\scriptsize\res{cas.all.vsr-exec.rl3000-9b.vs-cas.ci}} & {\scriptsize\res{cas.all.iou.rl3000-9b.vs-cas.ci}} & {\scriptsize\res{cas.all.f1.rl3000-9b.vs-cas.ci}} \\
\bottomrule
\end{tabular}

%% file: tables/cadbench-cas-families.tex
\begin{tabular}{@{}lccc@{}}
\toprule
Family & Code-Any-Shape & \dustNine & \dustNine minus Code-Any-Shape \\
\midrule
DeepCAD & \res{cas.deepcad.iou.cas} & \res{cas.deepcad.iou.rl3000-9b} & \res{cas.deepcad.iou.rl3000-9b.vs-cas}$^\dagger$ {\scriptsize\res{cas.deepcad.iou.rl3000-9b.vs-cas.ci}} \\
ABC extrude & \res{cas.abc-extrude.iou.cas} & \res{cas.abc-extrude.iou.rl3000-9b} & \res{cas.abc-extrude.iou.rl3000-9b.vs-cas}$^\dagger$ {\scriptsize\res{cas.abc-extrude.iou.rl3000-9b.vs-cas.ci}} \\
ABC all operations & \res{cas.abc-all.iou.cas} & \res{cas.abc-all.iou.rl3000-9b} & \res{cas.abc-all.iou.rl3000-9b.vs-cas}$^\dagger$ {\scriptsize\res{cas.abc-all.iou.rl3000-9b.vs-cas.ci}} \\
MCB & \res{cas.mcb.iou.cas} & \res{cas.mcb.iou.rl3000-9b} & \res{cas.mcb.iou.rl3000-9b.vs-cas} {\scriptsize\res{cas.mcb.iou.rl3000-9b.vs-cas.ci}} \\
\objaverse & \res{cas.objaverse.iou.cas} & \res{cas.objaverse.iou.rl3000-9b} & \res{cas.objaverse.iou.rl3000-9b.vs-cas} {\scriptsize\res{cas.objaverse.iou.rl3000-9b.vs-cas.ci}} \\
\bottomrule
\end{tabular}

%% file: tables/stages-paired.tex
\begin{tabular}{@{}l*{7}{c}@{}}
\toprule
 & \multicolumn{3}{c}{\codebench} & \multicolumn{2}{c}{\cadbench} & \multicolumn{2}{c}{\sandval} \\
\cmidrule(lr){2-4}\cmidrule(lr){5-6}\cmidrule(l){7-8}
Size & Exec. & F1$^{c}$ & Chamfer$^{c}$ & VSR & IoU$^{c}$ & Exec. & F1$^{c}$ \\
\midrule
2B & +0.348 & +0.064 & \textminus{}0.005 & +0.095 & +0.061 & +0.280 & +0.067 \\
 & \scriptsize[+0.281, +0.414] & \scriptsize[+0.032, +0.099] & \scriptsize[\textminus{}0.016, +0.005] & \scriptsize[+0.079, +0.111] & \scriptsize[+0.048, +0.075] & \scriptsize[+0.242, +0.318] & \scriptsize[+0.048, +0.086] \\
4B & +0.305 & +0.068 & \textminus{}0.009 & +0.095 & +0.075 & +0.263 & +0.077 \\
 & \scriptsize[+0.243, +0.367] & \scriptsize[+0.034, +0.104] & \scriptsize[\textminus{}0.025, +0.004] & \scriptsize[+0.078, +0.113] & \scriptsize[+0.062, +0.085] & \scriptsize[+0.227, +0.298] & \scriptsize[+0.059, +0.096] \\
9B & +0.295 & +0.082 & \textminus{}0.006 & +0.089 & +0.054 & +0.267 & +0.088 \\
 & \scriptsize[+0.233, +0.357] & \scriptsize[+0.043, +0.120] & \scriptsize[\textminus{}0.025, +0.011] & \scriptsize[+0.071, +0.105] & \scriptsize[+0.040, +0.067] & \scriptsize[+0.230, +0.305] & \scriptsize[+0.068, +0.108] \\
\bottomrule
\end{tabular}

%% file: tables/size-header.tex
\begin{tabular}{@{}l*{3}{r}@{}}
\toprule
Size condition & 2B & 4B & 9B \\
\midrule
None & 0.0 & 0.8 & 0.8 \\
Text & 50.8 & 47.5 & 37.5 \\
Sheet & 33.3 & 39.2 & 33.3 \\
Largest & 19.2 & 17.5 & 14.2 \\
Box & 59.2 & 65.0 & 63.3 \\
Box + sheet & 62.5 & 59.2 & 52.5 \\
Box scaled by $0.5$ & 38.3 & 37.5 & 35.0 \\
Box scaled by $2$ & 44.2 & 53.3 & 43.3 \\
Box scaled by $(2, 1, 0.5)$ & 26.7 & 18.3 & 20.8 \\
\bottomrule
\end{tabular}

%% file: sections/A6-substrate.tex
\section{The substrate study in full}
\label{sec:appendix-substrate}

This appendix gives the protocol and the measurements of \cref{sec:substrate} that the body only points to.
In its tables, the columns $0$, $1$ and $2$ under each system are the three training seeds.
A paired gap has its \res{proto.level}\% bootstrap interval over the test items on the line below it, and $\dagger$ when that interval contains zero.
That interval covers the sampling of the items only, not the seed or the GPU.

\paragraph{Recipe.}
Every run of this study is a supervised fine-tuning of \qwenbase-\twoB, and within a comparison only the language changes.
\begin{itemize}
  \item \textbf{What changes.} The target language, with its reference programs, its short section of the prompt and its interpreter.
  \item \textbf{What stays the same.} The objects, the pictures, the training settings (\cref{tab:sub-recipe}) and the code.
  \item \textbf{The pictures.} They are rendered from each object's reference mesh: one to four of four fixed views, with a random photometric render.
    The views and the render are drawn from the object and the epoch, never from the language.
    A fraction \res{sub.protocol.recette.abl1-sand3d-10k.nude} of the training examples is shown without the photometric render.
  \item \textbf{The prompt.} The same template for every language: the pictures only, without the size or the position of the object, and one short section per language that says how a program runs, with no API reference.
  \item \textbf{The checkpoint kept.} For the single-language Zero-To-CAD models, the one with the lowest validation loss in its own language, on \res{sub.seed0.data.val.n} validation parts.
    This loss picks a checkpoint within a language and does not rank the languages.
    The whole-asset and mixed models follow the rules of their own paragraphs below.
  \item \textbf{The seeds.} A seed sets the order of the examples and the draws of views and renders, and nothing else.
  \item \textbf{The test.} Each Zero-To-CAD test part is shown in four views, without its size.
\end{itemize}

\begin{table}[!htbp]
\centering
\caption{Training settings of every run of the substrate study.}
\label{tab:sub-recipe}
\small
\begin{tabular}{@{}ll@{}}
\toprule
Setting & Value \\
\midrule
Weights trained & The whole language model, vision encoder frozen \\
Examples per step & \res{sub.protocol.recette.abl1-sand3d-10k.grad_accum}, by gradient accumulation \\
Learning rate & \res{sub.protocol.recette.abl1-sand3d-10k.lr}, cosine schedule down to \res{sub.protocol.recette.abl1-sand3d-10k.lr_min_ratio} of it \\
Weight decay & \res{sub.protocol.recette.abl1-sand3d-10k.weight_decay} \\
Gradient clipping & \res{sub.protocol.recette.abl1-sand3d-10k.clip} \\
Longest sequence & \res{sub.protocol.recette.abl1-sand3d-10k.seq_max} tokens \\
Passes over the data & \res{sub.protocol.recette.abl1-sand3d-10k.epochs}, on the \res{sub.seed0.data.10k.n} parts of a single-part model \\
\bottomrule
\end{tabular}
\end{table}

\paragraph{Pool.}
The training and validation splits of the single-part models, \res{sub.seed0.data.10k.n} and \res{sub.seed0.data.val.n} parts, come from the filtered pool of \res{tok.n} parts that \cref{sec:appendix-sand3d-pool} describes and whose filters \cref{tab:sub-pool} counts.
The targets are not equally faithful (\cref{tab:sub-ceilings}): through the evaluation chain, \sand's reference programs reach the lowest IoU of the three on the validation parts, so \sand's shape lead does not come from cleaner targets.
No identifier of the Zero-To-CAD test split is in the pool (\res{sub.audit.fuites.ztc.ids_communs_avec_le_pool} shared identifiers), and the \articraft checks find no shared identifier, category, program or mesh between training and test (\cref{tab:sub-leakage}).

\begin{table}[!htbp]
\centering
\small
\caption{The filters of the single-part pool, counted in the files each of them wrote.}
\label{tab:sub-pool}
\input{andrea/sand3d-ablations/tables/pool}
\end{table}

\begin{table}[!htbp]
\centering
\small
\caption{The reference programs of the validation parts through the evaluation chain: the ceiling of each language on its own targets (seed-independent).}
\label{tab:sub-ceilings}
\input{andrea/sand3d-ablations/tables/ceilings}
\end{table}

\begin{table}[!htbp]
\centering
\small
\caption{Leakage checks between training and test (seed~$0$'s sets).}
\label{tab:sub-leakage}
\input{andrea/sand3d-ablations/tables/leakage}
\end{table}

\paragraph{Evaluation.}
Generation uses greedy decoding and one attempt per item, with a limit on generated tokens.
Programs run under each language's own interpreter, \bpy in the version the prompt names, and the build rate counts a program that leaves a non-empty mesh.
In the evaluated \sand runtime, apart from the out-of-distribution runs below, a cut, hole or pocket that misses the part warns and leaves the part unchanged, as \bpy and \cadquery do.
The IoU follows the Zero-To-CAD protocol: both shapes are normalized to the unit cube and voxelized as solids, and the best of a set of rotations about the vertical axis is kept.
The F-score is computed in that same frame, with the threshold given as a fraction of the cube side (F@\res{sub.fscore.tau_pct}\% for a threshold of \res{sub.fscore.tau_pct}\% of it).
\Cref{tab:substrate-full} gives \cref{tab:substrate} per training seed, with the interval of every gap.

\begin{table*}[!htbp]
\centering
\small
\setlength{\tabcolsep}{3pt}
\caption{\Cref{tab:substrate} per training seed, with the mixed model and the articulated build-rate gap.
A gap is \sand minus the language of its column, paired by test item, with its \res{proto.level}\% bootstrap interval below it, and $\dagger$ when the interval contains zero.
Single-part build-rate gaps: \cref{tab:sub-build-gaps}.}
\label{tab:substrate-full}
\setlength{\tabcolsep}{2pt}
\input{tables/substrate_full}
\end{table*}

\Cref{tab:sub-runs} gives the levels behind the gaps of \cref{tab:substrate}, for the three training sizes and seeds.
These levels are unpaired means over each model's own builds, while the gaps are paired on the parts both models build.

\begin{table*}[!htbp]
\centering
\small
\caption{The single-part models on the Zero-To-CAD test parts, per training size: IoU and F-score over each model's own builds, and IoU over all parts with failures at zero.}
\label{tab:sub-runs}
\input{andrea/sand3d-ablations/tables/ztc_runs}
\end{table*}

\paragraph{The shape lead: subsets, seeds and alignment.}
\sand's shape lead of \cref{tab:substrate} survives four checks, and only the alignment makes it smaller.
\begin{itemize}
  \item \textbf{Other measures.} On the parts both languages of a pair build, \sand's IoU and F-score gaps have an interval above zero under every seed and at every threshold, against \bpy and against \cadquery (\cref{tab:sub-lead}).
    \sand also has the lower Chamfer distance on more than half of these parts, with an interval that excludes one half.
  \item \textbf{Other subsets.} The IoU and F@\res{sub.fscore.tau_pct}\% gaps keep an interval above zero on the parts all three languages build, on closed meshes, on shapes that are not nearly empty, and over all parts with failures scored as zero.
  \item \textbf{Other seeds.} Pairing different seeds changes the size of the gap, not its sign (\cref{tab:sub-lead,tab:sub-lead-noise}).
  \item \textbf{Alignment.} Unlike \cref{sec:results}, the protocol only searches rotations about the vertical axis for the IoU and applies no ICP, so we also aligned each shape on its target with a rigid ICP (rotation and translation, no scale) and read the F-score again (\cref{tab:sub-icp}).
    The lead keeps its sign under every seed, with an interval above zero in every case but one, the tightest threshold against \cadquery under seed~$2$.
    At F@\res{sub.fscore.tau_pct}\%, the gap is smaller under every seed, most against \cadquery (no interval is computed for this change).
    The ICP helps \bpy and \cadquery a little more than \sand, because it turns their shapes further (\cref{tab:sub-icp-means}), which suggests that placement contributes to the lead.
    With failures scored as zero, the gap against \cadquery changes little.
\end{itemize}
The body keeps the protocol's IoU, because the ICP is rigid and one-sided and lowers the F-score of some parts in each language.

\begin{table}[!htbp]
\centering
\small
\caption{\sand's shape lead on Zero-To-CAD, by subset of the test parts.
Nearly empty: very low IoU or very few faces.
Lower Chamfer: share of the parts where \sand's Chamfer distance is the lower, with $\dagger$ when its interval contains one half.
Last rows: over the nine pairings of a \sand seed with a seed of the other language, on the parts both build.}
\label{tab:sub-lead}
\setlength{\tabcolsep}{4pt}
\input{tables/sub_lead}
\end{table}

\begin{table}[!htbp]
\centering
\small
\caption{What a seed alone changes in shape: each single-part model against itself under another seed, on the parts its two models build (mean gaps).}
\label{tab:sub-lead-noise}
\input{andrea/sand3d-ablations/tables/lead_noise}
\end{table}

\begin{table}[!htbp]
\centering
\small
\caption{\sand's F-score lead in the frame of the IoU (the protocol's) and after a rigid ICP of the generated points on the target's.}
\label{tab:sub-icp}
\input{tables/sub_icp}
\end{table}

\begin{table}[!htbp]
\centering
\small
\caption{Mean F-score of each single-part model's built parts, in the frame of the IoU and after the ICP, and the mean rotation the ICP applies.}
\label{tab:sub-icp-means}
\input{andrea/sand3d-ablations/tables/fscore_icp_means}
\end{table}

\paragraph{Build rate against \bpy.}
On Zero-To-CAD, \sand's build rate is statistically tied with \bpy's under seed~$0$ and below it under seeds~$1$ and~$2$ (\cref{tab:sub-build-gaps}), and this study does not identify the source of that gap.
\bpy also leaves more programs that run but build almost nothing, under every seed (last line of \cref{tab:sub-errors}), and no paired test counts them as failures.
Against \cadquery, most of the gap is fillets and chamfers that the geometry does not carry (\cref{tab:sub-errors}).

\begin{table}[!htbp]
\centering
\small
\caption{Build-rate gaps of the single-part models on Zero-To-CAD, \sand minus each language, over all test parts.}
\label{tab:sub-build-gaps}
\input{tables/sub_build_gaps}
\end{table}

\begin{table}[!htbp]
\centering
\small
\caption{The same seed-$0$ weights, greedy decoding, generated on two GPU types (out of distribution): share of programs written identically, execution on each GPU, and share of cases that change between built and failed.}
\label{tab:sub-card}
\input{andrea/sand3d-ablations/tables/card}
\end{table}

\keeptogether
\paragraph{Out of distribution.}
The tests above use Zero-To-CAD parts, which come from the same source as the training pool.
Outside that source, we find no shape gap between the languages that holds under every seed.
\begin{itemize}
  \item \textbf{The benchmarks.} We ran the single-part models on RealCADBench~\citep{li2026realcadbench}, called RealCAD in the tables, and on \pthreedbench~\citep{yang2026p3dbench}, with one picture per case.
  \item \textbf{The result.} On the parts all three languages build, no shape gap excludes zero under every seed, in IoU or in either benchmark's own measures (\cref{tab:sub-ood-gaps}).
    Most gaps change sign from one seed to another.
    Only the two gaps on the RealCADBench photos keep \sand's sign, with at most one interval excluding zero.
  \item \textbf{The tables.} \Cref{tab:sub-ood-runs} gives the levels of each language and seed, without a paired test, and \cref{tab:sub-ood-gaps} the number of parts all three languages build under each seed.
    In each language, some generations stop at the generated-token limit (last rows of \cref{tab:sub-ood-runs}).
  \item \textbf{The setup.} These runs used an earlier \sand version, in which a cut that misses the part raises an error instead of warning.
    On RealCADBench, the prediction is aligned to the reference by a PCA-based procedure.
    The source does not specify the centering and the scale, so we centered on the centroid of the surface samples, scaled by their RMS radius, then voxelized both shapes on one grid.
    On \pthreedbench, we used its own scoring code without its LLM judge, and left out the targets above a file-size limit.
  \item \textbf{Decoding on another GPU.} Decoding the same seed-$0$ weights on another GPU type changes most programs and moves the execution rate by up to a few points (\cref{tab:sub-card}), evidence that the out-of-distribution runs are sensitive to decoding.
    The GPU comparison covers seed~$0$'s three single-part models out of distribution only, and every comparison across seeds uses evaluations on the same GPU type.
\end{itemize}

\begin{table}[!htbp]
\centering
\small
\caption{The single-part models out of distribution, one picture per case, targets above a file-size limit left out.
RealCAD: solid IoU over each model's own builds.
\pthreedbench: validity and its own measures, failures at zero.}
\label{tab:sub-ood-runs}
\input{andrea/sand3d-ablations/tables/ood_runs}
\end{table}

\begin{table}[!htbp]
\centering
\small
\caption{Out of distribution, on the parts all three languages build, counted in the last rows: \sand minus each language.}
\label{tab:sub-ood-gaps}
\setlength{\tabcolsep}{4pt}
\input{tables/sub_ood_gaps}
\end{table}

\keeptogether
\paragraph{Whole assets.}
On whole articulated assets, \sand builds more often than the \articraftsdk, mostly because its generations end on their own, while no shape gap holds under every seed.
\begin{itemize}
  \item \textbf{Setup.} Two models, one per language, train for \res{sub.protocol.recette.abl4b-sand3d.max_steps} steps (\res{sub.protocol.recette.abl4b-sand3d.epochs} passes), and their checkpoint is chosen on \res{sub.audit.fuites.articraft.val} held-out assets of the training categories.
    Shapes are scored at rest against the rest mesh, with the Zero-To-CAD metrics, and articulations are not scored.
  \item \textbf{Why \sand builds more often.} On unseen \articraft categories, in both languages and under every seed, most generations that end on their own produce a mesh, and none of those stopped at the generated-token limit does (\cref{tab:sub-abl4}).
    The build-rate gap thus comes mostly from which generations finish (token-limit stops in \cref{tab:sub-abl4}).
    We did not compare the lengths of the training programs in the two languages.
  \item \textbf{Shape.} On the unseen-category assets both build, \sand's IoU and F@\res{sub.fscore.tau_pct}\% gaps are positive under every seed, but their interval excludes zero only under two seeds in IoU and one in F@\res{sub.fscore.tau_pct}\% (\cref{tab:sub-abl4-gaps}).
  \item \textbf{A second test set, SimReady.} The same models, not retrained, ran on \res{sub.simready.n} articulated assets of NVIDIA SimReady, variants of \res{sub.simready.familles} families.
    \sand again builds more often, with an interval excluding zero under every seed (\cref{tab:sub-simready-gaps}), also when each family counts once, since variants of a family are not independent.
    No shape gap on the assets both build excludes zero under every seed.
  \item \textbf{Counts.} Under seed~$0$, the \sand model builds \res{sub.simready.abl4b.0.f.sand3d.n_construits} of the \res{sub.simready.n} SimReady assets and \res{sub.fscore.abl4b.0.artval.sand3d.n_construits} of the \res{sub.abl4b.graines.artval.0.runs.sand3d.n} unseen-category assets.
    \Cref{tab:sub-simready} gives the build and token-limit stop rates on both test sets, which are not paired and not compared by a test.
\end{itemize}

\begin{table}[!htbp]
\centering
\small
\caption{Whole assets: one SFT in \sand and one in the \articraftsdk, on the same \articraft assets, tested on unseen categories and on as many training assets.
IoU and F-score are over each model's own builds.
Last rows: the generations that end on their own and those cut at the token limit.}
\label{tab:sub-abl4}
\input{tables/sub_abl4}
\end{table}

\begin{table}[!htbp]
\centering
\small
\caption{Paired gaps of the whole-asset models, \sand minus \articraftsdk, on each test set.}
\label{tab:sub-abl4-gaps}
\setlength{\tabcolsep}{4pt}
\input{tables/sub_abl4_gaps}
\end{table}

\begin{table}[!htbp]
\centering
\small
\caption{The whole-asset models, not retrained, on NVIDIA SimReady and on the unseen \articraft categories.
Right: a matched \cadquery subset of \codeverse~\citep{gao20263dcodeverse} against a \sand model trained on it.
Build rate and token-limit stops are over all generations, IoU and F-score over each model's own builds.}
\label{tab:sub-simready}
\input{andrea/sand3d-ablations/tables/simready}
\end{table}

\begin{table}[!htbp]
\centering
\small
\caption{Paired gaps on SimReady, \sand minus the other language of each comparison.
One per family: the build-rate gap on the first asset of each family.
Last row: the assets behind the IoU and F-score gaps.}
\label{tab:sub-simready-gaps}
\setlength{\tabcolsep}{4pt}
\input{tables/sub_simready_gaps}
\end{table}

\keeptogether
\paragraph{Failures and the one-cut repair.}
With failures scored as zero, part of \sand's IoU lead could come from building more often rather than from better shapes.
To separate the two, we repair every failed program by the same simple rule in the three languages, and score it again.
\begin{itemize}
  \item \textbf{Why programs fail.} \Cref{tab:sub-errors} sorts the failures of the single-part models by cause.
  \item \textbf{The repair.} It removes the failing call once, when it can be identified, with no model and no knowledge of the language.
    In a chain of calls, the failing link goes, with the selections that only fed it.
    When no call can be identified, the failing statement is replaced by one that does nothing, and a loop or a condition whose header fails is removed whole (\cref{tab:sub-repair}).
  \item \textbf{After the repair.} Under seed~$0$, the build rates are \res{sub.repair.sand3d.0.exec_pct.1.pct} for \sand, \res{sub.repair.bpy.0.exec_pct.1.pct} for \bpy and \res{sub.repair.cadquery.0.exec_pct.1.pct} for \cadquery.
    The IoU gap against \cadquery, failures at zero, shrinks from \res{sub.repair.gaps.sand3d-cadquery.0.iou_before.r3} \res{sub.repair.gaps.sand3d-cadquery.0.iou_before.r3.ci} to \res{sub.repair.gaps.sand3d-cadquery.0.iou_after.r3} \res{sub.repair.gaps.sand3d-cadquery.0.iou_after.r3.ci}, and stays above zero.
  \item \textbf{How to read it.} These gaps combine build success and shape fidelity, while the comparison on the parts both languages build leaves failures out.
    A repaired program lacks the operation removed, and \cref{tab:sub-repair} gives the mean IoU and F@\res{sub.fscore.tau_pct}\% of the repaired parts and of the parts built at first, per language and seed.
\end{itemize}

\begin{table}[!htbp]
\centering
\small
\caption{The failures of the single-part models on Zero-To-CAD, by cause, in \% of the test parts.
Last line: programs that run and leave almost nothing or a shape of very low IoU.}
\label{tab:sub-errors}
\input{tables/sub_errors}
\end{table}

\begin{table}[!htbp]
\centering
\small
\caption{One cut: each failed program of the single-part models on Zero-To-CAD with its failing call, when one could be identified, removed once, by the same rule in the three languages, then run and scored again.
The remaining failures stay failures.
``No call to cut'': a crash, a syntax error, a timeout, or a program that ends with no mesh.}
\label{tab:sub-repair}
\input{andrea/sand3d-ablations/tables/repair}
\end{table}

\paragraph{The mixed model.}
For each seed, one model learns the \res{sub.seed0.data.10k.n} parts in the three languages: its training set holds one program per part and language, training is configured for \res{sub.protocol.recette.abl5-mixed.epochs} passes, and its checkpoint is chosen on validation examples from the three languages together, not on the language evaluated.
Within the same weights, on the parts it builds in all three languages, \sand stays the most faithful of the three (\cref{tab:substrate}): the advantage is not an artifact of three separate trainings.

\FloatBarrier
\subsection{The writing study}
\label{sec:appendix-writing}

This subsection gives the protocol of the second study of \cref{sec:substrate-writing}, which keeps the language and the assets and changes only how each \sand program is written.

\textbf{The six writings.}
Each object of the set is written in six ways, and between the runs, only the writing of the target program changes (\cref{tab:writings}), except that two writings trained on a slightly smaller set (below).
With P the plan and A, B, C the parts, the first three writings only change the order of the blocks.
The two writings with constants on top move numbers out of the code into module constants.
The named-constant writing is an LLM rewrite, kept only when it builds the same mesh as the released program.

\begin{table}[!htbp]
\centering
\caption{The six writings of the writing study, named as in \cref{tab:writing}.}
\label{tab:writings}
\small
\begin{tabular}{@{}lp{0.7\textwidth}@{}}
\toprule
Writing & What the program looks like \\
\midrule
Released, plan first & The program of the corpus: the plan, then the parts (P A B C) \\
Plan last & The plan after the parts, in the same order (A B C P) \\
Plan last, reversed & The parts in reverse order, then the plan (C B A P), a procedural rewrite that builds the same mesh as the plan-last writing on every test object \\
Plan parameters on top & The numeric parameters of the plan lifted to module constants \\
Every literal on top & Every literal lifted to module constants \\
Named constants & A few named control constants, the other values derived from them or kept as literals, with the functions, their order and their names unchanged \\
\bottomrule
\end{tabular}
\end{table}

\textbf{Training and test.}
\begin{itemize}
  \item \textbf{Seeds.} Each writing was trained under \res{wr.seeds} training seeds, and each test object keeps the same sampling seed under every training seed.
  \item \textbf{Model.} Every run is an SFT of \qwenbase-\twoB, and the kept checkpoint, the one with the lowest validation loss in its own writing, is the last step of every run.
  \item \textbf{Training sets.} The released, plan-last, plan-parameter and every-literal writings trained on \res{wr.train.first} objects.
    The reversed and named-constant writings, marked $\dagger$ in \cref{tab:writing}, trained on a final set of \res{wr.train.final} objects, without the objects that failed a check of the rewrites.
  \item \textbf{The objects removed.} The \res{wr.removed.n} objects removed are not a random draw: their released programs are longer, with a median of \res{wr.removed.tokens.median} tokens against \res{wr.kept.tokens.median} for the objects kept, and more of them come from \objaverse.
  \item \textbf{Test.} Each model is sampled once per object at temperature \res{wr.temp.t07}, the temperature of RL, on the \res{wr.test} test objects the final set keeps.
    An object is built when its program executes and its shape is scored.
\end{itemize}

\begin{table*}[!htbp]
\centering
\caption{The writing study of \cref{tab:writing} under each training seed ($0$, $1$, $2$), sampled at temperature \res{wr.temp.t07} on \res{wr.test} test objects.
IoU over each run's own built objects.
$\dagger$: a slightly smaller training set.}
\label{tab:writing-seeds}
\small
\input{tables/writing_seeds}
\end{table*}

\textbf{Plan first against plan last, paired.}
On the \res{wr.test} test objects, the build rate of the released writing minus that of the plan-last writing is \res{wr.pair.first-last.s0} \res{wr.pair.first-last.s0.ci} under seed~$0$, \res{wr.pair.first-last.s1} \res{wr.pair.first-last.s1.ci} under seed~$1$ and \res{wr.pair.first-last.s2} \res{wr.pair.first-last.s2.ci} under seed~$2$, with \res{proto.level}\% percentile bootstrap intervals over the objects and \res{wr.pair.draws} draws.
The interval of seed~$1$ contains zero.
Averaged per object over the three seeds, the gap is \res{wr.pair.first-last.mean} \res{wr.pair.first-last.mean.ci}.

\textbf{Why the every-literal writing fails.}
In a separate greedy run of seed~$0$, on the test objects before the final set removed any, \res{wr.derail.loops} of the \res{wr.derail.n} generations of the every-literal writing loop until the token limit.
None of them writes a function before its loop: the generation loses its target inside the block of constants.

%% file: andrea/sand3d-ablations/tables/pool.tex
\begin{tabular}{lrrr}
\toprule
Filter & Objects & Train & Validation \\
\midrule
objects with a program in the three languages & 19{,}767 & 18{,}851 & 916 \\
without the copies of Zero-To-CAD test parts & 19{,}725 & 18{,}811 & 914 \\
Sand3D and \texttt{bpy} programs at F $\geq$ 0.97 against the reference & 11{,}680 & 11{,}132 & 548 \\
every program in the frame of the pictures (the pool trained on) & 10{,}353 & 9{,}855 & 498 \\
\bottomrule
\end{tabular}

%% file: andrea/sand3d-ablations/tables/ceilings.tex
\begin{tabular}{lrr}
\toprule
Language & Reference programs built & IoU against the target \\
\midrule
Sand3D & 498 / 498 & 0.977 \\
\texttt{bpy} & 498 / 498 & 0.983 \\
CadQuery & 497 / 498 & 0.992 \\
\bottomrule
\end{tabular}

%% file: andrea/sand3d-ablations/tables/leakage.tex
\begin{tabular}{lr}
\toprule
Check & Result \\
\midrule
Zero-To-CAD test ids found in the pool (train, validation) & 0 \\
Articraft ids shared between train, validation and test & 0 \\
Articraft categories shared between train and test & 0 \\
Articraft programs identical between train and test (Sand3D, SDK) & 0, 0 \\
Articraft meshes identical between train and test & 0 \\
Articraft near twins: highest F@1\% over the 60 closest test--train pairs & 0.77 \\
\bottomrule
\end{tabular}

%% file: tables/substrate_full.tex
\begin{tabular}{@{}l*{9}{c}@{}}
\toprule
& \multicolumn{3}{c}{\sand} & \multicolumn{3}{c}{\bpy} & \multicolumn{3}{c}{\cadquery} \\
\cmidrule(lr){2-4}\cmidrule(lr){5-7}\cmidrule(lr){8-10}
Seed & $0$ & $1$ & $2$ & $0$ & $1$ & $2$ & $0$ & $1$ & $2$ \\
\midrule
\multicolumn{10}{@{}l}{\emph{CAD parts, each model on its own}} \\
Build rate (\%) & 94.8 & 93.5 & 93.7 & 95.1 & 94.8 & 94.9 & 73.6 & 66.7 & 70.3 \\
IoU, parts it builds & 0.514 & 0.501 & 0.488 & 0.474 & 0.466 & 0.459 & 0.480 & 0.464 & 0.472 \\
\midrule
\multicolumn{10}{@{}l}{\emph{CAD parts, \sand{} minus this language}} \\
IoU, parts both build &  &  &  & +0.039 & +0.034 & +0.028 & +0.043 & +0.051 & +0.024 \\
 &  &  &  & {\scriptsize[+0.035; +0.043]} & {\scriptsize[+0.029; +0.039]} & {\scriptsize[+0.023; +0.033]} & {\scriptsize[+0.038; +0.048]} & {\scriptsize[+0.045; +0.055]} & {\scriptsize[+0.018; +0.029]} \\
IoU, one cut, failures at 0 &  &  &  & +0.050 & +0.042 & +0.037 & +0.053 & +0.063 & +0.038 \\
 &  &  &  & {\scriptsize[+0.046; +0.055]} & {\scriptsize[+0.037; +0.047]} & {\scriptsize[+0.032; +0.042]} & {\scriptsize[+0.048; +0.058]} & {\scriptsize[+0.058; +0.067]} & {\scriptsize[+0.034; +0.043]} \\
IoU, one model for all three &  &  &  & +0.033 & +0.027 & +0.027 & +0.040 & +0.028 & +0.021 \\
 &  &  &  & {\scriptsize[+0.027; +0.038]} & {\scriptsize[+0.022; +0.033]} & {\scriptsize[+0.022; +0.032]} & {\scriptsize[+0.034; +0.045]} & {\scriptsize[+0.022; +0.033]} & {\scriptsize[+0.015; +0.026]} \\
\midrule
\multicolumn{10}{@{}l}{\emph{Articulated assets, unseen categories}} \\[-0.2ex]
& \multicolumn{3}{c}{\sand} & \multicolumn{3}{c}{\articraftsdk} &  &  &  \\
\cmidrule(lr){2-4}\cmidrule(lr){5-7}
Build rate (\%) & 81.8 & 86.0 & 85.8 & 43.0 & 45.8 & 49.4 &  &  &  \\
Build-rate gap (pp) &  &  &  & +38.8 & +40.2 & +36.4 &  &  &  \\
 &  &  &  & {\scriptsize[+33.3; +44.3]} & {\scriptsize[+35.0; +45.6]} & {\scriptsize[+31.1; +41.7]} &  &  &  \\
Token-limit stops & 53 & 36 & 30 & 230 & 208 & 167 &  &  &  \\
\bottomrule
\end{tabular}

%% file: andrea/sand3d-ablations/tables/ztc_runs.tex
\begin{tabular}{@{}lccccccccc@{}}
\toprule
& \multicolumn{3}{c}{Sand3D} & \multicolumn{3}{c}{\texttt{bpy}} & \multicolumn{3}{c}{CadQuery} \\
\cmidrule(lr){2-4}\cmidrule(lr){5-7}\cmidrule(lr){8-10}
Seed & $0$ & $1$ & $2$ & $0$ & $1$ & $2$ & $0$ & $1$ & $2$ \\
\midrule
\multicolumn{10}{@{}l}{\emph{Build rate (\%)}} \\
10k training parts & 94.8 & 93.5 & 93.7 & 95.1 & 94.8 & 94.9 & 73.6 & 66.7 & 70.3 \\
3k training parts & 92.9 & 90.8 & 92.3 & 55.4 & 91.0 & 86.8 & 62.6 & 74.3 & 74.3 \\
1k training parts & 89.5 & 85.4 & 83.5 & 78.3 & 79.3 & 71.6 & 65.5 & 69.9 & 73.4 \\
\midrule
\multicolumn{10}{@{}l}{\emph{IoU, parts it builds}} \\
10k training parts & 0.514 & 0.501 & 0.488 & 0.474 & 0.466 & 0.459 & 0.480 & 0.464 & 0.472 \\
3k training parts & 0.446 & 0.437 & 0.420 & 0.400 & 0.377 & 0.380 & 0.395 & 0.394 & 0.375 \\
1k training parts & 0.347 & 0.370 & 0.358 & 0.315 & 0.343 & 0.337 & 0.358 & 0.384 & 0.344 \\
\midrule
\multicolumn{10}{@{}l}{\emph{F@2\%, parts it builds}} \\
10k training parts & 0.509 & 0.496 & 0.496 & 0.476 & 0.468 & 0.467 & 0.470 & 0.471 & 0.479 \\
3k training parts & 0.423 & 0.431 & 0.411 & 0.381 & 0.393 & 0.368 & 0.379 & 0.392 & 0.365 \\
1k training parts & 0.337 & 0.319 & 0.336 & 0.307 & 0.309 & 0.339 & 0.352 & 0.371 & 0.301 \\
\midrule
\multicolumn{10}{@{}l}{\emph{IoU, all parts, failures at 0}} \\
10k training parts & 0.488 & 0.468 & 0.458 & 0.451 & 0.442 & 0.435 & 0.353 & 0.309 & 0.332 \\
3k training parts & 0.415 & 0.397 & 0.388 & 0.222 & 0.343 & 0.329 & 0.248 & 0.293 & 0.278 \\
1k training parts & 0.310 & 0.316 & 0.298 & 0.246 & 0.272 & 0.241 & 0.235 & 0.268 & 0.253 \\
\bottomrule
\end{tabular}

%% file: tables/sub_lead.tex
\begin{tabular}{@{}l*{6}{c}@{}}
\toprule
 & \multicolumn{3}{c}{\sand{} $-$ \bpy} & \multicolumn{3}{c}{\sand{} $-$ \cadquery} \\
\cmidrule(lr){2-4}\cmidrule(lr){5-7}
Seed & $0$ & $1$ & $2$ & $0$ & $1$ & $2$ \\
\midrule
\multicolumn{7}{@{}l}{\emph{Parts both languages build}} \\
IoU & +0.039 & +0.034 & +0.028 & +0.043 & +0.051 & +0.024 \\
 & {\scriptsize[+0.035; +0.043]} & {\scriptsize[+0.029; +0.039]} & {\scriptsize[+0.023; +0.033]} & {\scriptsize[+0.038; +0.048]} & {\scriptsize[+0.045; +0.055]} & {\scriptsize[+0.018; +0.029]} \\
IoU, no rotation search & +0.039 & +0.031 & +0.029 & +0.041 & +0.048 & +0.020 \\
 & {\scriptsize[+0.035; +0.044]} & {\scriptsize[+0.026; +0.036]} & {\scriptsize[+0.024; +0.033]} & {\scriptsize[+0.036; +0.045]} & {\scriptsize[+0.042; +0.053]} & {\scriptsize[+0.016; +0.026]} \\
F@1\% & +0.020 & +0.018 & +0.014 & +0.032 & +0.032 & +0.016 \\
 & {\scriptsize[+0.016; +0.024]} & {\scriptsize[+0.014; +0.022]} & {\scriptsize[+0.010; +0.018]} & {\scriptsize[+0.027; +0.037]} & {\scriptsize[+0.027; +0.037]} & {\scriptsize[+0.012; +0.021]} \\
F@2\% & +0.032 & +0.027 & +0.029 & +0.048 & +0.039 & +0.026 \\
 & {\scriptsize[+0.027; +0.037]} & {\scriptsize[+0.022; +0.032]} & {\scriptsize[+0.024; +0.034]} & {\scriptsize[+0.043; +0.054]} & {\scriptsize[+0.033; +0.045]} & {\scriptsize[+0.021; +0.032]} \\
F@5\% & +0.031 & +0.027 & +0.027 & +0.038 & +0.033 & +0.016 \\
 & {\scriptsize[+0.027; +0.036]} & {\scriptsize[+0.022; +0.032]} & {\scriptsize[+0.022; +0.031]} & {\scriptsize[+0.033; +0.043]} & {\scriptsize[+0.027; +0.038]} & {\scriptsize[+0.011; +0.021]} \\
Lower Chamfer (\% of parts) & 57 & 55 & 56 & 58 & 58 & 54 \\
 & {\scriptsize[56; 58]} & {\scriptsize[54; 56]} & {\scriptsize[55; 57]} & {\scriptsize[57; 59]} & {\scriptsize[57; 59]} & {\scriptsize[52; 55]} \\
\midrule
\multicolumn{7}{@{}l}{\emph{Parts all three languages build}} \\
IoU & +0.039 & +0.041 & +0.028 & +0.043 & +0.051 & +0.023 \\
 & {\scriptsize[+0.034; +0.044]} & {\scriptsize[+0.035; +0.047]} & {\scriptsize[+0.023; +0.034]} & {\scriptsize[+0.037; +0.048]} & {\scriptsize[+0.045; +0.056]} & {\scriptsize[+0.018; +0.029]} \\
F@2\% & +0.033 & +0.032 & +0.030 & +0.048 & +0.039 & +0.026 \\
 & {\scriptsize[+0.027; +0.039]} & {\scriptsize[+0.025; +0.039]} & {\scriptsize[+0.024; +0.036]} & {\scriptsize[+0.042; +0.054]} & {\scriptsize[+0.033; +0.046]} & {\scriptsize[+0.021; +0.033]} \\
\midrule
\multicolumn{7}{@{}l}{\emph{Both meshes closed}} \\
IoU & +0.035 & +0.030 & +0.020 & +0.043 & +0.050 & +0.026 \\
 & {\scriptsize[+0.029; +0.040]} & {\scriptsize[+0.025; +0.036]} & {\scriptsize[+0.014; +0.025]} & {\scriptsize[+0.038; +0.048]} & {\scriptsize[+0.044; +0.055]} & {\scriptsize[+0.021; +0.032]} \\
F@2\% & +0.028 & +0.025 & +0.024 & +0.048 & +0.040 & +0.029 \\
 & {\scriptsize[+0.022; +0.034]} & {\scriptsize[+0.019; +0.031]} & {\scriptsize[+0.018; +0.030]} & {\scriptsize[+0.042; +0.055]} & {\scriptsize[+0.034; +0.047]} & {\scriptsize[+0.023; +0.035]} \\
\midrule
\multicolumn{7}{@{}l}{\emph{Neither shape nearly empty}} \\
IoU & +0.033 & +0.032 & +0.023 & +0.041 & +0.048 & +0.021 \\
 & {\scriptsize[+0.029; +0.038]} & {\scriptsize[+0.027; +0.037]} & {\scriptsize[+0.018; +0.027]} & {\scriptsize[+0.036; +0.046]} & {\scriptsize[+0.042; +0.053]} & {\scriptsize[+0.016; +0.026]} \\
F@2\% & +0.027 & +0.025 & +0.024 & +0.046 & +0.036 & +0.024 \\
 & {\scriptsize[+0.021; +0.032]} & {\scriptsize[+0.019; +0.031]} & {\scriptsize[+0.019; +0.029]} & {\scriptsize[+0.040; +0.053]} & {\scriptsize[+0.029; +0.042]} & {\scriptsize[+0.018; +0.030]} \\
\midrule
\multicolumn{7}{@{}l}{\emph{All parts, failures at zero}} \\
IoU & +0.037 & +0.026 & +0.023 & +0.134 & +0.159 & +0.126 \\
 & {\scriptsize[+0.032; +0.042]} & {\scriptsize[+0.021; +0.032]} & {\scriptsize[+0.017; +0.028]} & {\scriptsize[+0.128; +0.140]} & {\scriptsize[+0.152; +0.165]} & {\scriptsize[+0.120; +0.133]} \\
F@2\% & +0.030 & +0.020 & +0.022 & +0.137 & +0.150 & +0.128 \\
 & {\scriptsize[+0.024; +0.035]} & {\scriptsize[+0.015; +0.027]} & {\scriptsize[+0.016; +0.027]} & {\scriptsize[+0.131; +0.144]} & {\scriptsize[+0.143; +0.157]} & {\scriptsize[+0.122; +0.135]} \\
\midrule
\multicolumn{7}{@{}l}{\emph{Smallest to largest gap over the nine pairings of seeds}} \\
IoU & \multicolumn{3}{c}{+0.011 to +0.055} & \multicolumn{3}{c}{+0.016 to +0.064} \\
IoU, no rotation search & \multicolumn{3}{c}{+0.010 to +0.057} & \multicolumn{3}{c}{+0.012 to +0.065} \\
F@1\% & \multicolumn{3}{c}{+0.004 to +0.028} & \multicolumn{3}{c}{+0.016 to +0.041} \\
F@2\% & \multicolumn{3}{c}{+0.017 to +0.043} & \multicolumn{3}{c}{+0.025 to +0.054} \\
F@5\% & \multicolumn{3}{c}{+0.014 to +0.044} & \multicolumn{3}{c}{+0.016 to +0.046} \\
Lower Chamfer (\% of parts) & \multicolumn{3}{c}{53 to 59} & \multicolumn{3}{c}{54 to 60} \\
\bottomrule
\end{tabular}

%% file: andrea/sand3d-ablations/tables/lead_noise.tex
\begin{tabular}{lrrrrrr}
\toprule
& \multicolumn{3}{c}{IoU} & \multicolumn{3}{c}{F@2\%} \\
\cmidrule(lr){2-4}\cmidrule(lr){5-7}
Seeds & $0 - 1$ & $0 - 2$ & $1 - 2$ & $0 - 1$ & $0 - 2$ & $1 - 2$ \\
\midrule
Sand3D & +0.015 & +0.028 & +0.014 & +0.016 & +0.015 & $-$0.000 \\
\texttt{bpy} & +0.009 & +0.015 & +0.008 & +0.010 & +0.010 & +0.001 \\
CadQuery & +0.018 & +0.007 & $-$0.009 & +0.005 & $-$0.007 & $-$0.010 \\
\bottomrule
\end{tabular}

%% file: tables/sub_icp.tex
\begin{tabular}{@{}l*{6}{c}@{}}
\toprule
 & \multicolumn{3}{c}{\sand{} $-$ \bpy} & \multicolumn{3}{c}{\sand{} $-$ \cadquery} \\
\cmidrule(lr){2-4}\cmidrule(lr){5-7}
Seed & $0$ & $1$ & $2$ & $0$ & $1$ & $2$ \\
\midrule
\multicolumn{7}{@{}l}{\emph{Parts both languages build}} \\
F@1\%, IoU frame & +0.020 & +0.018 & +0.014 & +0.032 & +0.032 & +0.016 \\
 & {\scriptsize[+0.016; +0.024]} & {\scriptsize[+0.014; +0.022]} & {\scriptsize[+0.010; +0.018]} & {\scriptsize[+0.027; +0.037]} & {\scriptsize[+0.027; +0.037]} & {\scriptsize[+0.012; +0.021]} \\
F@1\%, after ICP & +0.012 & +0.017 & +0.014 & +0.015 & +0.021 & 0.000$^\dagger$ \\
 & {\scriptsize[+0.009; +0.016]} & {\scriptsize[+0.013; +0.021]} & {\scriptsize[+0.010; +0.018]} & {\scriptsize[+0.011; +0.019]} & {\scriptsize[+0.017; +0.026]} & {\scriptsize[\textminus{}0.004; +0.004]} \\
F@2\%, IoU frame & +0.032 & +0.027 & +0.029 & +0.048 & +0.039 & +0.026 \\
 & {\scriptsize[+0.027; +0.037]} & {\scriptsize[+0.022; +0.032]} & {\scriptsize[+0.024; +0.034]} & {\scriptsize[+0.043; +0.054]} & {\scriptsize[+0.033; +0.045]} & {\scriptsize[+0.021; +0.032]} \\
F@2\%, after ICP & +0.020 & +0.023 & +0.026 & +0.028 & +0.023 & +0.008 \\
 & {\scriptsize[+0.016; +0.025]} & {\scriptsize[+0.018; +0.027]} & {\scriptsize[+0.021; +0.031]} & {\scriptsize[+0.023; +0.033]} & {\scriptsize[+0.017; +0.028]} & {\scriptsize[+0.003; +0.014]} \\
F@5\%, IoU frame & +0.031 & +0.027 & +0.027 & +0.038 & +0.033 & +0.016 \\
 & {\scriptsize[+0.027; +0.036]} & {\scriptsize[+0.022; +0.032]} & {\scriptsize[+0.022; +0.031]} & {\scriptsize[+0.033; +0.043]} & {\scriptsize[+0.027; +0.038]} & {\scriptsize[+0.011; +0.021]} \\
F@5\%, after ICP & +0.025 & +0.020 & +0.022 & +0.029 & +0.023 & +0.009 \\
 & {\scriptsize[+0.021; +0.029]} & {\scriptsize[+0.015; +0.024]} & {\scriptsize[+0.018; +0.027]} & {\scriptsize[+0.025; +0.034]} & {\scriptsize[+0.018; +0.028]} & {\scriptsize[+0.004; +0.014]} \\
\midrule
\multicolumn{7}{@{}l}{\emph{All parts, failures at zero}} \\
F@2\%, IoU frame & +0.030 & +0.020 & +0.022 & +0.137 & +0.150 & +0.128 \\
 & {\scriptsize[+0.024; +0.035]} & {\scriptsize[+0.015; +0.027]} & {\scriptsize[+0.016; +0.027]} & {\scriptsize[+0.131; +0.144]} & {\scriptsize[+0.143; +0.157]} & {\scriptsize[+0.122; +0.135]} \\
F@2\%, after ICP & +0.019 & +0.016 & +0.018 & +0.136 & +0.157 & +0.132 \\
 & {\scriptsize[+0.014; +0.025]} & {\scriptsize[+0.011; +0.022]} & {\scriptsize[+0.013; +0.024]} & {\scriptsize[+0.129; +0.143]} & {\scriptsize[+0.150; +0.164]} & {\scriptsize[+0.125; +0.139]} \\
\bottomrule
\end{tabular}

%% file: andrea/sand3d-ablations/tables/fscore_icp_means.tex
\begin{tabular}{@{}lccccccccc@{}}
\toprule
& \multicolumn{3}{c}{Sand3D} & \multicolumn{3}{c}{\texttt{bpy}} & \multicolumn{3}{c}{CadQuery} \\
\cmidrule(lr){2-4}\cmidrule(lr){5-7}\cmidrule(lr){8-10}
Seed & $0$ & $1$ & $2$ & $0$ & $1$ & $2$ & $0$ & $1$ & $2$ \\
\midrule
F@2\%, IoU frame & 0.510 & 0.496 & 0.496 & 0.476 & 0.468 & 0.467 & 0.470 & 0.471 & 0.479 \\
F@2\%, after ICP & 0.566 & 0.560 & 0.558 & 0.544 & 0.534 & 0.532 & 0.545 & 0.549 & 0.557 \\
ICP rotation (degrees) & 5.8 & 5.3 & 5.7 & 6.7 & 6.6 & 6.9 & 6.2 & 6.4 & 6.5 \\
\bottomrule
\end{tabular}

%% file: tables/sub_build_gaps.tex
\begin{tabular}{@{}l*{6}{c}@{}}
\toprule
 & \multicolumn{3}{c}{\sand{} $-$ \bpy} & \multicolumn{3}{c}{\sand{} $-$ \cadquery} \\
\cmidrule(lr){2-4}\cmidrule(lr){5-7}
Seed & $0$ & $1$ & $2$ & $0$ & $1$ & $2$ \\
\midrule
Build rate (pp) & \textminus{}0.3$^\dagger$ & \textminus{}1.4 & \textminus{}1.2 & +21.2 & +26.8 & +23.4 \\
 & {\scriptsize[\textminus{}1.0; +0.3]} & {\scriptsize[\textminus{}2.0; \textminus{}0.8]} & {\scriptsize[\textminus{}1.8; \textminus{}0.6]} & {\scriptsize[+20.3; +22.1]} & {\scriptsize[+25.8; +27.8]} & {\scriptsize[+22.4; +24.4]} \\
\bottomrule
\end{tabular}

%% file: andrea/sand3d-ablations/tables/card.tex
\begin{tabular}{llrrrrr}
\toprule
Language & Benchmark & Cases & Identical programs (\%) & Exec. L40S (\%) & Exec. L4 (\%) & Cases that flip (\%) \\
\midrule
Sand3D & RealCAD & 796 & 29 & 94.3 & 93.6 & 5.3 \\
Sand3D & P3D-Bench & 378 & 39 & 90.0 & 90.7 & 5.0 \\
\texttt{bpy} & RealCAD & 796 & 9 & 93.2 & 91.8 & 10.2 \\
\texttt{bpy} & P3D-Bench & 378 & 9 & 87.8 & 89.4 & 14.3 \\
CadQuery & RealCAD & 796 & 22 & 65.8 & 61.8 & 22.4 \\
CadQuery & P3D-Bench & 378 & 22 & 56.1 & 56.1 & 21.7 \\
\bottomrule
\end{tabular}

%% file: andrea/sand3d-ablations/tables/ood_runs.tex
\begin{tabular}{@{}lccccccccc@{}}
\toprule
& \multicolumn{3}{c}{Sand3D} & \multicolumn{3}{c}{\texttt{bpy}} & \multicolumn{3}{c}{CadQuery} \\
\cmidrule(lr){2-4}\cmidrule(lr){5-7}\cmidrule(lr){8-10}
Seed & $0$ & $1$ & $2$ & $0$ & $1$ & $2$ & $0$ & $1$ & $2$ \\
\midrule
\multicolumn{10}{@{}l}{\emph{RealCAD photos}} \\
Build rate (\%) & 94.2 & 90.1 & 86.6 & 90.3 & 89.3 & 88.6 & 59.9 & 51.8 & 61.6 \\
Solid IoU, built & 0.298 & 0.261 & 0.269 & 0.257 & 0.268 & 0.261 & 0.299 & 0.267 & 0.267 \\
\midrule
\multicolumn{10}{@{}l}{\emph{RealCAD renders}} \\
Build rate (\%) & 92.1 & 89.9 & 91.7 & 95.6 & 90.8 & 94.3 & 66.7 & 57.0 & 62.7 \\
Solid IoU, built & 0.368 & 0.344 & 0.368 & 0.360 & 0.372 & 0.352 & 0.376 & 0.327 & 0.362 \\
\midrule
\multicolumn{10}{@{}l}{\emph{RealCAD single-view renders}} \\
Build rate (\%) & 94.7 & 89.5 & 94.7 & 93.0 & 91.2 & 93.0 & 61.4 & 61.4 & 64.9 \\
Solid IoU, built & 0.399 & 0.376 & 0.380 & 0.364 & 0.372 & 0.357 & 0.435 & 0.390 & 0.453 \\
\midrule
\multicolumn{10}{@{}l}{\emph{P3D-Bench, failures at 0}} \\
Valid (\%) & 90.7 & 84.9 & 87.8 & 89.4 & 88.1 & 90.0 & 56.1 & 42.9 & 54.0 \\
Geo & 0.334 & 0.307 & 0.317 & 0.338 & 0.326 & 0.325 & 0.207 & 0.167 & 0.200 \\
F@1\% & 0.116 & 0.116 & 0.112 & 0.121 & 0.120 & 0.116 & 0.075 & 0.066 & 0.077 \\
\midrule
\multicolumn{10}{@{}l}{\emph{Token-limit stops (\%)}} \\
RealCAD & 0.5 & 1.0 & 4.7 & 0.6 & 1.9 & 0.5 & 1.1 & 0.4 & 1.0 \\
P3D-Bench & 0.5 & 3.7 & 4.2 & 1.8 & 2.1 & 0.8 & 0.0 & 0.0 & 1.6 \\
\bottomrule
\end{tabular}

%% file: tables/sub_ood_gaps.tex
\begin{tabular}{@{}l*{6}{c}@{}}
\toprule
 & \multicolumn{3}{c}{\sand{} $-$ \bpy} & \multicolumn{3}{c}{\sand{} $-$ \cadquery} \\
\cmidrule(lr){2-4}\cmidrule(lr){5-7}
Seed & $0$ & $1$ & $2$ & $0$ & $1$ & $2$ \\
\midrule
RealCAD photos, solid IoU & +0.034 & +0.018$^\dagger$ & +0.011$^\dagger$ & +0.002$^\dagger$ & +0.003$^\dagger$ & +0.007$^\dagger$ \\
 & {\scriptsize[+0.016; +0.053]} & {\scriptsize[\textminus{}0.002; +0.038]} & {\scriptsize[\textminus{}0.008; +0.029]} & {\scriptsize[\textminus{}0.017; +0.019]} & {\scriptsize[\textminus{}0.018; +0.026]} & {\scriptsize[\textminus{}0.011; +0.025]} \\
RealCAD renders, solid IoU & +0.016$^\dagger$ & \textminus{}0.019$^\dagger$ & +0.018$^\dagger$ & \textminus{}0.018$^\dagger$ & +0.017$^\dagger$ & +0.004$^\dagger$ \\
 & {\scriptsize[\textminus{}0.017; +0.050]} & {\scriptsize[\textminus{}0.054; +0.015]} & {\scriptsize[\textminus{}0.021; +0.058]} & {\scriptsize[\textminus{}0.048; +0.013]} & {\scriptsize[\textminus{}0.017; +0.051]} & {\scriptsize[\textminus{}0.036; +0.043]} \\
\pthreedbench, Geo & +0.005$^\dagger$ & \textminus{}0.015$^\dagger$ & +0.020 & +0.008$^\dagger$ & \textminus{}0.006$^\dagger$ & +0.020 \\
 & {\scriptsize[\textminus{}0.010; +0.021]} & {\scriptsize[\textminus{}0.035; +0.004]} & {\scriptsize[0.000; +0.038]} & {\scriptsize[\textminus{}0.008; +0.024]} & {\scriptsize[\textminus{}0.025; +0.012]} & {\scriptsize[+0.003; +0.037]} \\
\pthreedbench, F@1\% & +0.002$^\dagger$ & \textminus{}0.007$^\dagger$ & +0.009$^\dagger$ & +0.004$^\dagger$ & \textminus{}0.009$^\dagger$ & +0.006$^\dagger$ \\
 & {\scriptsize[\textminus{}0.009; +0.013]} & {\scriptsize[\textminus{}0.026; +0.010]} & {\scriptsize[\textminus{}0.005; +0.022]} & {\scriptsize[\textminus{}0.013; +0.019]} & {\scriptsize[\textminus{}0.026; +0.008]} & {\scriptsize[\textminus{}0.010; +0.022]} \\
\pthreedbench, F@5\% & +0.009$^\dagger$ & \textminus{}0.014$^\dagger$ & +0.027$^\dagger$ & +0.009$^\dagger$ & \textminus{}0.010$^\dagger$ & +0.040 \\
 & {\scriptsize[\textminus{}0.017; +0.034]} & {\scriptsize[\textminus{}0.043; +0.016]} & {\scriptsize[\textminus{}0.003; +0.059]} & {\scriptsize[\textminus{}0.019; +0.036]} & {\scriptsize[\textminus{}0.039; +0.015]} & {\scriptsize[+0.012; +0.069]} \\
\midrule
\multicolumn{7}{@{}l}{\emph{Parts all three languages build}} \\
RealCAD photos & 296 & 245 & 282 & 296 & 245 & 282 \\
RealCAD renders & 135 & 108 & 125 & 135 & 108 & 125 \\
\pthreedbench & 176 & 131 & 165 & 176 & 131 & 165 \\
\bottomrule
\end{tabular}

%% file: tables/sub_abl4.tex
\begin{tabular}{@{}l*{6}{c}@{}}
\toprule
 & \multicolumn{3}{c}{\sand{}} & \multicolumn{3}{c}{\articraftsdk{}} \\
\cmidrule(lr){2-4}\cmidrule(lr){5-7}
Seed & $0$ & $1$ & $2$ & $0$ & $1$ & $2$ \\
\midrule
\multicolumn{7}{@{}l}{\emph{Unseen categories}} \\
Build rate (\%) & 81.8 & 86.0 & 85.8 & 43.0 & 45.8 & 49.4 \\
IoU, assets it builds & 0.267 & 0.275 & 0.267 & 0.270 & 0.261 & 0.249 \\
F@2\%, assets it builds & 0.420 & 0.438 & 0.430 & 0.438 & 0.442 & 0.421 \\
Token-limit stops (\%) & 11 & 8 & 6 & 49 & 44 & 35 \\
\midrule
\multicolumn{7}{@{}l}{\emph{Training assets}} \\
Build rate (\%) & 77.1 & 84.5 & 82.0 & 37.5 & 36.0 & 43.0 \\
IoU, assets it builds & 0.256 & 0.237 & 0.245 & 0.227 & 0.247 & 0.205 \\
F@2\%, assets it builds & 0.395 & 0.379 & 0.390 & 0.368 & 0.385 & 0.345 \\
Token-limit stops (\%) & 17 & 11 & 12 & 55 & 57 & 43 \\
\midrule
\multicolumn{7}{@{}l}{\emph{Unseen categories, built / generations}} \\
Ends on its own & 386 / 419 & 406 / 436 & 405 / 442 & 203 / 242 & 216 / 264 & 233 / 305 \\
Cut at the token limit & 0 / 53 & 0 / 36 & 0 / 30 & 0 / 230 & 0 / 208 & 0 / 167 \\
\bottomrule
\end{tabular}

%% file: tables/sub_abl4_gaps.tex
\begin{tabular}{@{}l*{6}{c}@{}}
\toprule
 & \multicolumn{3}{c}{Unseen categories} & \multicolumn{3}{c}{Training assets} \\
\cmidrule(lr){2-4}\cmidrule(lr){5-7}
Seed & $0$ & $1$ & $2$ & $0$ & $1$ & $2$ \\
\midrule
Build rate (pp) & +38.8 & +40.2 & +36.4 & +39.6 & +48.5 & +39.0 \\
 & {\scriptsize[+33.3; +44.3]} & {\scriptsize[+35.0; +45.6]} & {\scriptsize[+31.1; +41.7]} & {\scriptsize[+34.1; +44.9]} & {\scriptsize[+43.2; +53.6]} & {\scriptsize[+33.7; +44.3]} \\
IoU, assets both build & +0.017$^\dagger$ & +0.033 & +0.043 & +0.035 & \textminus{}0.001$^\dagger$ & +0.042 \\
 & {\scriptsize[\textminus{}0.012; +0.047]} & {\scriptsize[+0.005; +0.059]} & {\scriptsize[+0.018; +0.071]} & {\scriptsize[+0.006; +0.063]} & {\scriptsize[\textminus{}0.028; +0.026]} & {\scriptsize[+0.018; +0.068]} \\
F@2\%, assets both build & +0.028$^\dagger$ & +0.032$^\dagger$ & +0.057 & +0.050 & \textminus{}0.001$^\dagger$ & +0.042 \\
 & {\scriptsize[\textminus{}0.010; +0.068]} & {\scriptsize[\textminus{}0.004; +0.068]} & {\scriptsize[+0.025; +0.090]} & {\scriptsize[+0.012; +0.091]} & {\scriptsize[\textminus{}0.037; +0.035]} & {\scriptsize[+0.002; +0.081]} \\
\bottomrule
\end{tabular}

%% file: andrea/sand3d-ablations/tables/simready.tex
\begin{tabular}{@{}lcccccccccccc@{}}
\toprule
& \multicolumn{6}{c}{Trained on Articraft} & \multicolumn{6}{c}{Trained on 3DCodeVerse} \\
\cmidrule(lr){2-7}\cmidrule(lr){8-13}
& \multicolumn{3}{c}{Sand3D} & \multicolumn{3}{c}{Articraft SDK} & \multicolumn{3}{c}{Sand3D} & \multicolumn{3}{c}{CadQuery} \\
\cmidrule(lr){2-4}\cmidrule(lr){5-7}\cmidrule(lr){8-10}\cmidrule(lr){11-13}
Seed & $0$ & $1$ & $2$ & $0$ & $1$ & $2$ & $0$ & $1$ & $2$ & $0$ & $1$ & $2$ \\
\midrule
\multicolumn{13}{@{}l}{\emph{SimReady}} \\
Build rate (\%) & 47.0 & 58.6 & 55.5 & 14.6 & 16.8 & 21.4 & 49.7 & 63.1 & 52.8 & 26.3 & 20.5 & 25.1 \\
IoU, assets it builds & 0.187 & 0.175 & 0.177 & 0.165 & 0.158 & 0.159 & 0.198 & 0.162 & 0.170 & 0.147 & 0.159 & 0.175 \\
F@2\%, assets it builds & 0.233 & 0.226 & 0.222 & 0.252 & 0.224 & 0.249 & 0.218 & 0.193 & 0.188 & 0.192 & 0.192 & 0.201 \\
Token-limit stops (\%) & 46 & 35 & 37 & 78 & 75 & 65 & 42 & 29 & 38 & 60 & 67 & 62 \\
\midrule
\multicolumn{13}{@{}l}{\emph{Articraft, unseen categories}} \\
Build rate (\%) & 81.8 & 86.0 & 85.8 & 43.0 & 45.8 & 49.4 & 72.9 & 76.9 & 76.7 & 36.4 & 32.2 & 36.4 \\
IoU, assets it builds & 0.267 & 0.275 & 0.267 & 0.270 & 0.261 & 0.249 & 0.235 & 0.234 & 0.240 & 0.213 & 0.189 & 0.193 \\
F@2\%, assets it builds & 0.420 & 0.438 & 0.430 & 0.438 & 0.442 & 0.421 & 0.373 & 0.370 & 0.372 & 0.343 & 0.326 & 0.339 \\
Token-limit stops (\%) & 11 & 8 & 6 & 49 & 44 & 35 & 14 & 10 & 11 & 56 & 55 & 51 \\
\bottomrule
\end{tabular}

%% file: tables/sub_simready_gaps.tex
\begin{tabular}{@{}l*{6}{c}@{}}
\toprule
 & \multicolumn{3}{c}{\sand{} $-$ \articraftsdk{}} & \multicolumn{3}{c}{\sand{} $-$ \cadquery{}, \codeverse{}} \\
\cmidrule(lr){2-4}\cmidrule(lr){5-7}
Seed & $0$ & $1$ & $2$ & $0$ & $1$ & $2$ \\
\midrule
Build rate (pp) & +32.4 & +41.8 & +34.1 & +23.4 & +42.5 & +27.8 \\
 & {\scriptsize[+27.8; +37.3]} & {\scriptsize[+37.1; +46.7]} & {\scriptsize[+29.4; +38.7]} & {\scriptsize[+18.0; +28.6]} & {\scriptsize[+37.7; +47.4]} & {\scriptsize[+22.7; +32.6]} \\
Build rate, one per family (pp) & +31.9 & +45.1 & +29.9 & +19.2 & +42.9 & +27.2 \\
 & {\scriptsize[+25.8; +37.6]} & {\scriptsize[+39.0; +51.4]} & {\scriptsize[+24.4; +36.0]} & {\scriptsize[+12.4; +25.8]} & {\scriptsize[+36.5; +48.9]} & {\scriptsize[+21.1; +33.5]} \\
IoU, assets both build & +0.027$^\dagger$ & +0.059 & +0.017$^\dagger$ & +0.040 & \textminus{}0.036 & \textminus{}0.003$^\dagger$ \\
 & {\scriptsize[\textminus{}0.037; +0.095]} & {\scriptsize[+0.021; +0.097]} & {\scriptsize[\textminus{}0.014; +0.052]} & {\scriptsize[+0.002; +0.076]} & {\scriptsize[\textminus{}0.074; \textminus{}0.005]} & {\scriptsize[\textminus{}0.037; +0.034]} \\
F@2\%, assets both build & \textminus{}0.013$^\dagger$ & +0.027$^\dagger$ & \textminus{}0.002$^\dagger$ & +0.012$^\dagger$ & \textminus{}0.024$^\dagger$ & \textminus{}0.023$^\dagger$ \\
 & {\scriptsize[\textminus{}0.095; +0.060]} & {\scriptsize[\textminus{}0.026; +0.081]} & {\scriptsize[\textminus{}0.045; +0.044]} & {\scriptsize[\textminus{}0.025; +0.048]} & {\scriptsize[\textminus{}0.070; +0.021]} & {\scriptsize[\textminus{}0.062; +0.019]} \\
Assets both build & 47 & 60 & 90 & 86 & 79 & 89 \\
\bottomrule
\end{tabular}

%% file: tables/sub_errors.tex
\begin{tabular}{@{}lrrrrrrrrr}
\toprule
 & \multicolumn{3}{c}{\sand{}} & \multicolumn{3}{c}{\bpy{}} & \multicolumn{3}{c}{\cadquery{}} \\
\cmidrule(lr){2-4}\cmidrule(lr){5-7}\cmidrule(lr){8-10}
Cause (\% of the test parts) & $0$ & $1$ & $2$ & $0$ & $1$ & $2$ & $0$ & $1$ & $2$ \\
\midrule
truncated generation & 0.11 & 0.61 & 0.62 & 0.07 & 0.08 & 0.04 & 0.07 & 0.04 & 0.08 \\
does not parse & 0.25 & 0.04 & 0.08 & 0.23 & 0.18 & 0.21 & 0.09 & 0.17 & 0.09 \\
undefined variable & 0.18 & 0.17 & 0.43 & 1.29 & 1.30 & 1.28 & 0.29 & 0.39 & 0.45 \\
invented API (function, attribute, keyword) & 0.22 & 0.30 & 0.28 & 0.15 & 0.22 & 0.23 & 0.09 & 0.24 & 0.06 \\
argument of the wrong kind or count & 0.21 & 0.39 & 0.28 & 0.83 & 0.94 & 1.13 & 0.21 & 0.19 & 0.23 \\
edge, face or object that is not there & 2.05 & 2.16 & 2.39 & 0.18 & 0.29 & 0.17 & 2.05 & 3.05 & 2.99 \\
fillet or chamfer the geometry does not carry & 1.76 & 2.18 & 1.69 & 0.28 & 0.32 & 0.19 & 21.14 & 26.71 & 23.55 \\
other value the geometry cannot take & 0.40 & 0.53 & 0.42 & 0.32 & 0.25 & 0.24 & 1.53 & 1.30 & 1.12 \\
kernel failure or crash, elsewhere & 0.00 & 0.00 & 0.00 & 0.79 & 0.80 & 0.82 & 0.76 & 1.05 & 0.89 \\
runs, leaves no mesh & 0.00 & 0.00 & 0.00 & 0.57 & 0.54 & 0.59 & 0.00 & 0.00 & 0.00 \\
timeout & 0.01 & 0.09 & 0.01 & 0.12 & 0.16 & 0.13 & 0.08 & 0.08 & 0.07 \\
other & 0.01 & 0.08 & 0.07 & 0.02 & 0.06 & 0.03 & 0.07 & 0.08 & 0.16 \\
\midrule
all failures & 5.20 & 6.55 & 6.27 & 4.85 & 5.14 & 5.06 & 26.38 & 33.30 & 29.69 \\
silent failure (built, nearly empty or IoU $<$ 0.05) & 2.04 & 2.66 & 2.34 & 4.00 & 3.73 & 4.17 & 1.86 & 2.68 & 2.54 \\
\bottomrule
\end{tabular}

%% file: andrea/sand3d-ablations/tables/repair.tex
\begin{tabular}{@{}lccccccccc@{}}
\toprule
& \multicolumn{3}{c}{Sand3D} & \multicolumn{3}{c}{\texttt{bpy}} & \multicolumn{3}{c}{CadQuery} \\
\cmidrule(lr){2-4}\cmidrule(lr){5-7}\cmidrule(lr){8-10}
Seed & $0$ & $1$ & $2$ & $0$ & $1$ & $2$ & $0$ & $1$ & $2$ \\
\midrule
failures (\% of the 10{,}000 parts) & 5.2 & 6.6 & 6.3 & 4.9 & 5.1 & 5.1 & 26.4 & 33.3 & 29.7 \\
fillets, chamfers and bevels (\% of the failures) & 72 & 67 & 67 & 11 & 10 & 10 & 84 & 84 & 82 \\
no call to cut (\% of the failures) & 8 & 11 & 11 & 35 & 31 & 34 & 3 & 3 & 3 \\
\midrule
repaired by one cut (\% of the failures) & 72.5 & 68.4 & 65.9 & 13.0 & 13.2 & 16.0 & 85.4 & 81.9 & 81.3 \\
\quad in a fillet, chamfer or bevel (\%) & 90.7 & 92.3 & 89.5 & 28.8 & 16.0 & 32.7 & 94.0 & 90.9 & 90.9 \\
\quad elsewhere (\%) & 24.5 & 18.8 & 17.5 & 11.1 & 12.9 & 14.2 & 40.9 & 33.0 & 36.4 \\
\midrule
build rate, measured (\%) & 94.8 & 93.5 & 93.7 & 95.1 & 94.8 & 94.9 & 73.6 & 66.7 & 70.3 \\
build rate after one cut (\%) & 98.6 & 97.9 & 97.9 & 95.8 & 95.5 & 95.8 & 96.2 & 94.0 & 94.5 \\
\midrule
IoU, parts repaired & 0.436 & 0.417 & 0.427 & 0.450 & 0.455 & 0.361 & 0.433 & 0.419 & 0.438 \\
IoU, parts built at first & 0.514 & 0.501 & 0.488 & 0.474 & 0.466 & 0.459 & 0.480 & 0.464 & 0.472 \\
F@2\%, parts repaired & 0.454 & 0.401 & 0.442 & 0.486 & 0.476 & 0.385 & 0.424 & 0.427 & 0.449 \\
F@2\%, parts built at first & 0.509 & 0.496 & 0.496 & 0.476 & 0.468 & 0.467 & 0.470 & 0.471 & 0.479 \\
\bottomrule
\end{tabular}

%% file: tables/writing_seeds.tex
\begin{tabular}{@{}lrrrrrrrrr@{}}
\toprule
 & \multicolumn{3}{c}{Built (\%)} & \multicolumn{3}{c}{Token limit (\%)} & \multicolumn{3}{c}{IoU, built} \\
\cmidrule(lr){2-4}\cmidrule(lr){5-7}\cmidrule(l){8-10}
Writing & $0$ & $1$ & $2$ & $0$ & $1$ & $2$ & $0$ & $1$ & $2$ \\
\midrule
Released, plan first & 55.1 & 53.6 & 57.6 & 0.9 & 2.7 & 0.8 & 0.156 & 0.152 & 0.157 \\
Plan last & 48.1 & 50.2 & 47.2 & 2.1 & 4.2 & 2.5 & 0.158 & 0.151 & 0.170 \\
Plan last, reversed$^{\dagger}$ & 53.6 & 52.7 & 49.8 & 3.2 & 3.0 & 4.2 & 0.162 & 0.159 & 0.157 \\
Plan parameters on top & 32.4 & 33.7 & 35.0 & 15.5 & 13.6 & 10.2 & 0.178 & 0.178 & 0.162 \\
Every literal on top & 1.9 & 1.9 & 1.5 & 75.6 & 75.9 & 66.7 & 0.101 & 0.170 & 0.092 \\
Named constants$^{\dagger}$ & 56.2 & 57.0 & 57.8 & 1.1 & 0.8 & 1.1 & 0.149 & 0.151 & 0.161 \\
\bottomrule
\end{tabular}

%% file: sections/A7-bytecode.tex
\section{A compiled, flat encoding of the language}
\label{sec:appendix-bytecode}

This appendix measures what the readability of \sand costs, the trade-off named in \cref{sec:intro}.
We compiled every program of the corpus into a flat bytecode: one call per line, an upper-case opcode and its evaluated arguments, with no variable names, no named constants and no arithmetic.
A decompiler turns the bytecode back into an executable program.
The example below takes \res{bc.example.bytecode} tokens in bytecode, against \res{bc.example.source} for the same program in \sand.

\begin{lstlisting}[style=figcode]
RECT 100 80
A EXTRUDE _ 5
HOLE A 40
RING 4 30 angle= 360
HOLE A 6 on= _
CHAMFER A 2 edges= top
\end{lstlisting}

\textbf{Protocol.}
Of the \res{bc.corpus} programs of the single-part pool (\cref{sec:appendix-sand3d-pool}), \res{bc.compiled.pct}\% compile, and the others were removed.
We trained \qwenbase-\twoB on \res{bc.train} objects with the same recipe for every arm: full fine-tuning, a frozen vision encoder, \res{bc.epochs} epochs and one seed.
Each model is evaluated on the \res{bc.test} \zerotocad test parts, from four renders, with one greedy attempt, by volumetric IoU, and a failure scores zero.
These runs are separate from those of \cref{sec:substrate}: the source-language arm is not the \sand model of \cref{tab:substrate}, and the two are not compared.

\begin{table}[h]
\centering
\caption{\textbf{A flat bytecode is easier to write than \sand, and harder to read.} \qwenbase-\twoB trained on the same \res{bc.train} objects in each encoding, one seed per arm, evaluated on the \res{bc.test} \zerotocad test parts. IoU counts a failure as zero, and tokens are the median length of a generated program.}
\label{tab:bytecode}
\small
\begin{tabular}{@{}lccc@{}}
\toprule
Encoding & IoU & Executes (\%) & Tokens \\
\midrule
\sand, the source language & \res{bc.source.iou} & \res{bc.source.exec} & $\approx$\res{bc.source.tokens} \\
Bytecode & \textbf{\res{bc.bytecode.iou}} & \textbf{\res{bc.bytecode.exec}} & \res{bc.bytecode.tokens} \\
Bytecode, with added tokens & \res{bc.bytecode-tokens.iou} & \res{bc.bytecode-tokens.exec} & \res{bc.bytecode-tokens.tokens} \\
Bytecode, with mined macros & \res{bc.bytecode-macros.iou} & \res{bc.bytecode-macros.exec} & \textbf{\res{bc.bytecode-macros.tokens}} \\
\bottomrule
\end{tabular}
\end{table}

\textbf{Results.}
The bytecode raises IoU by \res{bc.gap} (\res{bc.level}\% bootstrap interval \res{bc.gap.lo} to \res{bc.gap.hi}) while it writes \res{bc.tokens.ratio} times fewer tokens (\cref{tab:bytecode}).
For scale, three seeds of the source-language baseline differ by about \res{bc.seed.spread}.
Adding tokens to the vocabulary brings no gain.
Compressing further with mined macros lowers the score, as the model often passes a macro the wrong number of arguments.

\textbf{What we keep.}
A more compact encoding is easier to write, but the bytecode loses the names and the structure a person needs to read and correct the asset.
We therefore keep the language as compact as readability allows, not as compact as possible.

\textbf{Limitations.}
Each arm has one seed, at a single data scale.
The bytecode changes both the syntax and the writing style, and this ablation does not separate the two.

%% file: figures/gallery-raw.tex
\section{Every output on the free prompts}
\label{sec:appendix-gallery-raw}

\begin{figure*}[p]
  \centering
  \includegraphics[width=\textwidth]{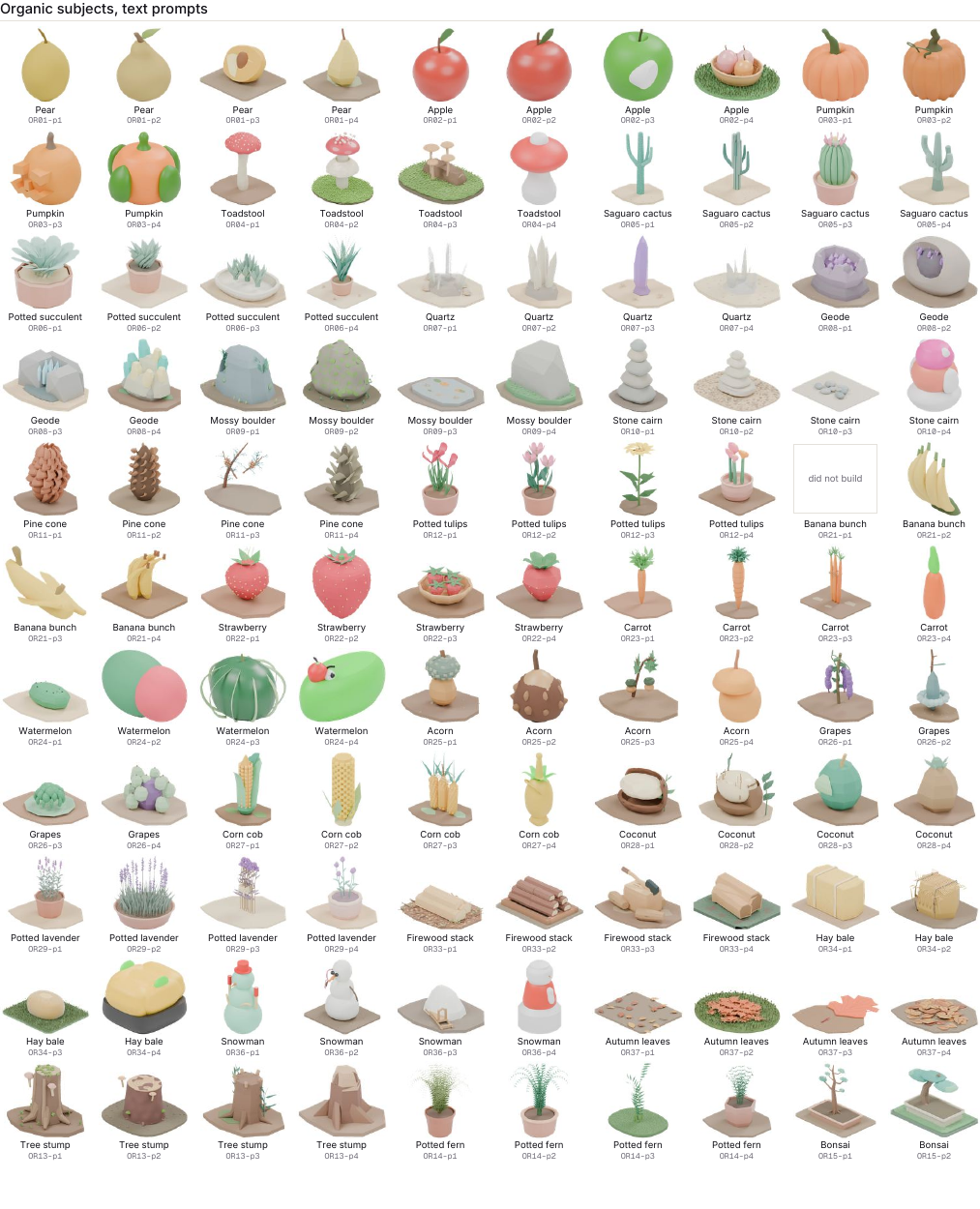}
  \caption{Every greedy output of \dustNine on the free prompts, no selection: subject and prompt identifier under each asset, an empty cell where the program did not build.}
  \label{fig:gallery-raw}
\end{figure*}

\begin{figure*}[p]
  \centering
  \includegraphics[width=\textwidth]{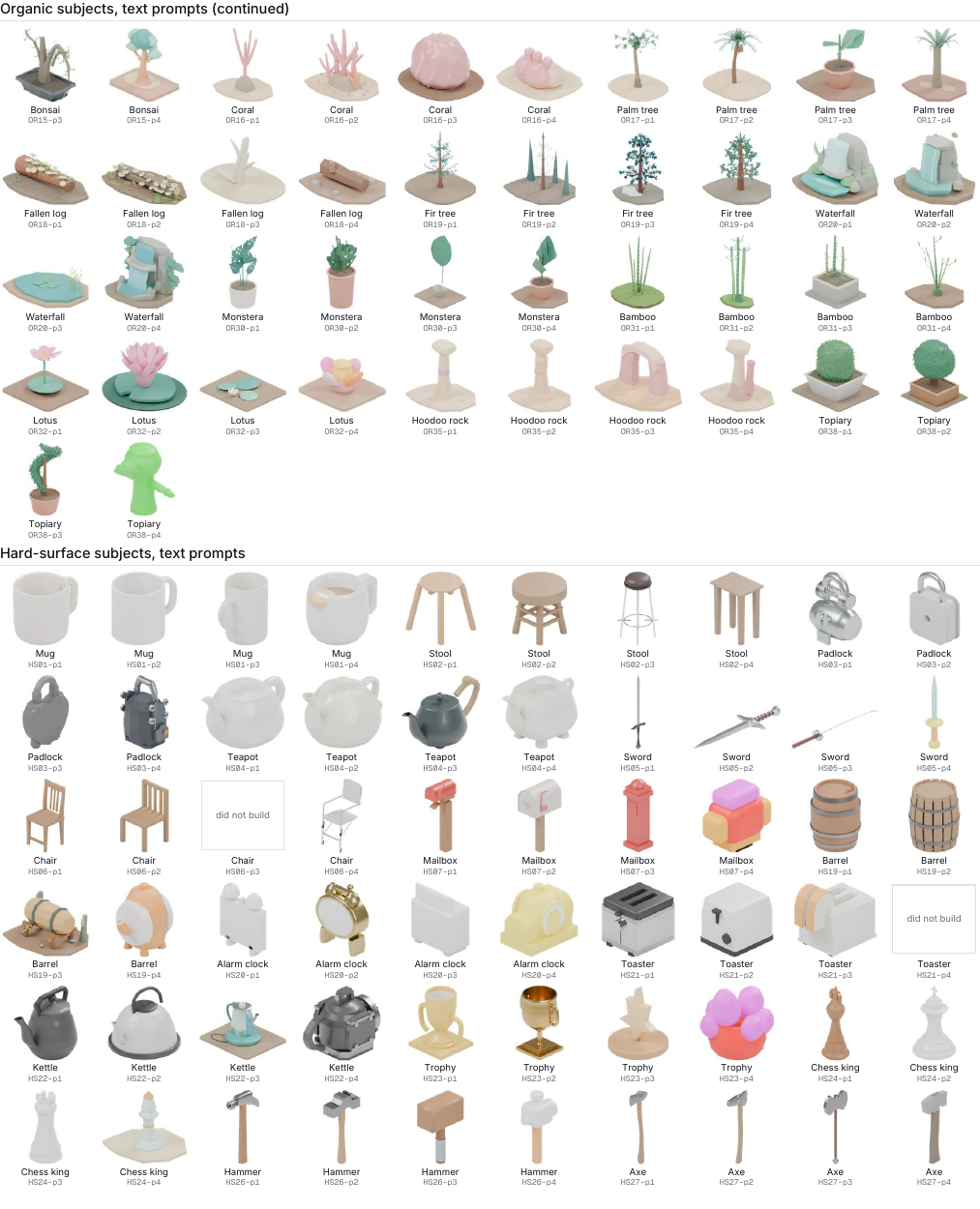}
  \caption{Every greedy output of \dustNine on the free prompts (continued, 2 of 4).}
  \label{fig:gallery-raw-2}
\end{figure*}

\begin{figure*}[p]
  \centering
  \includegraphics[width=\textwidth]{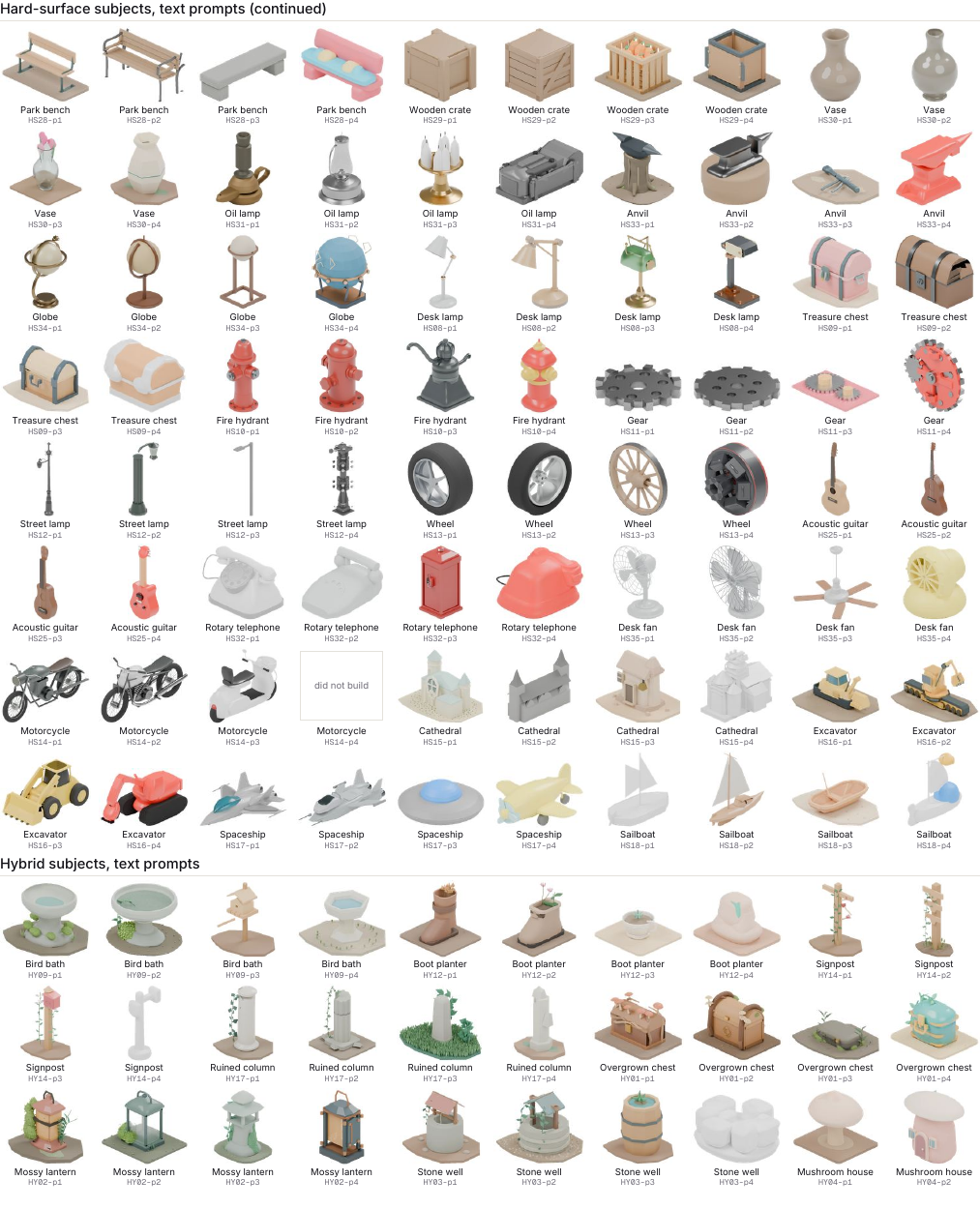}
  \caption{Every greedy output of \dustNine on the free prompts (continued, 3 of 4).}
  \label{fig:gallery-raw-3}
\end{figure*}

\begin{figure*}[p]
  \centering
  \includegraphics[width=\textwidth]{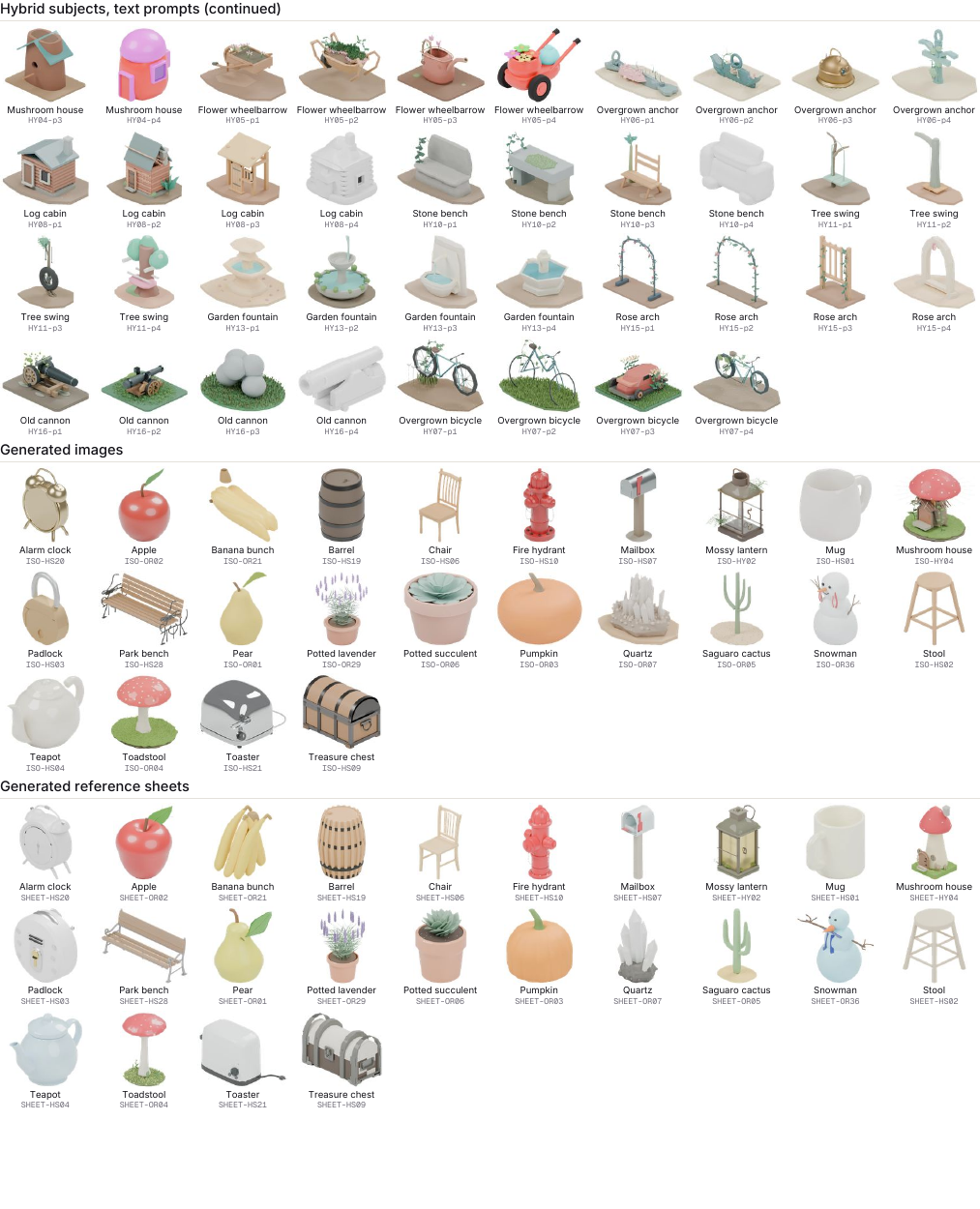}
  \caption{Every greedy output of \dustNine on the free prompts (continued, 4 of 4).}
  \label{fig:gallery-raw-4}
\end{figure*}

The unmarked assets of \cref{fig:teaser} and the assets of \cref{fig:gallery-prompts} were chosen among the outputs of \dustNine on free prompts written for a separate gallery, not taken from a benchmark.
\Crefrange{fig:gallery-raw}{fig:gallery-raw-4} show all of them, without selection: the greedy first attempt on each of the \res{gallery.raw.n} prompts, of which \res{gallery.raw.built} built an asset, in the order of the gallery.
Each cell gives the subject of the prompt and its identifier, and the inputs are not shown.

